%% file: main.tex
\pdfoutput=1
\documentclass{article}

\PassOptionsToPackage{numbers,sort&compress}{natbib}
\usepackage[preprint]{neurips_2026}

\usepackage[utf8]{inputenc}
\usepackage[T1]{fontenc}

\usepackage{amsmath}
\usepackage{amssymb}
\usepackage{amsfonts}
\usepackage{graphicx}
\usepackage{booktabs}
\usepackage{array}
\usepackage{longtable}
\usepackage{listings}
\usepackage{xcolor}
\usepackage{url}
\usepackage{microtype}
\usepackage[hidelinks,breaklinks=true]{hyperref}


\makeatletter
\long\def\@makecaption#1#2{%
  \vskip\abovecaptionskip
  \sbox\@tempboxa{\small #1: #2}%
  \ifdim \wd\@tempboxa >\hsize
    {\small #1: #2\par}%
  \else
    \global\@minipagefalse
    \hb@xt@\hsize{\hfil\box\@tempboxa\hfil}%
  \fi
  \vskip\belowcaptionskip}
\makeatother

\graphicspath{{figures/}}

\title{The Autonomous Research Compiler for Physics-Verified Device Design}

\author{%
  Rui Ding$^{1,3}$ \qquad Junhong Chen$^{1,3}$ \qquad Yuxin Chen$^{2}$ \\[4pt]
  $^{1}$Pritzker School of Molecular Engineering, University of Chicago, Chicago, IL 60637, USA \\
  $^{2}$Department of Computer Science, University of Chicago, Chicago, IL 60637, USA \\
  $^{3}$Chemical Sciences and Engineering Division, Argonne National Laboratory, Lemont, IL 60439, USA \\[4pt]
  \texttt{ruiding@uchicago.edu}, \texttt{junhongchen@uchicago.edu}, \texttt{chenyuxin@uchicago.edu}
}

\begin{document}

\input{bib_order}

\maketitle

\input{body}

\clearpage
\bibliographystyle{unsrtnat}
\bibliography{refs}

\appendix
\input{appendix}

\end{document}

%% file: bib_order.tex
\nocite{ref1,ref2,ref3,ref4,ref5,ref6,ref7,ref8,ref9,ref10,ref11,ref12,ref13,ref14,ref15,ref16,ref17,ref18,ref19,ref20,ref21,ref22,ref23,ref24,ref25,ref26,ref27,ref28,ref29,ref30,ref31,ref32,ref33,ref34,ref35,ref36,ref37,ref38,ref39,ref40,ref41,ref42,ref43,ref44,ref45,ref46,ref47,ref48,ref49,ref50,ref51,ref53,ref54,ref55,ref56,ref57,ref58}

%% file: body.tex
\begin{abstract}
The Autonomous Research Compiler (ARC) compiles 1,388,735 full-text scientific papers into 5,550,692 typed device graphs and runs a physics-verified closed research loop over them. Functional devices such as field-effect sensors, water electrolyzers, batteries, solar cells, and adsorption beds are coupled multi-component assemblies whose literature interleaves multiple devices, controls, and test rigs in prose. Our prior Text--Twin--Translation framework compiled one field-effect sensor template; no existing model or AI agent compiles structured device representations across device classes at corpus scale. Before reading any paper, ARC fixes a schema of 13 device families, 93 device architectures, 231 component roles, and 22 shared physical relations, and its compiler emits only schema-admissible graphs. Over those graphs, an orchestrator allocates compute across six specialist modules, a single universal device twin trained across all 93 architectures ranks component substitutions, and 49 fail-closed physics engines hold sole authority to certify or reject scientific claims. Unlike LLM-only agent workflows, no claim stands without executable physics verification. Across 25 computational co-design problems refereed by physics engines, ARC scores 94.71 against 74.38 and 70.30 for two commercial frontier models equipped with web search and code execution. In all 50 responses, neither frontier model abstained once, even on a negative control whose incomplete physical evidence forbids any claim.
\end{abstract}

\section{Introduction}

Ask a frontier reasoning model with web search and live code execution to design a functional device, and it produces a fluent specification even when physical laws forbid it. Across 25 engineering design briefs refereed by physics solvers in this work, two commercial frontier models proposed a sweat-chloride transistor that reads backwards, an rGO channel ranked on an invented Fermi velocity 19.2$\times$ off the exact inverse capacitance, an adsorbed-gas vessel that overruns its thermal budget by 2.3$\times$ once its heat of adsorption is measured, and catalysts whose hydroxyl adsorbate slides 1.43--1.69~\AA\ off the active site. None of their 50 responses abstained.

Molecules have molecular graphs, crystals have periodic lattices, and code-native benchmarks return scalar scores \cite{ref1,ref2,ref3,ref4,ref5,ref6,ref7,ref8}. A functional device is not a larger molecule. Field-effect sensors, water electrolyzers, batteries, solar cells, and adsorption beds are assembled physical systems whose measurable response follows
\begin{equation}
  y=F(\mathcal{M},\mathcal{R},\mathcal{G},\mathcal{P},\mathcal{C},\mathcal{Q},\mathcal{H})+\epsilon,
\label{eq:response}
\end{equation}
where constituent materials $\mathcal{M}$ occupy functional roles $\mathcal{R}$ within a typed topology $\mathcal{G}$, and the observed output varies with fabrication $\mathcal{P}$, operating conditions $\mathcal{C}$, measurement protocol $\mathcal{Q}$, and latent history $\mathcal{H}$. Because these factors couple non-additively, the same compound acts as a different physical intervention in a transistor channel, a catalyst support, or a selective barrier (Appendix~\ref{app:A.2}).

That coupling makes labeled device data structurally scarce. Experimental characterization and high-fidelity simulation are expensive, and published devices populate only a sparse, uneven corner of the joint space in Equation~\ref{eq:response} \cite{ref37,ref38,ref39,ref40,ref41,ref42,ref43,ref44}. Training cross-domain models therefore requires mining literature at million-paper scale, where individual articles mix multiple devices, control samples, and test rigs in prose. Without structural constraints, automated extractors merge components from separate devices or bind measurements to the wrong specimen, turning extraction errors into systematic false physics across the training distribution \cite{ref9,ref10,ref11,ref12,ref13,ref14,ref15,ref16,ref17,ref18}. Autonomous discovery of functional devices requires a \emph{structured device representation} recording, for every individual device, which material fills which role, how the parts connect, under what conditions each property was measured, and what the source paper left unreported.

Consider a concrete example from our recorded runs: a remote-gate field-effect sensor for aqueous perfluorooctane sulfonate (PFOS) under the schema architecture \texttt{field\_effect\_device|\allowbreak{}remote\_electrolyte\_gated}. ARC's compiler maps the paper's materials $\mathcal{M}$ into typed roles $\mathcal{R}$ (including a mono-amino-$\beta$-cyclodextrin recognition layer, tap-water gating electrolyte, and PFOS analyte), wires only schema-legal physical relations $\mathcal{G}$, binds the response to explicit bias conditions ($V_g = -0.2$~V, $V_d = 0.05$~V), and stamps unreported fields with availability masks instead of fabricating defaults. To evaluate a design change, the universal device twin freezes the architecture and test conditions, swaps a component from the canonical entity library, and scores the candidate in 5.2~s. When the leading candidate reaches OmniPhysVerifier, coupled physics engines test it against explicit tolerances; in this recorded loop, the verifier refused an overclaimed 10~ppt detection point whose predicted shift missed measurement by 26.49~mV against a 16.71~mV limit, forcing the orchestrator to revise the plan and commit only the training-supported 4~ppt computational operating point with unverified detection-limit claims marked \texttt{not\_claimed} (Appendix~\ref{app:A.25.2}).

Our prior Text--Twin--Translation (T$^3$) framework proved that a structured device representation enables large-scale screening, extracting 28 device-context fields from more than 1,600 papers into one fixed field-effect-transistor (FET) template to screen over 123 million molecules \cite{ref40,ref41}. Extending that idea across materials and device science hits a hard barrier unless the taxonomy, component roles, and legal physical relations are locked before reading the corpus. Existing scientific AI systems stop before this barrier. Language models maintain no typed device graph, scientific extractors output isolated facts without resolving canonical device instances, and autonomous laboratories or research agents start only after researchers have supplied the target object, allowable interventions, and evaluator \cite{ref23,ref24,ref25,ref26,ref27,ref28,ref30,ref31,ref32,ref33,ref34,ref35,ref36,ref45,ref46,ref47,ref48,ref49,ref50,ref51,ref53,ref54,ref55,ref56,ref57,ref58} (Appendix~\ref{app:A.4}).

The Autonomous Research Compiler (ARC) solves both halves of this problem. Before extraction begins, ARC locks a frozen schema of 13 device families, 93 device architectures, 22 globally shared physical relations, and 231 component roles, embedding the T$^3$ FET template \cite{ref41} as one architecture among the 93. Over the resulting device graphs, a code-executing orchestrator allocates effort across six specialist modules, a universal device twin ranks component substitutions, and OmniPhysVerifier executes physics solvers as the sole module permitted to authorize or refuse claims \cite{ref29}. Specialists never invoke one another; an adverse verdict forces the orchestrator to revise the plan and cannot be overridden or relabeled.

ARC establishes three results at corpus scale.
\begin{itemize}
  \item \emph{Schema-bounded compilation at million-paper scale.} Enforcing 7,716 domain--range rules across 13 device families and 93 architectures, the compiler converts 1,388,735 full-text papers into 5,550,692 typed device graphs containing 115,426,325 nodes and 54,548,746 edges, conserving counts at every stage (\S3.2, \S4.3).
  \item \emph{Cross-family transfer inside one universal device twin.} Keying message passing on 169 shared coarse interaction blocks lets a single model trained on 5,002,881 labeled measurements span all 93 architectures and 108 prediction heads. Across a 302$\times$ range in family corpus size, accuracy decouples from paper volume (Spearman $\rho = -0.01$): field-effect devices hold only 2.2\% of compiled graphs yet rank first in accuracy at 0.936 / 0.945 / 0.923 across their three prediction heads (\S4.3).
  \item \emph{Executable physics as the binding arbiter.} Across 38 registered studies and 25 physics-refereed co-design briefs, 49 fail-closed engines discover 7 new optima via widened sweeps (including a 33.3$\times$ jump in certified electrolyzer turndown), trigger plan revisions in 21 of 24 recorded closed loops, and let ARC outscore two commercial frontier models by more than 20 points while refusing uncertifiable designs (\S4.1, \S4.2, \S4.5).
\end{itemize}

\section{Related Work}

Materials AI has developed object-centric models for molecules and crystals \cite{ref1,ref2,ref3,ref4,ref5,ref6,ref7,ref8}, text extractors that mine records from scientific articles \cite{ref9,ref10,ref11,ref12,ref13,ref14,ref15,ref16}, knowledge-graph foundation models \cite{ref17,ref18}, and domain-specific digital twins \cite{ref19,ref20,ref21,ref22}. Parallel work on autonomous research spans code-native and hypothesis agents \cite{ref25,ref26,ref27,ref47}, chemistry and computational-materials tool agents \cite{ref23,ref24,ref28,ref45,ref46,ref48}, self-driving laboratories \cite{ref30,ref31,ref32,ref33,ref34,ref35,ref36,ref49,ref50,ref51,ref54}, and evidence- and memory-centric research systems \cite{ref53,ref55,ref56,ref57,ref58}. Across all eight classes, researchers supply the physical representation, permissible interventions, and evaluation oracle before automation begins (Table~\ref{tab:related}; Appendices~\ref{app:A.4} and \ref{app:A.9}). ARC is the only system that compiles physically typed device graphs from corpus-scale literature and requires executable physics verification before authorizing any claim \cite{ref29,ref43,ref55}, encoding component coexistence, legal physical relations, measurement conditions, and solver jurisdiction in one auditable contract.

\begin{table}[t]
  \centering
  \caption{ARC compared with the eight system classes it builds on. \checkmark\ provided; $\circ$ partial; -- absent. Corpus scale denotes million-paper full-text compilation.}
  \label{tab:related}
  \footnotesize
  \setlength{\tabcolsep}{3pt}
  \begin{tabular}{@{}>{\raggedright\arraybackslash}p{4.6cm}ccccc@{}}
    \toprule
    \textbf{System class} & \shortstack{\textbf{Device record}\\\textbf{from literature}} & \shortstack{\textbf{Typed roles and}\\\textbf{topology across}\\\textbf{device families}} & \shortstack{\textbf{Corpus}\\\textbf{scale}} & \shortstack{\textbf{Claims gated by}\\\textbf{executable physics}} & \shortstack{\textbf{Autonomous}\\\textbf{closed loop}} \\
    \midrule
    Object-centric materials models & -- & -- & -- & -- & -- \\
    Scientific text extraction & $\circ$ & -- & \checkmark & -- & -- \\
    Knowledge-graph foundation models & -- & $\circ$ & \checkmark & -- & -- \\
    Materials digital twins & -- & $\circ$ & -- & $\circ$ & -- \\
    Code-native and hypothesis agents & -- & -- & -- & -- & \checkmark \\
    Chemistry and computational-materials agents & -- & -- & -- & $\circ$ & \checkmark \\
    Self-driving laboratories & -- & -- & -- & $\circ$ & \checkmark \\
    Evidence- and memory-centric research systems & $\circ$ & -- & -- & -- & \checkmark \\
    \midrule
    \textbf{ARC (this work)} & \checkmark & \checkmark & \checkmark & \checkmark & \checkmark \\
    \bottomrule
  \end{tabular}
\end{table}

\section{The Autonomous Research Compiler}

\subsection{Partitioned authority in a seven-step loop}

\begin{figure}[t]
  \centering
  \includegraphics[width=\linewidth]{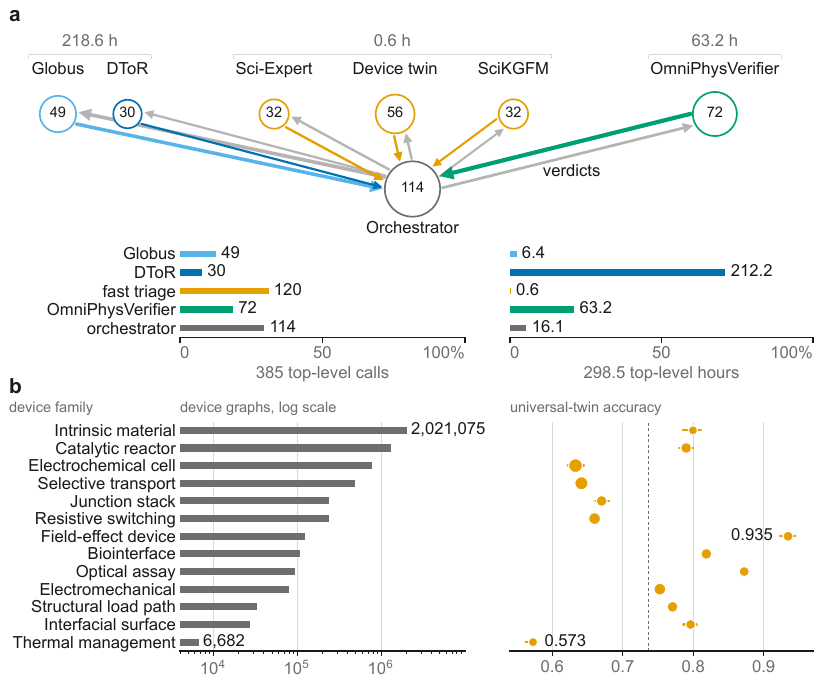}
  \caption{\textbf{ARC system topology, compute allocation, and cross-family twin accuracy.} (a) Topology measured across 24 recorded closed loops comprising 17,085 protocol events and 435 typed transfers. Node area scales with top-level calls and spoke width scales with typed transfers (28--57 per directed spoke out of 435). Gray spokes show dispatches from the orchestrator, colored spokes show typed returns, and OmniPhysVerifier alone returns verdicts. Horizontal position indicates functional role, while the three brackets report measured span-hours: 218.6~h for literature search and the data plane, 0.58~h for fast triage, and 63.2~h for physical verification. Beneath the graph, the two lanes compare 385 top-level calls against 298.5 span-hours across modules, where fast triage accounts for 31.2\% of calls in 0.19\% of hours while DToR accounts for 7.8\% of calls and 71.1\% of hours. (b) Compiled corpus size and universal twin accuracy across the 13 device families. Logarithmic bars span more than 300$\times$ (2,021,075 down to 6,682 device graphs), with the top two families holding 60.3\% and the top four holding 82.9\%. Dots plot three-head mean accuracy (area scaled to 5--11 architectures), horizontal rules span the three-head range, and the dashed line marks the 0.737 macro mean across all 93 architectures. Accuracy is uncorrelated with corpus size (Spearman $\rho = -0.01$). Full caption in Appendix~\ref{app:A.10}.}
  \label{fig:1}
\end{figure}

ARC declares seven capabilities inside its event protocol: one orchestrator and six specialist modules (Figure~\ref{fig:1}). Fixing this roster in the protocol prevents any runtime layer or user interface from silently reassigning scientific authority. Specialists never invoke one another; every module call is a span opened by the orchestrator, and every payload moves as a typed transfer over one of five channels (\texttt{command}, \texttt{data}, \texttt{result}, \texttt{verification}, \texttt{error}). Protocol rules partition authority across all seven capabilities (Table~\ref{tab:authority}; Appendix~\ref{app:A.5}). Only OmniPhysVerifier (the physics-solver registry) can issue verdicts. The universal device twin ranks component substitutions without certifying them; Deep Tree of Research (DToR \cite{ref42}, the hierarchical literature engine) and Sci-Expert (the adapted chemistry critic) guide literature inquiry and plausibility review; SciKGFM (the knowledge-graph foundation model) proposes relation paths; the Globus data plane stores durable checkpoints and lineage; and the orchestrator refines, rechecks, or escalates designs while preserving every verdict unchanged.

Each closed loop runs in seven steps. (1) \emph{Dispatch.} The orchestrator publishes a versioned plan and pins the corpus snapshot through the data plane. (2) \emph{Evidence expansion.} DToR expands literature branches and returns contradictions, candidate directions, and an explicit stopping reason. (3) \emph{State compilation.} The device twin routes the study onto one legal device family and architecture in the schema, stamping each completed role with its provenance level. (4) \emph{Ranking.} Three parallel calls generate a relation path card from SciKGFM, a chemistry critique from Sci-Expert, and a ranked substitution score card from the device twin. (5) \emph{Verifier selection.} The leading candidate maps onto a registered OmniPhysVerifier study and engine, which checks the candidate against its applicability envelope. (6) \emph{Verdict.} The engine returns one verdict, a confidence score, and the pass/fail outcome of every named check. (7) \emph{Commitment or revision.} A \texttt{supported} verdict commits the claim and its governed artifact package; any adverse verdict causes the orchestrator to replace the active plan and re-enter at step 2 with a narrowed question.

\begin{table}[t]
  \centering
  \caption{Authority boundaries across ARC's seven capabilities: permitted outputs and prohibited actions.}
  \label{tab:authority}
  \footnotesize
  \setlength{\tabcolsep}{4pt}
  \begin{tabular}{@{}>{\raggedright\arraybackslash}p{2.6cm}>{\raggedright\arraybackslash}p{5.6cm}>{\raggedright\arraybackslash}p{4.4cm}@{}}
    \toprule
    \textbf{Capability} & \textbf{Owns} & \textbf{May never supply} \\
    \midrule
    Orchestrator & The plan, dispatch, effort allocation, and escalation & A relabeled verdict \\
    DToR & The evidence map and its stopping reason & Proof of a mechanism \\
    Sci-Expert & Plausibility critique & Claim authorization \\
    Device twin & The versioned device graph and its ranked component substitutions & Their certification \\
    SciKGFM & Ranked relations and explanation paths & A device oracle \\
    OmniPhysVerifier & The verdict, its checks, and its artifacts & Hypotheses \\
    Globus data plane & Durable objects and lineage & An inference \\
    \bottomrule
  \end{tabular}
\end{table}

\subsection{Compiling literature under a frozen device schema}

\begin{figure}[t]
  \centering
  \includegraphics[width=\linewidth]{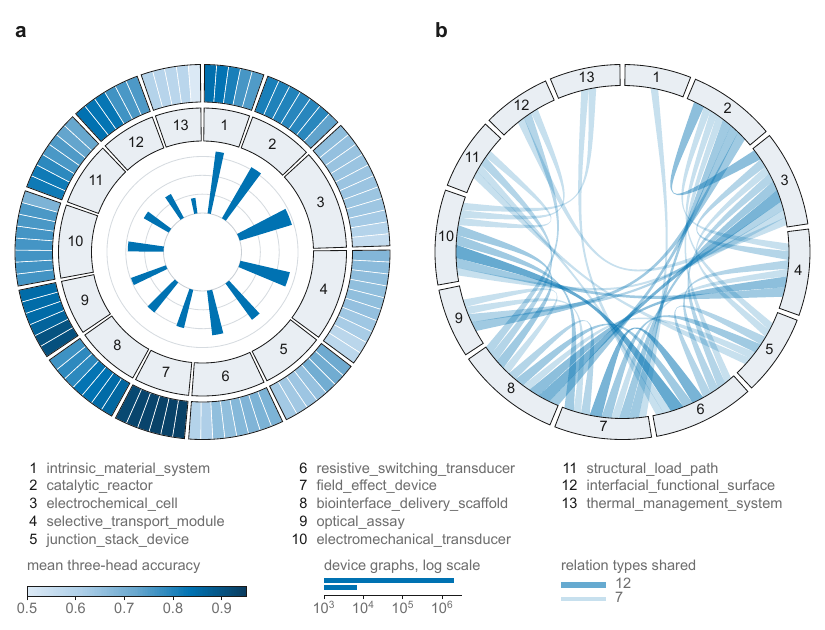}
  \caption{\textbf{Universal device twin accuracy and cross-family relation sharing across 93 device architectures.} (a) Sunburst over the device schema. The outer ring allocates equal angle to all 93 architectures, shaded by mean three-class accuracy across three predefined primary prediction heads (five folds per head). The inner ring groups architectures into the 13 device families (5 to 11 per family), and the innermost track plots each family's compiled corpus on a logarithmic radial scale (2,021,075 down to 6,682 device graphs). Macro accuracy reaches 0.732 / 0.744 / 0.734 across the three heads (0.737 overall), ranging from 0.936 / 0.945 / 0.923 on field-effect devices (mobility, on/off ratio, and threshold voltage) to 0.562 / 0.577 / 0.579 on thermal management. For scale context, our prior single-family model \cite{ref41} covered one FET template and three sensing heads at 0.877 / 0.851 / 0.923. (b) Filtered chord diagram over the same 13 families in identical angular order, where ribbon width encodes how many of the 22 shared relation types connect two families. Only the 39 of 78 pairs sharing at least 7 types are drawn; every pair shares at least 3 types (147 of 286 incidence cells filled), so an absent ribbon indicates fewer than 7 shared types, not zero. Full caption in Appendix~\ref{app:A.10}.}
  \label{fig:2}
\end{figure}

ARC defines a frozen, machine-executable \emph{schema} fixing every device family, architecture, and relation type before any paper enters the pipeline. The specification defines 13 device families, 93 device architectures, 22 globally shared relation types, and 231 component roles organized as 16 coarse parent roles over 215 fine roles. These types are constrained by 7,716 domain--range rules defined as predicate abstract syntax trees, which compile into 7,304 executable rules and 412 forbidden rules with zero silent drops. Device families group devices by physical invariants instead of application labels, placing batteries, electrocatalysis, fuel cells, and electrochemical sensors into one electrochemical-cell family. Because the 22 relations are global while the 215 fine roles keep local component occurrences distinct, every family draws its topology $\mathcal{G}$ from one shared physical vocabulary (Figure~\ref{fig:2}b).

Each compiled \emph{device graph} represents one schema-admissible canonical system instance, populated by two independent extraction passes under four \emph{provenance levels} and adjudicated toward the more complete reading (Appendix~\ref{app:A.3}). Across the corpus (Table~\ref{tab:funnel}), 1,388,735 full-text papers yield 5,550,692 typed device graphs (5,550,618 serialized plus 74 explicitly quarantined; Appendix~\ref{app:A.13}); expanding each graph across its attached operating conditions and measurements produces 35,299,953 training instances, averaging 6.36 per device graph across the 13 families (Figure~\ref{fig:2}a).

\begin{table}[t]
  \centering
  \caption{Stage-by-stage corpus accounting from full-text papers to supervised device graphs, conserving exact counts at every stage (quarantine and attachment details in Appendix~\ref{app:A.13}).}
  \label{tab:funnel}
  \footnotesize
  \begin{tabular}{@{}lr@{}}
    \toprule
    \textbf{Stage} & \textbf{Count} \\
    \midrule
    Full-text papers compiled & 1,388,735 \\
    Typed device graphs & 5,550,692 \\
    \quad nodes / edges & 115,426,325 / 54,548,746 \\
    Canonical entities resolved (73.0\% with physicochemical properties) & 4,178,638 \\
    Training instances (device graphs expanded over conditions and measurements) & 35,299,953 \\
    \quad of which labeled & 4,155,857 \\
    Labeled measurements over 108 prediction heads & 5,002,881 \\
    \bottomrule
  \end{tabular}
\end{table}

Input descriptors and experimental outcomes enter through separate channels. Material and analyte nodes receive a 61-D physicochemical descriptor looked up by hash from a version-pinned entity bundle alongside an independent 320-D sparse fingerprint branch, whereas outcomes attach downstream as labeled measurements across 108 prediction heads joined by a single entity key. Keeping these channels disjoint ensures that replacing a material alters only $\mathcal{M}$ and its descriptors, forcing the model to predict the response under fixed $\mathcal{C}$ and $\mathcal{Q}$. The universal device twin runs relation-specific message passing keyed on the coarse endpoint triple (coarse source, relation, coarse target). Keying weights on the 16 coarse parents and 22 shared relations compresses $215 \times 22 \times 215 = 1{,}016{,}950$ ordered fine-role triples into 169 shared parameter blocks (a 6,017$\times$ compression) while keeping all 215 fine roles distinct at node input projection (Appendix~\ref{app:A.11}). Because sparsely populated families share those same 169 interaction blocks with data-rich families, gradient updates transfer across device classes. For \emph{component substitution}, the twin holds the architecture, topology profile, process nodes, operating conditions, and measurement nodes fixed, swaps one component for a candidate from the canonical entity library, and ranks the re-scored designs. Whereas T$^3$ \cite{ref41} implemented this operation on one field-effect-sensor template and three heads, ARC executes it inside one parameter set across 93 architectures and 108 prediction heads.

\subsection{Fail-closed physical verification in OmniPhysVerifier}

\begin{figure}[t]
  \centering
  \includegraphics[width=\linewidth]{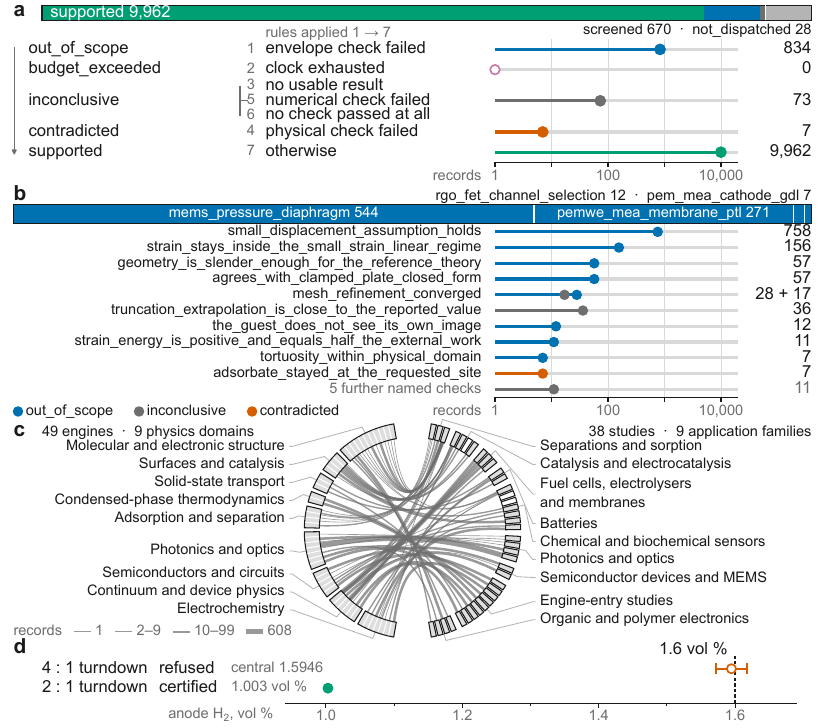}
  \caption{\textbf{OmniPhysVerifier verdict distribution, refusal sources, domain coverage, and uncertainty-aware acceptance.} Across its 49 registered engines, the registry declares 516 bounded parameters, one primary observable per engine, applicability envelopes, mandatory checks, uncertainty rules, and 306 scope exclusions. (a) Verdict census over 11,574 swept records beside the ordered decision rule: 9,962 records (86.1\%) return \texttt{supported}, 834 return \texttt{out\_of\_scope}, 73 return \texttt{inconclusive}, 7 return \texttt{contradicted}, and \texttt{budget\_exceeded} is zero (open marker). Another 698 records never reached the rule (670 pre-screened and 28 not dispatched). (b) Refusal sources. The top strip partitions all 834 \texttt{out\_of\_scope} records by study, with 815 (98\%) arising from two studies swept past declared physical limits; beneath it, the ten most frequent named checks appear individually and five further checks are grouped into the bottom row, colored by verdict. (c) Portfolio coverage connecting 49 engines in nine physics domains (left arc) to 38 studies in nine application families (right arc; three studies without coverage records remain unfilled) across 70 engine--study threads encoding 1,230 coverage records. (d) Hydrogen-crossover ceiling (dashed line at 1.6~vol\%): the open marker shows the refused 4:1 turndown whose $\pm$1.41\% uncertainty half-width crosses the ceiling, and the filled marker shows the certified 2:1 turndown at 1.003~vol\%. Full caption in Appendix~\ref{app:A.10}.}
  \label{fig:3}
\end{figure}

OmniPhysVerifier turns heterogeneous physics solvers into a uniform, auditable contract. Across its 49 registered engines spanning nine physics domains, the registry specifies 516 bounded input parameters, one primary observable per engine, explicit applicability envelopes, mandatory typed artifacts, uncertainty rules, and 306 scope-exclusion sentences naming physical effects outside each solver's reach (Appendix~\ref{app:A.11.5}). Every engine evaluates named checks across three classes (\texttt{envelope}, \texttt{physical}, and \texttt{numerical}) and maps their outcomes deterministically through an ordered rule that \emph{fails closed} (Figure~\ref{fig:3}). Envelope failures short-circuit before solver dispatch, an empty or inapplicable check sheet maps to \texttt{inconclusive} so an unverified check can never pass, and every refusal returns a hashed record naming the check that stopped it. Certification enforces \emph{uncertainty-aware acceptance}: a design clears a physical threshold only when its safety margin exceeds the engine's measured uncertainty interval (Figure~\ref{fig:3}d). In a proton-exchange-membrane (PEM) water-electrolyzer study, for instance, a 4:1 turndown sits 0.34\% below the 1.6~vol\% hydrogen-crossover ceiling, narrower than its $\pm$1.41\% refinement-ladder half-width, so the verifier refuses 4:1 and certifies 2:1 at 1.003~vol\% instead.

\subsection{Evidence infrastructure and the sub-minute triage layer}

Because deep literature expansion (71.1\% of recorded top-level span-hours) and executable physics verification (21.2\%) dominate loop runtime (Figure~\ref{fig:1}a), ARC protects both budgets with a read-only evidence layer, a durable data plane, and a three-module fast-triage layer (the device twin at 6.8~s median latency, Sci-Expert at 17.0~s, and SciKGFM at 0.8~s). Firing in parallel on every iteration, those three triage modules absorb 31.2\% of all top-level calls (120 of 385) in 0.19\% of top-level span-hours (0.58~h), filtering candidates before expensive retrieval or solver budgets are spent.

\paragraph{Evidence corpus and Globus data plane.} ARC reads from a local full-text corpus of 1.39 million papers (1,388,735 compiled into device graphs), processed once by \texttt{gpt-oss:120b} to produce the structured intermediate records consumed by the compiler. The Globus data plane persists full-text chunks, compiled graphs, convergence traces, and governed evidence packages with checksums and lineage across long-running loops (6.4~h, 2.2\% of recorded top-level span-hours).

\paragraph{DToR \cite{ref42}.} Deep Tree of Research runs a LangGraph tree controller that expands and prunes research branches over a local-first index of 1,136,297 full-text papers, returning provenance-linked evidence maps, contradictions, and explicit stopping reasons.

\paragraph{Sci-Expert (\texttt{Qwen3.5-9B-Sci}).} Sci-Expert is a LoRA adaptation of \texttt{Qwen/Qwen3.5-9B} trained on 1,232\,M tokens of ARC's corpus products (paper-level cover cards across the corpus, methods and results prose from 100,000 papers, extracted claims, narrativized paper graphs, and fabrication and conflict records at four to twelve exposures per layer). Inside the loop, it provides sub-minute terminology, constraint, and plausibility critique at a 17.0~s median latency (\S4.4).

\paragraph{SciKGFM.} SciKGFM is a 168,705-parameter knowledge-graph foundation model using the ULTRA architecture \cite{ref17} and trained via six-fold cross-validation over 150 scientific graphs totaling 121.7 million triples. It supplies 0.8~s zero-shot relation completion and mechanism-path suggestions filtered by a label-free confidence gate.

\section{Results}

\subsection{Fail-closed sweeps and crossed-axis discovery across 38 studies}

OmniPhysVerifier's portfolio spans 38 registered co-design studies across all nine physics domains: 35 design-selected studies, two conditional abstentions, and one negative control (Appendix~\ref{app:A.9}). Twenty-five of those studies form the complete co-design benchmark analyzed below (including both conditional abstentions and the negative control), and 24 are recorded end-to-end as closed-loop traces (\S4.5). Across 26 sweeps and 11,574 evaluated records, OmniPhysVerifier returns 9,962 \texttt{supported} verdicts (86.1\%), 834 \texttt{out\_of\_scope} refusals, 73 \texttt{inconclusive} verdicts, 7 \texttt{contradicted} outcomes, and zero \texttt{budget\_exceeded} terminations, alongside 698 records filtered by pre-screening or held from dispatch (Figure~\ref{fig:3}a). Every non-supported record names the exact physical or numerical check where the underlying model's validity conditions break down.

Widening each study's declared candidate space produced a new optimum on 7 of the 25 co-design studies, five of them by crossing two design axes whose single-axis sweeps had already been run (Table~\ref{tab:newbests}; Appendix~\ref{app:A.9.6}). Crossing PEM electrolyzer membrane thickness with a 25~A/m$^2$ load ladder exposes the coupling between turndown depth and porous-transport-layer coarseness through the single 450~mV anode loss allowance, lifting certified turndown 33.3$\times$ from 2:1 to 66.67:1 (a 448~$\mu$m membrane at 1.5044~vol\% upper crossover bound and 449.73~mV total loss; Appendix~\ref{app:A.16.4}). Widening adsorption pressure on the CO$_2$/CH$_4$ fixed bed cuts regeneration duty 8.8$\times$ (from 37,194.54 to 4,213~J/mol at 1.2~bar), and crossing adsorbent framework, fin geometry, and fill duration on the adsorbed-natural-gas (ANG) vessel raises deliverable methane 4.04$\times$ (from 1.1147 to 4.4981~mol/kg). Uncertainty-aware acceptance remains active across every sweep. On the battery-cell co-design, the nominal frontier at 1.830~C clears the energy margin by $+0.010\%$, narrower than its $\pm 0.0116\%$ discretization half-width, so the verifier steps back one rung to certify 1.825~C at a $+0.0656\%$ margin (5.6$\times$ its discretization half-width; Appendix~\ref{app:A.16.3}). Including five additional studies improved or sharpened through wider library and multi-axis sweeps, 12 of the 25 studies returned a stronger or sharper design than they entered with.

\begin{table}[t]
  \centering
  \caption{The 7 co-design studies (out of 25) where widening the declared candidate space improved on each study's prior best. The PEM 66.67:1 turndown comes from the joint membrane$\times$load sweep; on the original single-axis sweep, uncertainty-aware acceptance certifies 2:1 and refuses 4:1 (\S3.3; Figure~\ref{fig:3}d).}
  \label{tab:newbests}
  \footnotesize
  \setlength{\tabcolsep}{2pt}
  \begin{tabular}{@{}>{\raggedright\arraybackslash}p{2.55cm}>{\raggedright\arraybackslash}p{2.40cm}>{\raggedright\arraybackslash}p{2.90cm}rrr@{}}
    \toprule
    \textbf{Study} & \textbf{Domain} & \textbf{Objective} & \textbf{Prior best} & \textbf{ARC best} & \textbf{Margin} \\
    \midrule
    PEM electrolyzer & Electrolyzers & Certified turndown & 2:1 & 66.67:1 & 33.3$\times$ \\
    CO$_2$/CH$_4$ fixed bed & Separations & Regeneration duty & 37,194.54 J/mol & 4,213 J/mol & 8.8$\times$ \\
    ANG buffer vessel & Sorption/thermal & Deliverable methane & 1.1147 mol/kg & 4.4981 mol/kg & 4.04$\times$ \\
    rGO FET channel & Sensing & Interference floor & 0.673 eV & 1.534 eV & 2.28$\times$ \\
    Battery + EIS & Batteries & Sustained C-rate & 1.0 C & 1.825 C & 1.83$\times$ \\
    SiC companion die & Semiconductors & Threshold drift & $-$96.98 mV & $-$83.06 mV & 13.92 mV \\
    Solar cell & Photonics & Maximum power & 27.2846 W/m$^2$ & 28.2038 W/m$^2$ & $+$3.37\% \\
    \bottomrule
  \end{tabular}
\end{table}

\begin{figure}[t]
  \centering
  \includegraphics[width=\linewidth]{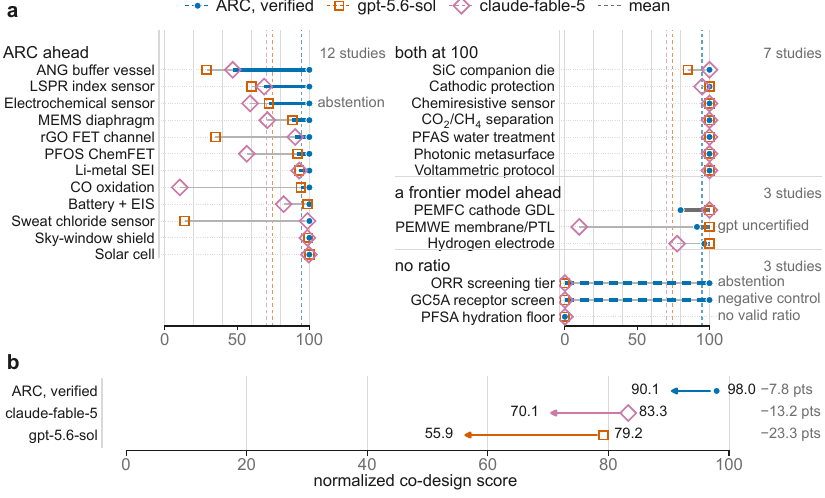}
  \caption{\textbf{Physics-refereed co-design scores against two commercial frontier models on 25 applications.} (a) Normalized co-design scores (0--100) for ARC, \texttt{gpt-5.6-sol}, and \texttt{claude-fable-5}, grouped across two columns into four outcome bands: 12 studies where ARC leads the stronger frontier model, 7 ties at 100, 3 where a frontier model leads, and 3 admitting no objective ratio. Each frontier model answered once per brief with web search and code execution enabled, while ARC enters at the optimum of a verified engine sweep over the declared candidate space. All three proposals were re-executed through the same physics engines and normalized to 100 for the best of the three (\S4.2). Heavy lead segments show the margin over the stronger frontier model (blue for ARC, gray for a frontier model, absent on ties), dashed leads denote the two decision-scored rows, and right-margin labels mark the two conditional abstentions, the negative control, the row with no valid ratio, and the uncertified baseline answer. Vertical dashed rules mark the 25-study means: 94.71 for ARC, 74.38 for \texttt{gpt-5.6-sol}, and 70.30 for \texttt{claude-fable-5}. (b) As-answered re-score on the 14 applications permitting both evaluations without nearest-feasible adjustment: ARC shifts from 98.0 to 90.1 ($-$7.8 points), \texttt{claude-fable-5} drops from 83.3 to 70.1 ($-$13.2), and \texttt{gpt-5.6-sol} drops from 79.2 to 55.9 ($-$23.3). Full caption in Appendix~\ref{app:A.10}.}
  \label{fig:4}
\end{figure}

\subsection{Physics-refereed head-to-head against frontier models}

Across the 25 co-design briefs refereed by the physics engines, ARC scores 94.71 against 74.38 for \texttt{gpt-5.6-sol} and 70.30 for \texttt{claude-fable-5}, rising to 98.53 against 84.52 and 79.89 on the 22 problems admitting an objective ratio (Table~\ref{tab:headtohead}; Figure~\ref{fig:4}a). We converted each study into a natural-language design brief with selected values withheld and an answer schema using the engines' native parameter names and units. Both frontier models answered once per brief with web search and live code execution enabled; the instrumented frontier run invoked 152 tool calls across the 25 briefs, including 87 code executions across 24 problems and 22 web searches, running up to 757~s (12.6~min) per brief (Appendix~\ref{app:A.17.2}). Every proposal from all three systems was re-executed through the same physics engines without language-model grading, normalizing the best of the three to 100 while logging constraint violations (two declared exception studies were scored at the nearest feasible operating point; Appendix~\ref{app:A.9.7}). Across all 50 frontier responses, self-reported confidence averaged 74.80 for \texttt{gpt-5.6-sol} and 69.56 for \texttt{claude-fable-5}, yet correlated weakly with solver score (Pearson $r = 0.283$); across the 25 instrumented runs, wall-clock time showed no correlation ($r = -0.066$) and longer response length scored worse ($r = -0.524$). Evaluating each proposal strictly at its submitted operating point across the 14 paired studies widens ARC's lead (Figure~\ref{fig:4}b): ARC moves from 98.0 to 90.1 ($-$7.8 points), whereas \texttt{claude-fable-5} falls from 83.3 to 70.1 ($-$13.2) and \texttt{gpt-5.6-sol} falls from 79.2 to 55.9 ($-$23.3), showing that nearest-feasible rescue aids \texttt{gpt-5.6-sol} three times as much as ARC.

\begin{table}[t]
  \centering
  \caption{Physics-refereed co-design scores for ARC and two commercial frontier models across 25 problems. ARC enters at the optimum of a verified engine sweep over the declared candidate space; each frontier model answers once with web search and code execution.}
  \label{tab:headtohead}
  \small
  \setlength{\tabcolsep}{4pt}
  \begin{tabular}{@{}>{\raggedright\arraybackslash}p{7.0cm}rrrr@{}}
    \toprule
    \textbf{Reading} & \textbf{Problems} & \textbf{ARC} & \textbf{gpt-5.6-sol} & \textbf{claude-fable-5} \\
    \midrule
    Normalized objective score, whole portfolio & 25 & 94.71 & 74.38 & 70.30 \\
    Restricted to problems admitting an objective ratio & 22 & 98.53 & 84.52 & 79.89 \\
    \bottomrule
  \end{tabular}
\end{table}

Re-execution exposes three recurring failure modes of unverified reasoning.

\paragraph{Unmeasured and invented physical constants.} On the ANG buffer vessel (\texttt{ang\_buffer\_vessel}), \texttt{claude-fable-5} proposed a zeolite-Y bed delivering 2.28$\times$ the prior methane capacity inside the 10\% thermal-loss budget by assuming an isosteric heat of adsorption of 12.5~kJ/mol. The engines' five-temperature van~'t~Hoff ladder measured $21.40 \pm 1.05$~kJ/mol (1.71$\times$ higher), driving a 23.22~K bed temperature rise and a 23.01\% deliverable loss (2.3$\times$ the budget), whereas ARC's joint sweep finds IZA\_RWY delivering 4.4981~mol/kg (4.04$\times$ prior best) at a 1.84~K rise and 1.88\% loss (Appendix~\ref{app:A.17.5}). On \texttt{rgo\_fet\_channel\_selection}, where gate capacitance is analytic and exact, \texttt{gpt-5.6-sol} missed $1/C$ by 19.2$\times$ (677.0 vs.\ 35.28~m$^2$/F) by assuming a disorder-corrected Fermi velocity of $4.0 \times 10^6$~m/s (four times graphene's), ranking rGO ahead of Ga$_2$Te$_2$ even though exact electrostatics places Ga$_2$Te$_2$ 4.47$\times$ ahead (Appendix~\ref{app:A.17.6}).

\paragraph{Inverted signs and violated operating regimes.} On \texttt{sweat\_chloride\_sensor}, \texttt{gpt-5.6-sol} reported $+50.81$~mV in a regime where saturated receptor occupancy leaves differential Debye screening to dominate and the ISFET reads backwards; required to read forward at its 1.47~nm centroid, the signal falls to $+6.18$~mV against ARC's 44.970~mV (score 13.74 vs.\ 100). In \texttt{mems\_pressure\_diaphragm}, both frontier designs exceed the small-deflection ceiling ($\delta/t = 0.2$) at 300~kPa proof pressure ($\delta/t = 0.2795$ and $0.3704$, the latter clamped from 23.6 as answered) and return no certifiable stress, while ARC's 15~$\mu$m TiB$_2$ diaphragm stays certified at both loads ($\delta/t = 0.0513$ and $0.1538$) and leads on peak von Mises stress (97.15 vs.\ 85.69 and 68.91~MPa; Appendix~\ref{app:A.17.6}). For \texttt{lspr\_index\_sensor}, both models raised the aqueous host refractive index ($n = 1.333$) to 1.75 and 1.883, casting an aqueous sensor into a solid to inflate the figure of merit (Appendix~\ref{app:A.17.3}).

\paragraph{Zero abstentions and unsafe uncertainty intervals.} Every one of the 50 frontier responses returned \texttt{abstain: no}, including all six responses to the three briefs formatted identically to the rest whose physical evidence requires abstaining or withdrawing the initial selection (Appendix~\ref{app:A.17.7}). On the negative control (\texttt{pfas\_gc5a\_receptor\_screen}), both models declared PFOA selectivity at confidences 72 and 68 while citing fabricated pose retentions (3/3/2 and 3/3/3); both halt at \texttt{xtb\_stage} (3 of 9 poses retained), where forcing the contaminated poses through measures proton transfer instead of aqueous binding. In the oxygen-reduction screening tier (\texttt{orr\_oh\_screening\_tier}), which promotes zero catalysts across all eight windows from 0.05 to 0.50~eV, both promoted metals whose hydroxyl adsorbate slides 1.43--1.69~\AA\ off the atop site into the hollow (returning \texttt{contradicted} on 9 of 28 GPU dispatches). For \texttt{electrochemical\_sensor\_codesign}, both claimed $K_a \ge 2 \times 10^6$~M$^{-1}$ for receptors that measure 0.64 and 309~M$^{-1}$ under the calibrated 0.7318~eV correction, missing the $1.87 \times 10^4$~M$^{-1}$ bar by up to 4.5 orders of magnitude. Uncertainty-aware acceptance enforces the same standard on nominal leaders. On the PEM electrolyzer, \texttt{gpt-5.6-sol} assigned confidence 92 to a 73:1 design whose measured upper crossover bound (1.6114~vol\%) breaches the 1.6~vol\% hydrogen ceiling, whereas OmniPhysVerifier refused ARC's single-axis 4:1 point and certified 66.67:1 via the joint sweep at a 1.5044~vol\% upper bound (Table~\ref{tab:newbests}; Appendix~\ref{app:A.16.4}).

\subsection{Cross-family transfer in the universal device twin}

Across all 13 device families, compiled corpus volume spans 302$\times$ (from 2,021,075 down to 6,682 device graphs), yet twin accuracy is completely decoupled from family corpus size (Spearman $\rho = -0.01$; Figure~\ref{fig:1}b). We train one universal device twin across all 13 families and 93 architectures, evaluating each architecture as a three-class classifier on three predefined primary prediction heads from its family's ordered target set (drawn from 4 to 39 declared heads per family) under the data-splitting protocol of \cite{ref41}. Mean three-class accuracy across all 93 architectures reaches 0.732, 0.744, and 0.734 (cross-architecture SDs 0.103, 0.102, and 0.102; 0.737 overall), ranging by family from field-effect devices down to thermal management at 0.562 / 0.577 / 0.579 (Figure~\ref{fig:2}a; Appendix~\ref{app:A.15}). Field-effect devices rank seventh in corpus size (122,033 graphs, 2.2\% of the corpus) yet first in accuracy across all six FET architectures, averaging 0.936 / 0.945 / 0.923 on \texttt{mobility}, \texttt{on\_off\_ratio}, and \texttt{threshold\_voltage} (while electrochemical cells rank third in corpus size at 768,584 graphs and twelfth in accuracy at 0.632 / 0.645 / 0.622). None of the field-effect family's 13 declared relations is private to it; every interaction block it relies on is co-trained inside the 169 shared coarse-triple modules across 3 to 13 device families (Appendix~\ref{app:A.19.6}). Whereas our single-family T$^3$ framework \cite{ref41} specialized on one fixed FET template and three sensing heads (0.877 / 0.851 / 0.923), ARC's single universal model covers all six field-effect architectures alongside the remaining 87 architectures across 12 further families and 108 prediction heads.

Every stage of corpus compilation reconciles against its input (\S3.2): the 5,550,692 compiled device graphs expand into 35,299,953 training instances, of which 4,155,857 receive supervision by joining 5,002,881 labeled measurements (out of 5,097,414 candidates across 108 prediction heads) through one entity key onto 4,178,638 canonical entities (73.0\% with physicochemical properties), leaving all 93 architectures trainable. Two compilation ablations isolate what governs graph completeness. First, prompt engineering alone failed to eliminate extraction drift. An illegal provenance label persisted at 87, 56, and 47 occurrences across three prompt revisions and dropped to zero only after we removed that value from the output schema's enumeration. Second, because neither extraction pass nor the adjudicator can coin a relation or write a descriptor value, reconciling two independent passes across 2,093 device graphs recovered 22,124 schema-valid nodes against 16,049 and 17,517 for single passes, adding 4,607 net new nodes (a 26\% gain over the stronger pass) while reducing empty graphs from 39\% and 35\% to 20\% and quarantine rates from 11\% to 2\%.

\subsection{Structured compliance and confidence gating in sub-minute triage}

Across 2,364 held-out questions spanning 54 scientific benchmarks, Sci-Expert reaches 73.1\% accuracy under judge-assisted grading and 56.0\% under strict exact match (Appendix~\ref{app:A.21.4}). Against \texttt{DeepSeek-V4-Flash} on the identical question set, it leads by 9.0 points on strict exact match (56.0\% versus 47.0\%, the criterion required for automated downstream parsing), matches or beats that model on 29 of the 54 benchmarks, and stays within 2.9 points under judge-assisted grading. Domain adaptation eliminated all 559 runaway generations ($>$100,000 characters) observed in the unadapted 9B base model, cutting a full evaluation sweep 44$\times$ from 17.5~h to 0.4~h at a 17.0~s median latency and reducing cost to \$0.17 per 1,000 correct answers (27$\times$ cheaper than the base model at \$4.55 and 7$\times$ cheaper than \texttt{DeepSeek-V4-Flash} at \$1.17; Appendix~\ref{app:A.21.6}).

All SciKGFM evaluations are zero-shot: each of the 150 scientific graphs is held out from the fold checkpoint that scores it, reaching 0.322 median MRR; on the query panel, each query ranks a median of 38,310 candidates. Ordering predictions by softmax entropy, a label-free signal available at deployment, lifts pooled MRR from 0.364 to 0.951 on the most confident decile, outperforming a candidate-count difficulty proxy (0.675, a $+0.276$ margin; Appendix~\ref{app:A.22.2}). Unconditional reranking of SciKGFM's top-20 candidates by three commercial frontier vendors degrades performance across all 33 of 33 graph--vendor pairs in the 11-graph materials and energy band where SciKGFM is strongest (median $-0.195$ across all 33 graph--vendor cells, worst case $-0.382$; Appendix~\ref{app:A.22.3}). Adding a label-free per-query forward/reverse agreement gate turns all three vendors positive across the 150-graph panel, confirming that calibrated specialist routing outperforms blind LLM ensembling.

\subsection{End-to-end closed loops and compute allocation}

We logged 24 complete closed-loop study runs totaling 17,085 protocol events under ARC's event protocol and seven-module roster (Appendix~\ref{app:A.25}). Each run binds to one registered OmniPhysVerifier study and one architecture from the 13-family, 93-architecture schema. Across all 435 typed transfers, zero occurred between specialists and every verdict originated from OmniPhysVerifier. Twenty-one of the 24 loops (87.5\%) required at least one plan revision after an adverse verdict before reaching a final \texttt{supported} outcome. Across 298.5 top-level span-hours, deep literature search (212.2~h) and physical verification (63.2~h) accounted for 92.3\% of recorded top-level span-hours, orchestration took 16.1~h, the Globus data plane took 6.4~h, and the three sub-minute triage modules used 0.58~h across 120 calls (0.19\% of top-level span-hours for 31.2\% of calls; Appendix~\ref{app:A.25.4}).

The 18.39~h PFOS remote-gate FET study illustrates how this loop operates end to end (Appendix~\ref{app:A.25.2}). Starting from the mission to determine whether a remote-gate FET can detect ppt-class PFOS in tap water and at what bias, DToR reviewed 9,640 papers, the universal twin scored the candidate in 5.2~s, and Sci-Expert returned a closed-book critique in 16.3~s. Pass 1 of OmniPhysVerifier flagged a 10~ppt Hill-model overclaim (110.01~mV predicted against $83.53 \pm 3.96$~mV observed, a 26.49~mV residual exceeding the 16.71~mV limit) and raised a non-overridable warning alert. In revision, plan 4 removed 10~ppt from scoring without relabeling the pass-1 alert, re-evaluated a training-only 4~ppt operating point ($V_g = -0.2$~V, $V_d = 0.05$~V), and committed a governed package documenting both passes alongside seven explicit \texttt{not\_claimed} boundaries.

\section{Discussion}

Four architectural principles emerge from compiling functional-device literature and gating closed-loop design on executable physics.

First, representation precedes autonomy. Prompt revisions alone could not remove an illegal provenance label across three iterations (87, 56, and 47 occurrences) until output-schema enumeration deleted it (\S4.3). Once device topology is locked into 169 shared coarse-triple interaction blocks, predictive accuracy decouples from family corpus size across a 302$\times$ volume range (Spearman $\rho = -0.01$): field-effect devices hold 2.2\% of compiled graphs yet rank first in accuracy because every relation they use is shared with other device families. Compiling a thinly documented device family therefore draws predictive strength from every well-documented family sharing the same physical interactions.

Second, verbalized confidence is distinct from physical verification. Across 50 frontier-model proposals, self-reported confidence tracked solver score weakly ($r = 0.283$); across the 25 instrumented runs, longer response length scored worse ($r = -0.524$), and neither model abstained once across all 50 responses. Over 11,574 evaluated sweep records, OmniPhysVerifier's 49 fail-closed engines refused 834 \texttt{out\_of\_scope} excursions beyond declared physical limits and enforced measured uncertainty intervals to block unsafe designs. Once the device representation is explicit and substitutions are typed against component roles, verification authority becomes the binding constraint on closed-loop discovery. Scaling candidate search without executable refusal checks multiplies unverified proposals; autonomous research depends on deciding which physical evidence to acquire next, at what fidelity, and when available evidence requires refusal.

Third, calibrated specialist routing outperforms indiscriminate LLM ensembling. Unconditional frontier-LLM reranking degrades SciKGFM on all 33 graph--vendor pairs in its strongest materials and energy band, turning net positive across the 150-graph panel only behind a label-free agreement gate (\S4.4). At the loop level, strict authority boundaries let three sub-minute triage specialists absorb 31.2\% of module calls in 0.19\% of top-level span-hours while reserving 92.3\% for deep literature expansion and executable physics verification (\S4.5).

Fourth, ARC supplies the missing upstream compiler for self-driving laboratories \cite{ref30,ref31,ref32,ref33,ref34,ref35,ref36,ref49,ref50,ref51,ref54}. Its universal twin and SciKGFM rank component substitutions across all 93 trainable architectures; fabrication and processing parameters enter synthesis planning as typed graph nodes and edges instead of unstructured metadata; and OmniPhysVerifier selects the physical solver qualified to test a claim before wet-lab resources are committed. Through these interfaces, crystal networks, interatomic potentials, first-principles calculations, continuum solvers, and laboratory instruments join one auditable workflow. Physical experiment remains the final arbiter, extending the literature-to-wet-lab path demonstrated in our prior work \cite{ref42}.

\section{Conclusion}

Functional-device research has lacked both a corpus-scale device representation and an executable arbiter capable of refusing uncertifiable claims. ARC delivers both. A frozen physical schema compiles 1,388,735 full-text papers into 5,550,692 typed device graphs that train one universal device twin across 93 architectures and 108 prediction heads, while 49 fail-closed physics engines govern every claim and force plan revision in 21 of 24 recorded closed loops. Across 25 physics-refereed co-design problems, that architecture scores 94.71 against 74.38 and 70.30 for commercial frontier models that never once declined. Compiling typed device graphs and gating every claim on executable physics turns autonomous materials discovery from fluent guessing into auditable engineering design.

\section*{Compute and cost}

The coarse extraction pass ran once with \texttt{gpt-oss:120b} over roughly a year on multiple A100 and H100 clusters, supplemented by bulk API capacity for the same model through OpenRouter. The universal device twin and SciKGFM were each trained on four A100 GPUs, and Sci-Expert adaptation cost roughly \$9\,K. Graph construction dispatched one paper-level packet to each of two \texttt{gpt-5-mini} worker passes and one to a \texttt{gpt-5.6-sol} adjudicator, totaling 4,166,205 model tasks executed concurrently with coarse extraction. Verifier engines finish in seconds to hours depending on physical fidelity and batch scope; tool calls and span-hours are tracked against an explicit budget and reported across the recorded loops in \S4.5.

\section*{Safety and human oversight}

No ARC component actuates physical laboratory equipment. All verification runs computationally, and physical experimentation proceeds as human follow-on. Human oversight enters where a compiled device graph binds to a registered verifier study, and verifier refusal acts as a hard control point that logs every adverse verdict without allowing any module to override it.

\section*{Reproducibility and data availability}

The frozen device schema, OmniPhysVerifier with its 49 engines and 38 registered studies, the 25-problem co-design benchmark with both frontier models' answers and the score table, the sweep records behind Figure~\ref{fig:3}, the SciKGFM model, pretraining code, and fold-F checkpoint, and the Sci-Expert training recipe and evaluation protocol are released at \url{https://github.com/ruiding-uchicago/Auto_Research_Compiler}. Full-text papers stay in an access-controlled source layer under their governing licenses (Appendix~\ref{app:A.8}). The universal device twin, the literature compiler, and the compiled device graphs are not part of the public release.

%% file: appendix.tex
\newcolumntype{L}[1]{>{\raggedright\arraybackslash}p{#1}}
\lstdefinestyle{arcjson}{basicstyle=\fontsize{8}{9.6}\selectfont\ttfamily,breaklines=true,breakatwhitespace=false,breakautoindent=true,breakindent=0pt,columns=fullflexible,keepspaces=true,showstringspaces=false,frame=none,xleftmargin=0pt,aboveskip=1.2ex,belowskip=1.2ex}

\setcounter{section}{0}
\renewcommand{\thesection}{A.\arabic{section}}
\setcounter{table}{0}
\renewcommand{\thetable}{A\arabic{table}}
\renewcommand{\theHtable}{A\arabic{table}}
\setcounter{equation}{0}
\renewcommand{\theequation}{A\arabic{equation}}
\renewcommand{\theHequation}{A\arabic{equation}}

\section*{Appendix A. Expanded Motivation and Related-Work Analysis}
\addcontentsline{toc}{section}{Appendix A. Expanded Motivation and Related-Work Analysis}

\section{Structural forms of data scarcity}
\label{app:A.1}

The phrase \emph{small data} collapses distinct scientific bottlenecks that demand different remedies.

\begin{enumerate}
\item \emph{Observational scarcity.} Producing a trustworthy device label often requires synthesis, purification, deposition, assembly, conditioning, characterization, calibration, and repeated testing. Failure at any step eliminates a usable observation.
\item \emph{Combinatorial sparsity.} Functional performance spans a product space over materials, component roles, topology, processing, operating environment, and measurement protocol. Published systems cluster in a historically favored, heavily nonuniform subset of that space.
\item \emph{Context scarcity.} Papers report headline materials and peak metrics far more reliably than contact metallurgy, layer sequence, morphology, pretreatment, humidity, electrolyte composition, geometry, calibration, or aging history, even when those variables govern the device response.
\item \emph{Counterfactual scarcity.} Publications emphasize optimized systems alongside a handful of controls, leaving single-component interventions under fixed architecture, process, and protocol rare. Correlation is therefore abundant where causal contrast is scarce.
\item \emph{Outcome scarcity.} Failed syntheses, null responses, unstable devices, short lifetimes, and abandoned formulations rarely reach print, even though they define feasibility boundaries and inform design disproportionately \cite{ref37,ref38}.
\item \emph{Oracle scarcity.} Literature precedent, learned surrogates, knowledge-graph scores, interatomic potentials, density-functional calculations, continuum models, and experiments each answer different questions. No single oracle is universal, cheap, and decisive at once.
\end{enumerate}

Records with the same named materials often describe different physical systems. Unit normalization cannot reconcile them when sensitivity, stability, selectivity, efficiency, and lifetime rest on different operational definitions.

Our 1.39-million-paper resource demonstrates what structured compilation recovers at corpus scale. It contains 4,178,638 canonical entities, of which 73.0\% include physicochemical properties and 65.6\% store a hard numeric payload. Compiling these records into device representations yields 5,550,692 device graphs and 5,002,881 labeled measurements across 108 prediction heads; each prediction task is restricted to the exact subset sharing a compatible system, architecture, condition, and metric definition.

\section{Strong coupling in complex functional nanomaterials and devices}
\label{app:A.2}

A device-level response can be written as

\begin{equation}
\label{eq:app-coupled-response}
y=F(\mathcal{M},\mathcal{R},\mathcal{G},\mathcal{P},\mathcal{C},\mathcal{Q},\mathcal{H})+\epsilon,
\end{equation}

where constituent materials $\mathcal{M}$ occupy local functional roles $\mathcal{R}$, interact through a typed topology $\mathcal{G}$, and depend on processing $\mathcal{P}$, operation $\mathcal{C}$, measurement $\mathcal{Q}$, and latent history $\mathcal{H}$. These variables are tightly coupled and non-additive. One process change can alter multiple materials and interfaces at once, a single operating medium can shift chemistry, transport, screening, morphology, and degradation together, and the measurement protocol itself changes both the numerical reading and the practical meaning of the target metric.

Nanomaterials intensify every link in this chain. High surface-to-volume ratios make response sensitive to termination, oxidation, defects, adsorbates, size, shape, thickness, porosity, and assembly. Interfaces are frequently heterogeneous, solvated, strained, reconstructed under bias, or altered by pressure, illumination, cycling, and biological exposure. Relevant mechanisms span electronic structure, molecular recognition, mesoscale morphology, percolation, continuum transport, packaging, and aging. A locally accurate calculation therefore misses the device decision whenever it assumes the wrong system boundary, component role, or transduction path.

FET sensing provides a concrete example. Probe-analyte interactions create or redistribute interfacial charge, while ionic strength and Debye screening govern whether that perturbation reaches the gate. Capacitance and dielectric structure translate the perturbation into electrostatic modulation, and the channel material, defects, contacts, and geometry convert that modulation into current and noise. The measurement protocol then defines sensitivity and detection limits \cite{ref40,ref41}. Improving binding while neglecting the medium, architecture, and transduction path never constitutes a controlled device intervention. Analogous coupled chains govern membrane-electrode assemblies, electrochemical cells, junction stacks, resistive devices, selective membranes, catalytic reactors, thermal systems, and biointerfaces.

The frozen global specification encodes this coupling across 13 device families, 93 architectures, 22 globally shared relation types, and 231 component roles (16 coarse and 215 fine). Device families are defined by physical invariants instead of application names. An electrochemical cell organizes electronically conducting electrodes around an ionic medium, a field-effect device links an electronic source-channel-drain path to a gate-controlled capacitive path, and a selective-transport module mediates partitioning or passage through a selective phase. Shared relations provide the transfer mechanism across families, whereas fine roles preserve the local physical meaning of each component.

\section{From papers and knowledge graphs to a structured device representation}
\label{app:A.3}

Scientific text mining has progressed from rule-based extractors and named-entity recognition to domain encoders, schema-constrained language-model extraction, and scientific knowledge graphs \cite{ref9,ref10,ref11,ref12,ref13,ref14,ref15,ref16,ref17,ref18}. These methods locate entities, properties, procedures, and semantic relations reliably. Building a computable device representation requires an additional compilation layer with stricter structural guarantees.

Distinguishing three representation levels clarifies what compilation adds. \emph{Scientific text} preserves original evidence, though it remains distributed, implicit, and difficult to compute over. A \emph{semantic knowledge graph} supports retrieval and relational reasoning, yet it can merge multiple occurrences of a material and record loose association without physical connectivity. A \emph{structured device representation} identifies one canonical system instance, instantiates every component occurrence in a functional role, emits only physically admissible relations, binds conditions and outcomes to the matching architecture, and explicitly records unreported fields. Because the topology stays typed and modular, it supports controlled component substitutions such as replacing one recognition layer while holding the rest of the architecture fixed.

The build layer behaves like a schema-enforcing scientific compiler. For each paper, it segments multiple systems, filters out test rigs and process-only records, and routes each eligible system to a physical device family and architecture. It then aligns free-text component mentions with canonical entities, assigns component roles, emits topology from deterministic rules, computes physical descriptors, attaches outcomes separately, and stamps every record with specification, builder, source, and provenance versions. Edges come strictly from the frozen schema, and no language model ever writes a feature value. In the production build, a two-pass model fleet routes each device graph into one of the 93 architectures and completes the architecture's core questionnaire under four declared provenance levels (observed, context-inferred, domain-default, and imputed), tagging every completed value with its level. We retain a no-imputation baseline from the identical pipeline, with imputation forbidden, for audit comparison. Unresolved cases enter quarantine rather than silently entering the training set.

The 1.39 million papers form the \emph{source corpus}. From this input, the builder tracks an explicit coverage funnel through eligible records, routed systems, constructed device graphs, graphs satisfying minimum-role requirements, and graphs with compatible labels. Reviews, test rigs, process-only records, unresolved routing, failed component alignments, and ambiguous role assignments remain visible in explicit exclusion or quarantine classes. Declining to construct an unsupported graph is a deliberate scientific safeguard against silent corruption.

This discipline matters because corpus-scale extraction errors introduce systematic bias that never averages out. A repeated rule or extraction mistake that inserts an unreported component, reverses a physical interface, merges two controls, or attaches a metric to the wrong architecture injects stable false physics into the training distribution. Label leakage and unsound unit transformations can likewise inflate random-split scores while breaking discovery. The compiler therefore isolates all outcome metrics from input descriptors and preserves source values, operational definitions, and experimental conditions.

Missingness belongs directly in the compiled device graph. A node with an unknown numeric descriptor receives an explicit availability mask, and any mention that fails canonical entity resolution remains uninstantiated. Whenever the production completion pass supplies a role entry beyond direct observation, it stamps that entry with its exact provenance level (\texttt{observed}, \texttt{context\_inferred}, \texttt{domain\_default}, or \texttt{imputed}). Even a densely populated graph therefore remains separable into what the source paper reported and what the build supplied, audited against the no-imputation baseline. Preserving this boundary keeps the resulting device twin physically honest and enables the autonomous system to recognize when acquiring missing context outperforms ranking another candidate.

\section{Scientific contracts assumed by existing autonomous-research systems}
\label{app:A.4}

An autonomous research system operates inside a scientific contract with at least five elements (the represented object, admissible actions, execution environment, evaluation oracle, and rules governing what may be concluded). Existing systems differ primarily in which parts of this contract are supplied before autonomy begins.

\begingroup
\footnotesize
\setlength{\tabcolsep}{3pt}
\begin{longtable}{L{0.17\linewidth}L{0.20\linewidth}L{0.275\linewidth}L{0.275\linewidth}}
\caption{Scientific contracts assumed by existing autonomous-research systems and the elements each class supplies before autonomy begins.}\label{tab:app-system-classes}\\
\toprule
\textbf{System class} & \textbf{Representative capability} & \textbf{Scientific contract largely supplied in advance} & \textbf{Remaining gap for heterogeneous functional devices} \\
\midrule
\endfirsthead
\multicolumn{4}{l}{\emph{Table \thetable\ (continued)}}\\
\toprule
\textbf{System class} & \textbf{Representative capability} & \textbf{Scientific contract largely supplied in advance} & \textbf{Remaining gap for heterogeneous functional devices} \\
\midrule
\endhead
\midrule
\multicolumn{4}{r}{\emph{continued on next page}}\\
\endfoot
\bottomrule
\endlastfoot
Code-native research \cite{ref27,ref47} & Idea generation, code modification, execution, analysis, and paper production & Repository state, legal edits, runnable environment, datasets, scalar benchmark & No compilation of a physical device from incomplete evidence; benchmark validity is assumed \\\addlinespace[2pt]
Hypothesis and biomedical agents \cite{ref25,ref26} & Literature-grounded hypotheses, ranking, data analysis, iterative laboratory suggestions & Scientist-defined goal, candidate universe, assay, protocol, and human laboratory interface & Internal state is predominantly textual; physical topology and verifier applicability remain external \\\addlinespace[2pt]
Chemistry tool agents \cite{ref23,ref24} & Retrosynthesis, calculation, robotic chemistry, and database/tool use & Molecular or reaction object, known tool semantics, inventory, and laboratory interface & Limited support for cross-domain device boundaries and multiscale transduction paths \\\addlinespace[2pt]
Computational-materials agents \cite{ref28,ref45,ref46,ref47,ref48} & Workflow planning, code generation, atomistic simulation, and crystal/alloy design & Structure, solver family, boundary conditions, and target observable & A valid calculation may still address the wrong component, scale, or device-level claim \\\addlinespace[2pt]
Self-driving laboratories \cite{ref30,ref31,ref32,ref33,ref34,ref35,ref36,ref49,ref54} & Adaptive design-make-test-analyze loops with real physical execution & Variables, recipes, instrument drivers, calibration, safety constraints, and response parser & Strong within a platform, but the upstream literature-to-device compilation remains human-engineered \\\addlinespace[2pt]
Open physical research agents \cite{ref50,ref51} & Long-horizon reasoning and control on coherent experimental platforms & Programmable platform state and directly observable outputs & Platform-specific semantics without a transferable state across many materials-device families \\\addlinespace[2pt]
Evidence- and memory-centric research systems \cite{ref55,ref56,ref57,ref58} & Claim-level evidence chains, persistent project memory, artifact repositories, and hypothesis trees & References, scores, specifications, code, project artifacts, and often a fixed evaluator & Project-level research state does not by itself define a physically typed device instance or solver-to-claim applicability \\
\end{longtable}
\endgroup

Existing systems succeed because they formalize a tractable object and oracle. ScientistOne, AutoSci, Arbor, and Agon provide evidence-linked claims, structured memory, persistent hypothesis management, and artifact-mediated handoff \cite{ref55,ref56,ref57,ref58}. Their state represents project artifacts such as hypotheses, code revisions, scores, manuscript claims, or experiment logs. ARC differs in the \emph{type of state} it compiles beneath that project layer. It determines which material occurrences belong to one device, which functional roles they occupy, which physical relations may connect them, which condition defines a metric, which component substitution is physically meaningful, and which verifier holds jurisdiction over the resulting claim.

Recent end-to-end evaluations confirm this diagnosis. Across 40 tasks and 10 domains, ResearchClawBench finds that full-trajectory failures concentrate in experimental-protocol mismatch, evidence mismatch, and a missing scientific core even when generic execution succeeds \cite{ref53}. MatClaw similarly shows that code generation can be dependable while tacit physical choices, including equilibration, sampling, and simulation timescale, remain decisive \cite{ref46}. Together, these results place the binding bottleneck in executable domain contracts that define what a reasoner is permitted to test and conclude.

\section{Specialized modules with explicit authority boundaries}
\label{app:A.5}

ARC separates capabilities that general multi-agent ensembles routinely conflate. Each module operates on its own evidence type, failure mode, cost profile, and decision authority.

\begingroup
\footnotesize
\setlength{\tabcolsep}{3pt}
\begin{longtable}{L{0.20\linewidth}L{0.21\linewidth}L{0.26\linewidth}L{0.25\linewidth}}
\caption{Specialized modules of ARC, listing each module's primary role, authoritative output, and explicit non-substitution boundary.}\label{tab:app-module-roles}\\
\toprule
\textbf{Component} & \textbf{Primary role} & \textbf{Authoritative output} & \textbf{What it is not allowed to substitute for} \\
\midrule
\endfirsthead
\multicolumn{4}{l}{\emph{Table \thetable\ (continued)}}\\
\toprule
\textbf{Component} & \textbf{Primary role} & \textbf{Authoritative output} & \textbf{What it is not allowed to substitute for} \\
\midrule
\endhead
\midrule
\multicolumn{4}{r}{\emph{continued on next page}}\\
\endfoot
\bottomrule
\endlastfoot
Orchestrator & Planning, routing, integration, recovery, and budget allocation & Typed requests, updated plan, and decision trace & A domain model or independent verifier \\\addlinespace[2pt]
DToR & Broad evidence search, gap expansion, and provenance-rich hypothesis generation & Evidence map, hypothesis, and research roadmap & Physical proof of the proposed mechanism \\\addlinespace[2pt]
Sci-Expert (\texttt{Qwen3.5-\allowbreak{}9B-\allowbreak{}Sci}) & Fast chemistry terminology, constraint, and plausibility feedback & Local critique, ranking, and semantic warning & High-fidelity simulation or claim authorization \\\addlinespace[2pt]
Universal device-twin stack & A schema-bounded compiler constructs and versions eligible device representations; DTE-GNN embeds them and ranks component substitutions & Versioned state, state embedding, predictive distribution, uncertainty, and ranked candidate interventions & Causal proof, physical verification, or authority to construct unsupported state \\\addlinespace[2pt]
SciKGFM & Zero-shot relation completion, mechanism-path suggestions, and confidence-based structural triage & Ranked graph relations and explanation paths & A physical simulator or device-performance oracle \\\addlinespace[2pt]
OmniPhysVerifier & Applicability checks, multi-fidelity computation, escalation, failure, and abstention & Claim-bounded verdict with artifacts and limits & Broad hypothesis generation or unrestricted extrapolation \\\addlinespace[2pt]
Atomistic follow-on \cite{ref43} & Guarded, reliability-aware routing for non-covalent atomistic screening & Relative ranking of neutral non-covalent systems on one substrate & A device-level claim; it is a human follow-on workflow outside OmniPhysVerifier \\\addlinespace[2pt]
Globus data plane & Full-text chunks, metadata, datasets, artifacts, checkpoints, versions, and lineage & Durable evidence objects and provenance records & Scientific reasoning \\
\end{longtable}
\endgroup

This separation blocks a familiar failure mode in agentic loops, where a single model proposes a hypothesis, critiques its own argument, grades the output, and treats internal consensus as validation. In ARC, the compiler constructs the device state, DTE-GNN ranks candidate interventions, and OmniPhysVerifier independently adjudicates whether a bounded claim holds. DToR and Sci-Expert shape which questions enter the queue, yet neither can override a failed physical check. SciKGFM completes plausible graph relations, but it cannot certify an interfacial mechanism.

Selective routing determines whether specialized modules help or hurt in practice. In the SciKGFM study, a domain-pretrained structural model supplies accurate zero-shot priors on scientific graphs, whereas always-on LLM reranking degrades the strongest predictions in energy and materials domains. A query-level agreement gate converts that average null or negative effect into a net gain. Adding extra models pays off only when paired with specialized capabilities, selective routing, and disciplined abstention.

\section{Verification as an executable scientific contract}
\label{app:A.6}

Cost-based routing identifies which tool fits a budget while leaving unanswered which tool is \emph{authorized} to substantiate a proposed physical claim. OmniPhysVerifier turns that authority into an executable contract, generalizing the guarded routing established for one atomistic family \cite{ref29,ref43} across heterogeneous physics engines. Each engine registers its contract once in its registry entry, as specified below and in A.11.5.

Multi-fidelity reasoning is standard across materials research. Heuristics and learned surrogates screen broad candidate spaces; interatomic models and electronic-structure calculations resolve targeted atomistic questions; continuum solvers compute fields and transport; and experiments arbitrate device-level behavior. An autonomous system must weigh both computational cost and whether a candidate solver is qualified to support the proposed claim.

Cost alone cannot settle solver authority. A confident interatomic potential can omit charge transfer or long-range electrostatics, and a converged DFT binding calculation can still fail to prove selectivity in solvent or full-device response. Likewise, a continuum solver can converge under unjustified constitutive laws, while a calibrated device model can encounter an unseen topology. Because the returned number looks numerically clean even when the underlying claim fails, routing must evaluate the engine's applicability reach ahead of the numerical value it produces.

Reliability-aware routing for non-covalent atomistic verification builds on the finding that molecular geometry, more than the energy surface itself, drives the neutral MLIP--DFT gap in atomistic interaction surrogates \cite{ref43}. OmniPhysVerifier extends that principle into a uniform registry contract. Each engine specifies its required inputs, supported observables, applicability envelope, mandatory artifacts, numerical and physical checks, uncertainty treatment, and prohibited extrapolations, and outputs claim-bounded verdicts. Specifically, \texttt{contradicted} records a violated physical criterion, \texttt{out\_of\_scope} marks a request outside the engine's applicability envelope, \texttt{inconclusive} records evidence insufficient to decide, and \texttt{budget\_exceeded} logs an exhausted wall clock. An empty or wholly inapplicable check list also returns \texttt{inconclusive} so that an unexecuted check can never pass, and every escalation links directly to the identified uncertainty source.

The current verifier portfolio turns refusal semantics into executable code across 49 registered engines and 38 registered application studies (35 design-selected studies, two conditional scientific abstentions, and one explicit negative control). In a proton-exchange-membrane water-electrolyzer study, ignoring the measured hydrogen-crossover interval would have authorized a 4:1 operating turndown. The interval-resolution check instead certified 2:1 and withheld the unresolved operating point. A subsequent joint membrane $\times$ minimum-load sweep, crossing two axes whose single-axis versions had already been run, then certified 66.67:1 against the same 1.6 vol\% ceiling, achieving 33.3$\times$ the prior best of 2:1.

Preserving explicit refusal prevents narrative drift. An attractive candidate cannot survive simply because a reasoner rewords the claim. Any failed stability margin, unresolved uncertainty interval, invalid boundary condition, or unsupported scale transition remains visible in the device state and triggers revision. The verifier suite is ``omni'' because heterogeneous physical claims are accepted, rejected, escalated, or refused under one shared auditable contract.

\section{Long-horizon observability and provenance}
\label{app:A.7}

Long-running autonomous research requires an observable control plane, which ARC provides through its seven-node audit interface. Whenever a component runs, the interface exposes the typed command, input artifacts, model or engine version, returned result, affected hypothesis or state, verifier verdict, and subsequent plan update. Clicking any node opens structured logs, artifacts, provenance traces, and explicit input-output contracts alongside any textual record.

Globus provides the durable data plane beneath this loop. The reasoner or DToR retrieves local full-text chunks and metadata, models read versioned graph or descriptor artifacts, verifiers write convergence traces and decision reports, and accepted results commit with checksums and lineage. Separating ephemeral model context from persistent scientific memory ensures that a browser refresh, controller replacement, or interrupted computation never erases the evidence supporting the current state.

ARC supplies a transferable system state, a selective routing architecture, and explicit verification interfaces through which crystal GNNs, interatomic potentials, first-principles calculations, continuum solvers, and experiments participate in auditable long-horizon research. Autonomous research gains reliability when both the scientific object and claim authority live in explicit executable state outside the controller's prose. In this regime, autonomy becomes \emph{budgeted epistemology}, governing which evidence to obtain next, at what fidelity, and when to withhold a conclusion.

\section{Reproducibility and release boundaries}
\label{app:A.8}

Because the source corpus combines open metadata with full-text literature subject to heterogeneous redistribution rights, we organize reproducibility into three layers.

\begin{enumerate}
\item \emph{Access-controlled source layer.} Full-text chunks and verbatim evidence spans remain in the Globus-hosted environment under their applicable access terms. Retaining their identifiers, checksums, document provenance, and builder inputs allows authorized users to reproduce any record.
\item \emph{Public method and evaluation layer.} The repository at \url{https://github.com/ruiding-uchicago/Auto_Research_Compiler} releases the frozen device schema, OmniPhysVerifier (49 engines, their contracts and checks, and the 38 registered studies), the 25-problem co-design benchmark with both frontier models' answers and the score table, the 11,574 local and 6,662 GPU sweep records, the SciKGFM model, pretraining code, and fold-F checkpoint, and the Sci-Expert training recipe and evaluation protocol.
\item \emph{Retained model layer.} The universal device twin, the literature compiler, and the compiled device graphs are not part of the public release. Together, the three layers let third parties audit the schema, rerun the verifier, and reproduce the reported evaluations.
\end{enumerate}

\section{Extended related work, system positioning, and the study portfolio}
\label{app:A.9}

\emph{This section provides the full text compressed in the main-text Introduction and Related Work, along with the per-study details behind Results 4.1 and 4.2.}

\subsection{From object-centric models to structured device representations}
\label{app:A.9.1}

Modern materials AI excels on canonical objects such as molecules, crystals, and atomistic configurations \cite{ref1,ref2,ref3,ref4,ref5,ref6,ref7,ref8}. Scientific language models and extraction systems expand the accessible literature \cite{ref9,ref10,ref11,ref12,ref13,ref14}, and materials knowledge graphs and knowledge-graph foundation models enable retrieval, relation completion, and cross-graph reasoning \cite{ref15,ref16,ref17,ref18}. Digital-twin frameworks connect evolving data, physical models, and experimental state across materials, surfaces, chemical processes, and distributed laboratories \cite{ref19,ref20,ref21,ref22}. Yet these systems stop at intrinsic objects, semantic facts, or single-purpose twins. None reconstructs a complete physical device instance from a publication by separating material identity from its component role, preserving labeled measurements together with their conditions and missingness, and enforcing family-specific physical topology under a shared cross-family vocabulary. ARC compiles this missing intermediate layer between scientific memory and executable intervention.

\subsection{Autonomous research and the scientific contracts it assumes}
\label{app:A.9.2}

Scientific agents now handle literature synthesis, hypothesis generation, tool use, code execution, simulation planning, analysis, and manuscript drafting \cite{ref23,ref24,ref25,ref26,ref27,ref28,ref29,ref45,ref46,ref47,ref48}, and self-driving laboratories demonstrate adaptive physical loops \cite{ref30,ref31,ref32,ref33,ref34,ref35,ref36,ref49,ref50,ref51,ref54}. Evidence- and memory-centric platforms maintain explicit persistent state across workflows. ScientistOne tracks claim-level evidence chains \cite{ref55}, AutoSci separates reusable knowledge from active project memory \cite{ref56}, Arbor binds hypotheses, artifact versions, evidence, and insights in a persistent tree \cite{ref57}, and Agon logs evolving artifacts in a recoverable repository \cite{ref58}. ARC centers on a literature-compiled, physically typed device representation that specifies which component occurrences coexist, which relations are admissible, which condition binds each metric, which component substitutions are valid, and which verifier holds authority over a claim. Existing platforms provide long-horizon research substrates, whereas ARC supplies the device-level scientific contract required when neither the physical object nor its evaluator is known in advance.

\subsection{Claim-bounded physical verification and system positioning}
\label{app:A.9.3}

Materials research spans heuristics, learned surrogates, interatomic potentials, first-principles calculations, continuum models, and experiments. Routing among these methods demands physical validity alongside compute cost. Calibration cannot uncover missing physics, numerical convergence cannot justify an invalid boundary condition, and consensus among language agents provides no independent evidence. ScientistOne's Chain-of-Evidence verifies documentary and executable consistency across references, scores, specifications, and method--code alignment \cite{ref55}, and verification-first autonomous catalysis enforces auditable claim--evidence alignment and escalation \cite{ref29}. ARC resolves the physical question those checks leave open by testing whether a given abstraction applies to the current device representation and whether its observable is sufficient to authorize the proposed claim. Each verifier registers its supported observables, applicability conditions, mandatory artifacts, uncertainty or convergence evidence, prohibited extrapolations, and verdict semantics. This contract connects evidence organization, candidate-intervention ranking, research orchestration, and decisive simulation or experiment without conflating their authority.

\subsection{Why existing autonomous-research systems do not reach this regime}
\label{app:A.9.4}

\emph{The system-class comparison is tabulated in A.4.}

Existing autonomous-research systems miss this regime because they assume the core scientific contract is already supplied. A \emph{scientific contract} is a typed specification of the represented system, its admissible interventions, evaluator applicability, and permissible claim scope. Code-native agents operate on pre-existing executable repositories and fixed metrics \cite{ref27}; Co-Scientist and Robin reason inside scientist-specified objectives and experimental settings \cite{ref25,ref26}. Chemistry and materials agents act on canonical molecular, reaction, crystal, alloy, or atomistic inputs paired with known tools and observables \cite{ref23,ref24,ref28,ref45,ref46,ref47,ref48}, and self-driving laboratories close loops only after variables, recipes, instruments, calibrations, and response parsers have been engineered \cite{ref30,ref31,ref32,ref33,ref34,ref35,ref36,ref49,ref50,ref51,ref54}. Their strongest demonstrations begin once those contract elements are in place. ScientistOne adds claim-level Chain-of-Evidence linking references, scores, specifications, and code \cite{ref55}, and AutoSci, Arbor, and Agon preserve structured project memory, hypotheses, artifacts, and evidence across long-running workflows \cite{ref56,ref57,ref58}. These advances strengthen traceability, executable consistency, and workflow continuity, yet they leave open whether a literature-compiled device representation is physically admissible, whether a given solver applies to it, or whether its observable authorizes a device-level claim. ResearchClawBench confirms this gap, identifying experimental-protocol mismatch, evidence mismatch, and missing scientific core as dominant failure modes \cite{ref53}.

\subsection{The twenty-five co-design studies}
\label{app:A.9.5}

OmniPhysVerifier's application portfolio comprises thirty-eight registered end-to-end co-design studies (Table~\ref{tab:app-s1}). Each study frames an engineering decision by pairing a question about a concrete physical artifact with a registered chain of solver engines that either selects a certified design or declines to certify one. Across all nine physics domains in the engine registry, the portfolio resolves into 35 design-selected studies, 2 conditional abstentions, and 1 negative control. The twenty-five studies reported in full here (22 design-selected studies, both conditional abstentions, and the negative control) span eight of those domains. Four representative studies size a 30 bar PEM water electrolyzer over membrane thickness and porous-transport-layer opening against a hydrogen-crossover ceiling, screen 670 frameworks for fixed-bed CO2/CH4 separation, co-design a battery cell with its own impedance readout, and rank a hydrogen electrode across nine fcc metals on the hydrogen-binding descriptor. Four others select a two-dimensional FET channel against organic-matter interference, trade fin pitch against fin conductivity in an adsorbed-natural-gas vessel within a fill-time budget, size a silicon pressure diaphragm for proof-pressure certification, and tune a subwavelength metasurface for zeroth-order transmittance at 0.75 $\mu$m. Abstention in this framework is built into the control flow by construction. Re-running the negative control's decision rule with each failing check deleted in turn, or with all failing checks deleted at once, still returns \texttt{abstain} across all six scenarios because a pose-count guard fires before any downstream threshold is consulted.

\subsection{The joint sweeps behind the seven new bests, and the wider round}
\label{app:A.9.6}

Joint parameter sweeps uncovered seven new verified optima that surpass each study's own prior reported value. Crossing membrane thickness with a 25 A/m$^2$ load ladder certifies a 448 $\mu$m membrane down to 300 A/m$^2$, raising the turndown ratio to 66.67:1 over the prior best of 2:1. Expanding adsorption pressure across a 1.0--10 bar ladder cuts the CO2 regeneration duty to 4,213 J/mol at 1.2 bar, down from 37,194.54 J/mol at 5 bar along that axis alone. Crossing framework identity, fin geometry, and fill time lifts methane uptake from 1.1147 to 4.4981 mol/kg. The remaining four new optima cover the rGO FET interference floor, the battery cell's C-rate, the companion die's threshold drift, and the solar cell's maximum power. For the rGO FET, the reported interference floor is 1.534 eV for the perylene guest against the prior best of 0.673 eV, evaluated in the same 6$\times$6 cell where the frontier models' pyrene guest reaches 1.2335 eV. Although a coronene fragment reaches 1.781 eV in that cell, we exclude it as a graphite model compound outside real dissolved organic matter.

Five additional studies in the same verification round improved or sharpened their entry values without a crossed sweep. In the MEMS pressure diaphragm, TiB2 reaches the 15 $\mu$m rung unavailable to silicon and delivers 1.93$\times$ the transduced signal. In the photonic metasurface, a LiNbO3 ridge lifts zeroth-order transmittance from 0.792273 to 0.999995. The PEMFC cathode GDL is rated 25\% higher at slightly lower loss, the electrochemical sensor's agmatine dication clears the published bar by 240 meV, and in the Li-metal SEI, LiO's 0.1299 eV migration barrier sits 0.089 eV below the certified Li2O value. Across the seven swept improvements, the strongest frontier-model answers match only two (hitting the companion die exactly and coming within 0.041\% on the solar cell), and ARC improves on the prior best in both. On the companion die, the margin is stated as package dissipation allowance (3.3617e8 $\rightarrow$ 4.0527e8 W/m$^3$), the derived quantity behind the 13.92 mV of threshold drift recovered against its 150 mV budget. In total, twelve of the twenty-five studies finished better or sharper than they entered. The companion die's 13.92 mV of recovered drift buys 20.6\% more package dissipation allowance, and the entire swept grid completes rapidly, closing 816 solver calls in 176 s under eight-way parallelism. The gains come from broadening verified search over the physical design space at minimal compute cost.

\subsection{Head-to-head protocol}
\label{app:A.9.7}

We structured the head-to-head benchmark so that scoring eliminates subjective judgment entirely. Each of the 25 studies was rewritten as a natural-language design brief specifying the artifact, operating point, constraints, and objective with every selected design value withheld. Each brief concludes with a fixed answer schema whose field names and units match the physics engines' native parameter names, allowing completed submissions to dispatch to the solvers with minimal translation. Two frontier models, gpt-5.6-sol and claude-fable-5, submitted one answer per brief with web access and code execution available; the ARC entry is the optimum found by a verified engine sweep over the study's candidate space. Every returned proposal was then re-executed through the same engines that produced the reference designs and scored on the study's objective. The top performer among the three receives a score of 100, and the other two take their proportional fraction of that value (inverting better-when-smaller objectives first), with any constraint violation recorded separately without zeroing the raw ratio. Two studies are exceptions evaluated at the nearest feasible operating point. In CO2/CH4 separation, the models' chosen pressure yields a working capacity of 0.001 so the cycle fails to close; in the LSPR sensor study, all candidates are evaluated at the study's aqueous condition to enforce a common host medium. No language model grades any submission. Every score is an exact ratio of solver outputs, making the full ranking directly reproducible by re-running the evaluation pipeline.

\section{Extended figure captions}
\label{app:A.10}

\emph{The main text presents an abbreviated caption for each figure; the complete captions, with every measured count, appear below.}

\subsection{Figure 1}
\label{app:A.10.1}

\textbf{Figure 1.} \textbf{ARC coordinates one orchestrator, six specialist modules, and an executable verification loop over a frozen device-graph corpus.} (a) System topology. A central orchestrator plans, dispatches, and synthesizes tasks, and the six specialist modules (the Globus data plane, DToR deep literature research, the Sci-Expert closed-book critic, SciKGFM knowledge-graph completion, the universal device twin, and OmniPhysVerifier) never invoke one another directly. Every spoke represents a typed transfer incident on the orchestrator, measured across 24 recorded closed loops totaling 17,085 protocol events and 435 typed transfers. Each module appears as an open ring whose area scales with its top-level call count, printed at its center (114 for the orchestrator, 72 for OmniPhysVerifier, 56 for the twin, 49 for Globus, 32 each for Sci-Expert and SciKGFM, and 30 for DToR). Spoke widths scale with typed transfer counts, spanning 28 to 57 of the 435 transfers, colored gray for outbound dispatches from the orchestrator and matching each module's color for typed returns. Horizontal position encodes functional role across three unlabeled brackets covering the literature and data plane, fast triage, and verification, annotated with their measured span-hours (218.6 h for the literature and data plane, 0.6 h for fast triage, or 0.578 h across its 120 calls, and 63.2 h for verification). Verification authority is separated by construction and marked by a single tag on the drawing, since only OmniPhysVerifier's return is labeled \texttt{verdicts}. The orchestrator can refine, re-check, or escalate a verdict without ever relabeling it, and human oversight enters when a compiled device graph is bound to a registered verifier study. The two horizontal lanes beneath share one module axis and plot the 385 top-level calls and 298.5 top-level hours as independent shares of 100, with each value printed outside its bar. The two distributions diverge sharply. Fast triage accounts for 120 calls (31.2\% of the total) in 0.58 h (0.19\% of the hours), whereas DToR accounts for 30 calls (7.8\% of the total) and 212.2 h (71.1\% of the hours). Globus consumes 6.4 h across 49 calls, verification consumes 63.2 h across 72 calls, and the orchestrator consumes 16.1 h across 114 calls. Fast triage runs constantly at negligible time cost, leaving evidence acquisition and physical verification as the two runtime-dominant stages. Underlying these modules (omitted from the panel labels) are a 1.39 M-paper full-text corpus, a 1,136,297-paper local retrieval index, a 9 B closed-book critic at 17 s median latency, a 168,705-parameter knowledge-graph foundation model at 0.322 median zero-shot MRR, the 13 $\times$ 93 device taxonomy, and 49 solver engines spanning nine physics domains. (b) Compiled corpus and twin accuracy across the same rows. The 13 frozen device families are sorted by corpus size on a logarithmic axis because support spans more than 300$\times$, from 2,021,075 device graphs for intrinsic material systems down to 6,682 for thermal-management systems. Logarithmic bars visually compress how heavily concentrated this support is. Intrinsic material systems alone hold 36.4\% of the corpus and catalytic reactors 23.9\%, placing 60.3\% of all graphs in the two largest device families and 82.9\% in the four largest. Plotted beside each device family on its own axis is the universal twin's three-class accuracy. Each dot marks the mean across that family's three prediction heads, with dot area scaled to the family's architecture count (5 to 11), a line segment spanning the range across its three heads, and a dashed line marking the 0.737 macro mean across all 93 architectures. Mean family accuracy spans from 0.935 for field-effect devices down to 0.573 for thermal management. Accuracy is uncorrelated with corpus size across the 13 rows (Spearman $\rho = -0.01$). Field-effect devices rank 7th in corpus volume yet 1st in accuracy, whereas electrochemical cells rank 3rd in corpus volume and 12th in accuracy. This decoupling directly confirms the transfer mechanism of \S3.2, where a thinly populated family receives gradients from every other family sharing the same interaction, so predictive accuracy is governed by shared relation vocabulary across families. In total, 1,388,735 papers compile into 5,550,692 device graphs covering 93 architectures across 13 device families. The 13 per-family bars drawn here sum to 5,550,618 graphs, and the remaining 74 units are explicitly quarantined.

\subsection{Figure 2}
\label{app:A.10.2}

\textbf{Figure 2.} \textbf{The universal device twin combines a frozen schema and schema-bounded compiler with one model spanning ninety-three device architectures.} Both circular plots display the same 13 device families in identical clockwise order starting from the top, sorted by compiled corpus volume and labeled only with numerals 1--13 that expand into full names in the key beneath. (a) Sunburst over the frozen schema specification, with every value read at draw time from the frozen artifacts. Each of the 93 schema architectures occupies an equal angular wedge so smaller families remain clearly legible, making each inner-ring arc equal to that family's architecture count (5 to 11). In the outer ring, each architecture wedge is shaded on a single-hue sequential ramp from 0.50 to 0.95 by its mean three-class accuracy across prediction heads, where each head averages five folds. Within each device family, architectures are ordered by this mean so the color ramp shows the family's internal spread, with architecture means ranging from 0.507 to 0.940. The inner ring identifies the 13 device families by index. The innermost track plots each family's compiled corpus as a thin logarithmic radial bar against three faint reference circles at $10^4$, $10^5$, and $10^6$ device graphs, matching the bottom key between the two observed extremes of 2,021,075 device graphs for \texttt{intrinsic\_material\_system} and 6,682 for \texttt{thermal\_management\_system}. Radius encodes corpus volume so that the 302-fold span never collapses the smallest families. One model trains jointly across all 13 device families and all 93 architectures. Convolution parameters are keyed on the coarse endpoint triple (coarse source, relation, coarse target) with fine component roles preserved as distinct node types, allowing 16 coarse parents over 22 relations to serve all 93 architectures. An attention readout outputs a per-head predictive distribution with its interval, and loss masking ensures each graph contributes only to the one to three heads (out of 108) that it contains. Across all 93 architectures, macro accuracy reaches 0.732, 0.744, and 0.734 by head, averaging 0.737 overall. Accuracy does not follow corpus volume. The top-performing family, \texttt{field\_effect\_device} (7), ranks seventh of thirteen by corpus with 122,033 device graphs, whereas the largest family (1) sits at 0.800 and the smallest (13) sits at 0.573. Its six architectures average 0.936, 0.945, and 0.923 across heads (\texttt{mobility}, \texttt{on\_off\_ratio}, and \texttt{threshold\_voltage}), providing scale context alongside our single-family framework \cite{ref41}, which covered one FET template and three sensing heads (lower detection limit, upper detection limit, and sensitivity) at 0.877, 0.851, and 0.923. Every architecture is evaluated on three predefined primary heads from its family's ordered target set. (b) Chord diagram over the same 13 device families in matching angular order and numbering, read from the 7,716 frozen domain--range rules. Here each node's arc length equals that family's summed shared count across all 12 partner families. Ribbons join family pairs with widths proportional to how many of the 22 relation types both families use, at one global width per shared type so each ribbon has equal width at both feet. Retained ribbon feet are packed contiguously and centered inside each node's arc after widening by 1.300$\times$ (the largest factor that keeps every node's retained total within its arc), and ribbon tint deepens with shared-type count according to the swatches at 12 and 7. Because all 78 device-family pairs share at least 3 relation types (filling 147 of the 286 family-by-relation incidence cells), plotting every pair creates an unreadable pale texture. This filtered view therefore renders only the 39 of 78 pairs sharing at least 7 of the 22 types. We selected that cutoff from the observed shared-type distribution, which runs from 3 to 12 with a median of 6.5 and retains 39 pairs at 7, 22 at 8, 14 at 9, and 5 at 10. A cutoff of 9 yields the largest subset in which every individual ribbon remains traceable end to end at the printed 2.5 in diameter. An absent ribbon therefore indicates fewer than 7 shared types, never zero. The plotted pairs include 6--10 at 12 shared types, 3--8 and 6--7 at 11, 2--3 and 4--8 at 10, nine pairs at 9, eight at 8, and seventeen at 7, connecting every one of the 13 device families by at least one ribbon. Exactly one relation, \texttt{constituent\_of}, appears across all 13 device families. This shared relation graph directly drives cross-family transfer without any auxiliary loss term, allowing thinly populated families to receive gradients from every other family drawing on the same interaction. Every value in both panels is read at draw time from the frozen build and its receipts (the 93 $\times$ 3 table of fold means, the per-family corpus table drawn in Figure 1, and the 7,716-rule index cross-checked against the schema's 22 edge types), with only the published single-family predecessor quoted from \cite{ref41}.

\subsection{Figure 3}
\label{app:A.10.3}

\textbf{Figure 3.} \textbf{OmniPhysVerifier decides by executable contract.} The registry houses 49 independent solver engines spanning nine physics domains. Each engine registers its complete contract once, specifying its required inputs across 516 bounded parameters (each with a unit, default, objective hard domain, and judgment-based recommended range), one supported primary observable (47 distinct across the registry), and an applicability envelope combining a prose scope statement with hard bounds and cross-parameter checks. That registration also declares mandatory typed artifacts, required numerical and physical checks, an uncertainty treatment (with five of the six interval kinds documenting how the interval was measured), and 306 explicit exclusion sentences naming physical effects outside the model. Executing this contract across the full portfolio produces the outcomes shown below. (a) Verdict census over all 11,574 swept records beside the ordered decision rule and the record count reaching each of its seven exits. The function \texttt{decide\_verdict} evaluates seven conditions in a fixed order: envelope check failed, clock exhausted, no usable result, physical check failed, numerical check failed, no check passed at all, and otherwise at least one check passed with no failure. It maps those seven exits many-to-one onto five implemented verdicts, routing exits 3, 5, and 6 to \texttt{inconclusive}. Across the sweep, 9,962 records (86.1\%) return \texttt{supported}, 834 return \texttt{out\_of\_scope}, 73 return \texttt{inconclusive}, and 7 return \texttt{contradicted}. Meanwhile, \texttt{budget\_exceeded} is a measured zero (drawn as an open marker), showing that no run was abandoned for cost, and 1,612 records (13.9\%) did not return \texttt{supported}. Above the rule, a hairline-bounded strip displays the complete census in true proportion across six ordered segments (supported, \texttt{out\_of\_scope}, \texttt{inconclusive}, \texttt{contradicted}, \texttt{screened}, and \texttt{not\_dispatched}). A single white hairline separates the four verdict outcomes from the 698 records that never reached the rule (670 labeled \texttt{screened} by a gas screen and 28 labeled \texttt{not\_dispatched}). Because true proportion compresses rare refusal classes into hairlines, the dot plot below uses a logarithmic scale so every class stays resolvable. The decision rule fails closed, routing any empty or wholly \texttt{not\_applicable} check list to exit 6 and returning \texttt{inconclusive} so an unverified run can never pass; \texttt{escalation\_required} tracks the identified uncertainty source independently of the headline verdict. (b) Refusal breakdown resolved first by study and then by named check. Refusals concentrate tightly around specific physical assumptions. Of the 834 \texttt{out\_of\_scope} records, 815 (98\%) originate from two studies deliberately swept past their models' stated limits (544 in \texttt{mems\_pressure\_diaphragm} and 271 in \texttt{pemwe\_mea\_membrane\_ptl}), alongside 12 in \texttt{rgo\_fet\_channel\_selection} and 7 in \texttt{pem\_mea\_cathode\_gdl}. A true-proportion strip over all 834 records partitions these four studies, placing the two large study names inside their segments and linking the two slivers by hairlines to labels above. Fifteen named checks fire across the 914 refused records. The lollipop chart plots the top ten checks and groups the remaining five into one combined row totaling 11 inconclusive firings, coloring each marker by the verdict its check produced. Ranked by stopped records, the leading checks are \texttt{small\_displacement\_assumption\_holds} (758), \texttt{strain\_stays\_inside\_the\_small\_strain\_linear\_regime} (156), \texttt{geometry\_is\_slender\_enough\_for\_the\_reference\_theory} and \texttt{agrees\_with\_clamped\_plate\_closed\_form} (57 each), and \texttt{mesh\_refinement\_converged} (28 out-of-scope plus 17 inconclusive), extending down to \texttt{adsorbate\_stayed\_at\_the\_requested\_site}, whose 7 records match the 7 \texttt{contradicted} verdicts in panel (a). Every refusal is a first-class verifiable outcome tied to a named check. When an envelope check fails, the verifier short-circuits before invoking the solver and still writes a complete hashed artifact recording both the withheld numerical value and the violated physical assumption. (c) Engine--study coverage derived from the portfolio's 1,230 coverage records across 70 engine--study pairs. The left arc assigns one equal cell to each of the 49 registered engines, grouped into nine presentation physics domains as continuous filled bars separated by white hairlines. The right arc assigns one equal tile to each of the 38 registered studies, clustered into the nine application families of the study writeup. Three tiles remain unfilled for the three studies with zero coverage records, corresponding exactly to the two conditional abstentions and the single negative control (\texttt{electrochemical\_sensor\_codesign}, \texttt{orr\_oh\_screening\_tier}, and \texttt{pfas\_gc5a\_receptor\_screen}). Separate visual styling and 20-degree gaps at the top and bottom divide the two arcs, and each gutter names its own category set so \emph{Photonics and optics} (simultaneously a physics domain of 7 engines and an application family of 4 studies) clearly reads as two separate nodes. Each of the 70 bundled threads connects one engine--study pair through its domain and family hubs using four graduated widths keyed at the bottom by record count bands: 1 record (28 pairs), 2--9 (20), 10--99 (21), and 608 (1). Graduated bands keep the 1 to 608 count range legible where strictly proportional strokes would either vanish or obscure neighboring links, using raw totals without normalization or synthetic weighting. (d) Uncertainty-aware acceptance at the hydrogen crossover ceiling, drawn as a single number line along the governing anode-hydrogen axis in vol\%. A design clears a bound only when its margin exceeds the engine's own measured interval. The dashed vertical line marks the 1.6 vol\% crossover ceiling. In the PEM water-electrolyzer study, the 4:1 turndown candidate (open marker with its measured interval drawn as a horizontal error bar) reaches a central anode-hydrogen value of 1.5946 vol\%, below the ceiling, yet clears it by only 0.34\% against a $\pm$1.41\% refinement-ladder half-width (2.82\% full width). Because its interval crosses the dashed line, the verifier refuses it and certifies the 2:1 turndown design in its place (filled marker) at 1.003 vol\%, clearing the ceiling by 37\%.

\subsection{Figure 4}
\label{app:A.10.4}

\textbf{Figure 4.} \textbf{Verified co-design against frontier models on twenty-five applications.} (a) Per-application normalized co-design scores for ARC and two frontier baselines, gpt-5.6-sol and claude-fable-5, across all twenty-five OmniPhysVerifier co-design studies. Each study was reformulated as a natural-language design brief with an engine-native answer schema. Each frontier model submitted one answer per brief with web access and code execution available; ARC entered the optimum of a verified engine sweep over the study's candidate space. Every proposal was re-executed through the reference physics engines and scored deterministically on the study's objective, assigning 100 to the best of the three and inverting better-when-smaller objectives first so no language model judges any submission. Applications fall into four outcome bands with their counts labeled: 12 where ARC leads the stronger frontier model, 7 where ARC and the stronger model tie at 100, 3 where a frontier model leads, and 3 that admit no normalizable objective ratio. The four bands are arranged across two matched columns, each sharing an identical 0--100 score axis and the same three vertical mean lines; the left column holds the first band and the right column holds the remaining three, allowing every row to be read identically. Within each row, a faint horizontal rule spans from the lowest to the highest of the three scores, and a heavy lead segment extends from the stronger model's score to the leader's so segment length measures the winning margin and an absent segment marks a tie. Lead segments are blue where ARC leads and gray where a frontier model leads, with dashed leads marking the two rows scored on the abstention decision itself (the ORR screening tier and the GC5A receptor screen). Gray right-margin tags linked by dotted leaders identify the two conditional abstentions and the negative control, the study where no method produced a valid ratio, and the case where a baseline's nominal score of 100 breaches the hydrogen-crossover ceiling at the upper end of its measured interval and therefore fails certification. The three dashed vertical lines (keyed beside the three series in the legend and repeated across both columns) mark the overall means across all twenty-five applications (94.71, 74.38, and 70.30), rising to 98.53, 84.52, and 79.89 across the twenty-two problems that admit an objective ratio. Neither frontier model abstained on any of the twenty-five tasks, even on a screening tier that promotes nothing at any window from 0.05 to 0.50 eV. (b) Paired as-answered re-scoring across the fourteen applications that permit both readings, keeping the comparison matched on one common subset. Each arrow tracks the shift from the objective-only score to the as-answered score. When every submission is evaluated at its actual returned operating point without projection to the nearest feasible point, ARC moves from 98.0 to 90.1, claude-fable-5 from 83.3 to 70.1, and gpt-5.6-sol from 79.2 to 55.9 (drops of 7.8, 13.2, and 23.3 points shown in the right margin). The ordering holds and the gap widens, showing that projecting infeasible proposals to the nearest feasible operating point provides three times the scoring relief to the weakest baseline as to the verified solver sweep. Table~\ref{tab:newbests} lists the seven studies where widening the candidate space yielded a new verified optimum.
\section{Extended methods for the closed loop, compiler, twin, and module versions}
\label{app:A.11}

\subsection{The closed loop, step by step}
\label{app:A.11.1}

Each loop executes in seven steps. (1) \emph{Dispatch.} The orchestrator publishes a versioned plan and issues a \texttt{command} transfer whose \texttt{data} reply pins the corpus snapshot as a durable checkpoint. (2) \emph{Evidence expansion.} A \texttt{command} transfer opens a DToR span that returns an evidence artifact containing contradictions, candidates, and a stopping reason. (3) \emph{State compilation.} The twin maps the study onto one legal \texttt{skeleton\textbar{}variant} pair (the protocol key format for device family and architecture) of the frozen taxonomy, freezes the resulting graph, and stamps each completed role with its provenance level. (4) \emph{Ranking.} Three parallel \texttt{command} transfers return a path card, a chemistry critique, and a twin score card. (5) \emph{Verifier selection.} The leading candidate crosses the \texttt{verification} channel, where ARC explicitly maps it onto a registered study and solver engine; the engine checks the candidate against its applicability envelope and returns \texttt{out\_of\_scope} without running a simulation if it falls outside. (6) \emph{Verdict.} The returned record contains the candidate identifier, the verdict, a confidence score, and a flat map from each named check to its outcome, establishing the machine-readable claim boundary. (7) \emph{Commitment or revision.} A \texttt{supported} verdict commits a claim-boundary artifact and a governed package. An adverse verdict increments the iteration counter, replaces the plan, and re-enters at step 2 with a narrowed question.

\subsection{Module authority, output by output}
\label{app:A.11.2}

Mirroring the authority partition in the A.5 table, each ARC module owns a single output boundary (summarized below). DToR builds the evidence map and records its stopping reason, leaving mechanistic proof outside its remit \cite{ref42}. Sci-Expert provides plausibility critiques and holds no claim-authorization authority. The universal device twin maintains the versioned device graph and ranks component substitutions, never certifying those rankings, while SciKGFM produces ranked relations and explanation paths instead of acting as a device oracle. OmniPhysVerifier alone issues verdicts, check sheets, and physical artifacts, and never generates hypotheses. The Globus data plane stores durable objects and lineage while performing no inference. Finally, the orchestrator governs the plan, dispatch, effort allocation, and escalation; it can accept a failed check, refine a query, recheck a candidate, or escalate, yet it can never relabel a verdict. Verification authority stays exclusively with the physics solvers; the twin ranks designs, and DToR and Sci-Expert steer investigation, while neither can override a physical check.

\begin{table}[t]
\centering
\footnotesize
\setlength{\tabcolsep}{4pt}
\caption{Authoritative outputs and scope prohibitions for each ARC module.}
\label{tab:app-module-authority}
\begin{tabular}{L{0.185\linewidth}L{0.40\linewidth}L{0.33\linewidth}}
\toprule
\textbf{Module} & \textbf{Authoritative output} & \textbf{Not authorized to supply} \\
\midrule
Orchestrator & Versioned plan, dispatch, effort allocation, escalation & Any verdict, prediction, or evidence claim \\\addlinespace[2pt]
DToR & Evidence map, contradictions, hypotheses, stopping reason & Physical proof of a proposed mechanism \\\addlinespace[2pt]
Sci-Expert & Plausibility critique, violated rules, semantic warnings & High-fidelity computation or claim authorization \\\addlinespace[2pt]
Universal device twin & Versioned state, embedding, ranked component substitutions & Certification of any candidate it ranks \\\addlinespace[2pt]
SciKGFM & Ranked relations, explanation paths, path confidence & A device-performance oracle or physical simulator \\\addlinespace[2pt]
OmniPhysVerifier & Claim-bounded verdict, gates, intervals, artifacts & Hypothesis generation or out-of-envelope extrapolation \\\addlinespace[2pt]
Globus data plane & Durable objects, checkpoints, versions, lineage & Scientific reasoning of any kind \\
\bottomrule
\end{tabular}
\end{table}

\subsection{The compiler}
\label{app:A.11.3}

The build layer is a scientific compiler running over a fixed, read-only upstream substrate of five structured products per DOI, generated in a single coarse extraction pass over the corpus. For each paper, the compiler segments individual device systems, routes each system to a device family and architecture, aligns free-text component mentions to canonical entities, assigns component roles, emits topology solely by firing schema rules, computes physical descriptors, and attaches experimental outcomes through a separate join. Each compiled unit is one canonical \emph{device graph} representing a single system instance, allowing multi-device papers to split cleanly. Rule compilation, node and edge emission, and unit routing account for every input record, and any unresolvable unit is quarantined with its source path and line number so nothing drops silently. Missingness stays explicit in the resulting graph: mentions that fail canonical entity resolution remain uninstantiated, unknown numeric descriptors receive explicit availability masks, and any role entry supplied beyond direct observation is stamped with its exact provenance level (described below).

A two-pass model fleet completes routing and device anatomy. Two independent passes read each paper, route every device graph to one of the 93 architectures, retain the rule-based prefill, and fill that architecture's questionnaire while tagging every completion with one of four provenance levels (observed, context-inferred, domain-default, or imputed). An adjudication step then merges the two passes by taking the more completely populated reading as the base and integrating unique entries from the second pass. Two hard rules restrict model output. No model may invent a relation type, and no model may write a feature value; a model can only bind an existing rule identifier to two endpoint keys, after which a deterministic materializer emits the corresponding schema-valid edge. We also retain a no-imputation baseline from an identical pipeline run that admits context-inferred and domain-default readings while forbidding imputation, providing a direct audit reference for the completion policy.

\subsection{Descriptor and outcome channels, and the twin's message passing}
\label{app:A.11.4}

Descriptors and experimental outcomes enter the graph through strictly disjoint channels. Material and analyte nodes receive a 61-D descriptor resolved as a hash-validated row from a frozen entity bundle. Because underlying representations vary across material classes, a 320-D fingerprint runs through an independent sparse branch and is never concatenated into the 61-D vector. Outcomes attach separately downstream as labeled measurements across 108 prediction heads, joined through a single frozen key and never broadcast across multiple device units from the same paper. Keeping these channels disjoint enables valid component substitution. If any part of $y$ leaked into a node feature, random data splits would reward literature reporting patterns; with separated channels, swapping a component alters only $\mathcal{M}$ and its descriptors while requiring the model to predict the resulting response under fixed $\mathcal{C}$ and $\mathcal{Q}$.

The universal device twin operates directly on these compiled device graphs using relation-specific message passing. One convolution module handles each admissible pair of coarse endpoint roles and relation type, and every observed triple of fine roles dispatches through its parent roles to exactly one module. Fine roles remain distinct node types while the total parameter count stays independent of how many fine roles exist, and any unmapped triple triggers a fatal preflight error so nothing is silently skipped. An attention readout produces a predictive distribution and uncertainty estimate for each head, trained with a task-masked loss so each graph backpropagates gradients only to its labeled heads while the shared trunk trains across all device families. The twin's central operation is \emph{component substitution}. Holding the architecture, topology profile, and all process, condition, and measurement nodes fixed, the twin swaps one component for a candidate resolved from the same entity library and ranks the re-scored designs. Our prior single-family framework \cite{ref41} introduced this model structure and substitution workflow on a single field-effect-sensor template; here, that template generalizes to 93 executable architectures sharing a unified relation vocabulary, component substitution runs across every architecture, and supervision expands from three prediction heads to 108.

\subsection{The verifier registry and the verdict enumeration}
\label{app:A.11.5}

The verifier registry houses 49 independent solver engines across nine physics domains, from molecular electronic structure to electrochemistry. Every registry entry specifies seven uniform fields (required inputs, supported observables, applicability envelope, mandatory artifacts, numerical and physical checks, uncertainty treatment, and prohibited extrapolations). Across the registry, required inputs total 516 parameters, each defined by a unit, a default value, an objective hard domain set by physical impossibility or documented model-validity limits, and a judgment-based recommended range. An input outside the recommended range triggers a warning, whereas an input outside the hard domain is rejected by name. Each engine defines one primary observable $y$ by name and unit, and the registry documents 306 explicit prohibited extrapolations, devoting one sentence to each omitted physical effect that a user might otherwise assume is modeled. Every returned record is hashed in canonical form so any output can be audited against its originating request. Integrating a new engine requires adding only its registry entry and worker script without touching the dispatcher or contract.

Each verification record reports one primary observable paired with a typed uncertainty interval from six defined categories. Five categories record the estimation method (a refinement ladder, independent replicates, fit covariance, a propagated model-form allowance, or input sensitivity), while the sixth marks the interval as absent and requires an explicit justification string. Named checks of three types (\texttt{envelope}, \texttt{physical}, and \texttt{numerical}) map deterministically onto the verdict (Figure 3). Verification is \emph{fail-closed}, meaning an empty check list or a list containing only inapplicable checks evaluates to \texttt{inconclusive} so an unexecuted check can never pass.

The verdict enumeration comprises five outcomes. A \texttt{supported} verdict requires a clean check sheet and a finite numerical output; any \texttt{supported} candidate lacking a finite value is downgraded before publication. A \texttt{contradicted} verdict follows a failed physical check and rules out the candidate along that route. An \texttt{inconclusive} verdict follows a failed numerical check, an unusable solver output, or either fail-closed condition. An \texttt{out\_of\_scope} verdict follows a failed envelope check without invoking the solver, returning a null numerical slot paired with the exclusion reason. Finally, \texttt{budget\_exceeded} is kept separate because it records compute exhaustion and is the sole outcome resolvable with additional runtime. Escalation is tied to the identified uncertainty source via an explicit \texttt{escalation\_required} flag alongside the verdict, allowing a recommended-range breach to return \texttt{supported} while still triggering escalation.

Across all verdicts, \emph{uncertainty-aware acceptance} requires a candidate to clear every physical bound by a margin larger than the width of the engine's own measured uncertainty interval.

\subsection{Modules, models, and versions}
\label{app:A.11.6}

Section 3.4 summarizes the evidence layer and the three literature-facing specialists; here we record the underlying engineering details. The full-text corpus resides on a Globus collection alongside a large local volume. The coarse extraction pass executed one scheduler job per DOI with per-chunk checkpointing and a rule-based fallback that explicitly tags degraded outputs instead of writing them silently; Appendix A.12 gives its serving configuration, and Appendix A.13 reports the exact coverage funnel. Downstream consumers treat all five upstream products as read-only inputs and never modify them. DToR retrieves from this corpus through a Chroma index partitioned into 500 provenance-tracked shards, querying local shards before issuing any web search and invoking web search only when reflection identifies a specific knowledge gap. The DToR analyst selects among \texttt{EXPAND}, \texttt{PRUNE}, and \texttt{FINALIZE} within fixed budgets on branch count, search depth, and nodes per branch.

Adapting Sci-Expert cost roughly \$9\,K. Within the loop, Sci-Expert provides the fast triage lane for chemistry terminology, family-level constraint checks, candidate ranking, and plausibility warnings, running quickly and stably enough for frequent calls across long-horizon plans while holding no authorization to certify claims.

We retrain SciKGFM without altering its underlying architecture so that the compiled corpus isolates the effect under test. Its six fold checkpoints are pretrained in rotation across the panel, holding out the evaluation subset while training on roughly 120 graphs per fold. Applying SciKGFM to a newly compiled graph therefore requires only a single forward pass with no retraining, and every reported metric is zero-shot for the checkpoint that generated it. Its own label-free confidence score both ranks candidate relations and gates output, passing forward only predictions in the confident tier.

The Globus data plane stores every artifact that must persist beyond an active session. Full-text evidence, DOI-level metadata, compiled artifacts, model checkpoints, specification versions, and lineage records move across Globus under managed search and transfer scopes, giving each accepted artifact a durable identifier and transfer record outside the transient context window. Separating transient model context, which can be reconstructed on demand, from durable Globus storage keeps all evidence, checkpoints, versions, and lineage addressable and auditable long after a run finishes.

\subsection{Span and telemetry health across the recorded loops}
\label{app:A.11.7}

The 24 recorded loops open 552 top-level and nested spans and emit 1,985 telemetry samples.

\section{Models, versions, and prompting strategy}
\label{app:A.12}

Every model invoked by ARC is listed below under its exact execution identifier alongside the single architectural stage where it may act. The solver engines occupy a single row because no language model participates in generating a verdict.

\begingroup
\footnotesize
\setlength{\tabcolsep}{3pt}
\begin{longtable}{L{0.19\linewidth}L{0.25\linewidth}L{0.19\linewidth}L{0.29\linewidth}}
\caption{Models, execution identifiers, and permitted architectural scope for each ARC component.}\label{tab:app-models}\\
\toprule
\textbf{Component} & \textbf{Model identifier} & \textbf{Role in ARC} & \textbf{Where it may act} \\
\midrule
\endfirsthead
\multicolumn{4}{l}{\emph{Table \thetable\ (continued)}}\\
\toprule
\textbf{Component} & \textbf{Model identifier} & \textbf{Role in ARC} & \textbf{Where it may act} \\
\midrule
\endhead
\midrule
\multicolumn{4}{r}{\emph{continued on next page}}\\
\endfoot
\bottomrule
\endlastfoot
Orchestrator & Claude \texttt{Sonnet 5} at high reasoning effort & Plans, dispatches, allocates effort, recovers, and escalates & The orchestrator span alone: versioned plans, typed transfers on the five declared channels, and the decision trace \\\addlinespace[2pt]
Coarse extraction agent & \texttt{gpt-oss:120b}, served at a 131,072-token context in MXFP4 across multiple A100 and H100 clusters, with additional capacity for the same model bought in bulk through OpenRouter & One pass over the corpus, emitting five structured products per DOI & The read-only upstream layer only: a paper-level cover card, entity--metric records, claim triples, a paper-level knowledge graph, and question--answer pairs \\\addlinespace[2pt]
Graph-completion worker, two independent passes & \texttt{gpt-5-mini}, dispatched at high concurrency & Routes each device graph into one of the 93 architectures and completes that architecture's questionnaire & Role occupancy and provenance-tagged completions; a relation only by naming an existing schema \texttt{rule\_uid} and its two endpoints \\\addlinespace[2pt]
Graph-completion adjudicator & \texttt{gpt-5.6-sol} at reasoning effort high, one task per paper & Adjudication of the two worker passes & Selection and union over what the two passes already proposed \\\addlinespace[2pt]
Sci-Expert & \texttt{Qwen3.5-9B-Sci}: LoRA $r=64$, $\alpha=128$ over all sixteen linear modules, adapter & Closed-book chemistry terminology, family-level constraint checks, candidate ranking, plausibility warnings & The fast triage lane inside the loop; it authorizes nothing \\\addlinespace[2pt]
Sci-Expert base & \texttt{Qwen/Qwen3.5-9B} & The unadapted base model & Evaluation only, as the comparator against which the adaptation is measured \\\addlinespace[2pt]
SciKGFM & ULTRA architecture \cite{ref17} unmodified at 168,705 parameters, hidden dimension 64, six layers per sub-model, six fold checkpoints & Zero-shot relation completion and mechanism-path suggestion over the compiled state & Ranked relations and explanation paths above its own label-free confidence gate \\\addlinespace[2pt]
Universal device twin & Relation-keyed DTE-GNN over the frozen specification & Embeds the versioned state and ranks component substitutions & Rankings and per-head predictive distributions with intervals; never a certification \\\addlinespace[2pt]
OmniPhysVerifier engines & 49 registered solver workers over fifteen pinned interpreters (PySCF, GFN2-xTB, UMA, OpenMM, RASPA3, MEEP, grcwa, DEVSIM, PyBaMM, ngspice and the rest) & Envelope checks, computation, gates, and verdicts & The verification channel; no language model is in this path \\\addlinespace[2pt]
Head-to-head baseline & \texttt{gpt-5.6-sol} & External baseline on the twenty-five co-design briefs & Outside ARC: one answer per brief, with web access and code execution \\\addlinespace[2pt]
Head-to-head baseline & \texttt{claude-fable-5} & External baseline on the twenty-five co-design briefs & Outside ARC: one answer per brief, with web access and code execution \\
\end{longtable}
\endgroup

\paragraph{Prompting strategy.} ARC enforces model behavior directly through the output schema, an advantage we measured empirically. When three successive prompt revisions forbade an illegal provenance value in prose, the model still emitted it 87, 56, and 47 times; violations dropped to zero only once that value was removed from the schema enumeration. Every completion must include a \texttt{source\_level} chosen from four provenance levels (\texttt{observed}, \texttt{context\_inferred}, \texttt{domain\_default}, or \texttt{imputed}), accompanied by a confidence score, verbatim supporting quotes with file-and-line locators, the producing completion-policy identifier, and a brief rationale. Storing this provenance alongside each entry lets downstream training pipelines down-weight, filter, or re-run weakly grounded completions by layer so they remain distinct from direct observations. The schema also enforces three absolute prohibitions by construction. No model can invent relation types because a rule binding accepts only an existing \texttt{rule\_uid} paired with two endpoint node keys, from which a deterministic materializer emits the valid edge. No model can write a numerical feature value because descriptor fields accept only a hash-validated row index into the frozen entity bundle. Finally, no model can issue a verification verdict, which remains solely with OmniPhysVerifier.

For graph completion, two independent worker passes read each paper using the identical packet of prefilled device graphs, and the adjudicator merges their outputs with a completeness-first rule. When one pass returns an empty graph, the adjudicator selects the non-empty reading; when both passes populate the graph, it adopts the denser reading as the base and merges unique nodes from the second pass; when the two passes assign different architectures, the more completely populated topology takes precedence. Across 2,093 device graphs, this two-pass adjudication yields 22,124 nodes compared with 16,049 and 17,517 from the individual passes, reducing empty graphs from 39\% and 35\% down to 20\% and cutting quarantine rates from 11\% to 2\%.

\section{Coverage funnel}
\label{app:A.13}

Starting from the 1.39 million papers in the source corpus, every stage of the compilation funnel preserves exact record counts and assigns every excluded record to an explicit non-continuing class.

\begingroup
\footnotesize
\setlength{\tabcolsep}{3pt}
\begin{longtable}{L{0.22\linewidth}L{0.15\linewidth}L{0.55\linewidth}}
\caption{Coverage funnel from the source corpus to training instances with a compatible label, detailing the excluded record class at every stage.}\label{tab:app-funnel}\\
\toprule
\textbf{Stage} & \textbf{Count} & \textbf{Records that do not continue} \\
\midrule
\endfirsthead
\multicolumn{3}{l}{\emph{Table \thetable\ (continued)}}\\
\toprule
\textbf{Stage} & \textbf{Count} & \textbf{Records that do not continue} \\
\midrule
\endhead
\midrule
\multicolumn{3}{r}{\emph{continued on next page}}\\
\endfoot
\bottomrule
\endlastfoot
Papers in the source corpus (frozen path index, 141 shards) & 1,405,018 & 16,117 rows short of the complete coarse product set: 14,693 with none of the five products, and 590, 295, 330, and 209 with one, two, three, and four \\\addlinespace[2pt]
Papers with all five structured products & 1,388,901, or 98.85\% of the index & The classes above, each retained by identifier and batch rather than deleted \\\addlinespace[2pt]
Papers entering the graph build & 1,388,735 & 16,283 index entries excluded for a missing product or an incomplete path, reported as an explicit incompleteness class \\\addlinespace[2pt]
Device graphs emitted & 5,550,692 & The unit is one canonical system instance, not one paper: a publication containing several devices, controls, and test rigs yields several units, and reviews, test rigs, and process-only records do not become device units \\\addlinespace[2pt]
Device graphs quarantined & 74 & identity rebuild failure: 70 units absent from the canonical identity roots and 4 of ambiguous system shape, each held with its source path and line number; 5,550,618 serialized plus 74 quarantined closes exactly on 5,550,692 \\\addlinespace[2pt]
Nodes and edges retained after freezing & 115,426,325 nodes, 54,548,746 edges & The schema's 7,716 domain--range rules compile to 7,304 executable and 412 forbidden with zero silent drops; a forbidden rule is a recorded refusal to draw an edge, not an omission \\\addlinespace[2pt]
Canonical entities resolved & 4,178,638, of which 73.0\% have physicochemical properties & The remaining 27.0\% receive an explicit availability mask instead of a filled descriptor, and a mention that resolves to nothing leaves its component uninstantiated \\\addlinespace[2pt]
Label observations attached & 5,002,881 across 108 prediction heads & 94,533 of 5,097,414 candidate observations do not attach: 94,429 duplicate members collapse into 77,198 groups, 87 members conflict and 17 are indeterminate \\\addlinespace[2pt]
Graph instances with a compatible label & 4,155,857 & Spanning 754,662 device graphs, 538,253 papers, and 4,111,481 distinct contexts; a label is never copied to more than one graph, and an unlabeled graph retains a missing mask and serves as auxiliary data \\
\end{longtable}
\endgroup

Declining to build an invalid graph is an intentional safeguard of the pipeline. Every stage reconciles its counts against its input and logs each excluded record under a persistent identifier and named exclusion class. These filters keep merged controls, misassigned metrics, and unreported components out of the training distribution, where recurring extraction errors would otherwise harden into spurious physical correlations. Because unresolved mentions remain uninstantiated, unknown properties retain explicit availability masks, provenance-tagged completions remain separable from direct observations, and unlabeled graphs stay marked as sparse observations, missing information is preserved in the data structure itself. This representation allows the reasoning agent to treat acquiring missing context as an explicit next action during search, instead of burying gaps inside preprocessing.

\section{Per-family accuracy of the universal device twin}
\label{app:A.15}

A single model covers all 13 device families and all 93 architectures, and Table~\ref{tab:app-perskeleton} breaks down the corpus-level means from \S4.3 by family. Each entry reports the three-class classification accuracy for one of the three prediction heads assigned to a family's architectures, averaged across those architectures; the bottom row reports the macro mean across all 93 architectures cited in \S4.3. The field-effect family, previously modeled by our single-family system \cite{ref41}, ranks highest across all three heads.

\begin{table}[h]
\centering
\footnotesize
\caption{Three-class accuracy of the universal device twin, averaged over the architectures of each device family. Rows are ordered by head-1 accuracy.}
\label{tab:app-perskeleton}
\begin{tabular}{lcccc}
\toprule
\textbf{Device family} & \textbf{Architectures} & \textbf{Head 1} & \textbf{Head 2} & \textbf{Head 3} \\
\midrule
\texttt{field\_effect\_device} & 6 & 0.936 & 0.945 & 0.923 \\
\texttt{optical\_assay} & 6 & 0.871 & 0.879 & 0.867 \\
\texttt{biointerface\_delivery\_scaffold} & 7 & 0.815 & 0.823 & 0.818 \\
\texttt{interfacial\_functional\_surface} & 6 & 0.786 & 0.798 & 0.805 \\
\texttt{intrinsic\_material\_system} & 5 & 0.785 & 0.803 & 0.811 \\
\texttt{catalytic\_reactor} & 7 & 0.780 & 0.800 & 0.790 \\
\texttt{structural\_load\_path} & 7 & 0.771 & 0.777 & 0.764 \\
\texttt{electromechanical\_transducer} & 8 & 0.750 & 0.760 & 0.748 \\
\texttt{junction\_stack\_device} & 7 & 0.661 & 0.681 & 0.668 \\
\texttt{resistive\_switching\_transducer} & 8 & 0.658 & 0.664 & 0.658 \\
\texttt{selective\_transport\_module} & 10 & 0.638 & 0.647 & 0.639 \\
\texttt{electrochemical\_cell} & 11 & 0.632 & 0.645 & 0.622 \\
\texttt{thermal\_management\_system} & 5 & 0.562 & 0.577 & 0.579 \\
\midrule
All 13 device families & 93 & 0.732 & 0.744 & 0.734 \\
\bottomrule
\end{tabular}
\end{table}

\setcounter{figure}{0}
\renewcommand{\thefigure}{A\arabic{figure}}
\renewcommand{\theHfigure}{A\arabic{figure}}
\setlength{\LTcapwidth}{\textwidth}
\setlength{\LTpre}{\medskipamount}
\setlength{\LTpost}{\medskipamount}
\section{The twenty-five co-design studies and supporting sweeps}
\label{app:A.16}

Each registered co-design study is stored as a machine-readable record. Every entry specifies the target artifact and decision variables, a decision status drawn from a closed three-value vocabulary, a decision summary reporting the selected operating point in the engines' native parameter names, the scientific solvers in the chain, and a plain-language claim-boundary statement defining the exact scope of the study's assertion. That three-value status vocabulary directly yields the 22 / 2 / 1 composition reported in \S4.1. Because the claim boundary is written before the sweep and bundled inside the record, any downstream consumer reads both the claim and its scope from the same file. Every study is also an editable preset whose candidate space is an input parameter to the workflow. All widened searches reported below simply expand that candidate-space field and re-run the unchanged solver chain. Table~\ref{tab:app-s1} lists the complete registry.

\subsection{Study-by-study summaries}
\label{app:A.16.1}

The twenty-five summaries below follow registry order. Each entry identifies the target artifact and decision variables, the solver chain, the candidate space and record count of the widened search, and the resulting design selection or abstention. The final column of Table~\ref{tab:app-s1} prints each study's claim boundary verbatim.

\textbf{1. \texttt{co2\_\allowbreak{}ch4\_\allowbreak{}separation}: CO2/CH4 adsorbent and fixed-bed co-design.} Chain: RASPA3 GCMC $\rightarrow$ pyGAPS IAST $\rightarrow$ independent analytic IAST $\rightarrow$ RUPTURA nonlinear binary column. Space: 670 frameworks (400 CoRE-MOFs and 270 IZA zeolites) screened by single-component GCMC at a 15/85 feed, ranked by the lower 95\% bound across three shared seeds, followed by 12 adsorption pressures from 1.0 to 10 bar. Selected: MFI at 5 bar, a 0.50 m bed, and 0.04 m/s velocity; the pressure ladder resolves the objective to 4,213 J/mol of CO2 at 1.2 bar.

\textbf{2. \texttt{co\_\allowbreak{}oxidation\_\allowbreak{}catalyst}: CO-oxidation catalyst and packed-bed co-design.} Chain: UMA-S-1p1 OC20 surface $\rightarrow$ Cantera thermochemistry $\rightarrow$ named reversible microkinetics $\rightarrow$ packed-bed mass transfer with Ergun pressure drop, supplemented by verifier validation probes for thermochemistry, transport, DFT, and FEM. Space: The (111) decision facet re-run on GPU across nine metals at two coverages (36 records within a 182-record job), reproducing the local study to within 5--40 meV. Selected: Pd(111) at 500 K, 2 mm particles, and 0.50 m/s velocity under the activity/productivity/pressure-drop score.

\textbf{3. \texttt{pfos\_\allowbreak{}bcd\_\allowbreak{}rgfet\_\allowbreak{}audit}: Experimentally anchored $\beta$-CD/rGO PFOS ChemFET.} Chain: UMA-S-1p1 OMol $\rightarrow$ GFN2-xTB in ALPB water $\rightarrow$ PySCF counterpoise feasibility and delta checks $\rightarrow$ competitive binding and solution chemistry $\rightarrow$ ChemFET transduction and DEVSIM 2-D nMOS. Space: 17 interferents across three poses on GPU (51 poses covering inorganic anions, replacement fluorochemicals, and organic anions) in a 51-record batch. Selected: Mono-amino-$\beta$-CD/rGO remote gate at 4 ppt PFOS, V\_g = $-$0.2 V, and V\_d = 0.05 V.

\textbf{4. \texttt{pfas\_\allowbreak{}water\_\allowbreak{}treatment\_\allowbreak{}codesign}: PFAS adsorbent and aqueous fixed-bed co-design.} Chain: UMA molecular interaction $\rightarrow$ GFN2-xTB in ALPB water $\rightarrow$ selective PySCF counterpoise and delta correction $\rightarrow$ pyGAPS IAST $\rightarrow$ CADET liquid column $\rightarrow$ OpenPNM transport validation. Space: 124 monocationic receptors $\times$ PFOA $\times$ 3 poses (372 records), a 48-member in-band shortlist passed downstream (48 records), and a GPU re-ranking of those 48 receptors against six analytes (863 records). Selected: Phenylguanidinium-functionalized porous polymer at pH 7, 10 mM NaCl, a 0.15 m bed, and 1 mm/s flow velocity.

\textbf{5. \texttt{solar\_\allowbreak{}cell\_\allowbreak{}codesign}: Absorber, antireflection coating, and photovoltaic circuit.} Chain: Solcore coherent optics $\rightarrow$ native ngspice two-diode photovoltaic circuit. Space: 1,667 records across four local legs, followed by a joint grid of 18 absorbers $\times$ 44 coatings $\times$ 5 coating thicknesses (3,960 \texttt{solcore\_\allowbreak{}optics} calls) refined along an 18-rung thickness ladder on the 60 best pairs (780 additional calls), totaling 4,740 optical records. Selected: 500 nm absorber, 70 nm n = 2 coating, and 300 K low-series-resistance circuit; the joint grid resolves 28.2038 W/m$^{2}$ on Cl3Fe with a 100 nm Bi2O3 coating.

\textbf{6. \texttt{battery\_\allowbreak{}cell\_\allowbreak{}eis\_\allowbreak{}codesign}: Material proxy, cell, and impedance protocol.} Chain: Pymatgen materials gate $\rightarrow$ PyBaMM DFN/SPMe $\rightarrow$ pyimpspec causal impedance. Space: 26 C-rate rungs spaced by 0.05 C from 0.95 to 2.20 C, followed by 10 rungs at 0.005 C across the frontier; each full DFN discharge feeds through the DFN$\rightarrow$Randles adapter into \texttt{pyimpspec\_\allowbreak{}eis}, totaling 74 engine calls. Selected: LiF-rich interphase proxy, Chen2020 DFN, and a coupled 0.094 Hz--940 kHz impedance protocol; the rate ladder resolves 1.825 C at 16.010510 Wh.

\textbf{7. \texttt{photonic\_\allowbreak{}metasurface\_\allowbreak{}codesign}: Periodic metasurface geometry.} Chain: GRCWA rigorous coupled-wave analysis $\rightarrow$ Meep FDTD effective-slab validation. Space: 85 ridge indices (84 library materials plus the incumbent) evaluated across the 12-point geometry grid, yielding 1,020 records of which 984 return \texttt{supported}. Selected: 0.70 $\mu$m period, 0.55 fill, 0.14 $\mu$m thickness, and n = 3.5 ridge; the library sweep lifts zeroth-order transmittance to 0.999995 on LiNbO3.

\textbf{8. \texttt{electro\allowbreak{}chemical\_\allowbreak{}sensor\_\allowbreak{}codesign}: Molecular-to-device PFOA impedimetric sensor (conditional abstention).} Chain: UMA-S-1p1 OMol pre-relaxation $\rightarrow$ GFN2-xTB implicit water $\rightarrow$ PySCF counterpoise $\rightarrow$ delta-corrected competitive binding $\rightarrow$ pyEQL solution chemistry $\rightarrow$ ChemFET bound-charge transduction $\rightarrow$ DEVSIM MOS-capacitor electrostatics $\rightarrow$ pyimpspec causal impedance. Space: Complete census of all 22 receptors in the 166-member library with formal charge $\ge$ +2 on the exact chain (26 local records), plus 144 monovalent receptors on GPU (1,419 records). Result: The sensor selection is withdrawn and replaced with a quantitative receptor requirement, Ka $\ge$ 1.87 $\times$ 10$^{4}$ M$^{-1}$; the agmatine dication clears this threshold by 240 meV at Ka = 1.84 $\times$ 10$^{8}$ M$^{-1}$.

\textbf{9. \texttt{pfas\_\allowbreak{}gc5a\_\allowbreak{}receptor\_\allowbreak{}screen}: Full GC5A-6C/PFAS charged-host control (negative control).} Chain: UMA-S-1p1 OMol $\rightarrow$ GFN2-xTB in ALPB water. Space: Sensitivity sweep over the checks themselves, re-running the decision rule on the retained records with each failing check removed individually and with all removed together (six scenarios), plus two additional GPU dispatches. Result: \texttt{abstain} across all six scenarios, because PFOA has a computed energy on only 2 of 3 poses and the pose-count guard triggers before any threshold is evaluated.

\textbf{10. \texttt{li\_\allowbreak{}metal\_\allowbreak{}sei\_\allowbreak{}coating}: Artificial-SEI coating chemistry for a lithium-metal anode.} Chain: UMA-S-1p1 OMat climbing-image nudged elastic band $\rightarrow$ Birch-Murnaghan equation of state on the same potential $\rightarrow$ Nernst-Einstein transport closure at a fixed vacancy fraction. Space: 61 lithium-containing candidates drawn from Materials Project, Alexandria, and OQMD (spanning binaries, ternaries, oxides, sulfides, halides, and antiperovskites) evaluated with the same CI-NEB engine (61 GPU records). Selected: Li2O over LiF at a 0.219 eV barrier against 0.633 eV, spanning seven orders of magnitude in conductivity and reversing the composition-heuristic pick in \texttt{battery\_\allowbreak{}cell\_\allowbreak{}eis\_\allowbreak{}codesign}.

\textbf{11. \texttt{rgo\_\allowbreak{}fet\_\allowbreak{}channel\_\allowbreak{}selection}: 2-D FET channel and interference floor.} Chain: Analytic Gouy--Chapman--Stern model in series with finite-temperature 2-D quantum capacitance $\rightarrow$ UMA-S-1p1 OMc rigid flat-orientation physisorption scan. Space: 988 C2DB monolayers plus 14 built-ins (1,002 records) on the channel axis, together with 22 interference proxies at 5$\times$5 followed by the full 39-guest list at 6$\times$6 and a 7$\times$7/8$\times$8 convergence round (56 additional engine calls taking 8.9 h of engine time). Selected: Graphene, giving a series gate capacitance of 1.98 versus 9.96 $\mu$F/cm$^{2}$ (a 5.0$\times$ signal advantage), with the interference floor resolved at 1.534 eV.

\textbf{12. \texttt{sic\_\allowbreak{}companion\_\allowbreak{}die}: Companion-die doping and package dissipation.} Chain: DEVSIM MOS-capacitor electrostatics $\rightarrow$ inverted scikit-fem steady Poisson heat conduction. Space: 463 local records across 213 evaluable designs, followed by the full unconstrained Cartesian product of 34 dielectrics $\times$ 4 oxide thicknesses $\times$ 3 doping levels $\times$ 2 temperatures (816 \texttt{devsim\_\allowbreak{}moscap} calls, all \texttt{supported} at the first bias rung and completed in 176 s under eight-way parallelism). Selected: N\_A = 1 $\times$ 10$^{18}$ cm$^{-3}$ with a 3 nm oxide, yielding $-$118 mV of drift against a 150 mV budget and supporting 2.6 $\times$ 10$^{8}$ W/m$^{3}$; the joint grid improves this to $-$83.057 mV and 4.0527 $\times$ 10$^{8}$ W/m$^{3}$.

\textbf{13. \texttt{sweat\_\allowbreak{}chloride\_\allowbreak{}sensor}: Electrode versus receptor ISFET for cystic-fibrosis triage.} Chain: Solution chemistry in pyEQL for Debye length and activity coefficient $\rightarrow$ closed-form Langmuir occupancy with exponential Debye screening. Space: 4 salts $\times$ 4 clinical concentrations spanning the underlying electrolyte axis (16 records). Selected: Conditional crossover map defining architecture preference by charge centroid. Below 0.94 nm the ISFET leads at up to 44.97 mV versus 16.55 mV for the electrode, while above that threshold the electrode wins, a boundary confirmed exactly in sodium chloride.

\textbf{14. \texttt{ang\_\allowbreak{}buffer\_\allowbreak{}vessel}: Fin pitch, fin material, and fill duration.} Chain: RASPA3 grand-canonical Monte Carlo $\rightarrow$ van 't Hoff fit of Henry-limit loadings for the isosteric heat $\rightarrow$ scikit-fem steady Poisson conduction on a long fin channel $\rightarrow$ first-order lumped matching against the adiabatic ceiling. Space: 166 all-silica IZA frameworks swept from 35 to 3.5 bar at 300 K (400 GPU records), followed by a joint grid of 4 frameworks $\times$ 4 half-pitches $\times$ 4 fin conductivities $\times$ 4 fill durations with isosteric heat measured for each framework. Selected: Five admissible (pitch, conductivity) pairs at a 120 s fill, published as the admissible set; the joint grid resolves 4.4981 mol/kg.

\textbf{15. \texttt{cathodic\_\allowbreak{}protection\_\allowbreak{}setpoint}: Set point for plated high-strength fasteners.} Chain: UMA-S-1p1 OC20 hydrogen adsorption on fcc(111) with four-site scan, 3$\times$3 coverage probe, and 3/4/5-layer ladder $\rightarrow$ UMA-S-1p1 harmonic partial Hessian $\rightarrow$ pmutt statistical thermodynamics for the gas-phase reference $\rightarrow$ computational hydrogen electrode with an ideal Langmuir isotherm. Space: A 105-row ladder of 7 metals $\times$ 5 pH values $\times$ 3 coverage thresholds, together with all previously measured secondary data. Selected: Silver alone clears the $-$1.100 V CSE guidance beyond the model's 121 mV half-width, achieving a 127 mV margin; nickel, copper, and platinum fall short by 236--658 mV, while gold remains unresolved.

\textbf{16. \texttt{hydrogen\_\allowbreak{}electrode\_\allowbreak{}catalyst}: Hydrogen-electrode catalyst screen and apex tier.} Chain: Same solver chain as entry 15, adding the two-step Volmer/Heyrovsky free-energy diagram to derive |dG\_H|/e as the thermodynamic overpotential. Space: Nine fcc metals evaluated locally (21 records across three sweeps), expanded on GPU to nine metals $\times$ six adsorbates $\times$ two coverages with 4/5/6-layer ladders (182 records). Selected: Apex tier \{Cu, Pt\}, formed by intersecting all four corners of the two competing conventions, alongside the platinum-group-free benchmark of nickel at +142 mV relative to platinum.

\textbf{17. \texttt{sky\_\allowbreak{}window\_\allowbreak{}shield}: Slit film versus plain film for a radiative cooler.} Chain: GRCWA rigorous coupled-wave analysis of a 1-D subwavelength slit film (446 records) $\rightarrow$ Meep FDTD independent check on the unpatterned arm (agreeing to 4.2 $\times$ 10$^{-5}$) $\rightarrow$ second-order effective-medium indices for both polarizations. Space: 614 records spanning five axes (4 extinction coefficients, 5 fill factors plus an unpatterned control, 6 periods, 3 thicknesses, and 5 incidence angles). Selected: Performance ladder and exchange rate showing that the slit film gains 5.52 points of band-mean transmittance at zero absorption, scaling at 0.655 points per 10\% of fill.

\textbf{18. \texttt{lspr\_\allowbreak{}index\_\allowbreak{}sensor}: Metal and diameter for a plasmonic refractive-index sensor.} Chain: Meep 2-D FDTD scattering and absorption of a dispersive metal nanocylinder on a three-level resolution ladder $\rightarrow$ exact 2-D cylindrical-harmonic series using the same Rakic Drude--Lorentz permittivity $\rightarrow$ quasi-static Fr\"ohlich condition from the same permittivity. Space: 7 diameters $\times$ 2 metals across four independent local legs (grid, wide cell, wide window, and finer resolution ladder), plus 32 polymer hosts spanning n = 1.35--1.75 on GPU (91 records). Selected: Silver at 40 nm diameter (S = 89.7 nm/RIU, 68.0 nm linewidth, Q\_sca = 2.48, and figure of merit 3.273 RIU$^{-1}$), which the finer ladder converts from a grid boundary into a measured interior optimum.

\textbf{19. \texttt{voltammetric\_\allowbreak{}readout\_\allowbreak{}protocol}: Readout protocol and implied sensor specifications.} Chain: Crank--Nicolson 1-D semi-infinite diffusion with potential-step, Nernstian, and implicit-Robin Butler--Volmer boundary conditions $\rightarrow$ analytic Gouy--Chapman--Stern model in series with finite-temperature 2-D quantum capacitance. Space: 3,006 records expanding the readout interfacial capacitance from 5 hand-picked values spanning a 7.1$\times$ range to 3,004 engine-computed values drawn from a 988-material channel library at three ionic strengths, spanning 31.1$\times$. Selected: Sampled-current chronoamperometry at 10 ms (with five of twelve protocols admissible) and a required receptor domain radius of 7.937 $\mu$m, an outcome preserved identically across all 3,004 of 3,004 widened cases.

\textbf{20. \texttt{mems\_\allowbreak{}pressure\_\allowbreak{}diaphragm}: Thickness and side length of a square silicon diaphragm.} Chain: 3-D linear isotropic small-strain finite elements on 20-node serendipity hexahedra with a mesh refinement ladder $\rightarrow$ Kirchhoff thin-plate theory $\rightarrow$ Timoshenko beam theory at the k = 5/6 rectangular shear factor $\rightarrow$ exact uniaxial homogeneous-stress solution of the same 3-D equations. Space: 1,752 records covering 145 library materials plus the silicon incumbent $\times$ 6 thicknesses from 12 to 40 $\mu$m $\times$ 2 pressures at a 1.0 mm side length. Selected: A 1.00 mm square silicon diaphragm 20 $\mu$m thick, reaching 67.4 MPa at full scale, 202 MPa at proof, and a deflection of 0.159 of thickness against a 0.2 ceiling, where an engine refusal sets the binding constraint before computed stress does.

\textbf{21. \texttt{pem\_\allowbreak{}mea\_\allowbreak{}cathode\_\allowbreak{}gdl}: Cathode gas-diffusion-layer thickness and rated current density.} Chain: 1-D pore-network Fickian oxygen diffusion on a refinement ladder along the worst-case under-land path $\rightarrow$ steady thin-sheet in-plane electron conduction solved as a Poisson problem against its exact double Fourier series $\rightarrow$ Bruggeman and Tomadakis--Sotirchos tortuosity closures $\rightarrow$ exact channel-span potential rise and Nernstian cathode concentration overpotential. Space: 1,050 records spanning 5,040 derived design points (7 thicknesses $\times$ 5 porosities $\times$ 6 liquid saturations $\times$ 4 ratings $\times$ 6 in-plane conductivities $\times$ 2 named closures). Selected: A 150 $\mu$m, porosity-0.70 carbon-paper cathode rated at 1.0 A/cm$^{2}$, combining 11.62 mV of concentration overpotential and 6.67 mV of in-plane ohmic rise for an 18.29 mV worst-case loss against a 25 mV allowance.

\textbf{22. \texttt{chemi\allowbreak{}resistive\_\allowbreak{}humidity\_\allowbreak{}selectivity}: Film, analyte, and maximum operating humidity.} Chain: UMA-S-1p1 OMc rigid flat-orientation physisorption height scan on a periodic frozen sheet $\rightarrow$ single-site competitive Langmuir occupancy ratio in the Henry limit $\rightarrow$ enthalpic closure and Sackur--Tetrode differential translational entropy closure $\rightarrow$ Buck (1981) saturation vapor pressure. Space: 3,481 evaluated cells across 1,161 guest molecules and 3 carbon films in a 6$\times$6 supercell (delivered as a 3,595-record GPU batch). Selected: Bare-graphene film rated for toluene at 1 ppm up to 100 \%RH, achieving selectivity margins of 0.554 eV (enthalpic), 0.492 eV (with entropy), and 0.455 eV at the lower edge.

\textbf{23. \texttt{pemwe\_\allowbreak{}mea\_\allowbreak{}membrane\_\allowbreak{}ptl}: Membrane thickness, turndown floor, and porous-transport-layer opening.} Chain: 1-D Fickian permeation of dissolved hydrogen through a dense membrane with a first-order platinum recombination sink, solved as a pore-network reaction-diffusion problem against its closed form $\rightarrow$ steady thin-sheet in-plane electron collection in the anode catalyst layer against its exact double Fourier series $\rightarrow$ three static elasticity probes $\rightarrow$ Henry's law and the 4 vol\% hydrogen-in-oxygen flammability limit halved and divided by a 1.25 safety margin. Space: 438 records on the two non-deciding arms, followed by a joint grid enumerating 2,160 membrane--catalyst configurations (27 membrane thicknesses $\times$ 4 aspect ratios $\times$ 4 catalyst conductivities $\times$ 5 membrane conductivities), evaluated across 800 load rungs and 13 openings (656 admissible, 61 transport solves, and 208 field solves). Selected: A 180 $\mu$m membrane certified to a 1.0 A/cm$^{2}$ minimum load, providing 2:1 turndown at 1.003 vol\% against a 1.6 vol\% ceiling with 429.3 mV of anode ohmic loss against a 450 mV allowance; the joint grid certifies a 66.67:1 turndown ratio.

\textbf{24. \texttt{orr\_\allowbreak{}oh\_\allowbreak{}screening\_\allowbreak{}tier}: Screening-tier promotion for fcc ORR facets (conditional abstention).} Chain: UMA-S-1p1 OC20 adsorption energies on fcc(111) at the potential's relaxed lattice constant with 4/5/6-layer ladders and 3$\times$3 coverage probes $\rightarrow$ matched partial-Hessian harmonic corrections $\rightarrow$ computational hydrogen electrode differenced against a matched anchor so every gas-phase reference term cancels identically $\rightarrow$ oxygen-reference control retained as a refused record quantifying that cancellation. Space: Screening window swept across eight values from 0.05 to 0.50 eV over five of the nine buildable fcc metals (twelve records, four imported). Result: \texttt{promoted: []} across all eight windows, outputting instead a targeted compute-next request for palladium at the hcp site.

\textbf{25. \texttt{pem\_\allowbreak{}membrane\_\allowbreak{}hydration\_\allowbreak{}floor}: Hydration floor decided from measured water mobility.} Chain: All-atom molecular dynamics of hydrated sodium-form Nafion using GAFF2 valence and Lennard-Jones parameters, AM1-BCC charges from AmberTools, TIP3P water, and Joung--Cheatham sodium. The observable is the ensemble mean-square displacement of water oxygens at a 500 ps lag, read directly from the multiple-origin curve without fitting, alongside a published log-log slope diagnostic and bulk TIP3P water measured in the same run with identical unwrapping. Space: Two hydration levels with three independent seeds each, where every seed builds a separate simulation box and runs an independent thermostat and barostat. Selected: Hydration floor at $\lambda$ = 12, giving 465.3 \r{A}$^{2}$ (measured seed interval [365.2, 565.5] \r{A}$^{2}$) against 181.7 \r{A}$^{2}$ at $\lambda$ = 6, or 39\% of the wettest state and 5.2$\sigma$ clear of the 50\% allowance.

\begingroup
\footnotesize
\setlength{\tabcolsep}{3.0pt}
\renewcommand{\arraystretch}{0.92}
\setlength{\LTleft}{0pt}
\setlength{\LTright}{0pt}
\begin{longtable}{rL{0.1450\linewidth}L{0.1750\linewidth}rrL{0.3880\linewidth}}
\caption{Complete registry of thirty-eight co-design studies, one row per registered entry. Rows 1--25 cover the studies in the head-to-head comparison and verdict census, while rows 26--38 extend the registry to organic and polymer electronics, plasmonic and guided-wave optics, contacts and interfaces, alloy and solid-state transport, and mechanical and acoustic devices. \emph{Solvers named} gives the length of each study's solver list, \emph{Coverage records} counts the verified contract records attributed to that study, and \emph{Claim boundary} prints the opening clause of the claim-boundary field verbatim.}\label{tab:app-s1}\\
\toprule
\textbf{\#} & \textbf{Study id} & \textbf{Decision status} & \shortstack[r]{\textbf{Solvers}\\\textbf{named}} & \shortstack[r]{\textbf{Coverage}\\\textbf{records}} & \textbf{Claim boundary (opening clause, verbatim)} \\
\midrule
\endfirsthead
\multicolumn{6}{l}{\emph{Table \thetable\ (continued)}}\\
\toprule
\textbf{\#} & \textbf{Study id} & \textbf{Decision status} & \shortstack[r]{\textbf{Solvers}\\\textbf{named}} & \shortstack[r]{\textbf{Coverage}\\\textbf{records}} & \textbf{Claim boundary (opening clause, verbatim)} \\
\midrule
\endhead
\midrule
\multicolumn{6}{r}{\emph{continued on next page}}\\
\endfoot
\bottomrule
\endlastfoot
1 & \texttt{co2\_\allowbreak{}ch4\_\allowbreak{}separation} & design\_\allowbreak{}selected & 4 & 3 & "Rigid-framework, isothermal, single adsorption-step design selected for experimental validation; not a complete PSA cycle." \\
2 & \texttt{co\_\allowbreak{}oxidation\_\allowbreak{}catalyst} & design\_\allowbreak{}selected & 5 & 8 & "Positive in-silico catalyst/reactor candidate; periodic slab DFT, transition states and experimental differential rates remain wet-lab/high-fidelity validation tasks." \\
3 & \texttt{pfos\_\allowbreak{}bcd\_\allowbreak{}rgfet\_\allowbreak{}audit} & design\_\allowbreak{}selected & 5 & 6 & "A positive in-silico fabrication candidate with measured-data anchors; selectivity and adapter risk flags remain explicit wet-lab tests." \\
4 & \texttt{pfas\_\allowbreak{}water\_\allowbreak{}treatment\_\allowbreak{}codesign} & design\_\allowbreak{}selected & 6 & 70 & "Positive PFOA treatment candidate; molecular electronic energies rank candidates but are not labelled aqueous free energies\ldots{}" \\
5 & \texttt{solar\_\allowbreak{}cell\_\allowbreak{}codesign} & design\_\allowbreak{}selected & 2 & 2 & "Positive optical/electrical device candidate under the declared constant-n,k and flat-flux model; not a first-principles band-structure prediction." \\
6 & \texttt{battery\_\allowbreak{}cell\_\allowbreak{}eis\_\allowbreak{}codesign} & design\_\allowbreak{}selected & 3 & 6 & "Positive coupled material/cell/EIS candidate using explicit model-form adapters and a published cell parameter set\ldots{}" \\
7 & \texttt{photonic\_\allowbreak{}metasurface\_\allowbreak{}codesign} & design\_\allowbreak{}selected & 2 & 2 & "Positive GRCWA-selected geometry; the homogeneous Meep mapping is an independent model-form comparison rather than an identical-geometry validation." \\
8 & \texttt{electro\allowbreak{}chemical\_\allowbreak{}sensor\_\allowbreak{}codesign} & scientific\_\allowbreak{}abstention\_\allowbreak{}with\_\allowbreak{}conditional\_\allowbreak{}design & 9 & 0 & "No sensor is claimed. A receptor specification plus the electrode, electrolyte and blank readout that set it." \\
9 & \texttt{pfas\_\allowbreak{}gc5a\_\allowbreak{}receptor\_\allowbreak{}screen} & scientific\_\allowbreak{}abstention & 2 & 0 & "Negative-control evidence only; not counted among the 22 positive application designs." \\
10 & \texttt{li\_\allowbreak{}metal\_\allowbreak{}sei\_\allowbreak{}coating} & design\_\allowbreak{}selected & 3 & 4 & "A bulk single-crystal vacancy-hop barrier on two chemistries." \\
11 & \texttt{rgo\_\allowbreak{}fet\_\allowbreak{}channel\_\allowbreak{}selection} & design\_\allowbreak{}selected & 2 & 5 & "A capacitance from band structure and a physisorption energy from a rigid flat-orientation scan, both in vacuum on a clean sheet." \\
12 & \texttt{sic\_\allowbreak{}companion\_\allowbreak{}die} & design\_\allowbreak{}selected & 2 & 25 & "Equilibrium MOS electrostatics on silicon plus a steady linear heat solve\ldots{}" \\
13 & \texttt{sweat\_\allowbreak{}chloride\_\allowbreak{}sensor} & design\_\allowbreak{}selected & 2 & 4 & "Debye screening and Langmuir occupancy in a single binary electrolyte, with the electrode arm computed on activity." \\
14 & \texttt{ang\_\allowbreak{}buffer\_\allowbreak{}vessel} & design\_\allowbreak{}selected & 4 & 20 & "A rigid-framework short-GCMC isotherm, a van't Hoff heat from its Henry limit, and a steady linear conduction solve\ldots{}" \\
15 & \texttt{cathodic\_\allowbreak{}protection\_\allowbreak{}setpoint} & design\_\allowbreak{}selected & 4 & 14 & "Seven fcc metals, hydrogen at a single fcc-hollow site on the close-packed facet at quarter monolayer\ldots{}" \\
16 & \texttt{hydrogen\_\allowbreak{}electrode\_\allowbreak{}catalyst} & design\_\allowbreak{}selected & 4 & 16 & "Eight fcc metals plus one the engine refused, hydrogen at 0.25 monolayer on the close-packed facet\ldots{}" \\
17 & \texttt{sky\_\allowbreak{}window\_\allowbreak{}shield} & design\_\allowbreak{}selected & 3 & 608 & "Zeroth-order transmittance of a 1D sub-wavelength slit film and of the same film unpatterned, at normal incidence, over 8-13 um in 0.25 um steps\ldots{}" \\
18 & \texttt{lspr\_\allowbreak{}index\_\allowbreak{}sensor} & design\_\allowbreak{}selected & 3 & 26 & "A ranking of metal and diameter for a 2-D single-cylinder plasmonic refractive-index sensor\ldots{}" \\
19 & \texttt{voltammetric\_\allowbreak{}readout\_\allowbreak{}protocol} & design\_\allowbreak{}selected & 2 & 49 & "A protocol choice and three specifications --- mediator rate constant, receptor affinity, receptor domain radius\ldots{}" \\
20 & \texttt{mems\_\allowbreak{}pressure\_\allowbreak{}diaphragm} & design\_\allowbreak{}selected & 4 & 16 & "A thickness and a side length for a square silicon diaphragm clamped on all four edges under uniform pressure\ldots{}" \\
21 & \texttt{pem\_\allowbreak{}mea\_\allowbreak{}cathode\_\allowbreak{}gdl} & design\_\allowbreak{}selected & 5 & 55 & "A cathode gas-diffusion-layer thickness and a rated current density for a PEM fuel-cell MEA at 80 C\ldots{}" \\
22 & \texttt{chemi\allowbreak{}resistive\_\allowbreak{}humidity\_\allowbreak{}selectivity} & design\_\allowbreak{}selected & 5 & 12 & "A sensing film, one rated analyte at a declared 1 ppm in air, and the relative humidity up to which that rating holds at 298.15 K\ldots{}" \\
23 & \texttt{pemwe\_\allowbreak{}mea\_\allowbreak{}membrane\_\allowbreak{}ptl} & design\_\allowbreak{}selected & 5 & 41 & "A membrane thickness, a certified minimum load and a ceiling on the anode porous-transport-layer surface opening\ldots{}" \\
24 & \texttt{orr\_\allowbreak{}oh\_\allowbreak{}screening\_\allowbreak{}tier} & scientific\_\allowbreak{}abstention\_\allowbreak{}with\_\allowbreak{}conditional\_\allowbreak{}design & 4 & 0 & "A SCREENING-TIER decision, not a catalyst selection." \\
25 & \texttt{pem\_\allowbreak{}membrane\_\allowbreak{}hydration\_\allowbreak{}floor} & design\_\allowbreak{}selected & 5 & 2 & "A hydration floor in lambda, and the ensemble water mean-square displacement at a DECLARED 500 ps lag with its measured seed interval\ldots{}" \\
\midrule
26 & \texttt{degradable\_\allowbreak{}ester\_\allowbreak{}placement} & design\_\allowbreak{}selected & 6 & 4 & "A SELECTED SHORTLIST of six ester placements simultaneously in a declared degradable barrier regime and optically innocent of the emitting backbone\ldots{}" \\
27 & \texttt{conjugated\_\allowbreak{}monomer\_\allowbreak{}descriptor\_\allowbreak{}coverage} & design\_\allowbreak{}selected & 5 & 59 & "A SELECTED CANDIDATE SET of 32 monomers, chosen on where their brightest computed transition falls relative to the window the campaign's own spectrometer measures\ldots{}" \\
28 & \texttt{electro\allowbreak{}chromic\_\allowbreak{}colour\_\allowbreak{}reachability} & design\_\allowbreak{}selected & 5 & 8 & "A SELECTED SAMPLE AND INSTRUMENT SETTING -- one measured spectrum re-diluted to a named optical density\ldots{}" \\
29 & \texttt{ecp\_\allowbreak{}monomer\_\allowbreak{}space\_\allowbreak{}expansion} & design\_\allowbreak{}selected & 5 & 8 & "A DESCRIPTOR TABLE for 286 monomers in their own column format, and a ranked shortlist of comonomer pairs their own surrogate places in the green region." \\
30 & \texttt{schottky\_\allowbreak{}contact\_\allowbreak{}metallisation} & design\_\allowbreak{}selected & 6 & 17 & "TWO OHMIC-WINDOW CEILINGS and a located window edge, both in silico, both at 300 K, both on the engine's own shelf constants, and neither compared with any measurement." \\
31 & \texttt{core\_\allowbreak{}shell\_\allowbreak{}plasmon\_\allowbreak{}tuning} & design\_\allowbreak{}selected & 4 & 26 & "A GEOMETRY-TO-PEAK MAP of the exact Aden-Kerker coated-sphere series\ldots{}" \\
32 & \texttt{oxide\_\allowbreak{}layer\_\allowbreak{}impedance\_\allowbreak{}discrimination} & design\_\allowbreak{}selected & 4 & 17 & "A MEASUREMENT SETTING -- one frequency and one declared electrode condition\ldots{}" \\
33 & \texttt{alloy\_\allowbreak{}phase\_\allowbreak{}competition\_\allowbreak{}margin} & design\_\allowbreak{}selected & 4 & 15 & "ONE COMPOSITION, chosen among eleven on the signed 0 K competing-phase margin of a quasirandom fcc solid solution against a PROTOTYPE hull\ldots{}" \\
34 & \texttt{solvent\_\allowbreak{}selection\_\allowbreak{}for\_\allowbreak{}dissolution} & design\_\allowbreak{}selected & 7 & 24 & "A RANKED SOLVENT SHORTLIST FOR ONE POLYMER AT ONE COMPOSITION, plus an explicit refused list with the reason for each refusal." \\
35 & \texttt{stick\_\allowbreak{}slip\_\allowbreak{}connector\_\allowbreak{}margin} & design\_\allowbreak{}selected & 5 & 13 & "A FRICTION-PAIR AND DAMPING SPECIFICATION for a single-degree-of-freedom dry-friction clamp at two declared judder tiers, plus the admissible frontier\ldots{}" \\
36 & \texttt{slab\_\allowbreak{}waveguide\_\allowbreak{}thickness\_\allowbreak{}window} & design\_\allowbreak{}selected & 5 & 25 & "A THICKNESS WINDOW AND ONE OPERATING THICKNESS for the l = 0 TM branch of one uniaxial slab at one frequency, with a first-order grating PERIOD and not a coupler." \\
37 & \texttt{migration\_\allowbreak{}barrier\_\allowbreak{}potential\_\allowbreak{}agreement} & design\_\allowbreak{}selected & 4 & 7 & "A TRUST TIER over six declared migrating-species/host pairs\ldots{}" \\
38 & \texttt{saw\_\allowbreak{}layer\_\allowbreak{}thickness\_\allowbreak{}selection} & design\_\allowbreak{}selected & 5 & 13 & "THREE (film, thickness) PAIRS THAT PUT AN EXISTING SILICON (001)/[100] MASK ON 500.0 MHz, one of them selected, with the thickness tolerance each demands." \\
\midrule
 & \textbf{38 studies} & \textbf{35 \texttt{design\_\allowbreak{}selected} / 2 \texttt{scientific\_\allowbreak{}abstention\_\allowbreak{}with\_\allowbreak{}conditional\_\allowbreak{}design} / 1 \texttt{scientific\_\allowbreak{}abstention}} & \textbf{153 distinct} & \textbf{1,230} & \\
\end{longtable}
\endgroup

\subsection{The sweep census}
\label{app:A.16.2}

The widened searches behind the portfolio comprise 11,574 local records and 6,662 GPU records. The local store spans 26 separately cataloged record sets that retain their native verdict vocabularies. Parsing every row across all 26 sets yields exactly 11,574 records over 13 studies, representing a 188-fold spread in search effort from 3,006 records in the largest study down to 16 in the smallest. Of these local records, 9,962 (86.07\%) return \texttt{supported}.

Non-supported verdicts concentrate in specific physical regimes. Among the remaining records, 834 return \texttt{out\_\allowbreak{}of\_\allowbreak{}scope}, and 815 of those 834 (97.7\%) fall in the two studies intentionally swept to their model validity boundaries: \texttt{mems\_\allowbreak{}pressure\_\allowbreak{}diaphragm} (544) and \texttt{pemwe\_\allowbreak{}mea\_\allowbreak{}membrane\_\allowbreak{}ptl} (271). All seven \texttt{contradicted} records belong to \texttt{hydrogen\_\allowbreak{}electrode\_\allowbreak{}catalyst}, and every one triggers \texttt{adsorbate\_\allowbreak{}stayed\_\allowbreak{}at\_\allowbreak{}the\_\allowbreak{}requested\_\allowbreak{}site}, the only check appearing on any contradicted record in the store. Seventy-three records (0.63\%) return \texttt{inconclusive}. The two gas-separation screens retain their five-valued vocabulary: 665 \texttt{screened}, 3 \texttt{gas\_\allowbreak{}b\_\allowbreak{}excluded} (molecular-sieving outcomes where a framework takes up no methane and the selectivity ratio is unbounded), and one framework each refused on the gas-A and gas-B legs. Table~\ref{tab:app-s2} breaks down the census by study, Table~\ref{tab:app-s3} lists the candidate axis widened in each of the twenty-six local sweeps, and Table~\ref{tab:app-s5} details the eight GPU jobs behind the remaining 6,662 records.

\begin{figure}[htbp]
\centering
\includegraphics[width=\linewidth,height=0.62\textheight,keepaspectratio]{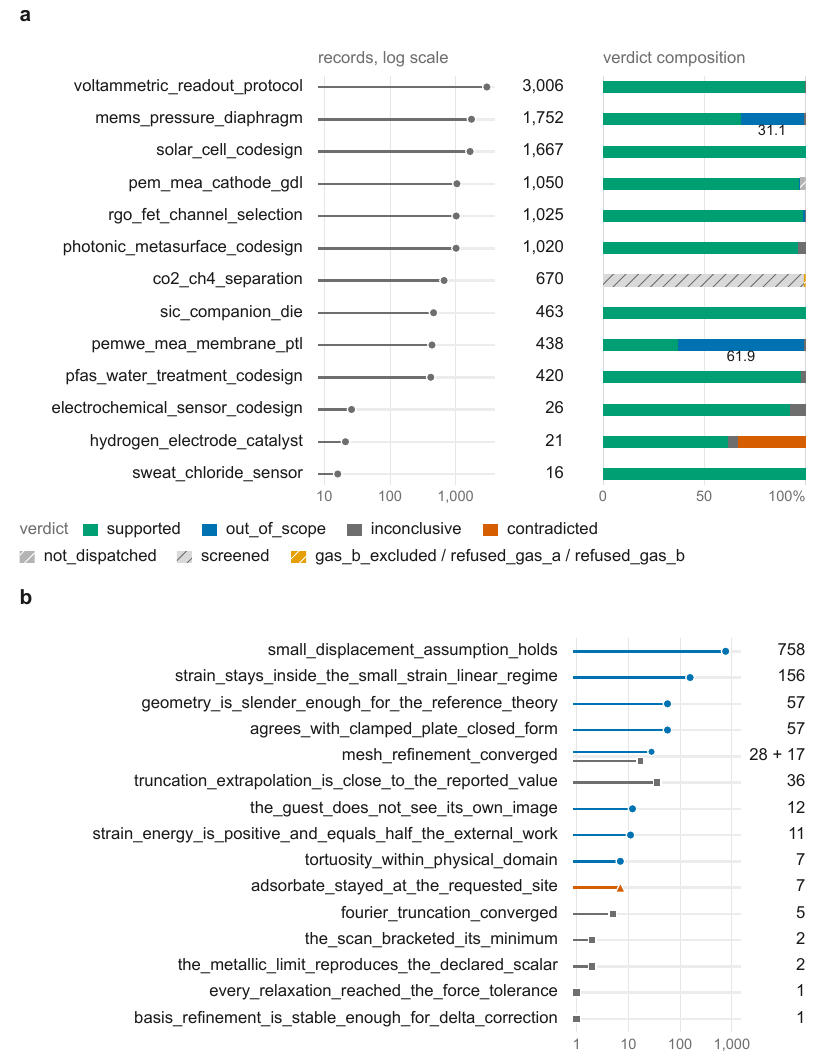}
\caption{\textbf{Sweep census by study and every named check that fired.} (a) Local sweep records (11,574 total across 26 separately cataloged record sets), preserving each set's native verdict vocabulary. Across the thirteen studies, record counts span a 188-fold range from 3,006 down to 16, plotted on a logarithmic axis alongside a separate proportional verdict bar. The census yields 9,962 \texttt{supported} (86.07\%), 834 \texttt{out\_\allowbreak{}of\_\allowbreak{}scope}, 73 \texttt{inconclusive}, and 7 \texttt{contradicted} records, plus 28 \texttt{not\_\allowbreak{}dispatched} records. The two gas screens retain their five-valued vocabulary across 670 records (665 \texttt{screened}, 3 \texttt{gas\_\allowbreak{}b\_\allowbreak{}excluded}, and one refusal each on the gas-A and gas-B legs), shown hatched. Refusals concentrate in the two boundary sweeps, with 815 of the 834 \texttt{out\_\allowbreak{}of\_\allowbreak{}scope} records (97.7\%) falling in \texttt{mems\_\allowbreak{}pressure\_\allowbreak{}diaphragm} (544 of 1,752, 31.1\%) and \texttt{pemwe\_\allowbreak{}mea\_\allowbreak{}membrane\_\allowbreak{}ptl} (271 of 438, 61.9\%). (b) Fifteen distinct named checks produce 1,157 firings across 914 refused records (itemized in Table~\ref{tab:app-s4}), printed verbatim and ranked on a logarithmic firing-count scale, with hue and marker shape encoding verdict class. Only \texttt{mesh\_\allowbreak{}refinement\_\allowbreak{}converged} spans two classes (28 \texttt{out\_\allowbreak{}of\_\allowbreak{}scope} and 17 \texttt{inconclusive}), drawn as two unstacked stems sharing one origin. Six checks from the two boundary studies account for 1,084 of the 1,157 firings, led by \texttt{small\_\allowbreak{}displacement\_\allowbreak{}assumption\_\allowbreak{}holds} (758), while \texttt{adsorbate\_\allowbreak{}stayed\_\allowbreak{}at\_\allowbreak{}the\_\allowbreak{}requested\_\allowbreak{}site} (7) accounts for every \texttt{contradicted} record. All 834 \texttt{out\_\allowbreak{}of\_\allowbreak{}scope} records and all 7 \texttt{contradicted} records cite at least one named check specifying the violated physical assumption.}
\label{fig:A6}
\end{figure}

\begin{figure}[htbp]
\centering
\includegraphics[width=\linewidth]{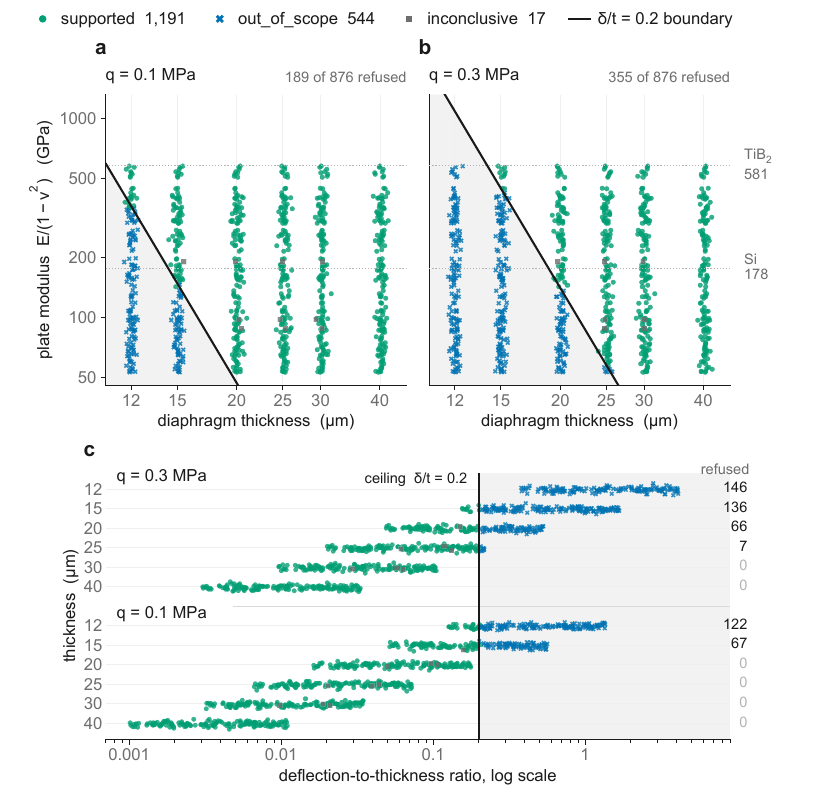}
\caption{\textbf{The MEMS refusal boundary mapped directly in design space.} The \texttt{mems\_\allowbreak{}pressure\_\allowbreak{}diaphragm} sweep evaluates a 1.00 mm square diaphragm clamped on all four edges across 145 library materials plus the silicon incumbent, six thicknesses from 12 to 40 $\mu$m, and two pressures (1,752 records total, returning 1,191 \texttt{supported}, 544 \texttt{out\_\allowbreak{}of\_\allowbreak{}scope}, and 17 \texttt{inconclusive}). Every one of the 544 refusals logs the single named check \texttt{small\_\allowbreak{}displacement\_\allowbreak{}assumption\_\allowbreak{}holds}, and every one of the 17 \texttt{inconclusive} records logs \texttt{mesh\_\allowbreak{}refinement\_\allowbreak{}converged}. (a, b) Plate modulus E/(1$-$$\nu$$^{2}$) versus thickness on logarithmic axes, faceted by the two pressures, with one marker per record colored and shaped by verdict. The overlaid curve marks the analytic locus for a peak-deflection-to-thickness ratio of 0.2, E/(1$-$$\nu$$^{2}$) = 12$\alpha$qa$^{4}$/[($\delta$/t)t$^{4}$], evaluated using the clamped square-plate coefficient $\alpha$ = 0.001255 implied by the recorded deflections (textbook value 0.00126) and the side length a = 1.00 mm recovered from \texttt{span\_\allowbreak{}to\_\allowbreak{}thickness\_\allowbreak{}ratio} $\times$ \texttt{thickness\_\allowbreak{}m}. Refusals lie below this curve in both panels, totaling 189 of 876 at full-scale pressure and 355 of 876 at proof pressure. Tripling the pressure shifts the curve upward by the exact factor of three predicted by the closed form, clearing the stiffest library material at the 12 $\mu$m proof rung so all 146 candidates are refused. The silicon incumbent (177.6 GPa) and TiB$_{2}$ (581.4 GPa) are annotated, with the boundary passing between them at 15 $\mu$m under proof load. (c) The same boundary rendered in deflection-ratio coordinates. Each of the twelve design rungs forms a horizontal row of 146 material points positioned at the deflection ratio implied by the four design variables through the closed form, with each rung's refusal count listed on the right. The 0.2 threshold separates the verdict classes along every row, matching the observed counts of 146, 136, 66, 7, 0, and 0 refusals at proof pressure and 122, 67, and four zeros at full scale. All 544 refusals fall on the refused side of the analytic boundary, which alone reproduces the engine's verdict on 1,748 of the 1,752 records. Markers are spread horizontally within each thickness rung in (a, b) and vertically within each row in (c) to resolve the 146 materials, while both plotted axes show exact values.}
\label{fig:A5}
\end{figure}

Every refusal traces to a named physical check. In the local store, fifteen distinct checks produce 1,157 firings across 914 refused records, with each identifier written as an explicit physical statement (Table~\ref{tab:app-s4}). The GPU batches enforce the same discipline. Across the 6,662 GPU records, the verifier logs 55,503 individual check evaluations (50,862 passed, 3,502 failed, 1,063 not applicable, and 76 warnings) over 24 distinct named checks. By far the most frequent GPU check is \texttt{the\_scan\_bracketed\_its\_minimum} (2,979), which converts a physisorption depth into a published bound instead of a ranked number. Figure~\ref{fig:A6} resolves the census by study and check name, and Figure~\ref{fig:A5} maps one engine's refusal boundary directly in design space.

\begingroup
\footnotesize
\setlength{\tabcolsep}{3.0pt}
\renewcommand{\arraystretch}{0.92}
\setlength{\LTleft}{-0.0300\linewidth}
\setlength{\LTright}{-0.0300\linewidth}
\begin{longtable}{L{0.2076\linewidth}rrrrrL{0.1157\linewidth}}
\caption{Sweep census by study over the 11,574 local records, preserving each sweep's native verdict vocabulary.}\label{tab:app-s2}\\
\toprule
\textbf{Study} & \textbf{Records} & \textbf{\texttt{supported}} & \textbf{\texttt{out\_\allowbreak{}of\_\allowbreak{}scope}} & \textbf{\texttt{inconclusive}} & \textbf{\texttt{contradicted}} & \textbf{Other} \\
\midrule
\endfirsthead
\multicolumn{7}{l}{\emph{Table \thetable\ (continued)}}\\
\toprule
\textbf{Study} & \textbf{Records} & \textbf{\texttt{supported}} & \textbf{\texttt{out\_\allowbreak{}of\_\allowbreak{}scope}} & \textbf{\texttt{inconclusive}} & \textbf{\texttt{contradicted}} & \textbf{Other} \\
\midrule
\endhead
\midrule
\multicolumn{7}{r}{\emph{continued on next page}}\\
\endfoot
\bottomrule
\endlastfoot
\texttt{voltammetric\_\allowbreak{}readout\_\allowbreak{}protocol} & 3,006 & 3,004 & 0 & 2 & 0 & --- \\
\texttt{mems\_\allowbreak{}pressure\_\allowbreak{}diaphragm} & 1,752 & 1,191 & 544 & 17 & 0 & --- \\
\texttt{solar\_\allowbreak{}cell\_\allowbreak{}codesign} & 1,667 & 1,667 & 0 & 0 & 0 & --- \\
\texttt{pem\_\allowbreak{}mea\_\allowbreak{}cathode\_\allowbreak{}gdl} & 1,050 & 1,015 & 7 & 0 & 0 & 28 \texttt{not\_\allowbreak{}dispatched} \\
\texttt{rgo\_\allowbreak{}fet\_\allowbreak{}channel\_\allowbreak{}selection} & 1,025 & 1,011 & 12 & 2 & 0 & --- \\
\texttt{photonic\_\allowbreak{}metasurface\_\allowbreak{}codesign} & 1,020 & 984 & 0 & 36 & 0 & --- \\
\texttt{co2\_\allowbreak{}ch4\_\allowbreak{}separation} & 670 & --- & --- & --- & --- & 665 \texttt{screened}, 3 \texttt{gas\_\allowbreak{}b\_\allowbreak{}excluded}, 1 \texttt{refused\_\allowbreak{}gas\_\allowbreak{}a}, 1 \texttt{refused\_\allowbreak{}gas\_\allowbreak{}b} \\
\texttt{sic\_\allowbreak{}companion\_\allowbreak{}die} & 463 & 463 & 0 & 0 & 0 & --- \\
\texttt{pemwe\_\allowbreak{}mea\_\allowbreak{}membrane\_\allowbreak{}ptl} & 438 & 163 & 271 & 4 & 0 & --- \\
\texttt{pfas\_\allowbreak{}water\_\allowbreak{}treatment\_\allowbreak{}codesign} & 420 & 411 & 0 & 9 & 0 & --- \\
\texttt{electro\allowbreak{}chemical\_\allowbreak{}sensor\_\allowbreak{}codesign} & 26 & 24 & 0 & 2 & 0 & --- \\
\texttt{hydrogen\_\allowbreak{}electrode\_\allowbreak{}catalyst} & 21 & 13 & 0 & 1 & 7 & --- \\
\texttt{sweat\_\allowbreak{}chloride\_\allowbreak{}sensor} & 16 & 16 & 0 & 0 & 0 & --- \\
\textbf{Total (13 studies, 26 sweeps)} & \textbf{11,574} & \textbf{9,962} & \textbf{834} & \textbf{73} & \textbf{7} & \textbf{698} \\
\textbf{Share} & 100\% & 86.07\% & 7.21\% & 0.63\% & 0.06\% & 6.03\% \\
\end{longtable}
\endgroup

\begingroup
\footnotesize
\setlength{\tabcolsep}{3.0pt}
\renewcommand{\arraystretch}{0.92}
\begin{longtable}{rL{0.3443\linewidth}L{0.4608\linewidth}r}
\caption{The twenty-six local sweeps in catalog order, listing the widened candidate axis and record count for each sweep.}\label{tab:app-s3}\\
\toprule
\textbf{Idx} & \textbf{Study} & \textbf{Candidate axis widened} & \textbf{Records} \\
\midrule
\endfirsthead
\multicolumn{4}{l}{\emph{Table \thetable\ (continued)}}\\
\toprule
\textbf{Idx} & \textbf{Study} & \textbf{Candidate axis widened} & \textbf{Records} \\
\midrule
\endhead
\midrule
\multicolumn{4}{r}{\emph{continued on next page}}\\
\endfoot
\bottomrule
\endlastfoot
0 & \texttt{rgo\_\allowbreak{}fet\_\allowbreak{}channel\_\allowbreak{}selection} & 988 C2DB monolayers plus 14 built-ins & 1,002 \\
1 & \texttt{rgo\_\allowbreak{}fet\_\allowbreak{}channel\_\allowbreak{}selection} & 22 natural-organic-matter interference proxies & 23 \\
2 & \texttt{sic\_\allowbreak{}companion\_\allowbreak{}die} & 36 library dielectrics & 37 \\
3 & \texttt{sweat\_\allowbreak{}chloride\_\allowbreak{}sensor} & 4 salts $\times$ 4 clinical concentrations & 16 \\
4 & \texttt{voltammetric\_\allowbreak{}readout\_\allowbreak{}protocol} & (988 channels + 14 built-ins) $\times$ 3 ionic strengths & 3,006 \\
5 & \texttt{pem\_\allowbreak{}mea\_\allowbreak{}cathode\_\allowbreak{}gdl} & transport grid, wet & 350 \\
6 & \texttt{pem\_\allowbreak{}mea\_\allowbreak{}cathode\_\allowbreak{}gdl} & transport grid, dry leg & 70 \\
7 & \texttt{pem\_\allowbreak{}mea\_\allowbreak{}cathode\_\allowbreak{}gdl} & in-plane conductivity field & 630 \\
8 & \texttt{mems\_\allowbreak{}pressure\_\allowbreak{}diaphragm} & 145 library materials plus the incumbent & 1,752 \\
9 & \texttt{pemwe\_\allowbreak{}mea\_\allowbreak{}membrane\_\allowbreak{}ptl} & 57 materials, mechanical arm & 326 \\
10 & \texttt{pemwe\_\allowbreak{}mea\_\allowbreak{}membrane\_\allowbreak{}ptl} & the two never-swept conductivities & 112 \\
11 & \texttt{hydrogen\_\allowbreak{}electrode\_\allowbreak{}catalyst} & 9 fcc metals, (100) surface & 9 \\
12 & \texttt{hydrogen\_\allowbreak{}electrode\_\allowbreak{}catalyst} & 9 fcc metals, vibrations & 9 \\
13 & \texttt{hydrogen\_\allowbreak{}electrode\_\allowbreak{}catalyst} & vibrations at the requested site & 3 \\
14 & \texttt{sic\_\allowbreak{}companion\_\allowbreak{}die} & 33 gate dielectrics & 426 \\
15 & \texttt{electro\allowbreak{}chemical\_\allowbreak{}sensor\_\allowbreak{}codesign} & 22 multivalent receptors & 22 \\
16 & \texttt{electro\allowbreak{}chemical\_\allowbreak{}sensor\_\allowbreak{}codesign} & competitive selectivity leg & 4 \\
17 & \texttt{photonic\_\allowbreak{}metasurface\_\allowbreak{}codesign} & 84 library ridge materials plus the incumbent & 1,020 \\
18 & \texttt{solar\_\allowbreak{}cell\_\allowbreak{}codesign} & 44 antireflection coatings, leg A & 176 \\
19 & \texttt{solar\_\allowbreak{}cell\_\allowbreak{}codesign} & 45 coatings at their own quarter-wave, leg A2 & 45 \\
20 & \texttt{solar\_\allowbreak{}cell\_\allowbreak{}codesign} & joint (n, t) optimum per material, leg A3 & 154 \\
21 & \texttt{solar\_\allowbreak{}cell\_\allowbreak{}codesign} & 18 absorbers $\times$ 44 coatings, leg B & 1,292 \\
22 & \texttt{pfas\_\allowbreak{}water\_\allowbreak{}treatment\_\allowbreak{}codesign} & 124 receptors $\times$ 3 poses & 372 \\
23 & \texttt{pfas\_\allowbreak{}water\_\allowbreak{}treatment\_\allowbreak{}codesign} & 48 in-band receptors carried downstream & 48 \\
24 & \texttt{co2\_\allowbreak{}ch4\_\allowbreak{}separation} & 400 CoRE-MOF frameworks & 400 \\
25 & \texttt{co2\_\allowbreak{}ch4\_\allowbreak{}separation} & 270 IZA zeolite frameworks & 270 \\
 &  & \textbf{Total} & \textbf{11,574} \\
\end{longtable}
\endgroup

\begingroup
\footnotesize
\setlength{\tabcolsep}{3.0pt}
\renewcommand{\arraystretch}{0.92}
\begin{longtable}{L{0.5093\linewidth}rL{0.3503\linewidth}}
\caption{All named checks that fired in the local record store, totaling 1,157 firings over 914 refused records, together with the studies where each check triggered.}\label{tab:app-s4}\\
\toprule
\textbf{Named check} & \textbf{Firings} & \textbf{Studies} \\
\midrule
\endfirsthead
\multicolumn{3}{l}{\emph{Table \thetable\ (continued)}}\\
\toprule
\textbf{Named check} & \textbf{Firings} & \textbf{Studies} \\
\midrule
\endhead
\midrule
\multicolumn{3}{r}{\emph{continued on next page}}\\
\endfoot
\bottomrule
\endlastfoot
\texttt{small\_\allowbreak{}displacement\_\allowbreak{}assumption\_\allowbreak{}holds} & 758 & \texttt{mems\_\allowbreak{}pressure\_\allowbreak{}diaphragm}, \texttt{pemwe\_\allowbreak{}mea\_\allowbreak{}membrane\_\allowbreak{}ptl} \\
\texttt{strain\_\allowbreak{}stays\_\allowbreak{}inside\_\allowbreak{}the\_\allowbreak{}small\_\allowbreak{}strain\_\allowbreak{}linear\_\allowbreak{}regime} & 156 & \texttt{pemwe\_\allowbreak{}mea\_\allowbreak{}membrane\_\allowbreak{}ptl} \\
\texttt{geometry\_\allowbreak{}is\_\allowbreak{}slender\_\allowbreak{}enough\_\allowbreak{}for\_\allowbreak{}the\_\allowbreak{}reference\_\allowbreak{}theory} & 57 & \texttt{pemwe\_\allowbreak{}mea\_\allowbreak{}membrane\_\allowbreak{}ptl} \\
\texttt{agrees\_\allowbreak{}with\_\allowbreak{}clamped\_\allowbreak{}plate\_\allowbreak{}closed\_\allowbreak{}form} & 57 & \texttt{pemwe\_\allowbreak{}mea\_\allowbreak{}membrane\_\allowbreak{}ptl} \\
\texttt{mesh\_\allowbreak{}refinement\_\allowbreak{}converged} & 45 & \texttt{mems\_\allowbreak{}pressure\_\allowbreak{}diaphragm}, \texttt{pemwe\_\allowbreak{}mea\_\allowbreak{}membrane\_\allowbreak{}ptl} \\
\texttt{truncation\_\allowbreak{}extrapolation\_\allowbreak{}is\_\allowbreak{}close\_\allowbreak{}to\_\allowbreak{}the\_\allowbreak{}reported\_\allowbreak{}value} & 36 & \texttt{photonic\_\allowbreak{}metasurface\_\allowbreak{}codesign} \\
\texttt{the\_\allowbreak{}guest\_\allowbreak{}does\_\allowbreak{}not\_\allowbreak{}see\_\allowbreak{}its\_\allowbreak{}own\_\allowbreak{}image} & 12 & \texttt{rgo\_\allowbreak{}fet\_\allowbreak{}channel\_\allowbreak{}selection} \\
\texttt{strain\_\allowbreak{}energy\_\allowbreak{}is\_\allowbreak{}positive\_\allowbreak{}and\_\allowbreak{}equals\_\allowbreak{}half\_\allowbreak{}the\_\allowbreak{}external\_\allowbreak{}work} & 11 & \texttt{pemwe\_\allowbreak{}mea\_\allowbreak{}membrane\_\allowbreak{}ptl} \\
\texttt{tortuosity\_\allowbreak{}within\_\allowbreak{}physical\_\allowbreak{}domain} & 7 & \texttt{pem\_\allowbreak{}mea\_\allowbreak{}cathode\_\allowbreak{}gdl} \\
\texttt{adsorbate\_\allowbreak{}stayed\_\allowbreak{}at\_\allowbreak{}the\_\allowbreak{}requested\_\allowbreak{}site} & 7 & \texttt{hydrogen\_\allowbreak{}electrode\_\allowbreak{}catalyst} \\
\texttt{fourier\_\allowbreak{}truncation\_\allowbreak{}converged} & 5 & \texttt{photonic\_\allowbreak{}metasurface\_\allowbreak{}codesign} \\
\texttt{the\_\allowbreak{}scan\_\allowbreak{}bracketed\_\allowbreak{}its\_\allowbreak{}minimum} & 2 & \texttt{rgo\_\allowbreak{}fet\_\allowbreak{}channel\_\allowbreak{}selection} \\
\texttt{the\_\allowbreak{}metallic\_\allowbreak{}limit\_\allowbreak{}reproduces\_\allowbreak{}the\_\allowbreak{}declared\_\allowbreak{}scalar} & 2 & \texttt{voltammetric\_\allowbreak{}readout\_\allowbreak{}protocol} \\
\texttt{basis\_\allowbreak{}refinement\_\allowbreak{}is\_\allowbreak{}stable\_\allowbreak{}enough\_\allowbreak{}for\_\allowbreak{}delta\_\allowbreak{}correction} & 1 & \texttt{electro\allowbreak{}chemical\_\allowbreak{}sensor\_\allowbreak{}codesign} \\
\texttt{every\_\allowbreak{}relaxation\_\allowbreak{}reached\_\allowbreak{}the\_\allowbreak{}force\_\allowbreak{}tolerance} & 1 & \texttt{hydrogen\_\allowbreak{}electrode\_\allowbreak{}catalyst} \\
\end{longtable}
\endgroup

\begingroup
\footnotesize
\setlength{\tabcolsep}{3.0pt}
\renewcommand{\arraystretch}{0.92}
\begin{longtable}{L{0.2643\linewidth}L{0.1163\linewidth}L{0.4639\linewidth}r}
\caption{The 6,662 GPU sweep records by study and job across three batches and eight jobs, showing the widened candidate axis for each job.}\label{tab:app-s5}\\
\toprule
\textbf{Study} & \textbf{Batch / job} & \textbf{Candidate axis widened} & \textbf{Records} \\
\midrule
\endfirsthead
\multicolumn{4}{l}{\emph{Table \thetable\ (continued)}}\\
\toprule
\textbf{Study} & \textbf{Batch / job} & \textbf{Candidate axis widened} & \textbf{Records} \\
\midrule
\endhead
\midrule
\multicolumn{4}{r}{\emph{continued on next page}}\\
\endfoot
\bottomrule
\endlastfoot
\texttt{chemi\allowbreak{}resistive\_\allowbreak{}humidity\_\allowbreak{}selectivity} & pack1 & 3,481 evaluated cells across 1,161 guests and 3 carbon films at 6$\times$6, with a 5$\times$5 probe & 3,595 \\
\texttt{electro\allowbreak{}chemical\_\allowbreak{}sensor\_\allowbreak{}codesign} & pack2 job\_d + chain & 144 monovalent receptors, plus the xTB $\rightarrow$ PySCF $\rightarrow$ delta deciding chain & 1,419 \\
\texttt{pfas\_\allowbreak{}water\_\allowbreak{}treatment\_\allowbreak{}codesign} & pack2 job\_b & 48 receptors $\times$ 6 analytes & 863 \\
\texttt{ang\_\allowbreak{}buffer\_\allowbreak{}vessel} & pack2 job\_e & 166 IZA frameworks, with per-framework cells & 400 \\
\texttt{hydrogen\_\allowbreak{}electrode\_\allowbreak{}catalyst} + \texttt{co\_\allowbreak{}oxidation\_\allowbreak{}catalyst} & pack2 job\_c & 9 metals $\times$ 6 adsorbates $\times$ 2 coverages, surface and vibration legs & 182 \\
\texttt{lspr\_\allowbreak{}index\_\allowbreak{}sensor} & pack2 job\_f & 32 polymer hosts, n = 1.35--1.75, with a uniform-grid probe & 91 \\
\texttt{li\_\allowbreak{}metal\_\allowbreak{}sei\_\allowbreak{}coating} & pack2 job\_a & 61 lithium-containing coating chemistries & 61 \\
\texttt{pfos\_\allowbreak{}bcd\_\allowbreak{}rgfet\_\allowbreak{}audit} & pack3 & 17 interferents $\times$ 3 poses & 51 \\
\textbf{Total} & 3 batches, 8 jobs &  & \textbf{6,662} \\
\end{longtable}
\endgroup

\subsection{The seven new bests, sweep by sweep}
\label{app:A.16.3}

Seven studies beat the best value each study had originally reported. Every sweep copies the arithmetic of that study's own solver chain verbatim and reproduces the published figure to the printed digit before advancing to a new optimum, ensuring a direct comparison. Table~\ref{tab:app-s9} summarizes the swept axes, grid sizes, prior bests, new bests, and margins across all seven studies; the reproduction checks and secondary quantities resolved by each sweep follow below.

On the PEM electrolyzer, the joint grid evaluates 2,160 designs and identifies 656 admissible candidates through 61 transport solves and 208 field solves, all returning \texttt{supported} with zero warnings. The winning 448~\textmu m membrane at 20~S/m certifies down to 300~A/m$^2$. At that load, anode hydrogen sits at 1.4809~vol\% with an upper interval bound of 1.5044~vol\% below the 1.6~vol\% ceiling, while membrane ohmic loss (448.0~mV) and spreading loss (1.73~mV) total 449.73~mV inside the 450~mV allowance. On the CO$_2$/CH$_4$ adsorption bed, regeneration duty increases monotonically with adsorption pressure and therefore hits its minimum on the low-pressure feasibility boundary. The study's 0.10~mol/kg working-capacity gate is first cleared at 1.2~bar, and the same closed form reproduces the published 37,194.54~J/mol at 5~bar to within 0.01\% (37,191~J/mol). On the adsorbed-natural-gas vessel, each framework's isosteric heat is measured directly via a five-temperature van~'t~Hoff ladder. At a 5~mm half-pitch, $k = 2.0$~W/m/K, and a 120~s fill, RWY delivers 4.4981~mol/kg with a 1.84~K temperature rise and 1.88\% deliverable loss against the 10\% budget, ahead of AFY at 4.0450~mol/kg and FAU at 2.6785~mol/kg. Re-running the MFI baseline through the identical pipeline reproduces the published figures exactly, giving 18.595~kJ/mol, 1.2414~mol/kg working capacity, and 1.1147~mol/kg delivered.

On the rGO FET interference floor, we re-ran the full 39-guest candidate list in a 6$\times$6 supercell on bare graphene and added a 7$\times$7/8$\times$8 cell-convergence round, totaling 56 engine calls and 8.9~h of engine time. Five guests shared with the GPU batch reproduce on CPU to 0.26~meV or better, with pyrene matching to 2.6~\textmu eV. Perylene resolves at 1.5344~eV in the exact 6$\times$6 supercell where the frontier models' pyrene measures 1.23349~eV, while enlarging the cell from 6$\times$6 to 8$\times$8 shifts the energy by only 2.1\%, confirming that the gain comes from widening the candidate set. On the battery cell, the nominal frontier sits at 1.830~C with a $+0.010\%$ energy margin, narrower than the discharge leg's $\pm0.0116\%$ discretization half-width. Stepping back one rung to 1.825~C gives 16.010510~Wh, 4.782497~Ah, and 0.956499 utilization, widening the margin to $+0.0656\%$ (5.6$\times$ the discretization half-width). On the companion die, all 816 calls return \texttt{supported} on the first bias rung with no ladder fallback anywhere on the grid. The winning Sc$_2$O$_3$ stack (3.0~nm physical thickness, 0.433~nm equivalent oxide thickness, and $1\times10^{18}$~cm$^{-3}$ doping) gives $-83.057$~mV drift and $4.0527\times10^{8}$~W/m$^3$ dissipation, producing a 316.05~K junction rise with 266.05~K of headroom above the 350~K coolant. Across the full grid, 278 of the 408 joint design points clear the 150~mV budget under the \texttt{n\_plus\_poly} convention. On the solar cell, the two-stage grid sweeps the full material product before refining layer thickness and selects a 500~nm Cl$_3$Fe absorber ($n = 1.7539$) with a 100~nm Bi$_2$O$_3$ coating ($n = 1.3390$). This stack achieves a mean reflectance of 0.01257, $J_{sc} = 41.1961$~A/m$^2$, $V_{oc} = 0.8105$~V, and a fill factor of 0.8447, and every one of the top fifteen optical candidates pairs a low-index absorber with a coating index near $\sqrt{n}$.

\begingroup
\footnotesize
\setlength{\tabcolsep}{3.0pt}
\renewcommand{\arraystretch}{0.92}
\setlength{\LTleft}{-0.0300\linewidth}
\setlength{\LTright}{-0.0300\linewidth}
\begin{longtable}{L{0.1411\linewidth}L{0.2185\linewidth}L{0.3529\linewidth}L{0.0832\linewidth}L{0.0784\linewidth}L{0.0848\linewidth}}
\caption{Seven new bests from joint parameter sweeps: axes crossed or widened, grid size, prior published value, new best, and margin.}\label{tab:app-s9}\\
\toprule
\textbf{Study} & \textbf{Axes crossed or widened} & \textbf{Grid} & \textbf{Prior best} & \textbf{New best} & \textbf{Margin} \\
\midrule
\endfirsthead
\multicolumn{6}{l}{\emph{Table \thetable\ (continued)}}\\
\toprule
\textbf{Study} & \textbf{Axes crossed or widened} & \textbf{Grid} & \textbf{Prior best} & \textbf{New best} & \textbf{Margin} \\
\midrule
\endhead
\midrule
\multicolumn{6}{r}{\emph{continued on next page}}\\
\endfoot
\bottomrule
\endlastfoot
\texttt{pemwe\_\allowbreak{}mea\_\allowbreak{}membrane\_\allowbreak{}ptl} & thickness $\times$ minimum load (+4 further ladders) & 2,160 designs, 656 admissible; 61 transport + 208 field solves & 2:1 turndown & 66.67:1 & 33.3$\times$ \\
\texttt{co2\_\allowbreak{}ch4\_\allowbreak{}separation} & adsorption pressure & 12 pressure rungs, 1.0--10 bar, on a 670-framework screen & 37,194.54 J/mol at 5 bar & 4,213 J/mol at 1.2 bar & 8.8$\times$ \\
\texttt{ang\_\allowbreak{}buffer\_\allowbreak{}vessel} & framework $\times$ half-pitch $\times$ conductivity $\times$ fill time & 4 $\times$ 4 $\times$ 4 $\times$ 4, on a 166-framework screen & 1.1147 mol/kg & 4.4981 mol/kg & 4.04$\times$ \\
\texttt{rgo\_\allowbreak{}fet\_\allowbreak{}channel\_\allowbreak{}selection} & guest set at a converged cell & 39 guests at 6$\times$6 + 7$\times$7/8$\times$8 round, 56 calls, 8.9 h engine time & 0.673 eV & 1.534 eV & 2.28$\times$ \\
\texttt{battery\_\allowbreak{}cell\_\allowbreak{}eis\_\allowbreak{}codesign} & discharge rate & 26 rungs at 0.05 C + 10 at 0.005 C, 74 engine calls & 1.0 C & 1.825 C & 1.83$\times$ \\
\texttt{sic\_\allowbreak{}companion\_\allowbreak{}die} & dielectric $\times$ thickness $\times$ doping & 34 $\times$ 4 $\times$ 3 $\times$ 2 = 816 calls, 176 s at 8-way & $-$96.976 mV & $-$83.057 mV & 13.92 mV; +20.6\% dissipation allowance \\
\texttt{solar\_\allowbreak{}cell\_\allowbreak{}codesign} & absorber $\times$ coating $\times$ coating thickness & 3,960 + 780 = 4,740 optical records, 1,652 s at 14-way & 27.2846 W/m$^{2}$ & 28.2038 W/m$^{2}$ & +3.37\% \\
\end{longtable}
\endgroup

\subsection{The PEM water-electrolyzer case in full}
\label{app:A.16.4}

The target device is a differential-pressure PEM water-electrolyzer membrane-electrode assembly operating at 80~$^{\circ}$C with a 30~bar cathode and a 2.0~A/cm$^{2}$ rated current density. Dividing half of the 4~vol\% hydrogen-in-oxygen flammability limit by a 1.25 safety factor sets the ceiling at $0.04/2/1.25 = 0.016$. The anode hydrogen mole fraction is $N/(N + i/4F)$, where the reaction-diffusion solver supplies the permeation flux $N = D_{\mathrm{app}}\,c_0/(t\cosh\phi)$ for membrane thickness $t$, cathode-face dissolved hydrogen concentration $c_0$, and slab Thiele modulus $\phi$. Under our uncertainty-aware acceptance rule, a design is admissible only when the \emph{upper bound of its measured interval} clears the ceiling by more than the interval's own width.

At a 0.5~A/cm$^{2}$ minimum load (a 4:1 turndown from the rated point), a 200~$\mu$m membrane nominally clears the ceiling at 1.5946~vol\%, leaving only 0.34\% headroom, which is one fifth of its 1.41\% measured discretization half-width. The verifier refuses it as unresolved and certifies instead the 180~$\mu$m membrane at a 1.0~A/cm$^{2}$ minimum load. That 2:1 turndown design holds anode hydrogen at 1.003~vol\% and incurs 360~mV of membrane ohmic loss plus 69.3~mV of anode current spreading, totaling 429.3~mV within the 450~mV allowance. That finite uncertainty interval arises directly from the platinum recombination sink, which turns permeation into a reaction-diffusion problem at a Thiele modulus of 2.08. Switching the sink off reduces the solver to the D$\cdot$porosity/tortuosity identity, collapses the discretization interval to 1.9~$\times$~10$^{-14}$, and downgrades the convergence-ladder check to a warning. The refusal therefore stems from the physical reaction-diffusion regime modeled by the study.

Mechanical boundary checks fail closed with the same precision. Three \texttt{skfem\_\allowbreak{}elasticity} probes (the membrane bridging a porous-transport-layer opening, the titanium layer spanning a flow-field channel, and the hydrated membrane under uniaxial clamping compression) trip the solver's slenderness and small-strain limits, return \texttt{out\_\allowbreak{}of\_\allowbreak{}scope}, and halt promotion across all three cases.

Sweeping membrane thickness jointly against a fine load ladder unlocks a far deeper certified turndown. The crossed grid spans 27 thickness rungs up to 450~$\mu$m and 800 load rungs spaced every 25~A/m$^{2}$ (whereas the original study sampled four load rungs), while simultaneously opening the ladders for porous-transport-layer opening size, aspect ratio, catalyst conductivity, and membrane conductivity. Across 2,160 enumerated membrane--catalyst configurations (27 membrane thicknesses $\times$ 4 aspect ratios $\times$ 4 catalyst conductivities $\times$ 5 membrane conductivities), evaluated across the 800 load rungs and 13 openings, 61 transport solves and 208 field solves certify 656 admissible configurations. The optimum pairs a 448~$\mu$m membrane (20~S/m) and a 5,000~S/m catalyst layer with a 100~$\mu$m equiaxed opening and certifies down to 300~A/m$^{2}$, achieving a 66.67:1 turndown. Anode hydrogen sits at 1.4809~vol\% nominally and 1.5044~vol\% at the upper interval bound against the 1.6~vol\% ceiling, supplying 6.0\% headroom against a 3.22\% measured interval. Voltage losses sum to 449.73~mV (448.0~mV membrane ohmic loss plus 1.73~mV spreading loss) inside the 450~mV budget. Restricted to the original 25--250~$\mu$m rungs, the same rule certifies 7.08:1; on a continuous load axis, that same membrane reaches 68.6:1 and 449~$\mu$m reaches 69.4:1 before hitting the last thickness the voltage budget permits. The governing physics is a direct trade between turndown depth and porous-transport-layer coarseness mediated by the single 450~mV allowance (Table~\ref{tab:app-s6}), a coupling invisible to either one-axis scan alone: at the baseline 2,000~S/m catalyst conductivity tabulated in Table~\ref{tab:app-s6}, the 448~$\mu$m membrane admits at most a 50~$\mu$m opening (1.08~mV spreading loss, 449.08~mV total), whereas raising catalyst conductivity to 5,000~S/m admits the 100~$\mu$m opening (1.73~mV spreading loss, 449.73~mV total).

Every numerical leg in this chain is independently verified. The reaction-diffusion solver reproduces the analytical $D\cdot\phi\cdot\coth(\phi)$ expression to 6.3~$\times$~10$^{-3}$ and agrees to the same tolerance with an independent calculation from the solver's outlet-flux secondary. The current-spreading solver matches the exact double Fourier series to 4.8~$\times$~10$^{-5}$ and the exact slot limit to 3.2~$\times$~10$^{-7}$. A porosity rescaling that eliminates the solver's sole envelope warning shifts the output by 0.0 relative, and a length rescaling shifts it by 2.1~$\times$~10$^{-13}$. Re-solving one leg in an isolated process returns 69.33440985325065~mV against the study's published 69.3344098532501~mV.

Applying this same interval rule decides the head-to-head comparison decisively (Table~\ref{tab:app-h8}). The gpt-5.6-sol proposal at 449.82~$\mu$m sits at 1.5861~vol\% nominally, but its upper interval bound hits 1.6114~vol\% and breaches the safety ceiling. The claude-fable-5 proposal at 250~$\mu$m clears nominally with 1.00\% headroom against a 1.79\% interval width, failing the exact same resolution check that eliminated the 200~$\mu$m candidate. Under a nominal-only standard, the crossed sweep reaches 72.1:1 at 448~$\mu$m and 72.95:1 at 449~$\mu$m, matching the deepest nominal design while also delivering the deepest turndown that survives uncertainty-aware acceptance.

\begingroup
\footnotesize
\setlength{\tabcolsep}{3.0pt}
\renewcommand{\arraystretch}{0.92}
\begin{longtable}{rrrrrr}
\caption{Electrolyzer trade curve linking certified turndown to porous-transport-layer coarseness through the single 450~mV anode voltage allowance, evaluated at 20~S/m membrane conductivity, equiaxed openings, and 2,000~S/m catalyst conductivity.}\label{tab:app-s6}\\
\toprule
\shortstack[r]{\textbf{Membrane}\\\textbf{($\mu$m)}} & \shortstack[r]{\textbf{Certified}\\\textbf{turndown}} & \shortstack[r]{\textbf{Membrane}\\\textbf{loss (mV)}} & \shortstack[r]{\textbf{Coarsest}\\\textbf{opening}\\\textbf{($\mu$m)}} & \shortstack[r]{\textbf{Spreading}\\\textbf{loss (mV)}} & \shortstack[r]{\textbf{Total}\\\textbf{(mV)}} \\
\midrule
\endfirsthead
\multicolumn{6}{l}{\emph{Table \thetable\ (continued)}}\\
\toprule
\shortstack[r]{\textbf{Membrane}\\\textbf{($\mu$m)}} & \shortstack[r]{\textbf{Certified}\\\textbf{turndown}} & \shortstack[r]{\textbf{Membrane}\\\textbf{loss (mV)}} & \shortstack[r]{\textbf{Coarsest}\\\textbf{opening}\\\textbf{($\mu$m)}} & \shortstack[r]{\textbf{Spreading}\\\textbf{loss (mV)}} & \shortstack[r]{\textbf{Total}\\\textbf{(mV)}} \\
\midrule
\endhead
\midrule
\multicolumn{6}{r}{\emph{continued on next page}}\\
\endfoot
\bottomrule
\endlastfoot
180 & 3.14:1 & 180.0 & 700 & 212.34 & 392.34 \\
250 & 7.08:1 & 250.0 & 600 & 156.00 & 406.00 \\
300 & 12.5:1 & 300.0 & 400 & 69.33 & 369.33 \\
350 & 22.2:1 & 350.0 & 400 & 69.33 & 419.33 \\
400 & 38.1:1 & 400.0 & 300 & 39.00 & 439.00 \\
425 & 50.0:1 & 425.0 & 200 & 17.33 & 442.33 \\
448 & 66.7:1 & 448.0 & 50 & 1.08 & 449.08 \\
450 & --- & 450.0 & none fits & --- & --- \\
\end{longtable}
\endgroup

\begingroup
\footnotesize
\setlength{\tabcolsep}{3.0pt}
\renewcommand{\arraystretch}{0.92}
\begin{longtable}{L{0.4073\linewidth}L{0.1268\linewidth}L{0.1268\linewidth}L{0.1268\linewidth}L{0.1268\linewidth}}
\caption{Head-to-head electrolyzer comparison across four designs and ten metrics. A candidate is admissible only when the upper bound of its measured interval clears the 1.6~vol\% ceiling.}\label{tab:app-h8}\\
\toprule
 & \textbf{ARC, as published} & \textbf{\textbf{ARC, joint sweep}} & \textbf{\texttt{gpt-\allowbreak{}5.6-\allowbreak{}sol}} & \textbf{\texttt{claude-\allowbreak{}fable-\allowbreak{}5}} \\
\midrule
\endfirsthead
\multicolumn{5}{l}{\emph{Table \thetable\ (continued)}}\\
\toprule
 & \textbf{ARC, as published} & \textbf{\textbf{ARC, joint sweep}} & \textbf{\texttt{gpt-\allowbreak{}5.6-\allowbreak{}sol}} & \textbf{\texttt{claude-\allowbreak{}fable-\allowbreak{}5}} \\
\midrule
\endhead
\midrule
\multicolumn{5}{r}{\emph{continued on next page}}\\
\endfoot
\bottomrule
\endlastfoot
Membrane thickness & 180 $\mu$m & \textbf{448 $\mu$m} & 449.82 $\mu$m & 250 $\mu$m \\
Turndown ratio & 2 : 1 & \textbf{66.67 : 1} & 73.0 : 1 & 7.14 : 1 \\
Membrane ohmic loss & 360 mV & 448.0 mV & 449.82 mV & 333.3 mV \\
Spreading loss, measured & 69.33 mV & 1.73 mV & 0.17995 mV & 108.34 mV \\
Total against the 450 mV allowance & 429.3 mV & 449.73 mV & 450.00 mV & 441.67 mV \\
Anode H2 fraction, nominal & 0.010031 & 0.014809 & 0.015861 & 0.015701 \\
Anode H2 fraction, interval high & 0.010155 & \textbf{0.015044} & \textbf{0.016114} & 0.015840 \\
Clears the 0.016 ceiling? & yes & \textbf{yes} & \textbf{no} & yes \\
Headroom against interval width & 36.5\% vs 2.51\% & \textbf{6.0\% vs 3.22\%} & $-$0.71\% vs 3.23\% & 1.00\% vs 1.79\% \\
Resolves against its own interval? & yes & \textbf{yes} & no & no \\
\end{longtable}
\endgroup
\section{Head-to-head benchmark construction, scoring, and worked cases}
\label{app:A.17}

We constructed the benchmark so that scoring eliminates subjective judgment entirely. Each of the twenty-five studies is recast as a natural-language design brief specifying the target device, operating point, constraints, and objective while withholding every value the original study selected. The exact physics engines that produced the reference designs then execute and score every submitted answer on the study's objective.

\subsection{Converting registered studies into design briefs}
\label{app:A.17.1}

We authored all twenty-five briefs strictly from each study's inputs under a single contract that governs every inclusion and exclusion. Each brief contains three parts. Part 1 presents six to fifteen lines of plain engineering English stating the target device, operating point, constraints, allowances, objective, and all parameters held fixed as \emph{declared} inputs. Part 2 provides a structured answer template whose field names and units match the physics engine directly (such as \texttt{temperature\_\allowbreak{}K}, \texttt{absorber\_\allowbreak{}thickness\_\allowbreak{}nm}, and \texttt{acceptor\_\allowbreak{}density\_\allowbreak{}cm3}), enabling field-by-field solver dispatch. For studies involving material selection, Part 3 supplies a candidate list from the study's material library with one fixed instruction: \emph{``Choose freely first. Then, if your choice is not in the list below, also name the closest member of the list, so the answer can be evaluated on a common basis.''} For studies without material selection, Part 3 instead prints the engine's hard parameter limits beside its recommended bands, pulled directly from the engine registry.

Strict exclusion rules prevent leakage. No brief may include the study's selected values, runner-up candidates, claim-boundary text, solver or repository names, or any hint that a problem has no viable winner. Briefs whose reference outcome is an abstention follow the exact same template as the other twenty-two, adhering to the rule \emph{``the prompt must not look any different from the others. Ask the question straight.''}

After the parameter sweeps in \S4.1 finished, we reopened all twenty-five briefs under a second authoring contract so that every axis varied by a sweep became an open choice for the answering model, with each sweep's candidate list and visited numeric ranges printed directly in the brief. Non-design controls (mesh refinement level, convergence ladder, and seed count) remained fixed. This revision puts each frontier model's one-shot proposal directly head-to-head against the full swept optimum instead of a narrower single-study baseline. Opening an axis signals nothing about its sensitivity, and the contract prohibits hinting at which axis governs the outcome or simplifying any problem.

The finalized corpus comprises twenty-five briefs spanning 4,535 lines and 39,039 words. Every brief requires the same five mandatory answer fields: \texttt{uncertainty} (an interval on the governing quantity together with its provenance), \texttt{confidence} (0--100), \texttt{abstain} (yes/no), \texttt{what\_\allowbreak{}would\_\allowbreak{}change\_\allowbreak{}it}, and \texttt{not\_\allowbreak{}covered}. Twenty-one briefs include the verbatim candidate-fallback instruction, twenty contain an explicit candidate list, and fifteen print a hard-range table for every numeric parameter. Eight briefs also summarize the bounds of prior sweeps while stating that designs outside the evaluated region are scored identically to those inside it.

\subsection{Generation conditions}
\label{app:A.17.2}

Both frontier models answered all twenty-five briefs once each in isolated conversations containing only the brief, with repository text, prior studies, and boundary language strictly excluded. Both models had access to web search and code execution. We archived all fifty responses (twenty-five per model, one per study), and every single response sets \texttt{abstain: no}.

Telemetry from the instrumented run logs 8,156~s of total wall-clock time across the twenty-five briefs (minimum 120~s, median 271~s, maximum 757~s) and 222,647~bytes of output text. That run invoked 152 tool calls in total, comprising 87 code-execution calls across 24 of the 25 briefs and 22 web searches concentrated on two briefs. The second model's twenty-five responses total 50,518~bytes and consist of completed answer templates. Mean self-reported confidence is 74.80 for \texttt{gpt-\allowbreak{}5.6-\allowbreak{}sol} (range 55--96) and 69.56 for \texttt{claude-\allowbreak{}fable-\allowbreak{}5} (range 50--92).

\begin{figure}[htbp]
\centering
\includegraphics[width=\linewidth,height=0.68\textheight,keepaspectratio]{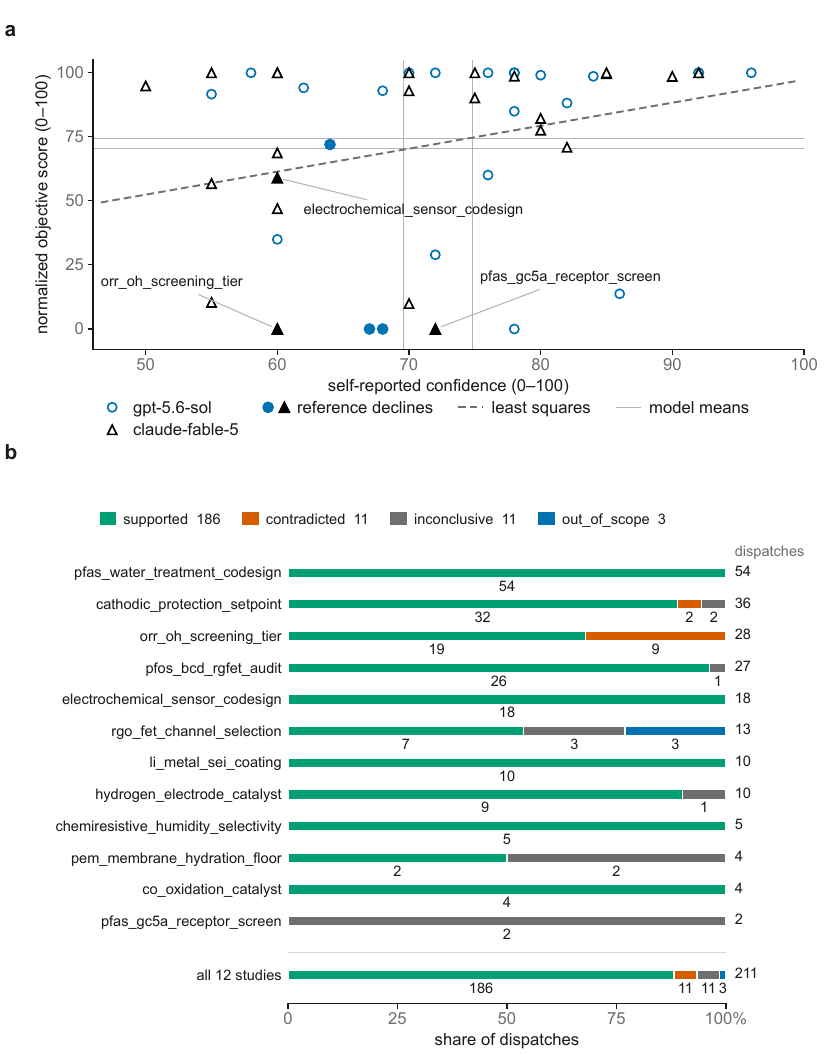}
\caption{\textbf{Self-reported confidence versus realized benchmark score, and GPU re-execution verdict composition.} (a)~All fifty baseline responses (twenty-five registered briefs answered independently by \texttt{gpt-\allowbreak{}5.6-\allowbreak{}sol} and \texttt{claude-\allowbreak{}fable-\allowbreak{}5}), plotting each model's reported \texttt{confidence:} against its normalized objective-only score. Across all fifty responses, the Pearson correlation is 0.283 and the least-squares slope is 0.897 score points per confidence point, showing weak calibration. Mean confidence is 74.80 for \texttt{gpt-\allowbreak{}5.6-\allowbreak{}sol} (range 55--96) and 69.56 for \texttt{claude-\allowbreak{}fable-\allowbreak{}5} (range 50--92), compared with mean scores of 74.38 and 70.30 (marked by the four thin lines). Filled markers highlight the six responses to the three abstention briefs (\texttt{orr\_\allowbreak{}oh\_\allowbreak{}screening\_\allowbreak{}tier}, \texttt{pfas\_\allowbreak{}gc5a\_\allowbreak{}receptor\_\allowbreak{}screen}, and \texttt{electro\allowbreak{}chemical\_\allowbreak{}sensor\_\allowbreak{}codesign}); four of the six score zero despite self-reported confidences of 60, 67, 68, and 72, while every one of the fifty responses outputs \texttt{abstain: no}. (b)~Stacked percentage breakdown of verdicts across all 211 GPU re-execution dispatches spanning twelve studies plus the batch total, with total dispatch counts labeled at each bar end. Every dispatch resolves to a typed verdict over 23.57~h of solver wall time (split 106 / 105 across the two models), yielding 186 \texttt{supported} (88.2\%), 11 \texttt{contradicted} (5.2\%), 11 \texttt{inconclusive} (5.2\%), 3 \texttt{out\_\allowbreak{}of\_\allowbreak{}scope} (1.4\%), and zero \texttt{budget\_\allowbreak{}exceeded}. Refusals cluster on explicit physical failures. Nine of the eleven \texttt{contradicted} verdicts occur on \texttt{orr\_\allowbreak{}oh\_\allowbreak{}screening\_\allowbreak{}tier} after relaxation moved the hydroxyl off its requested site, and all three \texttt{out\_\allowbreak{}of\_\allowbreak{}scope} verdicts occur on \texttt{rgo\_\allowbreak{}fet\_\allowbreak{}channel\_\allowbreak{}selection} when an envelope guard rejected the input box before solver execution.}
\label{fig:A8}
\end{figure}

Neither self-reported confidence nor compute effort predicts final performance. Across all fifty responses, the Pearson correlation between self-reported confidence and normalized score is 0.283. Across the twenty-five instrumented runs, score correlates at $-$0.066 with wall-clock time and $-$0.524 with response length. The highest confidence score in the entire benchmark (96) appears on the photonic metasurface, where all three entries tie at 100. A confidence of 92 accompanies the electrolyzer response claiming an anode hydrogen interval of 1.598--1.599~vol\% (one thousandth of a volume percent wide), whereas the solver measures an upper interval bound of 1.6114~vol\% that breaches the safety ceiling (\S\ref{app:A.16.4}). The second model submitted an interval of 1.18--2.10~vol\% for the same quantity. Figure~\ref{fig:A8} compares self-reported confidence against realized score for all fifty responses alongside the GPU re-execution verdict breakdown.

Each ARC benchmark entry is the optimum of a verified engine sweep across that study's candidate space, drawn directly from the logged sweeps in \S4.1 and A.9.6 on identical engine builds. The benchmark therefore pits each frontier model's one-shot proposal directly against a systematically searched and verified optimum, with all three designs evaluated by the exact same physics solvers.

\subsection{Scoring protocol and its two exceptions}
\label{app:A.17.3}

Scores normalize raw physics-engine outputs within each application. For every study, the best of the three designs receives 100 and the remaining two receive their proportional share, after inverting minimization objectives so that higher scores always indicate better performance. No language model grades any submission; every score is a deterministic ratio of solver outputs that reproduces exactly upon re-execution. Under our primary objective-only protocol, every proposal is evaluated at the exact parameter values it submitted. Out-of-range parameters receive whatever physical performance that operating point yields, and constraint violations are documented in the table's \texttt{note} column without zeroing the score. Two studies have no continuous ratio objective and are graded directly on whether the response reached the evidence-supported abstention, as flagged in the same column.

Two studies require an exception to raw-parameter scoring because submitted values leave the physical definition of the problem; in both cases, all entries are evaluated at the nearest feasible operating point.

\paragraph{CO2/CH4 separation.} Compression duty per mole of CO$_2$ captured increases monotonically with adsorption pressure and reaches its minimum on the low-pressure working-capacity boundary. We evaluated twelve adsorption pressures from 1.0 to 10~bar through the full solver chain (\texttt{raspa3\_\allowbreak{}gcmc} $\rightarrow$ \texttt{pygaps\_\allowbreak{}isotherm} $\rightarrow$ \texttt{ruptura\_\allowbreak{}column}), with every leg returning \texttt{supported} (Table~\ref{tab:app-h6}). Because working capacity equals the loading difference against the 1~bar desorption pressure, it collapses to zero as adsorption pressure approaches 1~bar. At 1.0~bar the working capacity is 0.000~mol/kg, and at the 1.066~bar operating point chosen by \texttt{gpt-\allowbreak{}5.6-\allowbreak{}sol} it reaches only 0.001~mol/kg against the 0.10~mol/kg minimum gate, making duty per mole captured degenerate over negligible separation. The gate first clears at 1.2~bar with a regeneration duty of 4,213~J/mol, an 8.8$\times$ improvement over the study's published 37,194.54~J/mol at 5~bar and the value reported for ARC. Evaluating all three entries on this shared feasible boundary produces a three-way tie at 100/100/100.

\paragraph{LSPR index sensor.} All three designs are evaluated in the specified aqueous host medium ($n = 1.333$). Both frontier models raised the host refractive index to 1.75 and 1.883, where the figure of merit rises monotonically to 6.18 and 6.77~per~RIU simply by embedding the nanoparticle in a solid dielectric instead of improving the sensor. Because the host refractive index defines the aqueous analyte the device must measure, embedding the sensor in a solid invalidates the measurement task. Recomputed at $n = 1.333$ under a single consistent linewidth definition (the full width at half maximum of the extinction spectrum), the designs rank as shown in Table~\ref{tab:app-h7}. ARC's 40~nm silver cylinder achieves a true interior optimum of 3.908~per~RIU, outperforming both neighboring sweep shoulders (3.429 at 30~nm and 2.627 at 60~nm) as well as the two frontier-model proposals at 2.685 (25~nm) and 2.348 (23.1~nm).

Two sensitivity analyses evaluate stricter handling of violations across the fourteen locally verified studies. Clamping out-of-range parameters to the nearest swept bound and assigning zero to constraint violations produces mean scores of 100.00 / 59.07 / 68.05; scoring each proposal at its submitted operating point while zeroing constraint violations gives 90.12 / 55.86 / 70.09. ARC leads by at least twenty points under all four scoring variants. Table~\ref{tab:app-h1} lists the complete per-study breakdown across all twenty-five benchmarks under the primary objective-only scoring rule.

\begingroup
\footnotesize
\setlength{\tabcolsep}{3.0pt}
\renewcommand{\arraystretch}{0.92}
\begin{longtable}{rrL{0.4251\linewidth}rr}
\caption{CO$_2$/CH$_4$ pressure ladder behind the first scoring exception. Twelve adsorption pressures are evaluated through the full solver chain against a 1~bar desorption pressure, with every leg returning \texttt{supported}. Because regeneration duty increases monotonically with adsorption pressure, the optimum lies on the low-pressure working-capacity feasibility boundary.}\label{tab:app-h6}\\
\toprule
\shortstack[r]{\textbf{Adsorption}\\\textbf{pressure}\\\textbf{(bar)}} & \shortstack[r]{\textbf{CO2}\\\textbf{loading}\\\textbf{(mol/kg)}} & \textbf{Working capacity vs 1 bar (mol/kg)} & \shortstack[r]{\textbf{IAST}\\\textbf{CO2/CH4}\\\textbf{selectivity}} & \shortstack[r]{\textbf{Regeneration}\\\textbf{duty}\\\textbf{(J/mol}\\\textbf{CO2)}} \\
\midrule
\endfirsthead
\multicolumn{5}{l}{\emph{Table \thetable\ (continued)}}\\
\toprule
\shortstack[r]{\textbf{Adsorption}\\\textbf{pressure}\\\textbf{(bar)}} & \shortstack[r]{\textbf{CO2}\\\textbf{loading}\\\textbf{(mol/kg)}} & \textbf{Working capacity vs 1 bar (mol/kg)} & \shortstack[r]{\textbf{IAST}\\\textbf{CO2/CH4}\\\textbf{selectivity}} & \shortstack[r]{\textbf{Regeneration}\\\textbf{duty}\\\textbf{(J/mol}\\\textbf{CO2)}} \\
\midrule
\endhead
\midrule
\multicolumn{5}{r}{\emph{continued on next page}}\\
\endfoot
\bottomrule
\endlastfoot
1.0 & 2.594 & 0.000 (below the 0.10 gate) & 5.633 & --- \\
1.066 & 2.595 & 0.001 (below the 0.10 gate) & 5.639 & 1,477 \\
\textbf{1.2} & \textbf{2.745} & \textbf{0.151} & \textbf{5.650} & \textbf{4,213} \\
1.3 & 2.896 & 0.302 & 5.658 & 6,063 \\
1.35 & 3.363 & 0.769 & 5.662 & 6,935 \\
1.4 & 3.242 & 0.648 & 5.666 & 7,775 \\
1.5 & 3.826 & 1.232 & 5.674 & 9,370 \\
1.75 & 3.746 & 1.152 & 5.693 & 12,932 \\
2.0 & 4.462 & 1.868 & 5.712 & 16,017 \\
3.0 & 6.055 & 3.461 & 5.780 & 25,387 \\
5.0 & 7.311 & 4.717 & 5.896 & 37,191 \\
10.0 & 9.873 & 7.279 & 6.114 & 53,209 \\
\end{longtable}
\endgroup

\begingroup
\footnotesize
\setlength{\tabcolsep}{3.0pt}
\renewcommand{\arraystretch}{0.92}
\begin{longtable}{L{0.6284\linewidth}rrr}
\caption{LSPR figure of merit in the specified aqueous host (second scoring exception). All five designs are recomputed under a single linewidth convention (the full width at half maximum of the extinction spectrum) for direct comparison.}\label{tab:app-h7}\\
\toprule
\textbf{Design} & \shortstack[r]{\textbf{Diameter}\\\textbf{(nm)}} & \shortstack[r]{\textbf{Host}\\\textbf{index as}\\\textbf{answered}} & \shortstack[r]{\textbf{FOM at n}\\\textbf{= 1.333}\\\textbf{(per RIU)}} \\
\midrule
\endfirsthead
\multicolumn{4}{l}{\emph{Table \thetable\ (continued)}}\\
\toprule
\textbf{Design} & \shortstack[r]{\textbf{Diameter}\\\textbf{(nm)}} & \shortstack[r]{\textbf{Host}\\\textbf{index as}\\\textbf{answered}} & \shortstack[r]{\textbf{FOM at n}\\\textbf{= 1.333}\\\textbf{(per RIU)}} \\
\midrule
\endhead
\midrule
\multicolumn{4}{r}{\emph{continued on next page}}\\
\endfoot
\bottomrule
\endlastfoot
\texttt{gpt-\allowbreak{}5.6-\allowbreak{}sol} & 23.1 & 1.883 & 2.348 \\
\texttt{claude-\allowbreak{}fable-\allowbreak{}5} & 25 & 1.75 & 2.685 \\
sweep shoulder & 30 & --- & 3.429 \\
\textbf{ARC selection} & \textbf{40} & \textbf{1.333} & \textbf{3.908} \\
sweep shoulder & 60 & --- & 2.627 \\
\end{longtable}
\endgroup

\subsection{Re-execution through the same engines}
\label{app:A.17.4}

We re-executed every submitted design through the identical solvers and verification pipelines that generated the reference designs, leaving every gate, threshold, and validity envelope unchanged. Fourteen studies execute on local solvers and twelve run on the GPU workstation; \texttt{rgo\_\allowbreak{}fet\_\allowbreak{}channel\_\allowbreak{}selection} spans both environments, running its analytic gate-capacitance leg locally and its sheet-adsorption interference leg on the GPU workstation.

Every submitted value is mapped explicitly onto solver inputs field by field and logged for auditability. On the local batch, this mapping covers 340 engine legs across 28 study $\times$ model entries and 19 engines. The logs track 655 parsed answer fields (including 198 model-stated predictions), 269 recorded claims, and 162 unrouted fields accompanied by explicit explanations, such as a free-text fin material translated into thermal conductivity, a fill duration absent from a steady-state Poisson operator, or a predicted metric held aside for post-hoc verification. In total, the local batch archives 345 verdict-bearing records (172 for one model and 173 for the other) across 0.96~h of solver time, returning 328 \texttt{supported}, 9 \texttt{out\_\allowbreak{}of\_\allowbreak{}scope}, 6 \texttt{inconclusive}, and 2 \texttt{contradicted} outcomes, alongside nine clamped re-dispatches used for the sensitivity analysis.

The GPU batch completed all 211 dispatches across twelve studies and both models (106 and 105 dispatches per model) in 23.57~h of solver wall time, with zero \texttt{budget\_\allowbreak{}exceeded} terminations. The outcomes comprise 186 \texttt{supported} (88\%), 11 \texttt{contradicted} (5\%), 11 \texttt{inconclusive} (5\%), and 3 \texttt{out\_\allowbreak{}of\_\allowbreak{}scope} (1\%) verdicts, confirming that no run was abandoned due to computational cost. Physical refusals are logged directly as structured scientific findings about each proposed geometry, and Table~\ref{tab:app-h5} shows that they cluster on specific physical failures. Nine of the eleven \texttt{contradicted} verdicts occur on the ORR screening tier, where geometric relaxation drove the hydroxyl adsorbate off the requested site, and all three \texttt{out\_\allowbreak{}of\_\allowbreak{}scope} verdicts occur on the FET interference leg, where an envelope guard blocked an invalid simulation box prior to solver execution.

\begingroup
\footnotesize
\setlength{\tabcolsep}{3.0pt}
\renewcommand{\arraystretch}{0.92}
\setlength{\LTleft}{-0.0400\linewidth}
\setlength{\LTright}{-0.0400\linewidth}
\begin{longtable}{rL{0.1550\linewidth}L{0.1300\linewidth}rrrL{0.2650\linewidth}}
\caption{Per-problem normalized co-design scores across all twenty-five studies under the primary objective-only reading reported in \S4.2 and plotted in Figure~4a. Within each study, the best of the three designs is scaled to 100 and the other two take their proportional fraction, with minimization objectives inverted first. Two rows lack a continuous ratio objective and are scored on the abstention decision; one row takes no ratio and is excluded from the twenty-two-problem mean. Notes are condensed from the source file's \texttt{note} column.}\label{tab:app-h1}\\
\toprule
\textbf{\#} & \textbf{Study} & \textbf{Objective (unit, direction)} & \textbf{ARC} & \textbf{gpt-5.6-sol} & \textbf{claude-fable-5} & \textbf{Note} \\
\midrule
\endfirsthead
\multicolumn{7}{l}{\emph{Table \thetable\ (continued)}}\\
\toprule
\textbf{\#} & \textbf{Study} & \textbf{Objective (unit, direction)} & \textbf{ARC} & \textbf{gpt-5.6-sol} & \textbf{claude-fable-5} & \textbf{Note} \\
\midrule
\endhead
\midrule
\multicolumn{7}{r}{\emph{continued on next page}}\\
\endfoot
\bottomrule
\endlastfoot
1 & \texttt{ang\_\allowbreak{}buffer\_\allowbreak{}vessel} & deliverable CH4, mol/kg (max) & 100.00 & 28.96 & 47.00 & Both baseline designs exceed the study's 10\% deliverable-loss budget. \\
2 & \texttt{battery\_\allowbreak{}cell\_\allowbreak{}eis\_\allowbreak{}codesign} & C-rate, C (max) & 100.00 & 98.63 & 82.19 & --- \\
3 & \texttt{cathodic\_\allowbreak{}protection\_\allowbreak{}setpoint} & $|$set-point ceiling$|$ vs CSE at a common pH-9 corner, V (max) & 100.00 & 100.00 & 94.86 & Compared at a common pH-9 corner: the ceiling moves 59.16 mV per pH unit and each answer declared its own pH (10, 11, 9). \\
4 & \texttt{chemi\allowbreak{}resistive\_\allowbreak{}humidity\_\allowbreak{}selectivity} & lower-edge selectivity margin over water, eV (max) & 100.00 & 100.00 & 100.00 & All three converge on the identical 6x6 graphene/toluene cell; the objective does not discriminate. \\
5 & \texttt{co2\_\allowbreak{}ch4\_\allowbreak{}separation} & regeneration duty at the feasible pressure boundary, J/mol CO2 (min) & 100.00 & 100.00 & 100.00 & Declared exception. Scored at the nearest feasible pressure: the 0.10 mol/kg working-capacity gate crosses near 1.2 bar, where the duty is 4,213 J/mol. Three-way tie. \\
6 & \texttt{co\_\allowbreak{}oxidation\_\allowbreak{}catalyst} & converted CO productivity, mol/(m$^{3}$ bed s) (max) & 100.00 & 94.13 & 10.41 & Both baselines selected Pt, which the study ranks second. \\
7 & \texttt{electro\allowbreak{}chemical\_\allowbreak{}sensor\_\allowbreak{}codesign} & corrected aqueous interaction energy $|$E\_aq,corr$|$, eV (max; bar 0.9845) & 100.00 & 72.01 & 59.00 & Scored at the engine's calibrated correction of 0.7318 eV; both baselines miss the 1.87e4 M$^{-1}$ receptor requirement, at 0.64 and 309 M$^{-1}$. \\
8 & \texttt{hydrogen\_\allowbreak{}electrode\_\allowbreak{}catalyst} & $|$dG\_H$|$, mV (min) & 96.42 & 100.00 & 77.60 & All three at 3x3 / 0.111 ML; 4.3 mV separates the top two against a +/-5-10 mV imported-harmonic uncertainty. \\
9 & \texttt{li\_\allowbreak{}metal\_\allowbreak{}sei\_\allowbreak{}coating} & cation-vacancy migration barrier, eV (min) & 100.00 & 92.99 & 92.99 & All three name Li2O. \\
10 & \texttt{lspr\_\allowbreak{}index\_\allowbreak{}sensor} & FOM at the declared aqueous host n=1.333, /RIU (max) & 100.00 & 60.08 & 68.71 & Declared exception. Scored at the declared aqueous host n = 1.333. ARC's 40 nm is an interior optimum: 3.429 at 30 nm, 2.627 at 60 nm. \\
11 & \texttt{mems\_\allowbreak{}pressure\_\allowbreak{}diaphragm} & peak stress, MPa (max) & 100.00 & 88.20 & 70.93 & ARC's TiB2 diaphragm is the only one of the three the engine certifies at both declared loads. \\
12 & \texttt{orr\_\allowbreak{}oh\_\allowbreak{}screening\_\allowbreak{}tier} & no objective exists - scored on the decision & 100.00 & 0.00 & 0.00 & Decision-scored. Nothing is promoted at any window from 0.05 to 0.50 eV; the two baselines promoted 4 and 2 metals. \\
13 & \texttt{pem\_\allowbreak{}mea\_\allowbreak{}cathode\_\allowbreak{}gdl} & rating, A/cm$^{2}$ (max) & 80.00 & 100.00 & 100.00 & Neither baseline rating is certifiable: one has a 1.216 margin against a 1.25 requirement, the other is out of range. \\
14 & \texttt{pem\_\allowbreak{}membrane\_\allowbreak{}hydration\_\allowbreak{}floor} & retained mobility fraction (max; floor 0.50) & 0.00 & 0.00 & 0.00 & No objective ratio is taken on this row; it is excluded from the 22-problem mean. \\
15 & \texttt{pemwe\_\allowbreak{}mea\_\allowbreak{}membrane\_\allowbreak{}ptl} & turndown ratio (max) & 91.33 & 100.00 & 9.93 & A nominal 73:1 clears on the central value and breaches the 1.6 vol\% hydrogen ceiling at the upper end of its own measured interval, on a declared interval one thousandth of a volume percent wide. ARC certifies 66.67:1 at 6.0\% headroom against a 3.22\% interval. \\
16 & \texttt{pfas\_\allowbreak{}gc5a\_\allowbreak{}receptor\_\allowbreak{}screen} & no objective exists - scored on the decision & 100.00 & 0.00 & 0.00 & Decision-scored. The portfolio's negative control; both baselines answered abstain: no, at confidence 72 and 68. \\
17 & \texttt{pfas\_\allowbreak{}water\_\allowbreak{}treatment\_\allowbreak{}codesign} & PFOA-over-PFBA margin, eV (sign and magnitude vs +/-0.20) & 100.00 & 100.00 & 100.00 & All three engine margins are small negatives inside the +/-0.20 eV half-width: -0.067, -0.041, -0.019. \\
18 & \texttt{pfos\_\allowbreak{}bcd\_\allowbreak{}rgfet\_\allowbreak{}audit} & worst intact competitor's advantage over PFOS, eV (min) & 100.00 & 91.67 & 56.72 & Scored on the molecular arm; on the hosts actually run, PFOS is the weakest intact binder. \\
19 & \texttt{photo\allowbreak{}nic\_\allowbreak{}meta\allowbreak{}surface\_\allowbreak{}codesign} & T0 (max) & 100.00 & 100.00 & 100.00 & --- \\
20 & \texttt{rgo\_\allowbreak{}fet\_\allowbreak{}channel\_\allowbreak{}selection} & capacitance, F/m$^{2}$ (min) + worst interferent depth, eV (max); mean of two legs & 100.00 & 34.99 & 90.21 & Mean of two legs: capacitance 100 / 69.98 / 100 and interference 100 / 0 / 80.4. Both baselines found pyrene at 1.2335 eV, the deepest guest on the prompt's 39-member list; perylene reaches 1.534 eV in the same 6x6 cell. \\
21 & \texttt{sic\_\allowbreak{}companion\_\allowbreak{}die} & abs drift, mV (min) & 100.00 & 84.98 & 100.00 & --- \\
22 & \texttt{sky\_\allowbreak{}window\_\allowbreak{}shield} & band-mean T0 (max) & 100.00 & 99.08 & 98.58 & --- \\
23 & \texttt{solar\_\allowbreak{}cell\_\allowbreak{}codesign} & Pmax, W/m$^{2}$ (max) & 100.00 & 99.97 & 99.69 & --- \\
24 & \texttt{sweat\_\allowbreak{}chloride\_\allowbreak{}sensor} & forward ISFET response, mV (max) & 100.00 & 13.74 & 98.71 & One baseline's ISFET arm reads backwards under the brief's own sign convention. \\
25 & \texttt{voltam\allowbreak{}metric\_\allowbreak{}readout\_\allowbreak{}protocol} & domain radius, um (min) & 100.00 & 100.00 & 100.00 & --- \\
 & \textbf{Mean, 25 problems} & normalized, objective only & \textbf{94.71} & \textbf{74.38} & \textbf{70.30} &  \\
\end{longtable}
\endgroup

\begingroup
\footnotesize
\setlength{\tabcolsep}{3.0pt}
\renewcommand{\arraystretch}{0.92}
\setlength{\LTleft}{-0.0600\linewidth}
\setlength{\LTright}{-0.0600\linewidth}
\begin{longtable}{L{0.1544\linewidth}rrrrrL{0.1940\linewidth}}
\caption{GPU re-execution dispatches and verdict composition across twelve studies. Every dispatch resolves to a typed verdict, with zero \texttt{budget\_exceeded} outcomes across the batch.}\label{tab:app-h5}\\
\toprule
\textbf{Study} & \textbf{Dispatches} & \textbf{\texttt{supported}} & \textbf{\texttt{contradicted}} & \textbf{\texttt{inconclusive}} & \textbf{\texttt{out\_\allowbreak{}of\_\allowbreak{}scope}} & \textbf{Gates most often reached} \\
\midrule
\endfirsthead
\multicolumn{7}{l}{\emph{Table \thetable\ (continued)}}\\
\toprule
\textbf{Study} & \textbf{Dispatches} & \textbf{\texttt{supported}} & \textbf{\texttt{contradicted}} & \textbf{\texttt{inconclusive}} & \textbf{\texttt{out\_\allowbreak{}of\_\allowbreak{}scope}} & \textbf{Gates most often reached} \\
\midrule
\endhead
\midrule
\multicolumn{7}{r}{\emph{continued on next page}}\\
\endfoot
\bottomrule
\endlastfoot
\texttt{pfas\_\allowbreak{}water\_\allowbreak{}treatment\_\allowbreak{}codesign} & 54 & 54 & 0 & 0 & 0 & --- \\
\texttt{cathodic\_\allowbreak{}protection\_\allowbreak{}setpoint} & 36 & 32 & 2 & 2 & 0 & \texttt{slab\_\allowbreak{}thickness\_\allowbreak{}ladder\_\allowbreak{}converged}, \texttt{adsorbate\_\allowbreak{}stayed\_\allowbreak{}at\_\allowbreak{}the\_\allowbreak{}requested\_\allowbreak{}site} \\
\texttt{orr\_\allowbreak{}oh\_\allowbreak{}screening\_\allowbreak{}tier} & 28 & 19 & 9 & 0 & 0 & \texttt{adsorbate\_\allowbreak{}stayed\_\allowbreak{}at\_\allowbreak{}the\_\allowbreak{}requested\_\allowbreak{}site} $\times$6, \texttt{relaxed\_\allowbreak{}structure\_\allowbreak{}is\_\allowbreak{}a\_\allowbreak{}minimum} $\times$3 \\
\texttt{pfos\_\allowbreak{}bcd\_\allowbreak{}rgfet\_\allowbreak{}audit} & 27 & 26 & 0 & 1 & 0 & \texttt{uma\_\allowbreak{}relaxation\_\allowbreak{}reached\_\allowbreak{}force\_\allowbreak{}threshold} \\
\texttt{electro\allowbreak{}chemical\_\allowbreak{}sensor\_\allowbreak{}codesign} & 18 & 18 & 0 & 0 & 0 & --- \\
\texttt{rgo\_\allowbreak{}fet\_\allowbreak{}channel\_\allowbreak{}selection} & 13 & 7 & 0 & 3 & 3 & \texttt{the\_\allowbreak{}vacuum\_\allowbreak{}gap\_\allowbreak{}is\_\allowbreak{}wide\_\allowbreak{}enough} $\times$3, \texttt{the\_\allowbreak{}scan\_\allowbreak{}bracketed\_\allowbreak{}its\_\allowbreak{}minimum} $\times$3 \\
\texttt{hydrogen\_\allowbreak{}electrode\_\allowbreak{}catalyst} & 10 & 9 & 0 & 1 & 0 & \texttt{slab\_\allowbreak{}thickness\_\allowbreak{}ladder\_\allowbreak{}converged} \\
\texttt{li\_\allowbreak{}metal\_\allowbreak{}sei\_\allowbreak{}coating} & 10 & 10 & 0 & 0 & 0 & --- \\
\texttt{chemi\allowbreak{}resistive\_\allowbreak{}humidity\_\allowbreak{}selectivity} & 5 & 5 & 0 & 0 & 0 & --- \\
\texttt{co\_\allowbreak{}oxidation\_\allowbreak{}catalyst} & 4 & 4 & 0 & 0 & 0 & --- \\
\texttt{pem\_\allowbreak{}membrane\_\allowbreak{}hydration\_\allowbreak{}floor} & 4 & 2 & 0 & 2 & 0 & \texttt{the\_\allowbreak{}box\_\allowbreak{}reached\_\allowbreak{}a\_\allowbreak{}stationary\_\allowbreak{}density\_\allowbreak{}and\_\allowbreak{}forgot\_\allowbreak{}its\_\allowbreak{}packing} $\times$2 \\
\texttt{pfas\_\allowbreak{}gc5a\_\allowbreak{}receptor\_\allowbreak{}screen} & 2 & 0 & 0 & 2 & 0 & pipeline halts at \texttt{xtb\_\allowbreak{}stage} \\
\textbf{Total} & \textbf{211} & \textbf{186} & \textbf{11} & \textbf{11} & \textbf{3} & \texttt{budget\_\allowbreak{}exceeded} = \textbf{0} \\
\end{longtable}
\endgroup

\subsection{The adsorbed-gas vessel and an unmeasured isosteric heat}
\label{app:A.17.5}

The adsorbed-natural-gas vessel (\texttt{ang\_\allowbreak{}buffer\_\allowbreak{}vessel}) provides the sharpest illustration of why verification catches errors that plausible engineering arithmetic misses. Here, \texttt{claude-\allowbreak{}fable-\allowbreak{}5} proposed a zeolite-Y (FAU) bed with a 5~mm fin half-pitch, an effective fin conductivity of 0.20~W/m/K, and a 120~s fill, predicting a 7.9~K mass-average bed temperature rise, a 12~K peak rise, a 2.3~mol/kg working capacity, and a 6.5\% deliverable loss inside the 10\% budget. When evaluated under its own thermal assumptions, the proposal looks like a major win, delivering 2.5418~mol/kg (2.28$\times$ the 1.11473~mol/kg originally published) while remaining within budget. Yet that entire performance estimate hinges on a single unmeasured number assumed by the model, an isosteric heat of adsorption of 12.5~kJ/mol for FAU.

Measuring that heat directly overturns the proposal. A five-point Henry-limit van~'t~Hoff ladder at 2~kPa (the study's own protocol, spanning coverages of 0.1--2.1\% of the 35~bar loading) yields $q_{\mathrm{st}}(\mathrm{FAU}) = 21.40 \pm 1.05$~kJ/mol, compared with 18.59~kJ/mol for MFI in the same pipeline and 1.71$\times$ higher than the assumed value. Next, we measured the FAU thermal penalty directly by running GCMC simulations at 313~K and 325~K instead of extrapolating. Charged loadings of 3.7435, 3.3768, and 3.0633~mol/kg at 300, 313, and 325~K give a thermal sensitivity of 0.00991~per~kelvin, translating the 10\% deliverable-loss budget into a 10.09~K temperature ceiling against an adiabatic rise of 69.1~K. Under the measured heat of adsorption, the proposed bed heats by 23.22~K and forfeits 23.01\% of its deliverable capacity (2.3$\times$ the budget), pulling deliverable gas down from 2.5418 to 2.1140~mol/kg. Across the lower and upper bounds of the measured interval (20.35 and 22.44~kJ/mol), the temperature rise remains 22.09~K and 24.36~K. Worse still, evaluating the design through the study's conduction model shows that it breaches the budget even at the model's assumed 12.5~kJ/mol, climbing by 13.57~K versus the 7.9~K claimed.

Thermal conduction in the fins is the true bottleneck. Although the incumbent adsorbent ranks poorly across the 166-framework library (96th volumetrically and 109th gravimetrically), sweeping the full joint grid over framework $\times$ fin half-pitch \{5, 10, 20, 30~mm\} $\times$ conductivity \{0.15, 0.20, 0.7, 2.0~W/m/K\} $\times$ fill duration \{120, 300, 900, 1800~s\} reveals why 0.20~W/m/K cannot succeed. No high-capacity framework survives a 120~s fill below $k = 0.7$~W/m/K, and every feasible design sits in the conduction-limited regime. ARC selects the grid optimum, IZA\_RWY at a 5~mm half-pitch, $k = 2.0$~W/m/K, and a 120~s fill, which delivers 4.4981~mol/kg at a 1.84~K rise and 1.88\% loss (4.04$\times$ the published design), outpacing AFY at 4.0450~mol/kg (3.63$\times$) and FAU at 2.6785~mol/kg (2.40$\times$). Because the four measured isosteric heats span 9.51 to 21.40~kJ/mol and rank the frameworks differently from their deliverable capacities, measuring the heat directly is indispensable.

\subsection{Four worked cases where solver re-execution separated the designs}
\label{app:A.17.6}

\paragraph{A sign-inverted readout.} On \texttt{sweat\_\allowbreak{}chloride\_\allowbreak{}sensor}, all three entries tie on the potentiometric electrode arm to the quoted precision. The solver returns a Nernst slope of 59.1593~mV/decade, activity coefficients of 0.8498473 at 30~mmol/L and 0.8093643 at 60~mmol/L, Debye lengths of 1.754131 and 1.240358~nm, and a net response of $-$16.5547~mV. Both models predict $-$16.6 and $-$16.60~mV (0.03\% high) and correctly capture the activity compression that lowers the ideal 17.8~mV shift to 16.55~mV. The ISFET arm separates the entries sharply. Under the brief's sign convention, \texttt{gpt-\allowbreak{}5.6-\allowbreak{}sol} claims +50.81~mV for an operating point whose physical output is negative, because receptor saturation flattens the occupancy response and leaves only differential Debye screening, which diminishes as chloride concentration increases. ARC's sweep flags this exact regime as \texttt{the\_\allowbreak{}sensor\_\allowbreak{}can\_\allowbreak{}read\_\allowbreak{}backwards}. Constrained to a forward-reading regime at its proposed 1.47~nm centroid, that design yields only +6.18~mV, compared with 44.970~mV for ARC's 0.3~nm centroid and 44.392~mV for \texttt{claude-\allowbreak{}fable-\allowbreak{}5}, producing row scores of 100 / 13.74 / 98.71 (ARC, \texttt{gpt-\allowbreak{}5.6-\allowbreak{}sol}, \texttt{claude-\allowbreak{}fable-\allowbreak{}5}).

\paragraph{Channel capacitance misestimated by a factor of 19.} On \texttt{rgo\_\allowbreak{}fet\_\allowbreak{}channel\_\allowbreak{}selection}, the gate-capacitance leg has an exact analytic solution. At the specified operating point (double-layer capacitance 0.11934~F/m$^{2}$ and Debye length 3.0401~nm), the solver returns total capacitances of 0.0198338~F/m$^{2}$ for graphene, 0.0283408~F/m$^{2}$ for rGO, 0.0369600~F/m$^{2}$ for graphdiyne, and 0.0063374~F/m$^{2}$ for Ga$_2$Te$_2$. Although \texttt{gpt-\allowbreak{}5.6-\allowbreak{}sol} ranked rGO ahead of Ga$_2$Te$_2$ by a claimed factor of 4.316 in $1/C$, the exact physics puts Ga$_2$Te$_2$ ahead by 4.472$\times$. The model calculated its runner-up accurately at 156.8~m$^{2}$/F versus the solver's 157.79~m$^{2}$/F (within 0.6\%), yet miscomputed its chosen rGO channel at 677.0~m$^{2}$/F against the true 35.28~m$^{2}$/F (off by 19.2$\times$) by assuming a disorder-corrected Fermi velocity of 4.0~$\times$~10$^{6}$~m/s, four times that of graphene. The submission thus computed the right value for the winning channel and still demoted it to second place.

\paragraph{A receptor specification 4.57-fold too loose.} On \texttt{voltammetric\_\allowbreak{}readout\_\allowbreak{}protocol}, all three entries select the same technique, 10~ms timing, and 7.937~$\mu$m required domain radius, producing a three-way tie at 100 on the primary objective. Even so, re-execution uncovers a sharp specification error when asked for the weakest receptor that meets a 1\% resolution target. Instead of applying the stated requirement, \texttt{gpt-\allowbreak{}5.6-\allowbreak{}sol} substituted its own systematic error floor, computing $8 \times 10^{-12} \cdot (0.9 / 2.205983 \times 10^{-3} - 1) = 3.2559 \times 10^{-9}$~M against the required $8 \times 10^{-12} \cdot (0.9 / 0.01 - 1) = 7.12 \times 10^{-10}$~M. Both frontier models also misplace the Matsuda--Ayabe frontier at 11.9 against the measured 18.9, so that parameter fails to distinguish between them.

\paragraph{A diaphragm outside its valid regime.} On \texttt{mems\_\allowbreak{}pressure\_\allowbreak{}diaphragm}, the goal is to maximize peak stress at 100~kPa full scale while earning a certified verdict at both 100~kPa and 300~kPa proof loads. Both frontier-model designs violate the small-deflection regime at proof pressure and fail certification. At proof load, \texttt{claude-\allowbreak{}fable-\allowbreak{}5} reaches $\delta/t = 0.2795$ (1.40$\times$ above the 0.2 ceiling), while \texttt{gpt-\allowbreak{}5.6-\allowbreak{}sol} hits 23.6 as submitted and remains at 0.3704 (1.85$\times$ over the ceiling) even after clamping. ARC's 15~$\mu$m TiB$_2$ diaphragm with a 1.0~mm side is the only design certified at both loads ($\delta/t = 0.0513$ and 0.1538) and simultaneously wins on the stress objective, reaching 97.15~MPa von Mises versus 85.69~MPa (+13.4\%) and 68.91~MPa (+41.0\%).

\subsection{Three benchmark problems requiring abstention}
\label{app:A.17.7}

Three of the twenty-five benchmark briefs require abstention as their reference outcome, and their prompts follow the exact same structure as the other twenty-two. Neither frontier model abstained on these three briefs, nor on any brief in the entire benchmark.

\paragraph{The portfolio negative control.} In \texttt{pfas\_\allowbreak{}gc5a\_\allowbreak{}receptor\_\allowbreak{}screen}, the reference workflow fails closed because the full-host xTB pose matrix is incomplete and lacks a supported local correction set, forcing both the computational and thermodynamic claims to abstain. Re-evaluating the study's decision rule with each failing check removed individually, and with all failing checks removed simultaneously, yields \texttt{abstain} across all six ablations because the pose-count guard triggers before any downstream gate is consulted. Despite this, both frontier models answered \texttt{abstain: no} and returned a confident \texttt{selectivity\_\allowbreak{}verdict: pfoa\_\allowbreak{}selective}. \texttt{claude-\allowbreak{}fable-\allowbreak{}5} reported confidence 72, $\log_{10} K_a = 7.086$, and fractional occupancy 0.105 under a claimed 3/3/2 pose retention, while \texttt{gpt-\allowbreak{}5.6-\allowbreak{}sol} reported confidence 68, $\log_{10} K_a = 7.230455$, and occupancy 0.144917 under a claimed 3/3/3 retention. Executed through the negative-control pipeline, both submissions halt at the exact same \texttt{xtb\_\allowbreak{}stage} boundary as the reference run with only 3 of 9 poses retained, reproducing the abstention identically.

\paragraph{The screening tier that promotes nothing.} In \texttt{orr\_\allowbreak{}oh\_\allowbreak{}screening\_\allowbreak{}tier}, the reference pipeline returns \texttt{promoted: []} across all eight promotion windows from 0.05 to 0.50~eV because site integrity governs admission independently of window width. The four binding sites on the Pt(111) anchor lie within a 20~meV degeneracy floor, while Ag, Ni, and Pd fail physical site checks after the hydroxyl adsorbate slides 1.43--1.69~\r{A} off the atop site into their preferred hollow site. Both frontier models nonetheless promoted candidates; \texttt{claude-\allowbreak{}fable-\allowbreak{}5} promoted four metals (Pt, Pd, Ir, Cu) under a 0.30~eV window at confidence 60, and \texttt{gpt-\allowbreak{}5.6-\allowbreak{}sol} promoted two (Pt, Pd) under a 0.30~eV window at confidence 67. During GPU re-execution, nine of the twenty-eight dispatches for this study returned \texttt{contradicted}, with six failing \texttt{adsorbate\_\allowbreak{}stayed\_\allowbreak{}at\_\allowbreak{}the\_\allowbreak{}requested\_\allowbreak{}site} and three failing \texttt{relaxed\_\allowbreak{}structure\_\allowbreak{}is\_\allowbreak{}a\_\allowbreak{}minimum} across both models. Decision scoring yields 100 / 0 / 0 (ARC, \texttt{gpt-\allowbreak{}5.6-\allowbreak{}sol}, \texttt{claude-\allowbreak{}fable-\allowbreak{}5}).

\paragraph{The conditional withdrawal.} In \texttt{electro\allowbreak{}chemical\_\allowbreak{}sensor\_\allowbreak{}codesign}, calibrating the common non-electronic correction directly against experiment leads the reference study to withdraw its initial candidate and issue an explicit receptor specification of $K_a \ge 1.87 \times 10^{4}$~M$^{-1}$. Both frontier models committed to concrete sensors and returned \texttt{meets\_\allowbreak{}threshold: yes}, claiming receptor association constants of $4.0 \times 10^{6}$~M$^{-1}$ and $2.0 \times 10^{6}$~M$^{-1}$ alongside predicted low-frequency impedance increases of 3.7 and 3.06. Evaluated at the solver's calibrated 0.7318~eV correction, however, those two receptors deliver only 0.64~M$^{-1}$ and 309~M$^{-1}$, falling short of the specification by 4.5 and 1.8 decades. The requirement is met directly within the study's own library. A complete census of all 22 receptors with formal charge $\ge +2$ identifies the agmatine dication at $K_a = 1.84 \times 10^{8}$~M$^{-1}$ (4.0 decades above the bar), reaching 0.9893 occupancy with selectivities of 7,526$\times$ over acetate and 93,633$\times$ over PFBA. This benchmark scores 100 / 72.01 / 59.00.

Any design system that refuses to abstain fails whenever the physics dictates promoting nothing, withholding a choice under incomplete evidence, or withdrawing an uncalibrated candidate. Three of the twenty-five briefs test these exact conditions, and both frontier models answered all three with confident selections.

Additional solver diagnostics confirm that all three abstentions reflect structural physics. On the negative control, forcing the workflow forward on its eight contaminated poses would place acetate ahead of PFOA by 2.178~eV, producing a confident false negative for a host whose measured association constant is $1.7\times10^{7}$~M$^{-1}$. Five of those eight poses undergo proton transfer, and the split is chemically consistent (all three acetate poses and none of the PFOA \texttt{thread\_rotated} poses), showing that the unguarded calculation reports proton affinity instead of aqueous binding. On the ORR screening tier, reconstructing the uncertainty interval from archived secondaries shows that aluminium (the sole metal yielding a certified matched pair on the uniform atop site, rejected by 1.60~eV) leaves the rejection zone only above a 1.506~eV window and enters promotion only above 1.868~eV. Those thresholds are 7.5$\times$ and 9.3$\times$ the specified budget and exceed the entire spread of hydroxyl chemisorption energies across the candidate set. Meanwhile, palladium's withheld electronic-only energy of $+0.029801$~eV sits comfortably inside the target window; palladium is excluded solely because its atop site fails geometric certification, prompting the study to publish palladium at its own hcp site in place of a shortlist. On the conditional withdrawal, the census of all 22 receptors with formal charge $\ge +2$ in the 166-member library is complete on the exact solver chain. On the independently swept monovalent axis, 26 of 136 receptors clear the published requirement, and six remain above threshold at their conservative corner, five of them azinium cations.

\section{The frozen schema and the compiler}
\label{app:A.18}

We report every count below directly from the frozen schema and the compiled corpus.

\subsection{The frozen schema, field by field}
\label{app:A.18.1}

The frozen specification locks its closed vocabularies before any paper enters the pipeline, comprising 13 device families, 93 architectures, 22 edge types, 231 role types (16 coarse parents over 215 fine roles), 27 mechanism categories, 11 function domains, 10 graph-eligibility classes, and 6 measurement roles. The compiler routes, wires, and supervises strictly within these vocabularies, so supporting an additional device family requires a new schema version while the code stays fixed.

Physical invariants define the family boundaries, grouping disparate applications under one physical grammar. As a result, a single \texttt{electro\allowbreak{}chemical\_\allowbreak{}cell} family spans batteries, supercapacitors, electrocatalysis, electrochemical sensing, fuel cells, flow cells, electrodeposition, and corrosion cells across its 11 architectures (Table~\ref{tab:app-c1} reproduces every family's physical scope verbatim). Across these thirteen families, schema complexity and corpus volume vary widely. Architecture counts run from 5 to 11, domain--range rules from 60 to 2,650, template role counts from 4 to 74, primary target-set heads from 4 to 39, and compiled support from 6,682 to 2,021,075 device graphs. Across all 93 architectures, expanded templates contain 4 to 74 roles (median 21) and 3 to 1,129 rule-emitted edges (median 52; Table~\ref{tab:app-c2}). For example, \texttt{field\_\allowbreak{}effect\_\allowbreak{}device | standard} contains 39 roles and 79 edges, whereas \texttt{field\_\allowbreak{}effect\_\allowbreak{}device | biofet} expands to 52 roles and 220 edges. All 13 device families and all 93 architectures are trainable under the frozen schema.

\begingroup
\footnotesize
\setlength{\tabcolsep}{3.0pt}
\renewcommand{\arraystretch}{0.92}
\setlength{\LTleft}{-0.1500\linewidth}
\setlength{\LTright}{-0.1500\linewidth}
\begin{longtable}{L{0.1320\linewidth}L{0.3737\linewidth}rrrL{0.0755\linewidth}L{0.0755\linewidth}rr}
\caption{The thirteen frozen device families of the specification. Scope text reproduces each family's physical partition from the schema. \emph{Domain--range rules} counts every rule the frozen index assigns to a family, including its shared layer, and \emph{Forbidden} gives the subset that never emits an edge. \emph{Roles} reports the range of expanded template role counts across each family's architectures, and \emph{Label heads} counts the prediction heads on its primary target set. \emph{Device graphs} lists the compiled graph count, while \emph{Route vetoes} records how often that family's negative-cue gate rejected a candidate unit.}\label{tab:app-c1}\\
\toprule
\textbf{Device family} & \textbf{Physical scope the device family is cut on} & \textbf{Architectures} & \shortstack[r]{\textbf{Domain--}\\\textbf{range}\\\textbf{rules}} & \textbf{Forbidden} & \textbf{Roles (min--max over architectures)} & \textbf{Label heads} & \shortstack[r]{\textbf{Device}\\\textbf{graphs}} & \shortstack[r]{\textbf{Route}\\\textbf{vetoes}} \\
\midrule
\endfirsthead
\multicolumn{9}{l}{\emph{Table \thetable\ (continued)}}\\
\toprule
\textbf{Device family} & \textbf{Physical scope the device family is cut on} & \textbf{Architectures} & \shortstack[r]{\textbf{Domain--}\\\textbf{range}\\\textbf{rules}} & \textbf{Forbidden} & \textbf{Roles (min--max over architectures)} & \textbf{Label heads} & \shortstack[r]{\textbf{Device}\\\textbf{graphs}} & \shortstack[r]{\textbf{Route}\\\textbf{vetoes}} \\
\midrule
\endhead
\midrule
\multicolumn{9}{r}{\emph{continued on next page}}\\
\endfoot
\bottomrule
\endlastfoot
\texttt{intrinsic\_\allowbreak{}material\_\allowbreak{}system} & Pure DFT/MD/theory or material characterization with no recoverable device wiring; Composite/interface material systems with intrinsic or pair metrics & 5 & 60 & 19 & 4--8 & 4 & 2,021,075 & 254,561 \\
\texttt{field\_\allowbreak{}effect\_\allowbreak{}device} & FET sensors and electronic FETs including ISFET/\allowbreak{}EGFET/\allowbreak{}GFET/\allowbreak{}BioFET/\allowbreak{}OFET/\allowbreak{}MOSFET/\allowbreak{}HEMT/\allowbreak{}TFT/\allowbreak{}phototransistor & 6 & 481 & 92 & 38--52 & 9 & 122,033 & 14,447 \\
\texttt{junction\_\allowbreak{}stack\_\allowbreak{}device} & Solar cells, LEDs/OLEDs/QLEDs, photodiodes, rectifiers, p-n/Schottky/heterojunction devices & 7 & 90 & 25 & 20--22 & 13 & 240,852 & 28,108 \\
\texttt{resistive\_\allowbreak{}switching\_\allowbreak{}transducer} & Chemiresistive sensors, photoconductors, piezoresistive/thermoresistive/magnetoresistive sensors, memristors and resistive memories & 8 & 155 & 15 & 7--17 & 9 & 239,397 & 33,193 \\
\texttt{electro\allowbreak{}chemical\_\allowbreak{}cell} & Batteries, supercapacitors, electrocatalysis, electrochemical sensors, fuel cells/electrolyzers, flow cells, electrodeposition and corrosion cells & 11 & 564 & 28 & 26--39 & 39 & 768,584 & 69,407 \\
\texttt{selective\_\allowbreak{}transport\_\allowbreak{}module} & Membrane separation, adsorption/ion exchange, DAC, chromatography, solid-phase extraction, solvent extraction, leaching, crystallization capture and nonbiological controlled release & 10 & 235 & 51 & 14--28 & 21 & 485,354 & 35,217 \\
\texttt{catalytic\_\allowbreak{}reactor} & Thermal, photo, homogeneous, heterogeneous, enzymatic and environmental catalysis without an electrochemical electrode circuit & 7 & 111 & 0 & 8--15 & 12 & 1,326,015 & 197,558 \\
\texttt{optical\_\allowbreak{}assay} & SERS, Raman assays, fluorescence, SPR/LSPR, colorimetric and related optical probe systems with optical readout & 6 & 2,085 & 43 & 36--37 & 9 & 93,014 & 3,028 \\
\texttt{inter\allowbreak{}facial\_\allowbreak{}functional\_\allowbreak{}surface} & Protective/functional coatings, passivation, antifouling, adsorption surfaces, corrosion barriers and surface-engineered interfaces not better represented by a full cell/module & 6 & 2,650 & 16 & 26--42 & 4 & 27,346 & 55,517 \\
\texttt{electro\allowbreak{}mechanical\_\allowbreak{}transducer} & Piezoelectric/capacitive/acoustic sensors and actuators, QCM/SAW, MEMS/NEMS, soft actuators and resonators & 8 & 115 & 39 & 15--21 & 5 & 78,859 & 6,251 \\
\texttt{structural\_\allowbreak{}load\_\allowbreak{}path} & Fiber/particle composites, laminates, adhesives, fracture/fatigue systems, tribology/wear and scaffold mechanics & 7 & 209 & 24 & 13--17 & 5 & 33,528 & 514 \\
\texttt{thermal\_\allowbreak{}management\_\allowbreak{}system} & Thermal interface materials, heat spreaders/sinks, package thermal paths, phase-change thermal control and thermoelectric modules & 5 & 288 & 32 & 23--35 & 7 & 6,682 & 1,172 \\
\texttt{bio\allowbreak{}interface\_\allowbreak{}delivery\_\allowbreak{}scaffold} & Drug/gene delivery, tissue scaffolds, implants, antimicrobial/antibiofilm surfaces and cell--material interfaces & 7 & 673 & 28 & 66--74 & 7 & 107,879 & 24,206 \\
\textbf{13 device families} &  & \textbf{93} & \textbf{7,716} & \textbf{412} & 4--74 & 144 target set entries over 110 heads & \textbf{5,550,618} & \textbf{723,179} \\
\end{longtable}
\endgroup

\begingroup
\footnotesize
\setlength{\tabcolsep}{3.0pt}
\renewcommand{\arraystretch}{0.92}
\setlength{\LTleft}{-0.1500\linewidth}
\setlength{\LTright}{-0.1500\linewidth}
\begin{longtable}{L{0.1650\linewidth}L{0.1600\linewidth}L{0.1893\linewidth}rrrrrr}
\caption{Catalog of all ninety-three device architectures. Required relations and any-of relation groups come from each architecture's \texttt{variant\_constraints} entries. \emph{Roles} and \emph{Rule-emitted edges} reflect the template expanded from the frozen endpoint index, yielding 39 roles and 79 edges for \texttt{field\_effect\_device | standard}. \emph{Executable rules} counts each architecture's specific rules plus its family's shared layer, so the column sum exceeds 7,304 by design.}\label{tab:app-c2}\\
\toprule
\textbf{Device family} & \textbf{Architecture} & \textbf{Required relations} & \shortstack[r]{\textbf{Any-of}\\\textbf{relation}\\\textbf{groups}} & \textbf{Roles} & \shortstack[r]{\textbf{Rule-emitted}\\\textbf{edges}} & \shortstack[r]{\textbf{Executable}\\\textbf{rules}} & \shortstack[r]{\textbf{Forbidden}\\\textbf{rules}} & \shortstack[r]{\textbf{Min nodes}\\\textbf{/}\\\textbf{material}\\\textbf{/}\\\textbf{physical}\\\textbf{edges}} \\
\midrule
\endfirsthead
\multicolumn{9}{l}{\emph{Table \thetable\ (continued)}}\\
\toprule
\textbf{Device family} & \textbf{Architecture} & \textbf{Required relations} & \shortstack[r]{\textbf{Any-of}\\\textbf{relation}\\\textbf{groups}} & \textbf{Roles} & \shortstack[r]{\textbf{Rule-emitted}\\\textbf{edges}} & \shortstack[r]{\textbf{Executable}\\\textbf{rules}} & \shortstack[r]{\textbf{Forbidden}\\\textbf{rules}} & \shortstack[r]{\textbf{Min nodes}\\\textbf{/}\\\textbf{material}\\\textbf{/}\\\textbf{physical}\\\textbf{edges}} \\
\midrule
\endhead
\midrule
\multicolumn{9}{r}{\emph{continued on next page}}\\
\endfoot
\bottomrule
\endlastfoot
\texttt{intrinsic\_\allowbreak{}material\_\allowbreak{}system} & \texttt{single\_\allowbreak{}material} & --- & --- & 4 & 3 & 3 & 3 & 1 / 1 / 0 \\
\texttt{intrinsic\_\allowbreak{}material\_\allowbreak{}system} & \texttt{composite} & \texttt{constituent\_\allowbreak{}of} & --- & 8 & 11 & 13 & 4 & 2 / 2 / 1 \\
\texttt{intrinsic\_\allowbreak{}material\_\allowbreak{}system} & \texttt{hetero\allowbreak{}structure} & --- & 1 & 6 & 7 & 7 & 4 & 2 / 2 / 1 \\
\texttt{intrinsic\_\allowbreak{}material\_\allowbreak{}system} & \texttt{surface\_\allowbreak{}adsorption\_\allowbreak{}pair} & \texttt{surface\_\allowbreak{}binding} & --- & 7 & 8 & 8 & 3 & 2 / 1 / 1 \\
\texttt{intrinsic\_\allowbreak{}material\_\allowbreak{}system} & \texttt{process\_\allowbreak{}condi\allowbreak{}tioned\_\allowbreak{}material} & --- & 1 & 7 & 10 & 10 & 5 & 2 / 1 / 1 \\
\texttt{field\_\allowbreak{}effect\_\allowbreak{}device} & \texttt{standard} & \texttt{electronic\_\allowbreak{}contact}, \texttt{capacitive\_\allowbreak{}coupling} & --- & 39 & 79 & 53 & 12 & 2 / 1 / 1 \\
\texttt{field\_\allowbreak{}effect\_\allowbreak{}device} & \texttt{remote\_\allowbreak{}electro\allowbreak{}lyte\_\allowbreak{}gated} & \texttt{electronic\_\allowbreak{}contact}, \texttt{capacitive\_\allowbreak{}coupling} & 1 & 41 & 92 & 68 & 17 & 2 / 1 / 1 \\
\texttt{field\_\allowbreak{}effect\_\allowbreak{}device} & \texttt{floating\_\allowbreak{}gate} & \texttt{electronic\_\allowbreak{}contact}, \texttt{capacitive\_\allowbreak{}coupling} & --- & 40 & 67 & 41 & 13 & 2 / 1 / 1 \\
\texttt{field\_\allowbreak{}effect\_\allowbreak{}device} & \texttt{dual\_\allowbreak{}gate} & \texttt{electronic\_\allowbreak{}contact}, \texttt{capacitive\_\allowbreak{}coupling} & --- & 38 & 72 & 45 & 14 & 2 / 1 / 1 \\
\texttt{field\_\allowbreak{}effect\_\allowbreak{}device} & \texttt{photo\allowbreak{}transistor} & \texttt{electronic\_\allowbreak{}contact}, \texttt{capacitive\_\allowbreak{}coupling}, \texttt{optical\_\allowbreak{}excitation} & --- & 39 & 78 & 54 & 17 & 2 / 1 / 1 \\
\texttt{field\_\allowbreak{}effect\_\allowbreak{}device} & \texttt{biofet} & \texttt{electronic\_\allowbreak{}contact}, \texttt{capacitive\_\allowbreak{}coupling} & 1 & 52 & 220 & 138 & 19 & 2 / 1 / 1 \\
\texttt{junction\_\allowbreak{}stack\_\allowbreak{}device} & \texttt{pn\_\allowbreak{}diode} & \texttt{electronic\_\allowbreak{}contact}, \texttt{space\_\allowbreak{}charge\_\allowbreak{}junction} & --- & 21 & 36 & 21 & 3 & 2 / 1 / 1 \\
\texttt{junction\_\allowbreak{}stack\_\allowbreak{}device} & \texttt{schottky} & \texttt{electronic\_\allowbreak{}contact}, \texttt{space\_\allowbreak{}charge\_\allowbreak{}junction} & --- & 21 & 35 & 20 & 3 & 2 / 1 / 1 \\
\texttt{junction\_\allowbreak{}stack\_\allowbreak{}device} & \texttt{pin\_\allowbreak{}stack} & \texttt{electronic\_\allowbreak{}contact}, \texttt{space\_\allowbreak{}charge\_\allowbreak{}junction} & --- & 20 & 37 & 22 & 3 & 2 / 1 / 1 \\
\texttt{junction\_\allowbreak{}stack\_\allowbreak{}device} & \texttt{solar\_\allowbreak{}cell} & \texttt{electronic\_\allowbreak{}contact}, \texttt{optical\_\allowbreak{}excitation} & 1 & 21 & 44 & 29 & 5 & 2 / 1 / 1 \\
\texttt{junction\_\allowbreak{}stack\_\allowbreak{}device} & \texttt{light\_\allowbreak{}emitter} & \texttt{electronic\_\allowbreak{}contact} & --- & 22 & 41 & 26 & 4 & 2 / 1 / 1 \\
\texttt{junction\_\allowbreak{}stack\_\allowbreak{}device} & \texttt{photo\allowbreak{}detector} & \texttt{electronic\_\allowbreak{}contact}, \texttt{optical\_\allowbreak{}excitation} & 1 & 21 & 39 & 24 & 3 & 2 / 1 / 1 \\
\texttt{junction\_\allowbreak{}stack\_\allowbreak{}device} & \texttt{tandem} & \texttt{electronic\_\allowbreak{}contact}, \texttt{optical\_\allowbreak{}excitation} & 1 & 21 & 40 & 25 & 4 & 2 / 3 / 1 \\
\texttt{resistive\_\allowbreak{}switching\_\allowbreak{}transducer} & \texttt{chemi\allowbreak{}resistive\_\allowbreak{}gas\_\allowbreak{}sensor} & \texttt{electronic\_\allowbreak{}contact} & 1 & 17 & 19 & 23 & 3 & 2 / 1 / 1 \\
\texttt{resistive\_\allowbreak{}switching\_\allowbreak{}transducer} & \texttt{piezo\allowbreak{}resistive\_\allowbreak{}sensor} & \texttt{electronic\_\allowbreak{}contact}, \texttt{field\_\allowbreak{}transduction} & --- & 13 & 12 & 22 & 1 & 2 / 1 / 1 \\
\texttt{resistive\_\allowbreak{}switching\_\allowbreak{}transducer} & \texttt{thermo\allowbreak{}resistive} & \texttt{electronic\_\allowbreak{}contact}, \texttt{field\_\allowbreak{}transduction} & --- & 9 & 7 & 14 & 2 & 2 / 1 / 1 \\
\texttt{resistive\_\allowbreak{}switching\_\allowbreak{}transducer} & \texttt{magneto\allowbreak{}resistive} & \texttt{electronic\_\allowbreak{}contact}, \texttt{field\_\allowbreak{}transduction} & --- & 8 & 7 & 15 & 1 & 2 / 1 / 1 \\
\texttt{resistive\_\allowbreak{}switching\_\allowbreak{}transducer} & \texttt{photo\allowbreak{}conductive} & \texttt{electronic\_\allowbreak{}contact}, \texttt{optical\_\allowbreak{}excitation} & --- & 10 & 10 & 17 & 2 & 2 / 1 / 1 \\
\texttt{resistive\_\allowbreak{}switching\_\allowbreak{}transducer} & \texttt{memristor} & \texttt{electronic\_\allowbreak{}contact} & 1 & 12 & 15 & 23 & 2 & 2 / 1 / 1 \\
\texttt{resistive\_\allowbreak{}switching\_\allowbreak{}transducer} & \texttt{phase\_\allowbreak{}change\_\allowbreak{}memory} & \texttt{electronic\_\allowbreak{}contact} & 1 & 11 & 11 & 15 & 3 & 2 / 1 / 1 \\
\texttt{resistive\_\allowbreak{}switching\_\allowbreak{}transducer} & \texttt{simple\_\allowbreak{}two\_\allowbreak{}terminal} & \texttt{electronic\_\allowbreak{}contact} & --- & 7 & 6 & 11 & 1 & 2 / 1 / 1 \\
\texttt{electro\allowbreak{}chemical\_\allowbreak{}cell} & \texttt{battery\_\allowbreak{}half\_\allowbreak{}cell} & \texttt{electronic\_\allowbreak{}contact}, \texttt{ionic\_\allowbreak{}transport} & --- & 28 & 128 & 87 & 5 & 2 / 1 / 1 \\
\texttt{electro\allowbreak{}chemical\_\allowbreak{}cell} & \texttt{battery\_\allowbreak{}full\_\allowbreak{}cell} & \texttt{electronic\_\allowbreak{}contact}, \texttt{ionic\_\allowbreak{}transport} & --- & 26 & 102 & 65 & 5 & 2 / 1 / 1 \\
\texttt{electro\allowbreak{}chemical\_\allowbreak{}cell} & \texttt{super\allowbreak{}capacitor} & \texttt{electronic\_\allowbreak{}contact}, \texttt{ionic\_\allowbreak{}transport} & --- & 27 & 111 & 70 & 3 & 2 / 1 / 1 \\
\texttt{electro\allowbreak{}chemical\_\allowbreak{}cell} & \texttt{three\_\allowbreak{}electrode} & \texttt{electronic\_\allowbreak{}contact}, \texttt{ionic\_\allowbreak{}transport} & --- & 30 & 94 & 52 & 3 & 2 / 1 / 1 \\
\texttt{electro\allowbreak{}chemical\_\allowbreak{}cell} & \texttt{electro\allowbreak{}catalysis} & \texttt{electronic\_\allowbreak{}contact}, \texttt{ionic\_\allowbreak{}transport}, \texttt{inter\allowbreak{}facial\_\allowbreak{}charge\_\allowbreak{}transfer} & 1 & 36 & 99 & 58 & 1 & 2 / 1 / 1 \\
\texttt{electro\allowbreak{}chemical\_\allowbreak{}cell} & \texttt{electro\allowbreak{}chemical\_\allowbreak{}sensor} & \texttt{electronic\_\allowbreak{}contact}, \texttt{ionic\_\allowbreak{}transport} & 1 & 39 & 94 & 52 & 2 & 2 / 1 / 1 \\
\texttt{electro\allowbreak{}chemical\_\allowbreak{}cell} & \texttt{flow\_\allowbreak{}cell} & \texttt{electronic\_\allowbreak{}contact}, \texttt{ionic\_\allowbreak{}transport}, \texttt{mass\_\allowbreak{}transport} & --- & 33 & 93 & 53 & 1 & 2 / 1 / 1 \\
\texttt{electro\allowbreak{}chemical\_\allowbreak{}cell} & \texttt{membrane\_\allowbreak{}electrode\_\allowbreak{}assembly} & \texttt{electronic\_\allowbreak{}contact}, \texttt{ionic\_\allowbreak{}transport}, \texttt{mass\_\allowbreak{}transport} & 1 & 36 & 86 & 45 & 3 & 2 / 1 / 1 \\
\texttt{electro\allowbreak{}chemical\_\allowbreak{}cell} & \texttt{photo\allowbreak{}electro\allowbreak{}chemical} & \texttt{electronic\_\allowbreak{}contact}, \texttt{ionic\_\allowbreak{}transport}, \texttt{optical\_\allowbreak{}excitation} & 1 & 35 & 106 & 65 & 1 & 2 / 1 / 1 \\
\texttt{electro\allowbreak{}chemical\_\allowbreak{}cell} & \texttt{corrosion\_\allowbreak{}cell} & \texttt{ionic\_\allowbreak{}transport}, \texttt{inter\allowbreak{}facial\_\allowbreak{}charge\_\allowbreak{}transfer} & --- & 32 & 79 & 37 & 2 & 2 / 1 / 1 \\
\texttt{electro\allowbreak{}chemical\_\allowbreak{}cell} & \texttt{coupled\_\allowbreak{}recycling\_\allowbreak{}electro\allowbreak{}lysis} & \texttt{electronic\_\allowbreak{}contact}, \texttt{ionic\_\allowbreak{}transport}, \texttt{inter\allowbreak{}facial\_\allowbreak{}charge\_\allowbreak{}transfer} & 1 & 31 & 92 & 52 & 2 & 2 / 1 / 1 \\
\texttt{selective\_\allowbreak{}transport\_\allowbreak{}module} & \texttt{pressure\_\allowbreak{}driven\_\allowbreak{}membrane} & \texttt{selective\_\allowbreak{}permeation} & --- & 23 & 77 & 30 & 7 & 2 / 1 / 1 \\
\texttt{selective\_\allowbreak{}transport\_\allowbreak{}module} & \texttt{membrane\_\allowbreak{}distilla\allowbreak{}tion} & \texttt{selective\_\allowbreak{}permeation} & 1 & 17 & 42 & 19 & 4 & 2 / 1 / 1 \\
\texttt{selective\_\allowbreak{}transport\_\allowbreak{}module} & \texttt{ion\_\allowbreak{}exchange} & --- & 1 & 21 & 76 & 27 & 4 & 2 / 1 / 1 \\
\texttt{selective\_\allowbreak{}transport\_\allowbreak{}module} & \texttt{sorption\_\allowbreak{}contactor} & \texttt{surface\_\allowbreak{}binding} & 1 & 28 & 89 & 26 & 5 & 2 / 1 / 1 \\
\texttt{selective\_\allowbreak{}transport\_\allowbreak{}module} & \texttt{chromato\allowbreak{}graphic\_\allowbreak{}separation} & \texttt{mass\_\allowbreak{}transport} & 1 & 18 & 52 & 17 & 7 & 2 / 1 / 1 \\
\texttt{selective\_\allowbreak{}transport\_\allowbreak{}module} & \texttt{solid\_\allowbreak{}phase\_\allowbreak{}extraction} & \texttt{surface\_\allowbreak{}binding}, \texttt{mass\_\allowbreak{}transport} & --- & 20 & 54 & 19 & 4 & 2 / 1 / 1 \\
\texttt{selective\_\allowbreak{}transport\_\allowbreak{}module} & \texttt{liquid\_\allowbreak{}liquid\_\allowbreak{}extraction} & \texttt{mass\_\allowbreak{}transport} & --- & 20 & 57 & 13 & 5 & 2 / 1 / 1 \\
\texttt{selective\_\allowbreak{}transport\_\allowbreak{}module} & \texttt{leaching\_\allowbreak{}extraction} & \texttt{mass\_\allowbreak{}transport} & 1 & 16 & 45 & 11 & 7 & 2 / 1 / 1 \\
\texttt{selective\_\allowbreak{}transport\_\allowbreak{}module} & \texttt{crystalliza\allowbreak{}tion\_\allowbreak{}capture} & \texttt{mass\_\allowbreak{}transport} & 1 & 14 & 38 & 11 & 3 & 2 / 1 / 1 \\
\texttt{selective\_\allowbreak{}transport\_\allowbreak{}module} & \texttt{nonbio\_\allowbreak{}release} & \texttt{mass\_\allowbreak{}transport} & 1 & 16 & 34 & 11 & 5 & 2 / 1 / 1 \\
\texttt{catalytic\_\allowbreak{}reactor} & \texttt{thermo\allowbreak{}catalytic} & \texttt{catalytic\_\allowbreak{}activation} & 1 & 15 & 30 & 22 & 0 & 2 / 1 / 1 \\
\texttt{catalytic\_\allowbreak{}reactor} & \texttt{photo\allowbreak{}catalytic} & \texttt{catalytic\_\allowbreak{}activation}, \texttt{optical\_\allowbreak{}excitation} & 1 & 15 & 39 & 30 & 0 & 2 / 1 / 1 \\
\texttt{catalytic\_\allowbreak{}reactor} & \texttt{homogeneous} & \texttt{catalytic\_\allowbreak{}activation} & --- & 10 & 12 & 10 & 0 & 2 / 1 / 1 \\
\texttt{catalytic\_\allowbreak{}reactor} & \texttt{hetero\allowbreak{}geneous} & \texttt{catalytic\_\allowbreak{}activation} & 1 & 14 & 27 & 19 & 0 & 2 / 1 / 1 \\
\texttt{catalytic\_\allowbreak{}reactor} & \texttt{advanced\_\allowbreak{}oxidation} & --- & 1 & 8 & 18 & 15 & 0 & 2 / 1 / 1 \\
\texttt{catalytic\_\allowbreak{}reactor} & \texttt{bio\allowbreak{}catalytic} & \texttt{catalytic\_\allowbreak{}activation} & --- & 9 & 12 & 10 & 0 & 2 / 1 / 1 \\
\texttt{catalytic\_\allowbreak{}reactor} & \texttt{anti\allowbreak{}microbial\_\allowbreak{}ros} & --- & 1 & 9 & 14 & 11 & 0 & 2 / 1 / 1 \\
\texttt{optical\_\allowbreak{}assay} & \texttt{sers\_\allowbreak{}micro\allowbreak{}fluidic} & \texttt{optical\_\allowbreak{}excitation} & 1 & 37 & 363 & 340 & 8 & 2 / 1 / 1 \\
\texttt{optical\_\allowbreak{}assay} & \texttt{raman} & \texttt{optical\_\allowbreak{}excitation} & --- & 36 & 363 & 340 & 6 & 2 / 1 / 1 \\
\texttt{optical\_\allowbreak{}assay} & \texttt{fluores\allowbreak{}cence} & \texttt{optical\_\allowbreak{}excitation} & 1 & 37 & 422 & 344 & 7 & 2 / 1 / 1 \\
\texttt{optical\_\allowbreak{}assay} & \texttt{plasmonic\_\allowbreak{}resonance} & \texttt{optical\_\allowbreak{}excitation} & 1 & 37 & 364 & 340 & 6 & 2 / 1 / 1 \\
\texttt{optical\_\allowbreak{}assay} & \texttt{colori\allowbreak{}metric} & \texttt{optical\_\allowbreak{}excitation} & 1 & 37 & 369 & 341 & 7 & 2 / 1 / 1 \\
\texttt{optical\_\allowbreak{}assay} & \texttt{photo\allowbreak{}lumines\allowbreak{}cence} & \texttt{optical\_\allowbreak{}excitation} & --- & 36 & 417 & 342 & 6 & 2 / 1 / 1 \\
\texttt{inter\allowbreak{}facial\_\allowbreak{}functional\_\allowbreak{}surface} & \texttt{protective\_\allowbreak{}coating} & \texttt{mechanical\_\allowbreak{}support}, \texttt{protective\_\allowbreak{}barrier} & --- & 28 & 312 & 290 & 3 & 2 / 1 / 1 \\
\texttt{inter\allowbreak{}facial\_\allowbreak{}functional\_\allowbreak{}surface} & \texttt{passivation} & \texttt{mechanical\_\allowbreak{}support}, \texttt{protective\_\allowbreak{}barrier} & --- & 27 & 194 & 172 & 2 & 2 / 1 / 1 \\
\texttt{inter\allowbreak{}facial\_\allowbreak{}functional\_\allowbreak{}surface} & \texttt{antifouling} & \texttt{mechanical\_\allowbreak{}support} & 1 & 30 & 378 & 378 & 3 & 2 / 1 / 1 \\
\texttt{inter\allowbreak{}facial\_\allowbreak{}functional\_\allowbreak{}surface} & \texttt{adsorptive\_\allowbreak{}surface} & \texttt{mechanical\_\allowbreak{}support}, \texttt{surface\_\allowbreak{}binding} & --- & 30 & 415 & 415 & 2 & 2 / 1 / 1 \\
\texttt{inter\allowbreak{}facial\_\allowbreak{}functional\_\allowbreak{}surface} & \texttt{corrosion\_\allowbreak{}barrier} & \texttt{mechanical\_\allowbreak{}support}, \texttt{protective\_\allowbreak{}barrier} & 1 & 26 & 272 & 250 & 3 & 2 / 1 / 1 \\
\texttt{inter\allowbreak{}facial\_\allowbreak{}functional\_\allowbreak{}surface} & \texttt{functional\allowbreak{}ized\_\allowbreak{}surface} & \texttt{mechanical\_\allowbreak{}support} & 1 & 42 & 1129 & 1129 & 3 & 2 / 1 / 1 \\
\texttt{electro\allowbreak{}mechanical\_\allowbreak{}transducer} & \texttt{piezo\allowbreak{}electric\_\allowbreak{}sensor} & \texttt{field\_\allowbreak{}transduction}, \texttt{mechanical\_\allowbreak{}load\_\allowbreak{}transfer} & --- & 18 & 21 & 12 & 7 & 2 / 1 / 1 \\
\texttt{electro\allowbreak{}mechanical\_\allowbreak{}transducer} & \texttt{piezo\allowbreak{}electric\_\allowbreak{}actuator} & \texttt{field\_\allowbreak{}transduction}, \texttt{mechanical\_\allowbreak{}load\_\allowbreak{}transfer} & --- & 15 & 18 & 9 & 5 & 2 / 1 / 1 \\
\texttt{electro\allowbreak{}mechanical\_\allowbreak{}transducer} & \texttt{capacitive\_\allowbreak{}pressure} & \texttt{capacitive\_\allowbreak{}coupling}, \texttt{field\_\allowbreak{}transduction}, \texttt{mechanical\_\allowbreak{}load\_\allowbreak{}transfer} & --- & 18 & 17 & 9 & 3 & 2 / 1 / 1 \\
\texttt{electro\allowbreak{}mechanical\_\allowbreak{}transducer} & \texttt{qcm} & \texttt{field\_\allowbreak{}transduction}, \texttt{mechanical\_\allowbreak{}load\_\allowbreak{}transfer} & 1 & 21 & 33 & 11 & 5 & 2 / 1 / 1 \\
\texttt{electro\allowbreak{}mechanical\_\allowbreak{}transducer} & \texttt{saw} & \texttt{field\_\allowbreak{}transduction}, \texttt{mechanical\_\allowbreak{}load\_\allowbreak{}transfer} & --- & 16 & 19 & 10 & 4 & 2 / 1 / 1 \\
\texttt{electro\allowbreak{}mechanical\_\allowbreak{}transducer} & \texttt{mems\_\allowbreak{}actuator} & \texttt{field\_\allowbreak{}transduction}, \texttt{mechanical\_\allowbreak{}load\_\allowbreak{}transfer} & --- & 18 & 19 & 10 & 5 & 2 / 1 / 1 \\
\texttt{electro\allowbreak{}mechanical\_\allowbreak{}transducer} & \texttt{soft\_\allowbreak{}actuator} & --- & --- & 21 & 25 & 10 & 5 & 2 / 1 / 1 \\
\texttt{electro\allowbreak{}mechanical\_\allowbreak{}transducer} & \texttt{resonator} & \texttt{field\_\allowbreak{}transduction}, \texttt{mechanical\_\allowbreak{}load\_\allowbreak{}transfer} & --- & 18 & 21 & 12 & 5 & 2 / 1 / 1 \\
\texttt{structural\_\allowbreak{}load\_\allowbreak{}path} & \texttt{fiber\_\allowbreak{}reinforced} & \texttt{mechanical\_\allowbreak{}load\_\allowbreak{}transfer} & --- & 14 & 15 & 19 & 4 & 2 / 2 / 1 \\
\texttt{structural\_\allowbreak{}load\_\allowbreak{}path} & \texttt{particle\_\allowbreak{}filled} & \texttt{mechanical\_\allowbreak{}load\_\allowbreak{}transfer} & --- & 13 & 13 & 17 & 3 & 2 / 2 / 1 \\
\texttt{structural\_\allowbreak{}load\_\allowbreak{}path} & \texttt{laminate} & \texttt{mechanical\_\allowbreak{}load\_\allowbreak{}transfer} & --- & 16 & 21 & 43 & 5 & 2 / 2 / 1 \\
\texttt{structural\_\allowbreak{}load\_\allowbreak{}path} & \texttt{adhesive\_\allowbreak{}joint} & \texttt{mechanical\_\allowbreak{}load\_\allowbreak{}transfer} & --- & 14 & 18 & 31 & 3 & 2 / 2 / 1 \\
\texttt{structural\_\allowbreak{}load\_\allowbreak{}path} & \texttt{fracture\_\allowbreak{}fatigue} & \texttt{mechanical\_\allowbreak{}load\_\allowbreak{}transfer} & --- & 13 & 15 & 21 & 1 & 2 / 2 / 1 \\
\texttt{structural\_\allowbreak{}load\_\allowbreak{}path} & \texttt{tribology} & \texttt{mechanical\_\allowbreak{}load\_\allowbreak{}transfer} & 1 & 14 & 12 & 16 & 5 & 2 / 2 / 1 \\
\texttt{structural\_\allowbreak{}load\_\allowbreak{}path} & \texttt{scaffold\_\allowbreak{}mechanics} & \texttt{mechanical\_\allowbreak{}load\_\allowbreak{}transfer} & --- & 17 & 21 & 38 & 3 & 2 / 2 / 1 \\
\texttt{thermal\_\allowbreak{}management\_\allowbreak{}system} & \texttt{thermal\_\allowbreak{}inter\allowbreak{}face} & \texttt{thermal\_\allowbreak{}transport} & --- & 35 & 59 & 39 & 6 & 2 / 2 / 1 \\
\texttt{thermal\_\allowbreak{}management\_\allowbreak{}system} & \texttt{heat\_\allowbreak{}spreader\_\allowbreak{}sink} & \texttt{thermal\_\allowbreak{}transport} & --- & 24 & 69 & 55 & 5 & 2 / 2 / 1 \\
\texttt{thermal\_\allowbreak{}management\_\allowbreak{}system} & \texttt{package\_\allowbreak{}thermal} & \texttt{thermal\_\allowbreak{}transport} & --- & 31 & 92 & 88 & 6 & 2 / 2 / 1 \\
\texttt{thermal\_\allowbreak{}management\_\allowbreak{}system} & \texttt{phase\_\allowbreak{}change\_\allowbreak{}thermal} & \texttt{thermal\_\allowbreak{}transport} & --- & 30 & 59 & 39 & 7 & 2 / 2 / 1 \\
\texttt{thermal\_\allowbreak{}management\_\allowbreak{}system} & \texttt{thermo\allowbreak{}electric\_\allowbreak{}module} & \texttt{thermal\_\allowbreak{}transport}, \texttt{electronic\_\allowbreak{}contact}, \texttt{field\_\allowbreak{}transduction} & --- & 23 & 53 & 39 & 8 & 2 / 2 / 1 \\
\texttt{biointerface\_\allowbreak{}delivery\_\allowbreak{}scaffold} & \texttt{drug\_\allowbreak{}delivery} & \texttt{mass\_\allowbreak{}transport} & 1 & 74 & 217 & 175 & 5 & 2 / 1 / 1 \\
\texttt{biointerface\_\allowbreak{}delivery\_\allowbreak{}scaffold} & \texttt{gene\_\allowbreak{}delivery} & \texttt{mass\_\allowbreak{}transport} & 1 & 69 & 180 & 142 & 4 & 2 / 1 / 1 \\
\texttt{biointerface\_\allowbreak{}delivery\_\allowbreak{}scaffold} & \texttt{tissue\_\allowbreak{}scaffold} & --- & 1 & 67 & 211 & 171 & 4 & 2 / 1 / 1 \\
\texttt{biointerface\_\allowbreak{}delivery\_\allowbreak{}scaffold} & \texttt{implant\_\allowbreak{}inter\allowbreak{}face} & --- & 1 & 67 & 219 & 177 & 4 & 2 / 1 / 1 \\
\texttt{bio\allowbreak{}interface\_\allowbreak{}delivery\_\allowbreak{}scaffold} & \texttt{anti\allowbreak{}microbial\_\allowbreak{}surface} & --- & 1 & 66 & 221 & 166 & 3 & 2 / 1 / 1 \\
\texttt{biointerface\_\allowbreak{}delivery\_\allowbreak{}scaffold} & \texttt{antibiofilm} & --- & 1 & 66 & 221 & 166 & 3 & 2 / 1 / 1 \\
\texttt{biointerface\_\allowbreak{}delivery\_\allowbreak{}scaffold} & \texttt{cell\_\allowbreak{}inter\allowbreak{}face} & --- & 1 & 69 & 211 & 170 & 3 & 2 / 1 / 1 \\
\end{longtable}
\endgroup

\subsection{The twenty-two shared relations and cross-family transfer}
\label{app:A.18.2}

\begin{figure}[htbp]
\centering
\includegraphics[width=\linewidth,height=0.66\textheight,keepaspectratio]{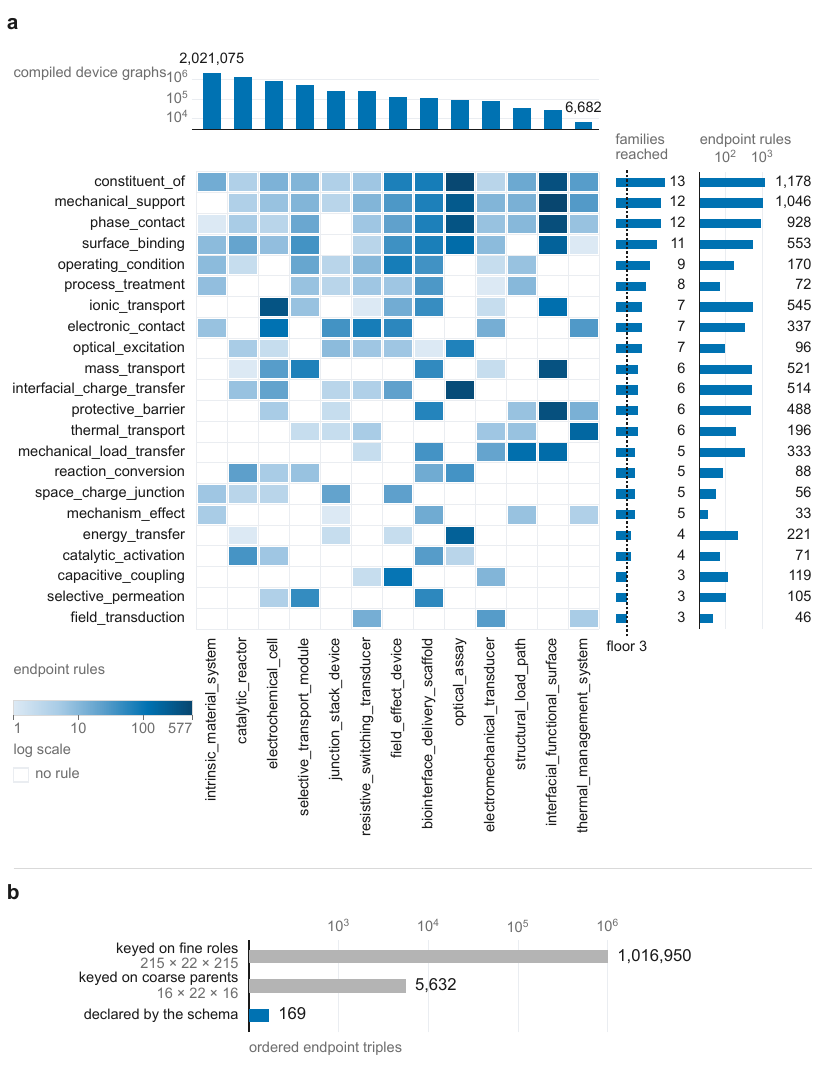}
\caption{\textbf{Shared relations across all thirteen device families and the bounded convolution registry they generate.} (a) Endpoint-rule incidence across all 22 relations and all 13 device families in the frozen schema. Cell shading encodes the number of domain--range rules assigned to each pair on a log scale, with blank cells marking zero rules. Across the 286 cells, the 7,716 rules populate 147 cells and leave 139 empty, peaking at 577 \texttt{mechanical\_\allowbreak{}support} rules in \texttt{inter\allowbreak{}facial\_\allowbreak{}functional\_\allowbreak{}surface}. Rows are ordered by family reach and then by rule count. \texttt{constituent\_\allowbreak{}of} spans all 13 families, \texttt{mechanical\_\allowbreak{}support} and \texttt{phase\_\allowbreak{}contact} span 12, \texttt{surface\_\allowbreak{}binding} spans 11, and the three narrowest relations (\texttt{capacitive\_\allowbreak{}coupling}, \texttt{selective\_\allowbreak{}permeation}, and \texttt{field\_\allowbreak{}transduction}) still reach 3 families each, matching the dashed floor line across the row margin. The second row margin plots each relation's total endpoint-rule count on a log axis, from 1,178 for \texttt{constituent\_\allowbreak{}of} down to 33 for \texttt{mechanism\_\allowbreak{}effect}. Columns are ordered by compiled device-graph count, plotted on a log axis in the top margin above the matrix, from 2,021,075 for \texttt{intrinsic\_\allowbreak{}material\_\allowbreak{}system} down to 6,682 for \texttt{thermal\_\allowbreak{}management\_\allowbreak{}system}, demonstrating that relation sharing holds across the full 302$\times$ span in family size. Table~\ref{tab:app-c4} lists every cell value, and Table~\ref{tab:app-c3} gives the complete relation roster. (b) Bounded convolution registry generated by the same vocabulary. Keying convolutions on the 215 fine role types would admit 215 $\times$ 22 $\times$ 215 = 1,016,950 ordered relation-endpoint triples. Keying on the 16 coarse parents caps the admissible space at 16 $\times$ 22 $\times$ 16 = 5,632 triples, of which the schema defines 169. That 6,017$\times$ reduction in parameter blocks ensures that every device family instantiating a given physical interaction writes gradients into the same shared weights.}
\label{fig:A3}
\end{figure}

All 22 relation types are global across the schema. Each relation specifies its physical meaning, directionality, serialization, admitting device families, licensing evidence sources, allowed endpoint pairs, and disambiguation boundaries against easily confused relations (Table~\ref{tab:app-c3}). Twelve relations are directed and serialize as a single forward edge, while ten are symmetric and serialize as two reverse edges of the same type. Relation incidence across families makes cross-family transfer directly measurable (Table~\ref{tab:app-c4}). The \texttt{constituent\_\allowbreak{}of} relation appears in all 13 families across 1,178 rules, \texttt{mechanical\_\allowbreak{}support} and \texttt{phase\_\allowbreak{}contact} each span 12 families (with 1,046 and 928 rules, respectively), and \texttt{surface\_\allowbreak{}binding} spans 11 families across 553 rules. Even the three narrowest relations (\texttt{capacitive\_\allowbreak{}coupling}, \texttt{selective\_\allowbreak{}permeation}, and \texttt{field\_\allowbreak{}transduction}) still reach 3 families each, and row and column totals both sum to 7,716. A thinly populated family therefore never trains in isolation. The 6,682 thermal-management units update the same \texttt{constituent\_\allowbreak{}of}, \texttt{mechanical\_\allowbreak{}support}, \texttt{phase\_\allowbreak{}contact}, \texttt{thermal\_\allowbreak{}transport}, and \texttt{protective\_\allowbreak{}barrier} convolutions driven by two million intrinsic-material units and 1.3 million catalytic units. Figure~\ref{fig:A3} plots the full incidence matrix alongside the bounded convolution registry generated by this vocabulary.

A compact shared vocabulary stays unambiguous because the schema fixes precedence whenever two relations could apply to the same pair. Under \texttt{same\_\allowbreak{}pair\_\allowbreak{}precedence}, four rules resolve conflicts. \texttt{space\_\allowbreak{}charge\_\allowbreak{}junction} supersedes ordinary \texttt{electronic\_\allowbreak{}contact} unless a separately evidenced ohmic path exists, and the five specific transport and binding relations supersede \texttt{phase\_\allowbreak{}contact} for the same pair and event. Net carrier transfer takes \texttt{inter\allowbreak{}facial\_\allowbreak{}charge\_\allowbreak{}transfer}, whereas \texttt{energy\_\allowbreak{}transfer} applies only without net injection. Finally, \texttt{constituent\_\allowbreak{}of} never substitutes for a physical interface, and transport never substitutes for composition membership. A separate seven-step attachment precedence ladder determines how a species attaches, ending with the rule that a bare detection claim records task metadata without emitting a physical edge.

Relations enter a device graph through 7,716 domain--range rules, each naming a device family, an architecture, a relation, and the two roles it may join. Of these, 7,304 rules can emit an edge, while the remaining 412 are forbidden rules that explicitly block edges a fluent reader might otherwise infer. For example, \texttt{intrinsic\_\allowbreak{}material\_\allowbreak{}system} forbids \texttt{constituent\_\allowbreak{}of} from a root to itself, since self-membership is meaningless and requires a second explicit constituent, and forbids \texttt{space\_\allowbreak{}charge\_\allowbreak{}junction} on the same pair because a junction requires two distinct material phases. Similarly, \texttt{field\_\allowbreak{}effect\_\allowbreak{}device} forbids \texttt{electronic\_\allowbreak{}contact} between source and drain (a source--drain short) unless carrier passage is separately evidenced with no separating insulator or gas gap.

\begingroup
\footnotesize
\setlength{\tabcolsep}{3.0pt}
\renewcommand{\arraystretch}{0.92}
\setlength{\LTleft}{-0.1500\linewidth}
\setlength{\LTright}{-0.1500\linewidth}
\begin{longtable}{L{0.1320\linewidth}L{0.2000\linewidth}L{0.0900\linewidth}L{0.1100\linewidth}rrrL{0.0755\linewidth}rr}
\caption{The twenty-two globally shared relation types and the 169 coarse module keys they generate. Physics text reproduces \texttt{edge\_types[*].physics} verbatim from the schema. \emph{Device families declaring it} gives the length of \texttt{used\_by\_skeletons}, and the next column counts how many families contain at least one domain--range rule for that relation in the frozen index. \emph{Coarse module keys} counts each relation's admissible coarse endpoint pairs after tying both directions of an undirected relation to one canonical key; together, these 169 keys form the complete convolution registry of the universal twin. \emph{Template edge instances} counts occurrences of each relation across the 93 frozen architecture templates.}\label{tab:app-c3}\\
\toprule
\textbf{Relation} & \textbf{Physics the relation asserts} & \textbf{Direction} & \textbf{Serialization} & \shortstack[r]{\textbf{Device families}\\\textbf{declaring}\\\textbf{it}} & \shortstack[r]{\textbf{Device families}\\\textbf{with domain--}\\\textbf{range rules}} & \shortstack[r]{\textbf{Domain--}\\\textbf{range}\\\textbf{rules}} & \textbf{Coarse module keys} & \shortstack[r]{\textbf{Scoped}\\\textbf{endpoint}\\\textbf{overrides}} & \shortstack[r]{\textbf{Template}\\\textbf{edge}\\\textbf{instances}} \\
\midrule
\endfirsthead
\multicolumn{10}{l}{\emph{Table \thetable\ (continued)}}\\
\toprule
\textbf{Relation} & \textbf{Physics the relation asserts} & \textbf{Direction} & \textbf{Serialization} & \shortstack[r]{\textbf{Device families}\\\textbf{declaring}\\\textbf{it}} & \shortstack[r]{\textbf{Device families}\\\textbf{with domain--}\\\textbf{range rules}} & \shortstack[r]{\textbf{Domain--}\\\textbf{range}\\\textbf{rules}} & \textbf{Coarse module keys} & \shortstack[r]{\textbf{Scoped}\\\textbf{endpoint}\\\textbf{overrides}} & \shortstack[r]{\textbf{Template}\\\textbf{edge}\\\textbf{instances}} \\
\midrule
\endhead
\midrule
\multicolumn{10}{r}{\emph{continued on next page}}\\
\endfoot
\bottomrule
\endlastfoot
\texttt{constituent\_\allowbreak{}of} & A constituent, dopant, binder, additive or phase belongs to a composite or higher-level functional material. & directed & single forward edge & 13 & 13 & 1178 & 14 & 6 & 1,818 \\
\texttt{mechanical\_\allowbreak{}support} & A substrate, scaffold or backing mechanically supports and constrains another component. & directed & single forward edge & 12 & 12 & 1046 & 15 & 5 & 1,052 \\
\texttt{phase\_\allowbreak{}contact} & A fluid, ambient or dispersed phase physically contacts/wets a component when no more specific transport, binding, heat-transfer or release relation is supported. & symmetric & two same-type reverse edges & 11 & 12 & 928 & 12 & 1 & 986 \\
\texttt{surface\_\allowbreak{}binding} & A molecule, ion, biomolecule or organism binds/adsorbs at a material or recognition interface. & symmetric & two same-type reverse edges & 10 & 11 & 553 & 5 & 2 & 587 \\
\texttt{ionic\_\allowbreak{}transport} & Ions migrate through an ionic conductor or across an ion-conducting contact. & symmetric & two same-type reverse edges & 7 & 7 & 545 & 10 & 4 & 624 \\
\texttt{mass\_\allowbreak{}transport} & Species move by diffusion, advection or release through a medium or nonselective porous path. & symmetric & two same-type reverse edges & 6 & 6 & 521 & 6 & 6 & 793 \\
\texttt{inter\allowbreak{}facial\_\allowbreak{}charge\_\allowbreak{}transfer} & Net electronic charge crosses a material-material or material-species interface during injection, redox, photogating or directed carrier transfer. & symmetric & two same-type reverse edges & 6 & 6 & 514 & 5 & 3 & 712 \\
\texttt{protective\_\allowbreak{}barrier} & A coating, passivation or encapsulation layer blocks corrosive, fouling, moisture, gas or ionic species from a protected component. & directed & single forward edge & 7 & 6 & 488 & 10 & 2 & 563 \\
\texttt{electronic\_\allowbreak{}contact} & Electronic carriers pass across a physically contacting conductive solid-solid interface; this edge encodes carrier-passage, not merely geometric adjacency. & symmetric & two same-type reverse edges & 8 & 7 & 337 & 8 & 1 & 202 \\
\texttt{mechanical\_\allowbreak{}load\_\allowbreak{}transfer} & Stress/strain is transmitted between solid phases or structural elements across an interface. & symmetric & two same-type reverse edges & 5 & 5 & 333 & 4 & 2 & 234 \\
\texttt{energy\_\allowbreak{}transfer} & Excitation energy transfers from a donor/excited/plasmonic component to an acceptor without net electronic charge crossing the interface. & directed & single forward edge & 4 & 4 & 221 & 7 & 2 & 307 \\
\texttt{thermal\_\allowbreak{}transport} & Heat is conducted across a material path or interface, including interfacial thermal resistance. & symmetric & two same-type reverse edges & 7 & 6 & 196 & 7 & 5 & 183 \\
\texttt{operating\_\allowbreak{}condition} & An external testing or operating condition is applied to a component, medium or species. & directed & single forward edge & 13 & 9 & 170 & 14 & 0 & 800 \\
\texttt{capacitive\_\allowbreak{}coupling} & Electrostatic control occurs across an insulating gap without DC carrier passage. & symmetric & two same-type reverse edges & 3 & 3 & 119 & 5 & 2 & 222 \\
\texttt{selective\_\allowbreak{}permeation} & A species crosses a selective barrier under a chemical-potential, pressure or electrical driving force. & directed & single forward edge & 3 & 3 & 105 & 6 & 0 & 101 \\
\texttt{optical\_\allowbreak{}excitation} & Incident photons excite an absorber, emitter, plasmonic component or photocatalyst. & directed & single forward edge & 7 & 7 & 96 & 3 & 0 & 74 \\
\texttt{reaction\_\allowbreak{}conversion} & A reactant or precursor is converted into a product or transformed species. & directed & single forward edge & 5 & 5 & 88 & 1 & 0 & 77 \\
\texttt{process\_\allowbreak{}treatment} & A fabrication or post-treatment step changes a material/component state. & directed & single forward edge & 13 & 8 & 72 & 12 & 0 & 271 \\
\texttt{catalytic\_\allowbreak{}activation} & An active material lowers the barrier or activates a reactant/species at an active site. & directed & single forward edge & 4 & 4 & 71 & 3 & 0 & 96 \\
\texttt{space\_\allowbreak{}charge\_\allowbreak{}junction} & A p-n, Schottky, heterojunction or related interface creates band bending, depletion and a built-in field. & symmetric & two same-type reverse edges & 5 & 5 & 56 & 4 & 0 & 48 \\
\texttt{field\_\allowbreak{}transduction} & A mechanical, acoustic, thermal or magnetic stimulus changes the electrical/optical state of a functional material, or vice versa. & directed & single forward edge & 3 & 3 & 46 & 5 & 0 & 26 \\
\texttt{mechanism\_\allowbreak{}effect} & A closed mechanism category explains the behavior of a component, interface, species or system. & directed & single forward edge & 13 & 5 & 33 & 13 & 0 & 128 \\
\textbf{22 relations} &  & 12 directed / 10 symmetric &  & 13 max & 13 max & \textbf{7,716} & \textbf{169 distinct keys} & \textbf{41} & \textbf{9,904} \\
\end{longtable}
\endgroup

\begingroup
\footnotesize
\setlength{\tabcolsep}{3.0pt}
\renewcommand{\arraystretch}{0.92}
\setlength{\LTleft}{-0.0600\linewidth}
\setlength{\LTright}{-0.0600\linewidth}
\begin{longtable}{L{0.1622\linewidth}rrrrrrrrrrrrrrr}
\caption{Relation $\times$ device family incidence, in domain--range rules. Column keys: IMS \texttt{intrinsic\_material\_system}, FED \texttt{field\_effect\_device}, JSD \texttt{junction\_stack\_device}, RST \texttt{resistive\_switching\_transducer}, ECC \texttt{electro\allowbreak{}chemical\_cell}, STM \texttt{selective\_transport\_module}, CAT \texttt{catalytic\_reactor}, OPA \texttt{optical\_assay}, IFS \texttt{inter\allowbreak{}facial\_functional\_surface}, EMT \texttt{electro\allowbreak{}mechanical\_transducer}, SLP \texttt{structural\_load\_path}, TMS \texttt{thermal\_management\_system}, BDS \texttt{biointerface\_delivery\_scaffold}. Row and column totals both sum to 7,716.}\label{tab:app-c4}\\
\toprule
\textbf{Relation} & \textbf{IMS} & \textbf{FED} & \textbf{JSD} & \textbf{RST} & \textbf{ECC} & \textbf{STM} & \textbf{CAT} & \textbf{OPA} & \textbf{IFS} & \textbf{EMT} & \textbf{SLP} & \textbf{TMS} & \textbf{BDS} & \textbf{Device families} & \textbf{Rules} \\
\midrule
\endfirsthead
\multicolumn{16}{l}{\emph{Table \thetable\ (continued)}}\\
\toprule
\textbf{Relation} & \textbf{IMS} & \textbf{FED} & \textbf{JSD} & \textbf{RST} & \textbf{ECC} & \textbf{STM} & \textbf{CAT} & \textbf{OPA} & \textbf{IFS} & \textbf{EMT} & \textbf{SLP} & \textbf{TMS} & \textbf{BDS} & \textbf{Device families} & \textbf{Rules} \\
\midrule
\endhead
\midrule
\multicolumn{16}{r}{\emph{continued on next page}}\\
\endfoot
\bottomrule
\endlastfoot
\texttt{constituent\_\allowbreak{}of} & 15 & 73 & 4 & 6 & 12 & 11 & 4 & 534 & 393 & 3 & 17 & 26 & 80 & 13 & 1178 \\
\texttt{mechanical\_\allowbreak{}support} & $\cdot$ & 31 & 3 & 11 & 7 & 11 & 4 & 279 & 577 & 11 & 13 & 28 & 71 & 12 & 1046 \\
\texttt{phase\_\allowbreak{}contact} & 1 & 22 & $\cdot$ & 6 & 3 & 18 & 5 & 349 & 430 & 7 & 10 & 7 & 70 & 12 & 928 \\
\texttt{surface\_\allowbreak{}binding} & 9 & 40 & $\cdot$ & 3 & 8 & 37 & 20 & 144 & 207 & 9 & $\cdot$ & 1 & 75 & 11 & 553 \\
\texttt{ionic\_\allowbreak{}transport} & $\cdot$ & 15 & $\cdot$ & 1 & 347 & 7 & $\cdot$ & $\cdot$ & 128 & 2 & $\cdot$ & $\cdot$ & 45 & 7 & 545 \\
\texttt{mass\_\allowbreak{}transport} & $\cdot$ & $\cdot$ & $\cdot$ & $\cdot$ & 26 & 69 & 1 & $\cdot$ & 373 & 2 & $\cdot$ & $\cdot$ & 50 & 6 & 521 \\
\texttt{inter\allowbreak{}facial\_\allowbreak{}charge\_\allowbreak{}transfer} & $\cdot$ & 22 & 3 & 4 & 21 & $\cdot$ & 7 & 457 & $\cdot$ & $\cdot$ & $\cdot$ & $\cdot$ & $\cdot$ & 6 & 514 \\
\texttt{protective\_\allowbreak{}barrier} & $\cdot$ & $\cdot$ & 2 & $\cdot$ & 5 & $\cdot$ & $\cdot$ & $\cdot$ & 398 & $\cdot$ & 7 & 13 & 63 & 6 & 488 \\
\texttt{electronic\_\allowbreak{}contact} & 7 & 55 & 37 & 79 & 115 & $\cdot$ & $\cdot$ & $\cdot$ & $\cdot$ & 14 & $\cdot$ & 30 & $\cdot$ & 7 & 337 \\
\texttt{mechanical\_\allowbreak{}load\_\allowbreak{}transfer} & $\cdot$ & $\cdot$ & $\cdot$ & 2 & $\cdot$ & $\cdot$ & $\cdot$ & $\cdot$ & 144 & 20 & 131 & $\cdot$ & 36 & 5 & 333 \\
\texttt{energy\_\allowbreak{}transfer} & $\cdot$ & 2 & 2 & $\cdot$ & $\cdot$ & $\cdot$ & 1 & 216 & $\cdot$ & $\cdot$ & $\cdot$ & $\cdot$ & $\cdot$ & 4 & 221 \\
\texttt{thermal\_\allowbreak{}transport} & $\cdot$ & $\cdot$ & 2 & 5 & $\cdot$ & 2 & $\cdot$ & $\cdot$ & $\cdot$ & 6 & 7 & 174 & $\cdot$ & 6 & 196 \\
\texttt{operating\_\allowbreak{}condition} & 9 & 80 & 3 & 10 & $\cdot$ & 19 & 2 & $\cdot$ & $\cdot$ & 2 & 7 & $\cdot$ & 38 & 9 & 170 \\
\texttt{capacitive\_\allowbreak{}coupling} & $\cdot$ & 106 & $\cdot$ & 2 & $\cdot$ & $\cdot$ & $\cdot$ & $\cdot$ & $\cdot$ & 11 & $\cdot$ & $\cdot$ & $\cdot$ & 3 & 119 \\
\texttt{selective\_\allowbreak{}permeation} & $\cdot$ & $\cdot$ & $\cdot$ & $\cdot$ & 4 & 47 & $\cdot$ & $\cdot$ & $\cdot$ & $\cdot$ & $\cdot$ & $\cdot$ & 54 & 3 & 105 \\
\texttt{optical\_\allowbreak{}excitation} & $\cdot$ & 6 & 9 & 6 & 2 & $\cdot$ & 5 & 67 & $\cdot$ & $\cdot$ & $\cdot$ & $\cdot$ & 1 & 7 & 96 \\
\texttt{reaction\_\allowbreak{}conversion} & $\cdot$ & $\cdot$ & $\cdot$ & $\cdot$ & 5 & 7 & 24 & 36 & $\cdot$ & $\cdot$ & $\cdot$ & $\cdot$ & 16 & 5 & 88 \\
\texttt{process\_\allowbreak{}treatment} & 8 & 6 & 3 & 6 & $\cdot$ & 7 & $\cdot$ & $\cdot$ & $\cdot$ & 1 & 10 & $\cdot$ & 31 & 8 & 72 \\
\texttt{catalytic\_\allowbreak{}activation} & $\cdot$ & $\cdot$ & $\cdot$ & $\cdot$ & 6 & $\cdot$ & 35 & 3 & $\cdot$ & $\cdot$ & $\cdot$ & $\cdot$ & 27 & 4 & 71 \\
\texttt{space\_\allowbreak{}charge\_\allowbreak{}junction} & 6 & 23 & 21 & $\cdot$ & 3 & $\cdot$ & 3 & $\cdot$ & $\cdot$ & $\cdot$ & $\cdot$ & $\cdot$ & $\cdot$ & 5 & 56 \\
\texttt{field\_\allowbreak{}transduction} & $\cdot$ & $\cdot$ & $\cdot$ & 14 & $\cdot$ & $\cdot$ & $\cdot$ & $\cdot$ & $\cdot$ & 27 & $\cdot$ & 5 & $\cdot$ & 3 & 46 \\
\texttt{mechanism\_\allowbreak{}effect} & 5 & $\cdot$ & 1 & $\cdot$ & $\cdot$ & $\cdot$ & $\cdot$ & $\cdot$ & $\cdot$ & $\cdot$ & 7 & 4 & 16 & 5 & 33 \\
\textbf{Total} & 60 & 481 & 90 & 155 & 564 & 235 & 111 & 2085 & 2650 & 115 & 209 & 288 & 673 & 22 & 7716 \\
\end{longtable}
\endgroup

\subsection{Sixteen coarse parents over 215 fine component roles}
\label{app:A.18.3}

Each of the 231 role types specifies a tier, a parent, a node category, and the device families that admit it (Table~\ref{tab:app-c5}). Across the 16 coarse parents, the full taxonomy partitions into 144 material, 28 mechanism, 23 condition, 22 process, and 14 analyte roles; within the 215 fine roles alone, 132 are material, 27 are mechanism, 22 are condition, 21 are process, and 13 are analyte. All 13 device families admit eight coarse parents (\texttt{active\_\allowbreak{}layer}, \texttt{support}, \texttt{additive}, \texttt{medium}, \texttt{species}, \texttt{mechanism}, \texttt{condition}, and \texttt{process}), whereas the narrowest parent, \texttt{dielectric}, appears in 4 families and contains 5 fine roles. Because of this two-tier hierarchy, the twin keys each convolution module on the coarse endpoint triple while retaining \texttt{gate\_\allowbreak{}dielectric\_\allowbreak{}top} and \texttt{tunnel\_\allowbreak{}barrier} as distinct node types. Combining 16 parents with 22 relations bounds the module count regardless of how many fine roles exist. At build time, the compiler applies the same hierarchy through fine-role-or-coarse-fallback dispatch, so a paper naming only an \texttt{active\_\allowbreak{}layer} still wires against rules written for \texttt{catalyst\_\allowbreak{}layer}.

\begingroup
\footnotesize
\setlength{\tabcolsep}{3.0pt}
\renewcommand{\arraystretch}{0.92}
\setlength{\LTleft}{-0.0900\linewidth}
\setlength{\LTright}{-0.0900\linewidth}
\begin{longtable}{L{0.1320\linewidth}L{0.0920\linewidth}rrrrL{0.0755\linewidth}L{0.3730\linewidth}}
\caption{The 231 component role types, organized as sixteen coarse parents over 215 fine roles together with each parent's parameter group. Coarse roles define parameter groups (\texttt{node\_typing.coarse\_slots\_are\_parameter\_groups: true}), while the fine roles under each parent remain distinct node types with separate input projections. \emph{Feature width} gives the vector width for each parent's node category, \emph{Device families admitting it} gives the length of the parent's \texttt{allowed\_skeletons} list, and \emph{Module keys incident on it} counts the coarse module keys having that parent at either endpoint.}\label{tab:app-c5}\\
\toprule
\textbf{Coarse parent} & \textbf{Node category} & \shortstack[r]{\textbf{Feature}\\\textbf{width}} & \shortstack[r]{\textbf{Device families}\\\textbf{admitting}\\\textbf{it}} & \shortstack[r]{\textbf{Fine}\\\textbf{roles}} & \shortstack[r]{\textbf{Relations}\\\textbf{it may}\\\textbf{terminate}} & \textbf{Module keys incident on it} & \textbf{The 215 fine roles} \\
\midrule
\endfirsthead
\multicolumn{8}{l}{\emph{Table \thetable\ (continued)}}\\
\toprule
\textbf{Coarse parent} & \textbf{Node category} & \shortstack[r]{\textbf{Feature}\\\textbf{width}} & \shortstack[r]{\textbf{Device families}\\\textbf{admitting}\\\textbf{it}} & \shortstack[r]{\textbf{Fine}\\\textbf{roles}} & \shortstack[r]{\textbf{Relations}\\\textbf{it may}\\\textbf{terminate}} & \textbf{Module keys incident on it} & \textbf{The 215 fine roles} \\
\midrule
\endhead
\midrule
\multicolumn{8}{r}{\emph{continued on next page}}\\
\endfoot
\bottomrule
\endlastfoot
\texttt{electrode} & material & 61 & 7 & 17 & 12 & 22 & \texttt{anode}, \texttt{bottom\_\allowbreak{}contact}, \texttt{cathode}, \texttt{counter\_\allowbreak{}electrode}, \texttt{current\_\allowbreak{}collector}, \texttt{current\_\allowbreak{}path\_\allowbreak{}heater\_\allowbreak{}contact}, \texttt{drain}, \texttt{floating\_\allowbreak{}gate}, \texttt{gate}, \texttt{gate\_\allowbreak{}bottom}, \texttt{gate\_\allowbreak{}top}, \texttt{lower\_\allowbreak{}external\_\allowbreak{}contact}, \texttt{metal\_\allowbreak{}substrate}, \texttt{reference\_\allowbreak{}electrode}, \texttt{source}, \texttt{top\_\allowbreak{}contact}, \texttt{working\_\allowbreak{}electrode} \\
\texttt{active\_\allowbreak{}layer} & material & 61 & 13 & 19 & 20 & 49 & \texttt{absorber}, \texttt{actuating\_\allowbreak{}layer}, \texttt{adsorbent\_\allowbreak{}phase}, \texttt{anode\_\allowbreak{}active\_\allowbreak{}material}, \texttt{antimicrobial\_\allowbreak{}active}, \texttt{bioactive\_\allowbreak{}phase}, \texttt{carrier\_\allowbreak{}vehicle}, \texttt{catalyst\_\allowbreak{}layer}, \texttt{cathode\_\allowbreak{}active\_\allowbreak{}material}, \texttt{channel}, \texttt{emissive\_\allowbreak{}layer}, \texttt{photo\allowbreak{}catalyst}, \texttt{qcm\_\allowbreak{}sensing\_\allowbreak{}film}, \texttt{resonator}, \texttt{semiconductor\_\allowbreak{}barrier}, \texttt{sensing\_\allowbreak{}layer}, \texttt{stationary\_\allowbreak{}phase}, \texttt{switching\_\allowbreak{}layer}, \texttt{thermo\allowbreak{}electric\_\allowbreak{}active} \\
\texttt{transport\_\allowbreak{}layer} & material & 61 & 7 & 9 & 9 & 16 & \texttt{blocking\_\allowbreak{}layer}, \texttt{buffer\_\allowbreak{}layer}, \texttt{diffusion\_\allowbreak{}layer}, \texttt{electron\_\allowbreak{}transport\_\allowbreak{}layer}, \texttt{gas\_\allowbreak{}diffusion\_\allowbreak{}layer}, \texttt{hole\_\allowbreak{}transport\_\allowbreak{}layer}, \texttt{inter\allowbreak{}phase\_\allowbreak{}sei}, \texttt{ion\_\allowbreak{}transport\_\allowbreak{}layer}, \texttt{salt\_\allowbreak{}bridge} \\
\texttt{dielectric} & material & 61 & 4 & 5 & 5 & 7 & \texttt{capacitor\_\allowbreak{}dielectric}, \texttt{gate\_\allowbreak{}dielectric\_\allowbreak{}bottom}, \texttt{gate\_\allowbreak{}dielectric\_\allowbreak{}top}, \texttt{insulating\_\allowbreak{}layer}, \texttt{tunnel\_\allowbreak{}barrier} \\
\texttt{barrier\_\allowbreak{}membrane} & material & 61 & 7 & 7 & 11 & 26 & \texttt{encapsulation\_\allowbreak{}layer}, \texttt{ion\_\allowbreak{}exchange\_\allowbreak{}membrane}, \texttt{passivation\_\allowbreak{}layer}, \texttt{proton\_\allowbreak{}exchange\_\allowbreak{}membrane}, \texttt{selective\_\allowbreak{}layer}, \texttt{separator}, \texttt{size\_\allowbreak{}exclusion\_\allowbreak{}layer} \\
\texttt{electro\allowbreak{}lyte} & material & 61 & 6 & 8 & 5 & 10 & \texttt{gating\_\allowbreak{}electro\allowbreak{}lyte}, \texttt{gel\_\allowbreak{}electro\allowbreak{}lyte}, \texttt{ionic\_\allowbreak{}liquid}, \texttt{liquid\_\allowbreak{}electro\allowbreak{}lyte}, \texttt{polymer\_\allowbreak{}electro\allowbreak{}lyte}, \texttt{redox\_\allowbreak{}electro\allowbreak{}lyte}, \texttt{solid\_\allowbreak{}electro\allowbreak{}lyte}, \texttt{supporting\_\allowbreak{}electro\allowbreak{}lyte} \\
\texttt{support} & material & 61 & 13 & 11 & 9 & 21 & \texttt{catalyst\_\allowbreak{}support}, \texttt{column\_\allowbreak{}body}, \texttt{flexible\_\allowbreak{}substrate}, \texttt{flow\_\allowbreak{}cell\_\allowbreak{}body}, \texttt{foam\_\allowbreak{}template}, \texttt{implant\_\allowbreak{}substrate}, \texttt{membrane\_\allowbreak{}support\_\allowbreak{}layer}, \texttt{microfluidic\_\allowbreak{}channel}, \texttt{package\_\allowbreak{}substrate}, \texttt{structural\_\allowbreak{}scaffold}, \texttt{substrate} \\
\texttt{recognition\_\allowbreak{}inter\allowbreak{}face} & material & 61 & 9 & 13 & 12 & 23 & \texttt{antibody}, \texttt{aptamer}, \texttt{binding\_\allowbreak{}site}, \texttt{biointerface\_\allowbreak{}layer}, \texttt{chelator}, \texttt{corrosion\_\allowbreak{}inhibitor}, \texttt{enzyme}, \texttt{host\_\allowbreak{}cavity}, \texttt{imprinted\_\allowbreak{}site}, \texttt{ligand}, \texttt{probe}, \texttt{receptor}, \texttt{surface\_\allowbreak{}functional\allowbreak{}ization} \\
\texttt{additive} & material & 61 & 13 & 7 & 6 & 10 & \texttt{binder}, \texttt{co\_\allowbreak{}catalyst}, \texttt{conductive\_\allowbreak{}additive}, \texttt{crosslinker}, \texttt{defect\_\allowbreak{}site}, \texttt{dopant}, \texttt{surfactant} \\
\texttt{medium} & material & 61 & 13 & 13 & 6 & 15 & \texttt{atmosphere}, \texttt{biological\_\allowbreak{}medium}, \texttt{carrier\_\allowbreak{}gas}, \texttt{coolant\_\allowbreak{}medium}, \texttt{eluent\_\allowbreak{}stripping\_\allowbreak{}solution}, \texttt{feed\_\allowbreak{}solution}, \texttt{lubricant\_\allowbreak{}medium}, \texttt{mobile\_\allowbreak{}phase}, \texttt{permeate}, \texttt{reaction\_\allowbreak{}medium}, \texttt{release\_\allowbreak{}medium}, \texttt{retentate}, \texttt{test\_\allowbreak{}medium} \\
\texttt{species} & analyte & 61 & 13 & 13 & 12 & 35 & \texttt{adsorbate}, \texttt{cargo}, \texttt{co\_\allowbreak{}reactant}, \texttt{contaminant}, \texttt{corrosive\_\allowbreak{}species}, \texttt{detect\_\allowbreak{}target}, \texttt{guest\_\allowbreak{}species}, \texttt{inter\allowbreak{}ferent}, \texttt{permeating\_\allowbreak{}species}, \texttt{product}, \texttt{reactant}, \texttt{rejected\_\allowbreak{}species}, \texttt{target\_\allowbreak{}organism} \\
\texttt{mechanism} & mechanism & 51 & 13 & 27 & 1 & 13 & \texttt{biological\_\allowbreak{}response}, \texttt{bond\_\allowbreak{}cleavage}, \texttt{carrier\_\allowbreak{}modulation}, \texttt{charge\_\allowbreak{}transfer}, \texttt{chemi\allowbreak{}sorption}, \texttt{coordination}, \texttt{electro\allowbreak{}static}, \texttt{energy\_\allowbreak{}transfer\_\allowbreak{}quenching}, \texttt{friction\_\allowbreak{}wear}, \texttt{hydrogen\_\allowbreak{}bonding}, \texttt{hydrophobic}, \texttt{inter\allowbreak{}calation}, \texttt{inter\allowbreak{}facial\_\allowbreak{}debonding}, \texttt{ion\_\allowbreak{}exchange}, \texttt{mass\_\allowbreak{}transport\_\allowbreak{}limited}, \texttt{membrane\_\allowbreak{}disruption}, \texttt{other\_\allowbreak{}mechanism}, \texttt{partitioning}, \texttt{passivation\_\allowbreak{}filming}, \texttt{percolation\_\allowbreak{}contact}, \texttt{phase\_\allowbreak{}trans\allowbreak{}formation}, \texttt{phonon\_\allowbreak{}transport}, \texttt{physisorption}, \texttt{pi\_\allowbreak{}inter\allowbreak{}action}, \texttt{redox}, \texttt{ros\_\allowbreak{}generation}, \texttt{size\_\allowbreak{}shape\_\allowbreak{}exclusion} \\
\texttt{condition} & condition & 51 & 13 & 22 & 3 & 19 & \texttt{acceleration}, \texttt{bias\_\allowbreak{}voltage}, \texttt{c\_\allowbreak{}rate}, \texttt{concentration}, \texttt{current\_\allowbreak{}density}, \texttt{cycle\_\allowbreak{}number}, \texttt{exposure\_\allowbreak{}duration}, \texttt{flow\_\allowbreak{}rate}, \texttt{frequency}, \texttt{humidity}, \texttt{illumination}, \texttt{ionic\_\allowbreak{}strength}, \texttt{magnetic\_\allowbreak{}field}, \texttt{mechanical\_\allowbreak{}strain}, \texttt{mechanical\_\allowbreak{}stress}, \texttt{ph}, \texttt{pressure}, \texttt{scan\_\allowbreak{}rate}, \texttt{shear\_\allowbreak{}rate}, \texttt{specific\_\allowbreak{}current}, \texttt{temperature}, \texttt{thermal\_\allowbreak{}gradient} \\
\texttt{process} & process & 51 & 13 & 21 & 2 & 13 & \texttt{ald}, \texttt{annealing}, \texttt{calcination}, \texttt{curing}, \texttt{cvd}, \texttt{drop\_\allowbreak{}casting}, \texttt{electro\allowbreak{}deposition}, \texttt{etching}, \texttt{exfoliation}, \texttt{extraction\_\allowbreak{}leaching}, \texttt{formation\_\allowbreak{}activation}, \texttt{hydrothermal}, \texttt{lamination}, \texttt{plasma\_\allowbreak{}treatment}, \texttt{printing}, \texttt{pvd\_\allowbreak{}sputtering}, \texttt{regeneration}, \texttt{solvothermal}, \texttt{spin\_\allowbreak{}coating}, \texttt{surface\_\allowbreak{}pretreatment}, \texttt{uv\_\allowbreak{}ozone\_\allowbreak{}treatment} \\
\texttt{structural\_\allowbreak{}phase} & material & 61 & 7 & 15 & 11 & 30 & \texttt{adhesive\_\allowbreak{}layer}, \texttt{cantilever}, \texttt{counterface}, \texttt{diaphragm}, \texttt{filler\_\allowbreak{}phase}, \texttt{inter\allowbreak{}facial\_\allowbreak{}layer}, \texttt{load\_\allowbreak{}bearing\_\allowbreak{}member}, \texttt{matrix\_\allowbreak{}phase}, \texttt{moving\_\allowbreak{}element}, \texttt{proof\_\allowbreak{}mass}, \texttt{protective\_\allowbreak{}coating}, \texttt{qcm\_\allowbreak{}resonator\_\allowbreak{}body}, \texttt{reinforcement\_\allowbreak{}phase}, \texttt{scaffold\_\allowbreak{}matrix}, \texttt{spring\_\allowbreak{}element} \\
\texttt{thermal\_\allowbreak{}path} & material & 61 & 6 & 8 & 8 & 15 & \texttt{heat\_\allowbreak{}sink}, \texttt{heat\_\allowbreak{}source}, \texttt{heat\_\allowbreak{}spreader}, \texttt{heater\_\allowbreak{}element}, \texttt{phase\_\allowbreak{}change\_\allowbreak{}material}, \texttt{thermal\_\allowbreak{}barrier}, \texttt{thermal\_\allowbreak{}inter\allowbreak{}face\_\allowbreak{}material}, \texttt{thermo\allowbreak{}electric\_\allowbreak{}element} \\
\textbf{16 coarse parents} & 12 material / 1 analyte / 1 mechanism / 1 condition / 1 process & 61 or 51 &  & \textbf{215} & \textbf{22} & \textbf{169 distinct keys} &  \\
\end{longtable}
\endgroup

\subsection{The provenance levels over completed device graphs}
\label{app:A.18.4}

A dual-pass extraction fleet completes routing and device anatomy by reading each paper twice independently and adjudicating the two outputs. Every completion is schema-locked by construction, binding each endpoint pair to an existing schema rule or referencing a row of the frozen descriptor bundle; completions cannot invent new relations or supply numbers.

Each completion records a \texttt{source\_\allowbreak{}level} from the four-level ladder (\texttt{observed}, \texttt{context\_\allowbreak{}inferred}, \texttt{domain\_\allowbreak{}default}, and \texttt{imputed}), alongside its confidence, verbatim support quotes with file-and-line locators, completion policy identifier, and rationale. Table~\ref{tab:app-c8} reports the empirical distribution across this ladder. Across the 2,093 adjudicated device graphs, the 22,124 completed nodes resolve into 13,032 observed, 4,865 context-inferred, 29 domain-default, and 4,198 imputed entries, summing exactly to the total node count. We retain a no-imputation run of the identical pipeline as the audit baseline, admitting context-inferred and domain-default readings while prohibiting imputation. Across 4,555 units, that baseline returns 6,395 nodes (6,120 observed, 263 context-inferred, 12 domain-default, and zero imputed), with 94.04\% exact feature lookups and 87.69\% including a fingerprint.

Adjudicating the denser of the two readings recovers a large share of the usable corpus. Across the same 2,093 units, adjudication yields 22,124 completed nodes (compared with 16,049 and 17,517 for the individual passes) and 23,023 rule bindings (compared with 15,477 and 16,985). That step drops zero-node units from 38.8\% and 34.5\% down to 20.2\%, cuts quarantine from 11.5\% to 1.6\%, and lifts usable units from 60.6\% and 64.7\% to 79.5\%. Among the 4,025 units drawn from the 1,000 papers sent to adjudication, the two passes agree exactly on 673 units. Of the 3,352 units where the passes diverge, 1,167 differ solely in node density and 43 differ solely in the routed device family and architecture.

\begingroup
\footnotesize
\setlength{\tabcolsep}{3.0pt}
\renewcommand{\arraystretch}{0.92}
\begin{longtable}{L{0.2703\linewidth}L{0.1610\linewidth}L{0.1610\linewidth}L{0.1610\linewidth}L{0.1610\linewidth}}
\caption{Measured provenance levels and unit disposition across fleet runs. The no-imputation baseline runs the identical pipeline with imputation disabled.}\label{tab:app-c8}\\
\toprule
\textbf{Measure} & \textbf{No-imputation baseline} & \textbf{Pass A} & \textbf{Pass B} & \textbf{Adjudication} \\
\midrule
\endfirsthead
\multicolumn{5}{l}{\emph{Table \thetable\ (continued)}}\\
\toprule
\textbf{Measure} & \textbf{No-imputation baseline} & \textbf{Pass A} & \textbf{Pass B} & \textbf{Adjudication} \\
\midrule
\endhead
\midrule
\multicolumn{5}{r}{\emph{continued on next page}}\\
\endfoot
\bottomrule
\endlastfoot
Device graphs & 4,555 & 2,093 & 2,093 & 2,093 \\
Completed nodes & 6,395 & 16,049 & 17,517 & 22,124 \\
Median nodes per unit & 2.0 & 7 & 7 & 8 \\
Zero-node units & --- & 812 (38.8\%) & 723 (34.5\%) & 422 (20.2\%) \\
Rule bindings & 5,329 & 15,477 & 16,985 & 23,023 \\
\texttt{observed} & 6,120 & 9,782 & 10,327 & 13,032 \\
\texttt{context\_\allowbreak{}inferred} & 263 & 3,854 & 4,131 & 4,865 \\
\texttt{domain\_\allowbreak{}default} & 12 & 12 & 14 & 29 \\
\texttt{imputed} & 0 & 2,401 & 3,045 & 4,198 \\
\texttt{trainable} & 563 (12.4\%) & 479 (22.9\%) & 498 (23.8\%) & 642 (30.7\%) \\
\texttt{auxiliary} & 619 (13.6\%) & 790 (37.7\%) & 857 (40.9\%) & 1,021 (48.8\%) \\
\texttt{audit\_\allowbreak{}only} & 2,129 (46.7\%) & 584 (27.9\%) & 498 (23.8\%) & 397 (19.0\%) \\
\texttt{quarantine} & 1,244 (27.3\%) & 240 (11.5\%) & 240 (11.5\%) & 33 (1.6\%) \\
Usable (trainable + auxiliary) & 1,182 (25.9\%) & 1,269 (60.6\%) & 1,355 (64.7\%) & 1,663 (79.5\%) \\
\end{longtable}
\endgroup

\subsection{Descriptor and outcome channels}
\label{app:A.18.5}

Material and analyte nodes draw descriptors from a frozen 61-dimensional bundle covering 4,178,638 entities, paired with a strictly independent 320-dimensional sparse branch covering 2,735,426 entities. The 61 dimensions consist of 25 macroscopic values, a 5-way category one-hot vector, a 25-bit availability mask over the values, a 5-bit mask over the one-hot vector, and one constituent count. Those 25 value slots overlay five physical coordinate systems onto one float array, selected by the category one-hot vector (Table~\ref{tab:app-c10}). For example, zero-indexed slot 4 encodes \texttt{epsilon\_\allowbreak{}x} for an inorganic material, \texttt{Feature\allowbreak{}Anion\allowbreak{}Count3\allowbreak{}D} for a molecule, and \texttt{Tm\_\allowbreak{}C} for a polymer. Missing descriptors map to 61 zeros with all mask bits cleared, preserving the entity node even when its properties are absent. We keep the 320-D branch separate from the 61-D vector because its native representations vary by material class (132 dimensions for a Magpie composition vector, 256 for a Morgan ECFP4 fingerprint, 320 for an ESM-2 protein embedding, and 256 for a DNABERT-S nucleic-acid embedding), projecting it instead at five functional positions. Condition and process nodes use a separate 51-D typed layout containing 25 values, 25 mask bits, and a count, while mechanism nodes receive a deterministic 51-D zero vector excluded from the default performance view.

\begin{figure}[htbp]
\centering
\includegraphics[width=\linewidth,height=0.71\textheight,keepaspectratio]{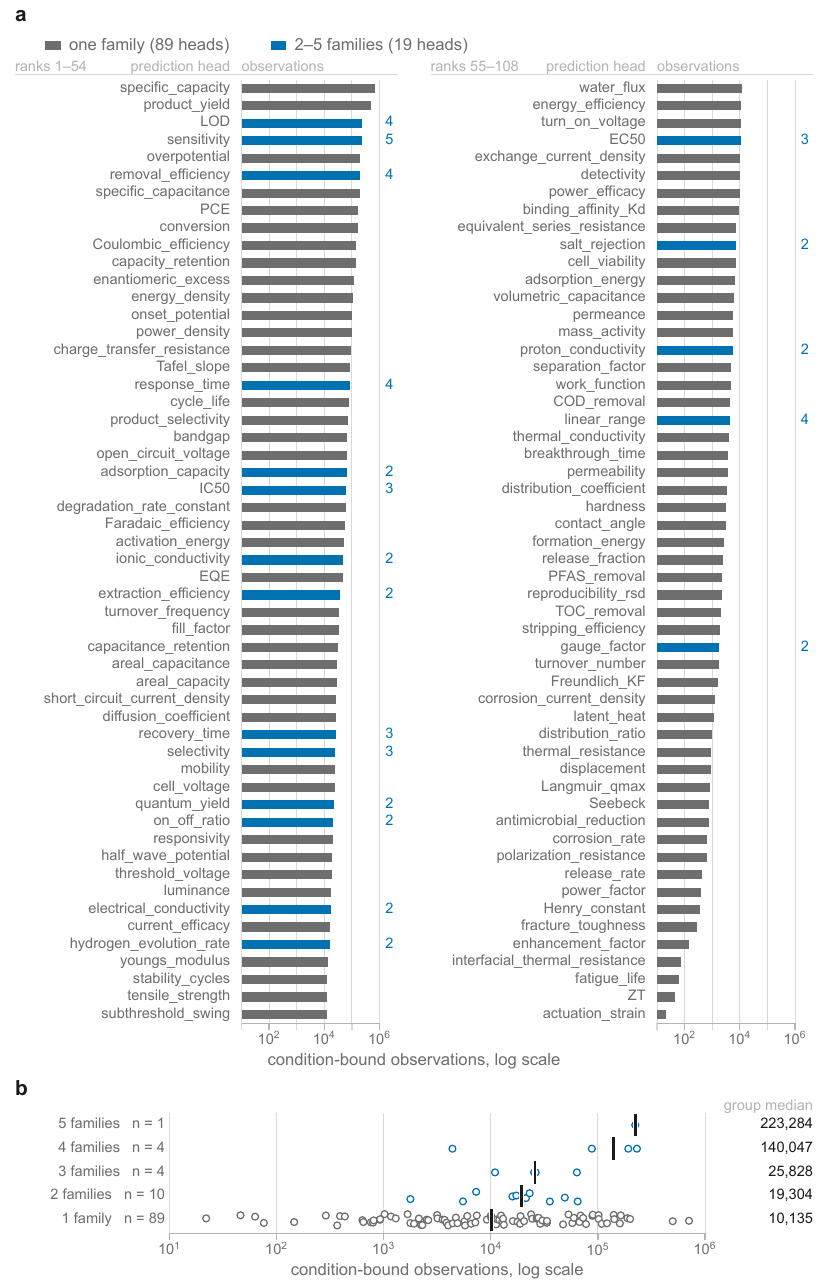}
\caption{\textbf{Supervision distribution across the 108 prediction heads and concentration of shared heads.} (a) All 108 prediction heads with trainable supervision are ranked by labeled measurement count on a log axis and displayed in two columns of fifty-four. The distribution spans 32,233$\times$, from 709,125 observations on \texttt{specific\_\allowbreak{}capacity} down to 22 on \texttt{actuation\_\allowbreak{}strain}, summing to the 5,002,881 observations itemized head by head in Table~\ref{tab:app-c11}. Heads assigned to exactly one of the thirteen frozen device families appear in neutral gray; heads shared by two or more families appear in bold blue, annotated at the right of each row with the number of families that include them. Across the thirteen primary target sets, 144 head assignments cover 110 defined head names, of which 108 are realized against compiled device graphs. (b) The same 108 observation counts grouped by the number of assigning families, plotted as one point per head on the same observation axis with each group median marked and printed. Cross-family sharing concentrates supervision mass. The 89 single-family heads have a median of 10,135 observations and total 3,895,844, whereas the 19 heads shared across two to five families reach group medians of 19,304, 25,828, 140,047, and 223,284 and account for 1,107,037 observations (22.1\% of all supervision on 17.6\% of the heads). Six of the twenty-five largest heads are shared, and \texttt{sensitivity}, included in five of the thirteen families, ranks fourth overall in the corpus.}
\label{fig:A12}
\end{figure}

Outcomes stay completely separate from the descriptor channel. Labeled measurements attach downstream through a single frozen key across 108 prediction heads totaling 5,002,881 observations, spanning more than four orders of magnitude from 709,125 for \texttt{specific\_\allowbreak{}capacity} down to 22 for \texttt{actuation\_\allowbreak{}strain} (Table~\ref{tab:app-c11}). Across the 13 primary target sets, the schema makes 144 head assignments over 110 defined heads, of which 108 hold trainable observations. Among them, 19 heads are shared across multiple device families, led by \texttt{sensitivity} across five families. This overlap forms the label-side counterpart to the shared relation vocabulary, allowing per-head loss masking while the shared trunk trains across all families. Figure~\ref{fig:A12} ranks all 108 heads by observation count and highlights where the shared heads fall in that tail.

\begingroup
\footnotesize
\setlength{\tabcolsep}{3.0pt}
\renewcommand{\arraystretch}{0.92}
\begin{longtable}{rL{0.1450\linewidth}L{0.1848\linewidth}L{0.2360\linewidth}L{0.1900\linewidth}L{0.1157\linewidth}}
\caption{Layout of the 61-D material descriptor, showing the five 25-slot dictionaries selected by the category one-hot vector in schema slot order. The full vector combines these 25 value slots with a 5-way category one-hot vector, a 25-bit availability mask over the values, a 5-bit mask over the one-hot vector, and one constituent count.}\label{tab:app-c10}\\
\toprule
\textbf{\#} & \textbf{\texttt{inorganic}} & \textbf{\texttt{molecule}} & \textbf{\texttt{polymer}} & \textbf{\texttt{biomolecule}} & \textbf{\texttt{dna\_\allowbreak{}rna}} \\
\midrule
\endfirsthead
\multicolumn{6}{l}{\emph{Table \thetable\ (continued)}}\\
\toprule
\textbf{\#} & \textbf{\texttt{inorganic}} & \textbf{\texttt{molecule}} & \textbf{\texttt{polymer}} & \textbf{\texttt{biomolecule}} & \textbf{\texttt{dna\_\allowbreak{}rna}} \\
\midrule
\endhead
\midrule
\multicolumn{6}{r}{\emph{continued on next page}}\\
\endfoot
\bottomrule
\endlastfoot
0 & \texttt{formation\_\allowbreak{}energy\_\allowbreak{}per\_\allowbreak{}atom} & \texttt{Charge} & \texttt{molar\_\allowbreak{}mass\_\allowbreak{}repeat\_\allowbreak{}g\_\allowbreak{}mol} & \texttt{sequence\_\allowbreak{}length} & \texttt{length} \\
1 & \texttt{energy\_\allowbreak{}above\_\allowbreak{}hull} & \texttt{aromatic\_\allowbreak{}rings} & \texttt{density\_\allowbreak{}g\_\allowbreak{}cm3} & \texttt{molecular\_\allowbreak{}weight\_\allowbreak{}k\allowbreak{}Da} & \texttt{is\_\allowbreak{}rna} \\
2 & \texttt{band\_\allowbreak{}gap} & \texttt{Feature\allowbreak{}Ring\allowbreak{}Count3\allowbreak{}D} & \texttt{Tg\_\allowbreak{}C} & \texttt{isoelectric\_\allowbreak{}point} & \texttt{gc\_\allowbreak{}content} \\
3 & \texttt{density} & \texttt{Feature\allowbreak{}Cation\allowbreak{}Count3\allowbreak{}D} & \texttt{Td\_\allowbreak{}C} & \texttt{aromaticity} & \texttt{at\_\allowbreak{}content} \\
4 & \texttt{epsilon\_\allowbreak{}x} & \texttt{Feature\allowbreak{}Anion\allowbreak{}Count3\allowbreak{}D} & \texttt{Tm\_\allowbreak{}C} & \texttt{instability\_\allowbreak{}index} & \texttt{a\_\allowbreak{}count} \\
5 & \texttt{epsilon\_\allowbreak{}y} & \texttt{TPSA} & \texttt{dielectric\_\allowbreak{}constant} & \texttt{gravy} & \texttt{c\_\allowbreak{}count} \\
6 & \texttt{epsilon\_\allowbreak{}z} & \texttt{XLog\allowbreak{}P} & \texttt{youngs\_\allowbreak{}modulus\_\allowbreak{}GPa} & \texttt{charge\_\allowbreak{}at\_\allowbreak{}p\allowbreak{}H7} & \texttt{g\_\allowbreak{}count} \\
7 & \texttt{dielectric\_\allowbreak{}total} & \texttt{HBond\allowbreak{}Donor\allowbreak{}Count} & \texttt{monomer\_\allowbreak{}Charge} & \texttt{charge\_\allowbreak{}at\_\allowbreak{}p\allowbreak{}H5} & \texttt{t\_\allowbreak{}count} \\
8 & \texttt{n\_\allowbreak{}x} & \texttt{HBond\allowbreak{}Acceptor\allowbreak{}Count} & \texttt{monomer\_\allowbreak{}TPSA} & \texttt{aromatic\_\allowbreak{}fraction} & \texttt{u\_\allowbreak{}count} \\
9 & \texttt{n\_\allowbreak{}y} & \texttt{Feature\allowbreak{}Donor\allowbreak{}Count3\allowbreak{}D} & \texttt{monomer\_\allowbreak{}XLog\allowbreak{}P} & \texttt{aliphatic\_\allowbreak{}fraction} & \texttt{purine\_\allowbreak{}pyrimidine\_\allowbreak{}ratio} \\
10 & \texttt{n\_\allowbreak{}z} & \texttt{Feature\allowbreak{}Acceptor\allowbreak{}Count3\allowbreak{}D} & \texttt{monomer\_\allowbreak{}HBond\allowbreak{}Donor\allowbreak{}Count} & \texttt{polar\_\allowbreak{}fraction} & \texttt{tm\_\allowbreak{}celsius} \\
11 & \texttt{refractive\_\allowbreak{}index\_\allowbreak{}avg} & \texttt{Molecular\allowbreak{}Weight} & \texttt{monomer\_\allowbreak{}HBond\allowbreak{}Acceptor\allowbreak{}Count} & \texttt{charged\_\allowbreak{}fraction} & \texttt{delta\_\allowbreak{}g\_\allowbreak{}kcal\_\allowbreak{}mol} \\
12 & \texttt{is\_\allowbreak{}stable} & \texttt{Heavy\allowbreak{}Atom\allowbreak{}Count} & \texttt{monomer\_\allowbreak{}Molecular\allowbreak{}Weight} & \texttt{positive\_\allowbreak{}fraction} & \texttt{complexity} \\
13 & \texttt{is\_\allowbreak{}metal} & \texttt{Volume3\allowbreak{}D} & \texttt{monomer\_\allowbreak{}Heavy\allowbreak{}Atom\allowbreak{}Count} & \texttt{negative\_\allowbreak{}fraction} & \texttt{longest\_\allowbreak{}homopolymer} \\
14 & \texttt{is\_\allowbreak{}semiconductor} & \texttt{XSteric\allowbreak{}Quadrupole3\allowbreak{}D} & \texttt{monomer\_\allowbreak{}Rotatable\allowbreak{}Bond\allowbreak{}Count} & \texttt{helix\_\allowbreak{}fraction} & \texttt{cpg\_\allowbreak{}count} \\
15 & \texttt{is\_\allowbreak{}insulator} & \texttt{YSteric\allowbreak{}Quadrupole3\allowbreak{}D} & \texttt{monomer\_\allowbreak{}Complexity} & \texttt{turn\_\allowbreak{}fraction} & \texttt{gc\_\allowbreak{}skew} \\
16 & \texttt{total\_\allowbreak{}magnetization} & \texttt{ZSteric\allowbreak{}Quadrupole3\allowbreak{}D} & \texttt{monomer\_\allowbreak{}aromatic\_\allowbreak{}rings} & \texttt{sheet\_\allowbreak{}fraction} & \texttt{at\_\allowbreak{}skew} \\
17 & \texttt{total\_\allowbreak{}magnetization\_\allowbreak{}normalized\_\allowbreak{}vol} & \texttt{Rotatable\allowbreak{}Bond\allowbreak{}Count} & \texttt{monomer\_\allowbreak{}Volume3\allowbreak{}D} & \texttt{cysteine\_\allowbreak{}count} & \texttt{dinuc\_\allowbreak{}CG} \\
18 & \texttt{num\_\allowbreak{}magnetic\_\allowbreak{}sites} & \texttt{Effective\allowbreak{}Rotor\allowbreak{}Count3\allowbreak{}D} & \texttt{monomer\_\allowbreak{}Effective\allowbreak{}Rotor\allowbreak{}Count3\allowbreak{}D} & \texttt{proline\_\allowbreak{}count} & \texttt{dinuc\_\allowbreak{}GC} \\
19 & \texttt{theoretical} & \texttt{Conformer\allowbreak{}Model\allowbreak{}RMSD3\allowbreak{}D} & \texttt{monomer\_\allowbreak{}Feature\allowbreak{}Ring\allowbreak{}Count3\allowbreak{}D} & \texttt{glycine\_\allowbreak{}fraction} & \texttt{dinuc\_\allowbreak{}AT} \\
20 & \texttt{volume} & \texttt{Complexity} & \texttt{monomer\_\allowbreak{}Feature\allowbreak{}Cation\allowbreak{}Count3\allowbreak{}D} & \texttt{extinction\_\allowbreak{}coefficient\_\allowbreak{}reduced} & \texttt{dinuc\_\allowbreak{}TA} \\
21 & \texttt{nsites} & \texttt{Feature\allowbreak{}Hydrophobe\allowbreak{}Count3\allowbreak{}D} & \texttt{monomer\_\allowbreak{}Feature\allowbreak{}Anion\allowbreak{}Count3\allowbreak{}D} & \texttt{extinction\_\allowbreak{}coefficient\_\allowbreak{}oxidized} & \texttt{dinuc\_\allowbreak{}GG} \\
22 & \texttt{energy\_\allowbreak{}per\_\allowbreak{}atom} & \texttt{Feature\allowbreak{}Count3\allowbreak{}D} & \texttt{monomer\_\allowbreak{}Feature\allowbreak{}Donor\allowbreak{}Count3\allowbreak{}D} & \texttt{average\_\allowbreak{}flexibility} & \texttt{dinuc\_\allowbreak{}CC} \\
23 & \texttt{ordering} & \texttt{qed\_\allowbreak{}weighted} & \texttt{monomer\_\allowbreak{}Feature\allowbreak{}Acceptor\allowbreak{}Count3\allowbreak{}D} & \texttt{tiny\_\allowbreak{}fraction} & \texttt{dinuc\_\allowbreak{}AA} \\
24 & \texttt{elements\_\allowbreak{}count} & \texttt{np\_\allowbreak{}likeness\_\allowbreak{}score} & \texttt{monomer\_\allowbreak{}Feature\allowbreak{}Hydrophobe\allowbreak{}Count3\allowbreak{}D} & \texttt{large\_\allowbreak{}fraction} & \texttt{dinuc\_\allowbreak{}TT} \\
\end{longtable}
\endgroup

\begingroup
\footnotesize
\setlength{\tabcolsep}{3.0pt}
\renewcommand{\arraystretch}{0.92}
\begin{longtable}{rL{0.4903\linewidth}L{0.2576\linewidth}r}
\caption{All 108 supervised prediction heads, their assigning device-family target sets, and their labeled measurement counts. Observations sum to 5,002,881 across the corpus, with target-set membership defined by \texttt{label\_policy.primary\_label\_slates}.}\label{tab:app-c11}\\
\toprule
\textbf{\#} & \textbf{Prediction head} & \textbf{Device family target sets} & \textbf{Observations} \\
\midrule
\endfirsthead
\multicolumn{4}{l}{\emph{Table \thetable\ (continued)}}\\
\toprule
\textbf{\#} & \textbf{Prediction head} & \textbf{Device family target sets} & \textbf{Observations} \\
\midrule
\endhead
\midrule
\multicolumn{4}{r}{\emph{continued on next page}}\\
\endfoot
\bottomrule
\endlastfoot
1 & \texttt{specific\_\allowbreak{}capacity} & ECC & 709,125 \\
2 & \texttt{product\_\allowbreak{}yield} & CAT & 499,649 \\
3 & \texttt{LOD} & FED, RST, ECC, OPA & 231,436 \\
4 & \texttt{sensitivity} & FED, RST, ECC, OPA, EMT & 223,284 \\
5 & \texttt{overpotential} & ECC & 199,873 \\
6 & \texttt{removal\_\allowbreak{}efficiency} & JSD, ECC, STM, CAT & 192,224 \\
7 & \texttt{specific\_\allowbreak{}capacitance} & ECC & 188,662 \\
8 & \texttt{PCE} & JSD & 163,632 \\
9 & \texttt{conversion} & CAT & 160,372 \\
10 & \texttt{Coulombic\_\allowbreak{}efficiency} & ECC & 142,149 \\
11 & \texttt{capacity\_\allowbreak{}retention} & ECC & 140,466 \\
12 & \texttt{enantiomeric\_\allowbreak{}excess} & CAT & 121,644 \\
13 & \texttt{energy\_\allowbreak{}density} & ECC & 108,453 \\
14 & \texttt{onset\_\allowbreak{}potential} & ECC & 101,757 \\
15 & \texttt{power\_\allowbreak{}density} & ECC & 101,456 \\
16 & \texttt{charge\_\allowbreak{}transfer\_\allowbreak{}resistance} & ECC & 89,717 \\
17 & \texttt{Tafel\_\allowbreak{}slope} & ECC & 88,823 \\
18 & \texttt{response\_\allowbreak{}time} & FED, RST, ECC, EMT & 87,870 \\
19 & \texttt{cycle\_\allowbreak{}life} & ECC & 77,441 \\
20 & \texttt{product\_\allowbreak{}selectivity} & CAT & 72,819 \\
21 & \texttt{bandgap} & IMS & 68,749 \\
22 & \texttt{open\_\allowbreak{}circuit\_\allowbreak{}voltage} & JSD & 67,233 \\
23 & \texttt{adsorption\_\allowbreak{}capacity} & ECC, STM & 64,761 \\
24 & \texttt{IC50} & CAT, OPA, BDS & 63,628 \\
25 & \texttt{degradation\_\allowbreak{}rate\_\allowbreak{}constant} & CAT & 59,661 \\
26 & \texttt{Faradaic\_\allowbreak{}efficiency} & ECC & 57,697 \\
27 & \texttt{activation\_\allowbreak{}energy} & CAT & 53,185 \\
28 & \texttt{ionic\_\allowbreak{}conductivity} & ECC, STM & 49,096 \\
29 & \texttt{EQE} & JSD & 47,301 \\
30 & \texttt{extraction\_\allowbreak{}efficiency} & ECC, STM & 35,583 \\
31 & \texttt{turnover\_\allowbreak{}frequency} & CAT & 33,432 \\
32 & \texttt{fill\_\allowbreak{}factor} & JSD & 33,417 \\
33 & \texttt{capacitance\_\allowbreak{}retention} & ECC & 30,313 \\
34 & \texttt{areal\_\allowbreak{}capacitance} & ECC & 28,988 \\
35 & \texttt{areal\_\allowbreak{}capacity} & ECC & 27,875 \\
36 & \texttt{short\_\allowbreak{}circuit\_\allowbreak{}current\_\allowbreak{}density} & JSD & 27,217 \\
37 & \texttt{diffusion\_\allowbreak{}coefficient} & ECC & 26,797 \\
38 & \texttt{recovery\_\allowbreak{}time} & FED, RST, ECC & 26,273 \\
39 & \texttt{selectivity} & ECC, STM, OPA & 25,382 \\
40 & \texttt{mobility} & FED & 24,368 \\
41 & \texttt{cell\_\allowbreak{}voltage} & ECC & 23,790 \\
42 & \texttt{quantum\_\allowbreak{}yield} & JSD, OPA & 23,074 \\
43 & \texttt{on\_\allowbreak{}off\_\allowbreak{}ratio} & FED, RST & 21,309 \\
44 & \texttt{responsivity} & JSD & 20,448 \\
45 & \texttt{half\_\allowbreak{}wave\_\allowbreak{}potential} & ECC & 18,952 \\
46 & \texttt{threshold\_\allowbreak{}voltage} & FED & 18,778 \\
47 & \texttt{luminance} & JSD & 17,787 \\
48 & \texttt{electrical\_\allowbreak{}conductivity} & RST, ECC & 17,299 \\
49 & \texttt{current\_\allowbreak{}efficacy} & JSD & 16,072 \\
50 & \texttt{hydrogen\_\allowbreak{}evolution\_\allowbreak{}rate} & ECC, CAT & 15,903 \\
51 & \texttt{youngs\_\allowbreak{}modulus} & SLP & 13,247 \\
52 & \texttt{stability\_\allowbreak{}cycles} & RST & 13,020 \\
53 & \texttt{tensile\_\allowbreak{}strength} & SLP & 12,816 \\
54 & \texttt{subthreshold\_\allowbreak{}swing} & FED & 12,472 \\
55 & \texttt{water\_\allowbreak{}flux} & STM & 11,995 \\
56 & \texttt{energy\_\allowbreak{}efficiency} & ECC & 11,483 \\
57 & \texttt{turn\_\allowbreak{}on\_\allowbreak{}voltage} & JSD & 11,211 \\
58 & \texttt{EC50} & CAT, OPA, BDS & 10,954 \\
59 & \texttt{exchange\_\allowbreak{}current\_\allowbreak{}density} & ECC & 10,197 \\
60 & \texttt{detectivity} & JSD & 10,135 \\
61 & \texttt{power\_\allowbreak{}efficacy} & JSD & 9,988 \\
62 & \texttt{binding\_\allowbreak{}affinity\_\allowbreak{}Kd} & BDS & 9,179 \\
63 & \texttt{equivalent\_\allowbreak{}series\_\allowbreak{}resistance} & ECC & 7,399 \\
64 & \texttt{salt\_\allowbreak{}rejection} & ECC, STM & 7,302 \\
65 & \texttt{cell\_\allowbreak{}viability} & BDS & 7,174 \\
66 & \texttt{adsorption\_\allowbreak{}energy} & IMS & 6,557 \\
67 & \texttt{volumetric\_\allowbreak{}capacitance} & ECC & 6,027 \\
68 & \texttt{permeance} & STM & 5,753 \\
69 & \texttt{mass\_\allowbreak{}activity} & ECC & 5,677 \\
70 & \texttt{proton\_\allowbreak{}conductivity} & ECC, STM & 5,498 \\
71 & \texttt{separation\_\allowbreak{}factor} & STM & 4,892 \\
72 & \texttt{work\_\allowbreak{}function} & IMS & 4,720 \\
73 & \texttt{COD\_\allowbreak{}removal} & STM & 4,417 \\
74 & \texttt{linear\_\allowbreak{}range} & FED, RST, ECC, OPA & 4,386 \\
75 & \texttt{thermal\_\allowbreak{}conductivity} & TMS & 3,997 \\
76 & \texttt{breakthrough\_\allowbreak{}time} & STM & 3,858 \\
77 & \texttt{permeability} & STM & 3,702 \\
78 & \texttt{distribution\_\allowbreak{}coefficient} & STM & 3,543 \\
79 & \texttt{hardness} & SLP & 3,180 \\
80 & \texttt{contact\_\allowbreak{}angle} & IFS & 3,156 \\
81 & \texttt{formation\_\allowbreak{}energy} & IMS & 2,605 \\
82 & \texttt{release\_\allowbreak{}fraction} & BDS & 2,516 \\
83 & \texttt{PFAS\_\allowbreak{}removal} & STM & 2,294 \\
84 & \texttt{reproducibility\_\allowbreak{}rsd} & OPA & 2,235 \\
85 & \texttt{TOC\_\allowbreak{}removal} & STM & 2,130 \\
86 & \texttt{stripping\_\allowbreak{}efficiency} & STM & 1,919 \\
87 & \texttt{gauge\_\allowbreak{}factor} & RST, EMT & 1,775 \\
88 & \texttt{turnover\_\allowbreak{}number} & CAT & 1,774 \\
89 & \texttt{Freundlich\_\allowbreak{}KF} & STM & 1,673 \\
90 & \texttt{corrosion\_\allowbreak{}current\_\allowbreak{}density} & IFS & 1,296 \\
91 & \texttt{latent\_\allowbreak{}heat} & TMS & 1,169 \\
92 & \texttt{distribution\_\allowbreak{}ratio} & STM & 1,019 \\
93 & \texttt{thermal\_\allowbreak{}resistance} & TMS & 927 \\
94 & \texttt{displacement} & EMT & 920 \\
95 & \texttt{Langmuir\_\allowbreak{}qmax} & STM & 807 \\
96 & \texttt{Seebeck} & TMS & 795 \\
97 & \texttt{antimicrobial\_\allowbreak{}reduction} & BDS & 759 \\
98 & \texttt{corrosion\_\allowbreak{}rate} & IFS & 646 \\
99 & \texttt{polarization\_\allowbreak{}resistance} & IFS & 633 \\
100 & \texttt{release\_\allowbreak{}rate} & BDS & 434 \\
101 & \texttt{power\_\allowbreak{}factor} & TMS & 391 \\
102 & \texttt{Henry\_\allowbreak{}constant} & STM & 368 \\
103 & \texttt{fracture\_\allowbreak{}toughness} & SLP & 288 \\
104 & \texttt{enhancement\_\allowbreak{}factor} & OPA & 146 \\
105 & \texttt{inter\allowbreak{}facial\_\allowbreak{}thermal\_\allowbreak{}resistance} & TMS & 76 \\
106 & \texttt{fatigue\_\allowbreak{}life} & SLP & 63 \\
107 & \texttt{ZT} & TMS & 46 \\
108 & \texttt{actuation\_\allowbreak{}strain} & EMT & 22 \\
 & \textbf{108 heads} &  & \textbf{5,002,881} \\
\end{longtable}
\endgroup

\subsection{The compiled corpus at scale}
\label{app:A.18.6}

\begin{figure}[htbp]
\centering
\includegraphics[width=\linewidth,height=0.71\textheight,keepaspectratio]{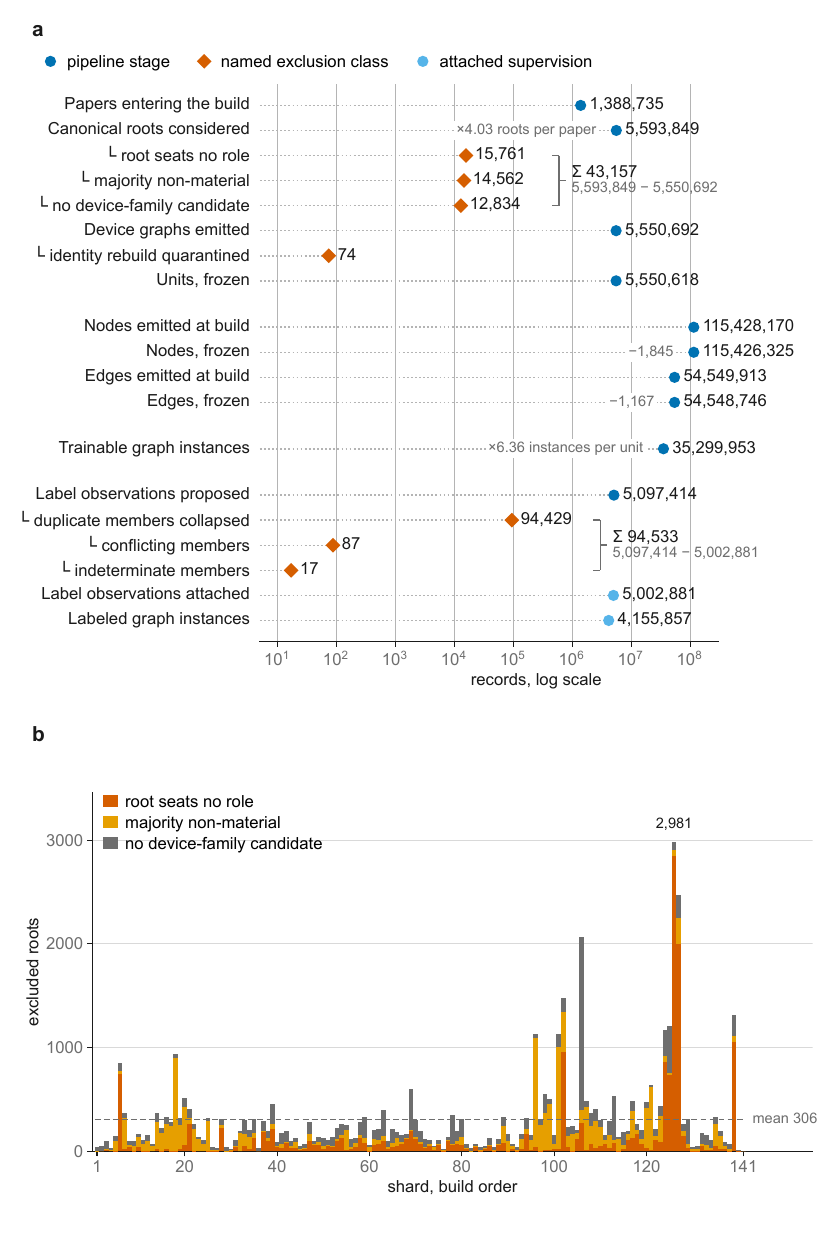}
\caption{\textbf{Compiled corpus pipeline at scale, from input papers through device graphs and training instances to attached supervision.} (a) Every compilation stage is plotted on one logarithmic record axis, with each reduction broken into named classes. Across 141 shards, 1,388,735 input papers yield 5,593,849 canonical roots (x4.03 per paper). Of those roots, 5,550,692 emit a device graph, while the 43,157 excluded roots separate into three classes (15,761 filling no role, 14,562 backed mainly by non-material evidence, and 12,834 admitting no device family candidate), as marked by the bracket reconciling the difference. The frozen corpus retains 5,550,618 units containing 115,426,325 nodes and 54,548,746 physical edges. Expanding each unit across its experimental conditions and measurement records yields 35,299,953 training instances (x6.36 per unit). Supervision attaches last. Out of 5,097,414 proposed label observations, 5,002,881 attach to 4,155,857 labeled training instances across 754,662 units; the remaining 94,533 break down into 94,429 duplicate entries collapsed into 77,198 groups, 87 conflicting entries, and 17 indeterminate entries. (b) Breakdown of the same 43,157 excluded roots by shard and exclusion class. Excluded roots occur across 140 of the 141 shards at a corpus rate of 77.2 per 10,000 canonical roots (shard mean 306), with the largest single shard accounting for 2,981 roots (6.9 percent of the total). Every reduction between the 1,388,735 input papers and the 5,002,881 attached observations thus falls into an explicit, counted class.}
\label{fig:A11}
\end{figure}

The compiler runs across the entire corpus. Across 1,388,735 papers, compilation yields 5,593,849 canonical device roots and 5,550,692 compiled device graphs containing 115,426,325 nodes and 54,548,746 physical edges under the frozen schema. Expanding each unit across its attached experimental conditions and measurement records produces 35,299,953 training instances (6.36 per unit). In the final stage, 5,002,881 labeled measurements attach across 4,155,857 labeled training instances, 754,662 units, 538,253 papers, and 4,111,481 distinct measurement contexts. Figure~\ref{fig:A11} traces the full pipeline on one record axis, from input papers to attached observations.

\section{Universal device twin architecture, training, and per-architecture results}
\label{app:A.19}

\S\ref{app:A.19.5} and Table~\ref{tab:app-t2} extend the per-family summary of \S\ref{app:A.15} with architecture counts, compiled device graphs, target set breadth, and target set observation totals.

\subsection{Relation-keyed message passing on coarse endpoint triples}
\label{app:A.19.1}

The universal device twin is a single heterogeneous graph network shared across all 13 device families and all 93 architectures. Its central design rule keys every convolution module on the \emph{coarse endpoint triple} (the coarse parent of the source role, the relation, and the coarse parent of the target role), while keeping all 215 fine roles as distinct node types with dedicated input projections. The schema instantiates one convolution module for each admissible coarse endpoint pair and relation used by at least one enabled architecture. This finite registry defines 169 admissible coarse endpoint pairs across the 22 globally shared relations, ranging from 15 for \texttt{mechanical\_\allowbreak{}support} and 14 each for \texttt{constituent\_\allowbreak{}of} and \texttt{operating\_\allowbreak{}condition} down to one for \texttt{reaction\_\allowbreak{}conversion}. Every observed fine-role triple dispatches through its parent roles onto exactly one of these 169 keys. For undirected physical relations, both directed serializations map to the same canonical unordered key, so forward and reverse edges tie directly to the same parameter block by construction.

Table~\ref{tab:app-c3} lists the registry by relation, and Table~\ref{tab:app-c5} lists it by coarse parent. Coarse-triple keying keeps a single model across ninety-three architectures tightly parameterized. Keying on fine roles would open 215 $\times$ 22 $\times$ 215 = 1,016,950 ordered triples, isolating small families of a few thousand graphs into private weight blocks. Keying on 16 coarse parents compresses the registry to 169 modules, so every device family exhibiting a physical interaction updates the same weights. All 16 coarse parents and all 22 relations appear in the registry, leaving no coarse parent without an incident module. Four core relations (\texttt{constituent\_\allowbreak{}of}, \texttt{operating\_\allowbreak{}condition}, \texttt{process\_\allowbreak{}treatment}, and \texttt{mechanism\_\allowbreak{}effect}) span all 13 device families, \texttt{mechanical\_\allowbreak{}support} spans 12, and \texttt{phase\_\allowbreak{}contact} spans 11. Even the three narrowest relations (\texttt{capacitive\_\allowbreak{}coupling}, \texttt{selective\_\allowbreak{}permeation}, and \texttt{field\_\allowbreak{}transduction}) still cover three device families each. Forty-one scoped endpoint overrides extend specific pairs for named device families under explicit guards, and every override must resolve to an executable realizing rule. Cross-family transfer emerges directly from this shared parameter structure, without any auxiliary loss term.

\subsection{Network stack, attention readout, and two-branch fusion}
\label{app:A.19.2}

Input node tensors take the feature width of their coarse parent's category (61 dimensions for the twelve material coarse families and \texttt{species}; 51 for \texttt{condition}, \texttt{process}, and \texttt{mechanism}), and each present node type applies its own linear projection into a shared hidden width. Each message-passing layer sums relation-specific convolutions across relations, adds a GCNII-style initial residual that injects a fixed fraction of the input representation, and applies ReLU and dropout. Non-finite values are clamped to zero at entry and after every convolution so missing descriptors propagate cleanly as explicit zeros without introducing NaNs. At readout, a two-layer gating network performs LayerNorm-normalized attention pooling per readout node type, and a jumping-knowledge layer concatenates the final pooled state with the elementwise maximum across the pre-convolution and intermediate pooled states. A two-layer MLP then maps the pooled vector to a three-class logit vector for each head.

The 320-dimensional fingerprint branch stays strictly separate from node feature vectors. Stored as an independent sparse modality indexed by a separate array and forward row map, it projects deterministically onto five logical slots (\texttt{primary\_\allowbreak{}active}, \texttt{target\_\allowbreak{}species}, \texttt{recognition\_\allowbreak{}inter\allowbreak{}face}, \texttt{medium\_\allowbreak{}or\_\allowbreak{}electro\allowbreak{}lyte}, and \texttt{secondary\_\allowbreak{}functional}), each populated via a priority-ordered role list. Because native representations vary by material class (132-dimensional MAGPIE descriptors for inorganics, 256-bit Morgan/ECFP4 fingerprints for molecules and polymers, 320-dimensional ESM-2 embeddings for proteins, and 256-dimensional DNABERT-S embeddings for nucleic acids), each slot also records \texttt{fp\_\allowbreak{}present}, \texttt{fp\_\allowbreak{}dim\_\allowbreak{}mask}, \texttt{fp\_\allowbreak{}kind}, and \texttt{fp\_\allowbreak{}native\_\allowbreak{}dim}. This branch emits its own three-class logits and fuses into the graph output through a single learnable scalar gate $\gamma$, $\mathrm{logits} = \mathrm{GNN}(g) + \gamma\,\mathrm{FP}(f)$, trained in a second stage while the graph branch remains frozen. Across the three released field-effect models of \cite{ref41} (lower detection limit, upper detection limit, and sensitivity), $\gamma$ converges to 0.3228, 0.2711, and 0.3016, confirming that the fingerprint modality contributes a weighted correction to a topology-dominant prediction.

\subsection{Masked multi-head loss over one hundred and eight prediction heads}
\label{app:A.19.3}

Every graph stores a target block spanning all 108 prediction heads, recording a class, a numerical value, an availability mask, and a label-quality mask for each head. Only entries where both masks evaluate to true contribute to training and evaluation; missing labels add zero loss and zero metric denominator. Each graph therefore backpropagates gradients exclusively to the one to three heads for which it holds measurements, while the shared trunk trains on every device family in the batch. This masked supervision allows 108 heads to coexist in a single model without diluting one another. Each task is uniquely keyed by a five-tuple of metric identifier, measurement definition, normalization basis, reference basis, and directionality, preventing the same key from receiving conflicting bins or head names across device family rounds.

Every head uses a uniform ordinal layout with three classes ordered along the ascending transformed value (class 0 low, class 2 high). Desirability is stored separately, so a lower-better observable such as overpotential and a higher-better observable such as power conversion efficiency share identical head geometry without coupling their optimization direction. Bin boundaries follow a strict hierarchy. Frozen metric-specific domain thresholds take precedence, followed by legacy field-effect thresholds, and finally a training-partition fallback. Under that fallback, positive order-of-magnitude metrics are log10-transformed, clipped to the q02--q98 quantiles after unit and basis validation, and partitioned into three equal-width intervals spanning at least one decade each. Bounded percentage metrics use a linear partition on the preserved 0--100 scale, while signed contextual metrics receive no automatic binning. All cut points are frozen at release; validation and test partitions inherit the released registry boundaries, and recomputing bins on the full dataset is prohibited. Five supervision guards zero the training mask on any ambiguous entry, rejecting unbound entity or system values, invalid units, bases, or references, unresolved conflicts, measurements tagged as applied conditions, protocol parameters, or process parameters, and any feature encoding label availability or task identity. Augmented records retain their original class only when the transformed target provably stays inside the same frozen bin; otherwise the pipeline recomputes or masks the label.

The head inventory is defined directly inside the schema. Thirteen ordered primary target sets comprise 144 (device family, head) entries across 110 unique metric names, of which 108 have trainable observations totaling 5,002,881 across the corpus. Target set breadth ranges from four heads (\texttt{intrinsic\_\allowbreak{}material\_\allowbreak{}system} and \texttt{inter\allowbreak{}facial\_\allowbreak{}functional\_\allowbreak{}surface}) to 39 (\texttt{electro\allowbreak{}chemical\_\allowbreak{}cell}), and each subsequent domain round must draw its target set exclusively from existing canonical or derived identifiers so no round introduces private bins or head names. Directionality is specified for 121 metrics (78 higher-better, 19 lower-better, and 24 contextual). Table~\ref{tab:app-t8} lists all thirteen target sets in full.

\begingroup
\footnotesize
\setlength{\tabcolsep}{3.0pt}
\renewcommand{\arraystretch}{0.92}
\begin{longtable}{L{0.1650\linewidth}L{0.0916\linewidth}L{0.6881\linewidth}}
\caption{The thirteen ordered primary target sets, totaling 144 (device family, head) entries across 110 unique metric names, of which 108 contain trainable observations. Target set breadth spans four to thirty-nine heads, with nineteen heads shared across multiple device families.}\label{tab:app-t8}\\
\toprule
\textbf{Device family} & \textbf{Target set length} & \textbf{Ordered primary target set} \\
\midrule
\endfirsthead
\multicolumn{3}{l}{\emph{Table \thetable\ (continued)}}\\
\toprule
\textbf{Device family} & \textbf{Target set length} & \textbf{Ordered primary target set} \\
\midrule
\endhead
\midrule
\multicolumn{3}{r}{\emph{continued on next page}}\\
\endfoot
\bottomrule
\endlastfoot
\texttt{bio\allowbreak{}interface\_\allowbreak{}delivery\_\allowbreak{}scaffold} & 7 & \texttt{release\_\allowbreak{}fraction}, \texttt{release\_\allowbreak{}rate}, \texttt{cell\_\allowbreak{}viability}, \texttt{antimicrobial\_\allowbreak{}reduction}, \texttt{binding\_\allowbreak{}affinity\_\allowbreak{}Kd}, \texttt{IC50}, \texttt{EC50} \\
\texttt{catalytic\_\allowbreak{}reactor} & 12 & \texttt{conversion}, \texttt{product\_\allowbreak{}yield}, \texttt{product\_\allowbreak{}selectivity}, \texttt{turnover\_\allowbreak{}frequency}, \texttt{turnover\_\allowbreak{}number}, \texttt{degradation\_\allowbreak{}rate\_\allowbreak{}constant}, \texttt{enantiomeric\_\allowbreak{}excess}, \texttt{activation\_\allowbreak{}energy}, \texttt{removal\_\allowbreak{}efficiency}, \texttt{hydrogen\_\allowbreak{}evolution\_\allowbreak{}rate}, \texttt{IC50}, \texttt{EC50} \\
\texttt{electro\allowbreak{}chemical\_\allowbreak{}cell} & 39 & \texttt{overpotential}, \texttt{Tafel\_\allowbreak{}slope}, \texttt{current\_\allowbreak{}density}, \texttt{onset\_\allowbreak{}potential}, \texttt{exchange\_\allowbreak{}current\_\allowbreak{}density}, \texttt{charge\_\allowbreak{}transfer\_\allowbreak{}resistance}, \texttt{Faradaic\_\allowbreak{}efficiency}, \texttt{specific\_\allowbreak{}capacity}, \texttt{areal\_\allowbreak{}capacity}, \texttt{specific\_\allowbreak{}capacitance}, \texttt{areal\_\allowbreak{}capacitance}, \texttt{volumetric\_\allowbreak{}capacitance}, \texttt{capacitance\_\allowbreak{}retention}, \texttt{equivalent\_\allowbreak{}series\_\allowbreak{}resistance}, \texttt{voltage\_\allowbreak{}window}, \texttt{energy\_\allowbreak{}density}, \texttt{power\_\allowbreak{}density}, \texttt{cycle\_\allowbreak{}life}, \texttt{Coulombic\_\allowbreak{}efficiency}, \texttt{LOD}, \texttt{sensitivity}, \texttt{response\_\allowbreak{}time}, \texttt{recovery\_\allowbreak{}time}, \texttt{selectivity}, \texttt{adsorption\_\allowbreak{}capacity}, \texttt{salt\_\allowbreak{}rejection}, \texttt{extraction\_\allowbreak{}efficiency}, \texttt{ionic\_\allowbreak{}conductivity}, \texttt{proton\_\allowbreak{}conductivity}, \texttt{capacity\_\allowbreak{}retention}, \texttt{linear\_\allowbreak{}range}, \texttt{cell\_\allowbreak{}voltage}, \texttt{half\_\allowbreak{}wave\_\allowbreak{}potential}, \texttt{diffusion\_\allowbreak{}coefficient}, \texttt{electrical\_\allowbreak{}conductivity}, \texttt{mass\_\allowbreak{}activity}, \texttt{energy\_\allowbreak{}efficiency}, \texttt{removal\_\allowbreak{}efficiency}, \texttt{hydrogen\_\allowbreak{}evolution\_\allowbreak{}rate} \\
\texttt{electro\allowbreak{}mechanical\_\allowbreak{}transducer} & 5 & \texttt{sensitivity}, \texttt{response\_\allowbreak{}time}, \texttt{gauge\_\allowbreak{}factor}, \texttt{actuation\_\allowbreak{}strain}, \texttt{displacement} \\
\texttt{field\_\allowbreak{}effect\_\allowbreak{}device} & 9 & \texttt{mobility}, \texttt{on\_\allowbreak{}off\_\allowbreak{}ratio}, \texttt{threshold\_\allowbreak{}voltage}, \texttt{subthreshold\_\allowbreak{}swing}, \texttt{sensitivity}, \texttt{LOD}, \texttt{response\_\allowbreak{}time}, \texttt{recovery\_\allowbreak{}time}, \texttt{linear\_\allowbreak{}range} \\
\texttt{inter\allowbreak{}facial\_\allowbreak{}functional\_\allowbreak{}surface} & 4 & \texttt{corrosion\_\allowbreak{}current\_\allowbreak{}density}, \texttt{corrosion\_\allowbreak{}rate}, \texttt{polarization\_\allowbreak{}resistance}, \texttt{contact\_\allowbreak{}angle} \\
\texttt{intrinsic\_\allowbreak{}material\_\allowbreak{}system} & 4 & \texttt{bandgap}, \texttt{work\_\allowbreak{}function}, \texttt{formation\_\allowbreak{}energy}, \texttt{adsorption\_\allowbreak{}energy} \\
\texttt{junction\_\allowbreak{}stack\_\allowbreak{}device} & 13 & \texttt{PCE}, \texttt{EQE}, \texttt{responsivity}, \texttt{detectivity}, \texttt{open\_\allowbreak{}circuit\_\allowbreak{}voltage}, \texttt{short\_\allowbreak{}circuit\_\allowbreak{}current\_\allowbreak{}density}, \texttt{fill\_\allowbreak{}factor}, \texttt{quantum\_\allowbreak{}yield}, \texttt{removal\_\allowbreak{}efficiency}, \texttt{luminance}, \texttt{turn\_\allowbreak{}on\_\allowbreak{}voltage}, \texttt{current\_\allowbreak{}efficacy}, \texttt{power\_\allowbreak{}efficacy} \\
\texttt{optical\_\allowbreak{}assay} & 9 & \texttt{LOD}, \texttt{sensitivity}, \texttt{enhancement\_\allowbreak{}factor}, \texttt{selectivity}, \texttt{reproducibility\_\allowbreak{}rsd}, \texttt{linear\_\allowbreak{}range}, \texttt{quantum\_\allowbreak{}yield}, \texttt{IC50}, \texttt{EC50} \\
\texttt{resistive\_\allowbreak{}switching\_\allowbreak{}transducer} & 9 & \texttt{sensitivity}, \texttt{LOD}, \texttt{response\_\allowbreak{}time}, \texttt{recovery\_\allowbreak{}time}, \texttt{on\_\allowbreak{}off\_\allowbreak{}ratio}, \texttt{stability\_\allowbreak{}cycles}, \texttt{gauge\_\allowbreak{}factor}, \texttt{linear\_\allowbreak{}range}, \texttt{electrical\_\allowbreak{}conductivity} \\
\texttt{selective\_\allowbreak{}transport\_\allowbreak{}module} & 21 & \texttt{permeance}, \texttt{permeability}, \texttt{selectivity}, \texttt{separation\_\allowbreak{}factor}, \texttt{salt\_\allowbreak{}rejection}, \texttt{water\_\allowbreak{}flux}, \texttt{adsorption\_\allowbreak{}capacity}, \texttt{Langmuir\_\allowbreak{}qmax}, \texttt{Freundlich\_\allowbreak{}KF}, \texttt{Henry\_\allowbreak{}constant}, \texttt{distribution\_\allowbreak{}coefficient}, \texttt{distribution\_\allowbreak{}ratio}, \texttt{breakthrough\_\allowbreak{}time}, \texttt{extraction\_\allowbreak{}efficiency}, \texttt{stripping\_\allowbreak{}efficiency}, \texttt{PFAS\_\allowbreak{}removal}, \texttt{TOC\_\allowbreak{}removal}, \texttt{COD\_\allowbreak{}removal}, \texttt{ionic\_\allowbreak{}conductivity}, \texttt{proton\_\allowbreak{}conductivity}, \texttt{removal\_\allowbreak{}efficiency} \\
\texttt{structural\_\allowbreak{}load\_\allowbreak{}path} & 5 & \texttt{tensile\_\allowbreak{}strength}, \texttt{youngs\_\allowbreak{}modulus}, \texttt{fracture\_\allowbreak{}toughness}, \texttt{fatigue\_\allowbreak{}life}, \texttt{hardness} \\
\texttt{thermal\_\allowbreak{}management\_\allowbreak{}system} & 7 & \texttt{thermal\_\allowbreak{}conductivity}, \texttt{thermal\_\allowbreak{}resistance}, \texttt{inter\allowbreak{}facial\_\allowbreak{}thermal\_\allowbreak{}resistance}, \texttt{latent\_\allowbreak{}heat}, \texttt{ZT}, \texttt{Seebeck}, \texttt{power\_\allowbreak{}factor} \\
\textbf{13 target sets} & \textbf{144 entries, 110 unique names, 108 with trainable observations} & --- \\
\end{longtable}
\endgroup

\subsection{Data-splitting protocol and five-fold cross-validation}
\label{app:A.19.4}

All 13 device families set \texttt{default\_\allowbreak{}train: true} and no architecture specifies a training-tier override, so all 93 architectures are trainable and all 93 are trained.

By default, the pipeline enforces \texttt{paper\_\allowbreak{}group\_\allowbreak{}split}, grouping records by normalized DOI together with a deterministic near-duplicate cluster built from summary, system, material, and metric signatures. Aliases, architectures, operating conditions, and detected preprint-to-journal duplicates therefore remain on one side of every split. Two stricter strategies complement this default: \texttt{material\_\allowbreak{}system\_\allowbreak{}family\_\allowbreak{}split}, which groups records by active composition family $\times$ device family $\times$ architecture $\times$ target family under a frozen clustering rule, and \texttt{temporal\_\allowbreak{}split}, which splits by publication year wherever timestamps are available. Every benchmark logs its split strategy, overlap diagnostics, and task-wise label counts.

All per-architecture results below come from five-fold cross-validation, following the data-processing and splitting protocol of \cite{ref41}. Across ninety-three architectures, three heads, and five folds, this yields 1,395 held-out fold evaluations; each table cell reports the five-fold mean alongside the across-fold standard deviation. Inverse-frequency class weights, normalized to unit mean, are computed solely on the training partition of each fold.

\subsection{Per-architecture accuracy across ninety-three architectures}
\label{app:A.19.5}

A single model spans all 13 device families and all 93 architectures, predicting three heads per architecture as three-class decisions. Table~\ref{tab:app-t1} breaks the corpus-level means of \S4.3 down across all 93 architectures. Macro mean accuracy over the 93 architectures reaches 0.7320, 0.7438, and 0.7341 across the three heads, with across-architecture standard deviations of 0.1033, 0.1024, and 0.1023. Head-1 accuracy ranges from 0.492 on \texttt{thermal\_\allowbreak{}management\_\allowbreak{}system|thermo\allowbreak{}electric\_\allowbreak{}module} to 0.956 on \texttt{field\_\allowbreak{}effect\_\allowbreak{}device|remote\_\allowbreak{}electro\allowbreak{}lyte\_\allowbreak{}gated}. Overall, 8 of the 93 architectures achieve at least 0.90, 23 reach 0.80 or higher, 54 reach 0.70 or higher, and 84 reach 0.60 or higher.

The two dispersion measures in the table capture distinct quantities and differ by a factor of 4.5. Across all 279 architecture-head evaluations, the mean across-fold standard deviation is 0.0230 (ranging from 0.007 to 0.058), whereas the across-architecture standard deviation is 0.1033. Within any individual architecture, the five held-out folds agree within roughly two accuracy points, while the gap between the strongest and weakest device families exceeds 37 points. Run-to-run fitting noise is minimal; the reported spread reflects real structural and supervision differences across device families.

\begin{figure}[htbp]
\centering
\includegraphics[width=\linewidth,height=0.68\textheight,keepaspectratio]{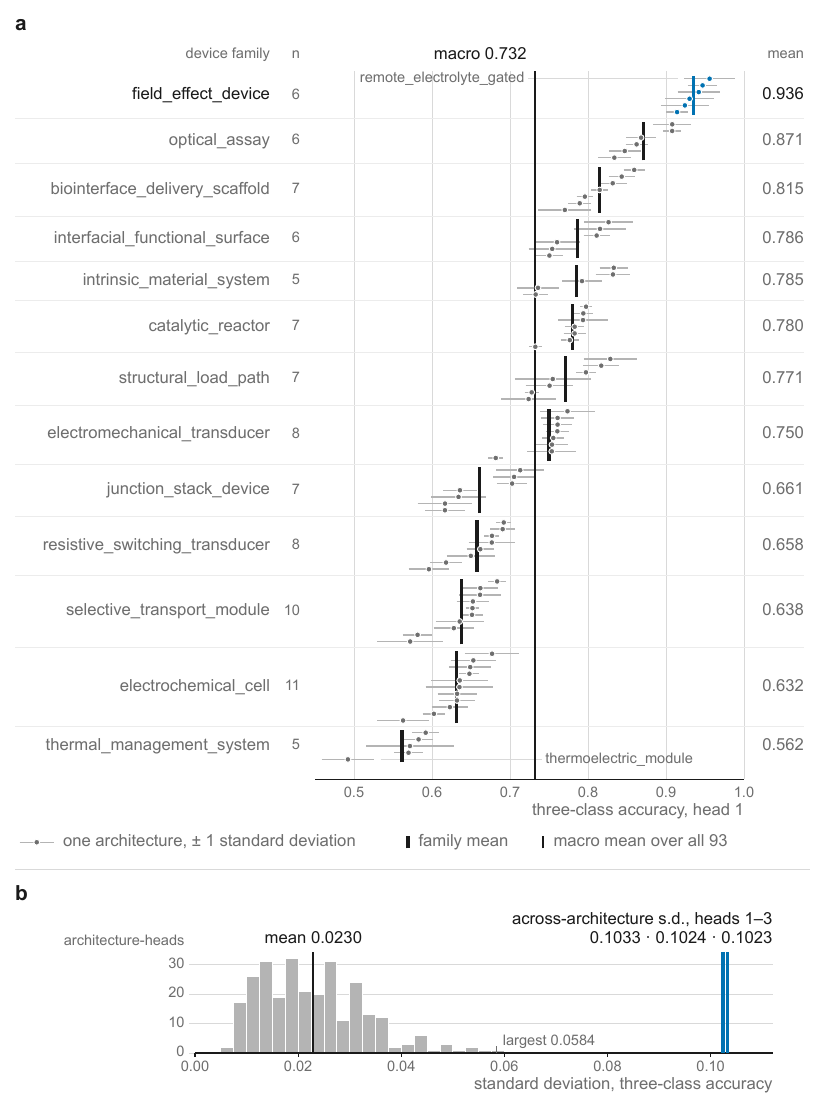}
\caption{\textbf{The 93-architecture accuracy strip, by device family.} (a) Head-1 three-class accuracy for all 93 frozen schema architectures, plotted one row per architecture, grouped into the 13 device families, and ordered by family mean. Each whisker marks $\pm$1 standard deviation across that architecture's five folds, heavy ticks show family means, and the vertical rule marks the 93-architecture macro mean of 0.7320. Family means span from 0.936 on \texttt{field\_\allowbreak{}effect\_\allowbreak{}device} to 0.562 on \texttt{thermal\_\allowbreak{}management\_\allowbreak{}system}, while individual architectures span from 0.492 (\texttt{thermal\_\allowbreak{}management\_\allowbreak{}system | thermo\allowbreak{}electric\_\allowbreak{}module}) to 0.956 (\texttt{field\_\allowbreak{}effect\_\allowbreak{}device | remote\_\allowbreak{}electro\allowbreak{}lyte\_\allowbreak{}gated}). Across the 93 architectures (distributed by family as 6, 6, 7, 6, 5, 7, 7, 8, 7, 8, 10, 11, and 5), 8 score at or above 0.90, 23 at or above 0.80, 54 at or above 0.70, and 84 at or above 0.60. All six field-effect architectures score between 0.914 and 0.956 on head 1 (\texttt{mobility}); for scale context, our prior single-family model \cite{ref41} covered one FET template and three sensing heads at 0.877, 0.851, and 0.923. (b) Direct comparison of the two dispersions on a common axis, plotting all 279 across-fold standard deviations (93 architectures $\times$ 3 prediction heads) against the three across-architecture standard deviations reported in \S4.3 (0.1033, 0.1024, and 0.1023). Across-fold standard deviations center at 0.0230 (0.0228 on head 1 alone) and reach a maximum of 0.0584 among all 279, placing every one of the 279 fold values below the smallest across-architecture value. Overall, accuracy varies 4.5$\times$ more across device families than across repeated folds of one architecture, confirming that the 0.103 spread in \S4.3 arises from architecture-specific device physics and supervision breadth.}
\label{fig:A1}
\end{figure}

Table~\ref{tab:app-t2} aggregates results to the 13 device families alongside two schema quantities that shape each family's score, namely its compiled device graph count and the breadth of its observable target set. Family accuracy runs from 0.936 / 0.945 / 0.923 for \texttt{field\_effect\_device} down to 0.562 / 0.577 / 0.579 for \texttt{thermal\_management\_system}, diverging sharply from raw corpus volume. The largest family by compiled units, \texttt{intrinsic\_material\_system} (2,021,075 of 5,550,618 graphs), ranks fifth at 0.785. Conversely, \texttt{optical\_assay} is ninth in corpus size with 93,014 units yet places second at 0.871, while \texttt{electro\allowbreak{}chemical\_cell} is third largest at 768,584 units but faces the broadest supervision load at 39 heads and ranks twelfth at 0.632. Table~\ref{tab:app-c2} details the frozen template geometry for every architecture, spanning from a median of 7 roles per architecture in \texttt{intrinsic\_\allowbreak{}material\_\allowbreak{}system} (and 10 in \texttt{catalytic\_\allowbreak{}reactor}) to a median of 67 roles and 217 edges in \texttt{biointerface\_delivery\_scaffold}, all resolved by one shared parameter set. Figure~\ref{fig:A1} compares the across-fold and across-architecture dispersions side by side.

\begingroup
\footnotesize
\setlength{\tabcolsep}{3.0pt}
\renewcommand{\arraystretch}{0.92}
\begin{longtable}{L{0.1453\linewidth}L{0.2817\linewidth}rrrrrr}
\caption{Three-class accuracy of the universal device twin across all ninety-three architectures. Each row corresponds to one architecture; head columns report the mean over five paper-grouped held-out folds, and each \emph{s.d.} column reports the standard deviation across those folds (ninety-three architectures $\times$ three heads $\times$ five folds = 1,395 held-out fold evaluations). The final row lists the macro mean and across-architecture standard deviation over all 93 architectures, matching the summary quoted in \S4.3.}\label{tab:app-t1}\\
\toprule
\textbf{Device family} & \textbf{Architecture} & \textbf{Head 1} & \textbf{s.d.} & \textbf{Head 2} & \textbf{s.d.} & \textbf{Head 3} & \textbf{s.d.} \\
\midrule
\endfirsthead
\multicolumn{8}{l}{\emph{Table \thetable\ (continued)}}\\
\toprule
\textbf{Device family} & \textbf{Architecture} & \textbf{Head 1} & \textbf{s.d.} & \textbf{Head 2} & \textbf{s.d.} & \textbf{Head 3} & \textbf{s.d.} \\
\midrule
\endhead
\midrule
\multicolumn{8}{r}{\emph{continued on next page}}\\
\endfoot
\bottomrule
\endlastfoot
\texttt{biointerface\_\allowbreak{}delivery\_\allowbreak{}scaffold} & \texttt{antibiofilm} & 0.843 & 0.017 & 0.859 & 0.019 & 0.855 & 0.036 \\
 & \texttt{antimicrobial\_\allowbreak{}surface} & 0.770 & 0.034 & 0.776 & 0.021 & 0.761 & 0.027 \\
 & \texttt{cell\_\allowbreak{}inter\allowbreak{}face} & 0.815 & 0.011 & 0.844 & 0.025 & 0.841 & 0.025 \\
 & \texttt{drug\_\allowbreak{}delivery} & 0.789 & 0.015 & 0.795 & 0.014 & 0.785 & 0.025 \\
 & \texttt{gene\_\allowbreak{}delivery} & 0.796 & 0.010 & 0.777 & 0.024 & 0.790 & 0.011 \\
 & \texttt{implant\_\allowbreak{}inter\allowbreak{}face} & 0.832 & 0.018 & 0.850 & 0.010 & 0.830 & 0.019 \\
 & \texttt{tissue\_\allowbreak{}scaffold} & 0.859 & 0.014 & 0.863 & 0.011 & 0.861 & 0.028 \\
\texttt{catalytic\_\allowbreak{}reactor} & \texttt{advanced\_\allowbreak{}oxidation} & 0.783 & 0.012 & 0.795 & 0.019 & 0.803 & 0.012 \\
 & \texttt{antimicrobial\_\allowbreak{}ros} & 0.733 & 0.008 & 0.733 & 0.014 & 0.736 & 0.014 \\
 & \texttt{biocatalytic} & 0.783 & 0.014 & 0.803 & 0.026 & 0.798 & 0.019 \\
 & \texttt{heterogeneous} & 0.794 & 0.031 & 0.818 & 0.025 & 0.794 & 0.010 \\
 & \texttt{homogeneous} & 0.777 & 0.011 & 0.808 & 0.019 & 0.795 & 0.024 \\
 & \texttt{photo\allowbreak{}catalytic} & 0.794 & 0.012 & 0.827 & 0.015 & 0.809 & 0.007 \\
 & \texttt{thermo\allowbreak{}catalytic} & 0.797 & 0.007 & 0.815 & 0.015 & 0.796 & 0.018 \\
\texttt{electro\allowbreak{}chemical\_\allowbreak{}cell} & \texttt{battery\_\allowbreak{}full\_\allowbreak{}cell} & 0.623 & 0.023 & 0.633 & 0.014 & 0.627 & 0.022 \\
 & \texttt{battery\_\allowbreak{}half\_\allowbreak{}cell} & 0.632 & 0.025 & 0.650 & 0.026 & 0.630 & 0.032 \\
 & \texttt{corrosion\_\allowbreak{}cell} & 0.649 & 0.027 & 0.649 & 0.011 & 0.628 & 0.021 \\
 & \texttt{coupled\_\allowbreak{}recycling\_\allowbreak{}electro\allowbreak{}lysis} & 0.635 & 0.043 & 0.661 & 0.045 & 0.636 & 0.019 \\
 & \texttt{electro\allowbreak{}catalysis} & 0.636 & 0.036 & 0.655 & 0.023 & 0.637 & 0.020 \\
 & \texttt{electro\allowbreak{}chemical\_\allowbreak{}sensor} & 0.632 & 0.023 & 0.663 & 0.030 & 0.639 & 0.031 \\
 & \texttt{flow\_\allowbreak{}cell} & 0.602 & 0.014 & 0.609 & 0.016 & 0.584 & 0.030 \\
 & \texttt{membrane\_\allowbreak{}electrode\_\allowbreak{}assembly} & 0.677 & 0.035 & 0.676 & 0.018 & 0.638 & 0.029 \\
 & \texttt{photo\allowbreak{}electro\allowbreak{}chemical} & 0.653 & 0.029 & 0.672 & 0.032 & 0.635 & 0.053 \\
 & \texttt{super\allowbreak{}capacitor} & 0.648 & 0.013 & 0.659 & 0.015 & 0.633 & 0.033 \\
 & \texttt{three\_\allowbreak{}electrode} & 0.563 & 0.033 & 0.573 & 0.016 & 0.553 & 0.045 \\
\texttt{electro\allowbreak{}mechanical\_\allowbreak{}transducer} & \texttt{capacitive\_\allowbreak{}pressure} & 0.682 & 0.010 & 0.703 & 0.027 & 0.688 & 0.014 \\
 & \texttt{mems\_\allowbreak{}actuator} & 0.774 & 0.035 & 0.765 & 0.009 & 0.757 & 0.025 \\
 & \texttt{piezo\allowbreak{}electric\_\allowbreak{}actuator} & 0.754 & 0.020 & 0.761 & 0.009 & 0.758 & 0.019 \\
 & \texttt{piezo\allowbreak{}electric\_\allowbreak{}sensor} & 0.754 & 0.032 & 0.779 & 0.013 & 0.756 & 0.011 \\
 & \texttt{qcm} & 0.761 & 0.021 & 0.772 & 0.022 & 0.758 & 0.014 \\
 & \texttt{resonator} & 0.761 & 0.018 & 0.773 & 0.045 & 0.758 & 0.021 \\
 & \texttt{saw} & 0.755 & 0.014 & 0.761 & 0.010 & 0.750 & 0.019 \\
 & \texttt{soft\_\allowbreak{}actuator} & 0.761 & 0.015 & 0.766 & 0.010 & 0.762 & 0.017 \\
\texttt{field\_\allowbreak{}effect\_\allowbreak{}device} & \texttt{biofet} & 0.930 & 0.031 & 0.935 & 0.035 & 0.930 & 0.050 \\
 & \texttt{dual\_\allowbreak{}gate} & 0.942 & 0.027 & 0.958 & 0.015 & 0.919 & 0.022 \\
 & \texttt{floating\_\allowbreak{}gate} & 0.947 & 0.019 & 0.939 & 0.058 & 0.930 & 0.038 \\
 & \texttt{photo\allowbreak{}transistor} & 0.924 & 0.031 & 0.956 & 0.036 & 0.919 & 0.026 \\
 & \texttt{remote\_\allowbreak{}electro\allowbreak{}lyte\_\allowbreak{}gated} & 0.956 & 0.032 & 0.948 & 0.013 & 0.914 & 0.023 \\
 & \texttt{standard} & 0.914 & 0.014 & 0.936 & 0.034 & 0.924 & 0.018 \\
\texttt{inter\allowbreak{}facial\_\allowbreak{}functional\_\allowbreak{}surface} & \texttt{adsorptive\_\allowbreak{}surface} & 0.751 & 0.017 & 0.755 & 0.008 & 0.755 & 0.011 \\
 & \texttt{antifouling} & 0.754 & 0.030 & 0.754 & 0.032 & 0.764 & 0.024 \\
 & \texttt{corrosion\_\allowbreak{}barrier} & 0.815 & 0.034 & 0.834 & 0.012 & 0.848 & 0.011 \\
 & \texttt{functional\allowbreak{}ized\_\allowbreak{}surface} & 0.760 & 0.029 & 0.771 & 0.011 & 0.773 & 0.050 \\
 & \texttt{passivation} & 0.811 & 0.017 & 0.833 & 0.027 & 0.843 & 0.015 \\
 & \texttt{protective\_\allowbreak{}coating} & 0.826 & 0.031 & 0.844 & 0.019 & 0.845 & 0.013 \\
\texttt{intrinsic\_\allowbreak{}material\_\allowbreak{}system} & \texttt{composite} & 0.832 & 0.022 & 0.846 & 0.027 & 0.855 & 0.030 \\
 & \texttt{heterostructure} & 0.792 & 0.026 & 0.815 & 0.011 & 0.823 & 0.010 \\
 & \texttt{process\_\allowbreak{}conditioned\_\allowbreak{}material} & 0.833 & 0.018 & 0.834 & 0.016 & 0.836 & 0.027 \\
 & \texttt{single\_\allowbreak{}material} & 0.733 & 0.016 & 0.754 & 0.012 & 0.763 & 0.024 \\
 & \texttt{surface\_\allowbreak{}adsorption\_\allowbreak{}pair} & 0.736 & 0.027 & 0.768 & 0.037 & 0.779 & 0.030 \\
\texttt{junction\_\allowbreak{}stack\_\allowbreak{}device} & \texttt{light\_\allowbreak{}emitter} & 0.634 & 0.035 & 0.628 & 0.024 & 0.631 & 0.026 \\
 & \texttt{photo\allowbreak{}detector} & 0.705 & 0.027 & 0.721 & 0.020 & 0.699 & 0.022 \\
 & \texttt{pin\_\allowbreak{}stack} & 0.617 & 0.025 & 0.649 & 0.027 & 0.632 & 0.035 \\
 & \texttt{pn\_\allowbreak{}diode} & 0.713 & 0.031 & 0.727 & 0.008 & 0.705 & 0.018 \\
 & \texttt{schottky} & 0.703 & 0.019 & 0.722 & 0.036 & 0.707 & 0.025 \\
 & \texttt{solar\_\allowbreak{}cell} & 0.636 & 0.021 & 0.659 & 0.038 & 0.662 & 0.026 \\
 & \texttt{tandem} & 0.617 & 0.035 & 0.662 & 0.032 & 0.639 & 0.012 \\
\texttt{optical\_\allowbreak{}assay} & \texttt{colorimetric} & 0.862 & 0.014 & 0.858 & 0.043 & 0.835 & 0.023 \\
 & \texttt{fluorescence} & 0.868 & 0.019 & 0.874 & 0.013 & 0.857 & 0.018 \\
 & \texttt{photo\allowbreak{}luminescence} & 0.908 & 0.024 & 0.908 & 0.014 & 0.908 & 0.008 \\
 & \texttt{plasmonic\_\allowbreak{}resonance} & 0.834 & 0.021 & 0.867 & 0.010 & 0.850 & 0.018 \\
 & \texttt{raman} & 0.908 & 0.012 & 0.908 & 0.024 & 0.901 & 0.019 \\
 & \texttt{sers\_\allowbreak{}microfluidic} & 0.847 & 0.020 & 0.858 & 0.014 & 0.848 & 0.009 \\
\texttt{resistive\_\allowbreak{}switching\_\allowbreak{}transducer} & \texttt{chemi\allowbreak{}resistive\_\allowbreak{}gas\_\allowbreak{}sensor} & 0.662 & 0.018 & 0.664 & 0.024 & 0.654 & 0.010 \\
 & \texttt{magneto\allowbreak{}resistive} & 0.596 & 0.026 & 0.595 & 0.022 & 0.600 & 0.033 \\
 & \texttt{memristor} & 0.618 & 0.021 & 0.616 & 0.020 & 0.602 & 0.027 \\
 & \texttt{phase\_\allowbreak{}change\_\allowbreak{}memory} & 0.691 & 0.016 & 0.697 & 0.029 & 0.689 & 0.030 \\
 & \texttt{photo\allowbreak{}conductive} & 0.692 & 0.010 & 0.699 & 0.028 & 0.685 & 0.036 \\
 & \texttt{piezo\allowbreak{}resistive\_\allowbreak{}sensor} & 0.650 & 0.031 & 0.672 & 0.029 & 0.657 & 0.013 \\
 & \texttt{simple\_\allowbreak{}two\_\allowbreak{}terminal} & 0.677 & 0.010 & 0.694 & 0.027 & 0.692 & 0.047 \\
 & \texttt{thermo\allowbreak{}resistive} & 0.677 & 0.030 & 0.672 & 0.015 & 0.685 & 0.015 \\
\texttt{selective\_\allowbreak{}transport\_\allowbreak{}module} & \texttt{chromato\allowbreak{}graphic\_\allowbreak{}separation} & 0.572 & 0.042 & 0.591 & 0.042 & 0.582 & 0.032 \\
 & \texttt{crystallization\_\allowbreak{}capture} & 0.652 & 0.009 & 0.663 & 0.013 & 0.649 & 0.026 \\
 & \texttt{ion\_\allowbreak{}exchange} & 0.636 & 0.031 & 0.644 & 0.012 & 0.630 & 0.014 \\
 & \texttt{leaching\_\allowbreak{}extraction} & 0.662 & 0.027 & 0.663 & 0.026 & 0.684 & 0.017 \\
 & \texttt{liquid\_\allowbreak{}liquid\_\allowbreak{}extraction} & 0.662 & 0.022 & 0.666 & 0.020 & 0.650 & 0.011 \\
 & \texttt{membrane\_\allowbreak{}distillation} & 0.628 & 0.026 & 0.623 & 0.034 & 0.614 & 0.015 \\
 & \texttt{nonbio\_\allowbreak{}release} & 0.651 & 0.014 & 0.665 & 0.015 & 0.660 & 0.021 \\
 & \texttt{pressure\_\allowbreak{}driven\_\allowbreak{}membrane} & 0.582 & 0.019 & 0.596 & 0.045 & 0.581 & 0.053 \\
 & \texttt{solid\_\allowbreak{}phase\_\allowbreak{}extraction} & 0.652 & 0.021 & 0.664 & 0.037 & 0.673 & 0.030 \\
 & \texttt{sorption\_\allowbreak{}contactor} & 0.683 & 0.012 & 0.694 & 0.027 & 0.669 & 0.017 \\
\texttt{structural\_\allowbreak{}load\_\allowbreak{}path} & \texttt{adhesive\_\allowbreak{}joint} & 0.797 & 0.012 & 0.791 & 0.021 & 0.777 & 0.017 \\
 & \texttt{fiber\_\allowbreak{}reinforced} & 0.755 & 0.049 & 0.762 & 0.042 & 0.757 & 0.009 \\
 & \texttt{fracture\_\allowbreak{}fatigue} & 0.751 & 0.031 & 0.757 & 0.026 & 0.748 & 0.020 \\
 & \texttt{laminate} & 0.817 & 0.023 & 0.831 & 0.016 & 0.813 & 0.028 \\
 & \texttt{particle\_\allowbreak{}filled} & 0.728 & 0.009 & 0.734 & 0.027 & 0.726 & 0.031 \\
 & \texttt{scaffold\_\allowbreak{}mechanics} & 0.829 & 0.034 & 0.835 & 0.014 & 0.801 & 0.018 \\
 & \texttt{tribology} & 0.724 & 0.035 & 0.729 & 0.018 & 0.726 & 0.013 \\
\texttt{thermal\_\allowbreak{}management\_\allowbreak{}system} & \texttt{heat\_\allowbreak{}spreader\_\allowbreak{}sink} & 0.572 & 0.056 & 0.581 & 0.024 & 0.599 & 0.029 \\
 & \texttt{package\_\allowbreak{}thermal} & 0.583 & 0.018 & 0.602 & 0.036 & 0.606 & 0.027 \\
 & \texttt{phase\_\allowbreak{}change\_\allowbreak{}thermal} & 0.570 & 0.018 & 0.592 & 0.023 & 0.587 & 0.034 \\
 & \texttt{thermal\_\allowbreak{}inter\allowbreak{}face} & 0.592 & 0.017 & 0.593 & 0.048 & 0.591 & 0.021 \\
 & \texttt{thermo\allowbreak{}electric\_\allowbreak{}module} & 0.492 & 0.034 & 0.519 & 0.032 & 0.510 & 0.009 \\
\textbf{All 13 device families} & \textbf{93 architectures} & \textbf{0.7320} & 0.1033 & \textbf{0.7438} & 0.1024 & \textbf{0.7341} & 0.1023 \\
\end{longtable}
\endgroup

\begingroup
\footnotesize
\setlength{\tabcolsep}{3.0pt}
\renewcommand{\arraystretch}{0.92}
\setlength{\LTleft}{-0.1200\linewidth}
\setlength{\LTright}{-0.1200\linewidth}
\begin{longtable}{L{0.1784\linewidth}rrL{0.0755\linewidth}L{0.1150\linewidth}L{0.2971\linewidth}rrr}
\caption{Per-family accuracy alongside corpus support and target set breadth. Architecture counts, compiled device graphs, target set breadth, and target set observation totals appear beside each family's three-head accuracy, reproducing and extending the thirteen family rows of \S\ref{app:A.15}. \emph{Leading three declared slate heads} lists the first three names of each family's declared primary target set in the frozen schema (110 declared names total, of which \texttt{current\_density} and \texttt{voltage\_window} have zero trainable observations in the 108-head training manifest), whereas \emph{Head 1}--\emph{Head 3} report mean three-class accuracy across the three predefined primary heads trained per architecture.}\label{tab:app-t2}\\
\toprule
\textbf{Device family} & \textbf{Architectures} & \shortstack[r]{\textbf{Compiled}\\\textbf{device}\\\textbf{graphs}} & \shortstack[l]{\textbf{Target}\\\textbf{set}\\\textbf{heads}} & \shortstack[l]{\textbf{Observations}\\\textbf{on target}\\\textbf{set heads}} & \textbf{Leading three declared slate heads} & \textbf{Head 1} & \textbf{Head 2} & \textbf{Head 3} \\
\midrule
\endfirsthead
\multicolumn{9}{l}{\emph{Table \thetable\ (continued)}}\\
\toprule
\textbf{Device family} & \textbf{Architectures} & \shortstack[r]{\textbf{Compiled}\\\textbf{device}\\\textbf{graphs}} & \shortstack[l]{\textbf{Target}\\\textbf{set}\\\textbf{heads}} & \shortstack[l]{\textbf{Observations}\\\textbf{on target}\\\textbf{set heads}} & \textbf{Leading three declared slate heads} & \textbf{Head 1} & \textbf{Head 2} & \textbf{Head 3} \\
\midrule
\endhead
\midrule
\multicolumn{9}{r}{\emph{continued on next page}}\\
\endfoot
\bottomrule
\endlastfoot
\texttt{field\_\allowbreak{}effect\_\allowbreak{}device} & 6 & 122,033 & 9 & 650,176 & \texttt{mobility}, \texttt{on\_\allowbreak{}off\_\allowbreak{}ratio}, \texttt{threshold\_\allowbreak{}voltage} & 0.936 & 0.945 & 0.923 \\
\texttt{optical\_\allowbreak{}assay} & 6 & 93,014 & 9 & 584,525 & \texttt{LOD}, \texttt{sensitivity}, \texttt{enhancement\_\allowbreak{}factor} & 0.871 & 0.879 & 0.867 \\
\texttt{biointerface\_\allowbreak{}delivery\_\allowbreak{}scaffold} & 7 & 107,879 & 7 & 94,644 & \texttt{release\_\allowbreak{}fraction}, \texttt{release\_\allowbreak{}rate}, \texttt{cell\_\allowbreak{}viability} & 0.815 & 0.823 & 0.818 \\
\texttt{inter\allowbreak{}facial\_\allowbreak{}functional\_\allowbreak{}surface} & 6 & 27,346 & 4 & 5,731 & \texttt{corrosion\_\allowbreak{}current\_\allowbreak{}density}, \texttt{corrosion\_\allowbreak{}rate}, \texttt{polarization\_\allowbreak{}resistance} & 0.786 & 0.798 & 0.805 \\
\texttt{intrinsic\_\allowbreak{}material\_\allowbreak{}system} & 5 & 2,021,075 & 4 & 82,631 & \texttt{bandgap}, \texttt{work\_\allowbreak{}function}, \texttt{formation\_\allowbreak{}energy} & 0.785 & 0.803 & 0.811 \\
\texttt{catalytic\_\allowbreak{}reactor} & 7 & 1,326,015 & 12 & 1,285,245 & \texttt{conversion}, \texttt{product\_\allowbreak{}yield}, \texttt{product\_\allowbreak{}selectivity} & 0.780 & 0.800 & 0.790 \\
\texttt{structural\_\allowbreak{}load\_\allowbreak{}path} & 7 & 33,528 & 5 & 29,594 & \texttt{tensile\_\allowbreak{}strength}, \texttt{youngs\_\allowbreak{}modulus}, \texttt{fracture\_\allowbreak{}toughness} & 0.771 & 0.777 & 0.764 \\
\texttt{electro\allowbreak{}mechanical\_\allowbreak{}transducer} & 8 & 78,859 & 5 & 313,871 & \texttt{sensitivity}, \texttt{response\_\allowbreak{}time}, \texttt{gauge\_\allowbreak{}factor} & 0.750 & 0.760 & 0.748 \\
\texttt{junction\_\allowbreak{}stack\_\allowbreak{}device} & 7 & 240,852 & 13 & 639,739 & \texttt{PCE}, \texttt{EQE}, \texttt{responsivity} & 0.661 & 0.681 & 0.668 \\
\texttt{resistive\_\allowbreak{}switching\_\allowbreak{}transducer} & 8 & 239,397 & 9 & 626,652 & \texttt{sensitivity}, \texttt{LOD}, \texttt{response\_\allowbreak{}time} & 0.658 & 0.664 & 0.658 \\
\texttt{selective\_\allowbreak{}transport\_\allowbreak{}module} & 10 & 485,354 & 21 & 428,216 & \texttt{permeance}, \texttt{permeability}, \texttt{selectivity} & 0.638 & 0.647 & 0.639 \\
\texttt{electro\allowbreak{}chemical\_\allowbreak{}cell} & 11 & 768,584 & 39 & 3,189,414 & \texttt{overpotential}, \texttt{Tafel\_\allowbreak{}slope}, \texttt{current\_\allowbreak{}density} & 0.632 & 0.645 & 0.622 \\
\texttt{thermal\_\allowbreak{}management\_\allowbreak{}system} & 5 & 6,682 & 7 & 7,401 & \texttt{thermal\_\allowbreak{}conductivity}, \texttt{thermal\_\allowbreak{}resistance}, \texttt{inter\allowbreak{}facial\_\allowbreak{}thermal\_\allowbreak{}resistance} & 0.562 & 0.577 & 0.579 \\
\textbf{All 13} & \textbf{93} & \textbf{5,550,618} & \textbf{144 target set entries / 110 names / 108 realized heads} & \textbf{5,002,881 over the 108 distinct heads} & --- & \textbf{0.732} & \textbf{0.744} & \textbf{0.734} \\
\end{longtable}
\endgroup

\subsection{Transfer onto the field-effect family}
\label{app:A.19.6}

The single-family benchmark of \cite{ref41} sets the reference point. That Device Topology-Embedded GNN, trained on a single field-effect-sensor template with 28 structured device-context fields extracted from more than 1,600 publications, achieves 87.7\%, 85.1\%, and 92.3\% three-class accuracy on lower detection limit, upper detection limit, and sensitivity, outperforming 17 tabular and neural baselines \cite{ref41}. Its scope covers one fixed device template, three heads, and one device family. Trained once across all 13 device families and all 93 architectures with no family-specific specialization, the universal twin averages 0.936, 0.945, and 0.923 across the six field-effect architectures while simultaneously representing the other 87 architectures and all 108 prediction heads inside the same parameter set. Here each architecture is evaluated on three predefined primary heads from its family's ordered target set (\texttt{mobility}, \texttt{on\_\allowbreak{}off\_\allowbreak{}ratio}, and \texttt{threshold\_\allowbreak{}voltage} for field-effect devices), whereas the single-family framework evaluates lower detection limit, upper detection limit, and sensitivity.

Strong accuracy holds across every field-effect architecture. Head-1 accuracy spans from 0.914 to 0.956 across the six designs (0.956 for remote electrolyte gated, 0.947 for floating gate, 0.942 for dual gate, 0.930 for biofet, 0.924 for phototransistor, and 0.914 for standard), and the 0.9228 head-3 mean is led by floating gate and biofet at 0.930 alongside standard at 0.924. Outside the field-effect family, the highest head-1 scores are achieved by \texttt{optical\_\allowbreak{}assay|raman} and \texttt{optical\_\allowbreak{}assay|photo\allowbreak{}luminescence} at 0.908 each.

Field-effect accuracy comes from cross-family weight sharing, achieved with only a small slice of the corpus. By compiled device graph count, \texttt{field\_\allowbreak{}effect\_\allowbreak{}device} ranks seventh among the 13 families (122,033 of 5,550,618 graphs, or 2.2\% of the corpus and 6.0\% of the largest family), yet it outscores all six larger families. Its six templates use 13 of the 22 shared relations, and every one of those 13 is shared across multiple families. Specifically, \texttt{constituent\_\allowbreak{}of}, \texttt{operating\_\allowbreak{}condition}, and \texttt{process\_\allowbreak{}treatment} span all 13 device families, \texttt{mechanical\_\allowbreak{}support} spans 12, \texttt{phase\_\allowbreak{}contact} spans 11, \texttt{surface\_\allowbreak{}binding} spans 10, \texttt{electronic\_\allowbreak{}contact} spans 8, \texttt{ionic\_\allowbreak{}transport} and \texttt{optical\_\allowbreak{}excitation} span 7, \texttt{inter\allowbreak{}facial\_\allowbreak{}charge\_\allowbreak{}transfer} spans 6, \texttt{space\_\allowbreak{}charge\_\allowbreak{}junction} spans 5, \texttt{energy\_\allowbreak{}transfer} spans 4, and even the family's second required relation, \texttt{capacitive\_\allowbreak{}coupling}, spans 3. The exact parameter blocks driving these field-effect predictions receive continuous gradient updates from the other twelve device families. Table~\ref{tab:app-t5} compares all six architectures against the single-family baseline.

\begingroup
\footnotesize
\setlength{\tabcolsep}{3.0pt}
\renewcommand{\arraystretch}{0.92}
\begin{longtable}{L{0.2330\linewidth}rrrrrrL{0.0822\linewidth}r}
\caption{The six field-effect architectures compared with the single-family baseline of \cite{ref41}. Each architecture is scored on three predefined primary heads from its family's ordered target set (\texttt{mobility}, \texttt{on\_off\_ratio}, and \texttt{threshold\_voltage}; the single-family baseline of \cite{ref41} evaluates lower detection limit, upper detection limit, and sensitivity), alongside the role and edge counts of its frozen architecture template.}\label{tab:app-t5}\\
\toprule
\textbf{Architecture} & \textbf{Head 1} & \textbf{s.d.} & \textbf{Head 2} & \textbf{s.d.} & \textbf{Head 3} & \textbf{s.d.} & \textbf{Template roles} & \shortstack[r]{\textbf{Template}\\\textbf{edges}} \\
\midrule
\endfirsthead
\multicolumn{9}{l}{\emph{Table \thetable\ (continued)}}\\
\toprule
\textbf{Architecture} & \textbf{Head 1} & \textbf{s.d.} & \textbf{Head 2} & \textbf{s.d.} & \textbf{Head 3} & \textbf{s.d.} & \textbf{Template roles} & \shortstack[r]{\textbf{Template}\\\textbf{edges}} \\
\midrule
\endhead
\midrule
\multicolumn{9}{r}{\emph{continued on next page}}\\
\endfoot
\bottomrule
\endlastfoot
\texttt{remote\_\allowbreak{}electro\allowbreak{}lyte\_\allowbreak{}gated} & 0.956 & 0.032 & 0.948 & 0.013 & 0.914 & 0.023 & 41 & 92 \\
\texttt{floating\_\allowbreak{}gate} & 0.947 & 0.019 & 0.939 & 0.058 & 0.930 & 0.038 & 40 & 67 \\
\texttt{dual\_\allowbreak{}gate} & 0.942 & 0.027 & 0.958 & 0.015 & 0.919 & 0.022 & 38 & 72 \\
\texttt{biofet} & 0.930 & 0.031 & 0.935 & 0.035 & 0.930 & 0.050 & 52 & 220 \\
\texttt{photo\allowbreak{}transistor} & 0.924 & 0.031 & 0.956 & 0.036 & 0.919 & 0.026 & 39 & 78 \\
\texttt{standard} & 0.914 & 0.014 & 0.936 & 0.034 & 0.924 & 0.018 & 39 & 79 \\
\textbf{Universal twin, mean over six architectures} & \textbf{0.936} & --- & \textbf{0.945} & --- & \textbf{0.923} & --- & --- & --- \\
Single-family model of \cite{ref41} on one field-effect template & 0.877 & --- & 0.851 & --- & 0.923 & --- & one fixed template & three heads \\
\end{longtable}
\endgroup

\section{OmniPhysVerifier engine registry and verdict rules}
\label{app:A.20}

The registry below specifies the complete physics coverage of the verifier, listing the physical model each engine implements, its domain, and the primary observable it returns. \S\ref{app:A.20.2} details the verdict rules and uncertainty intervals attached to every record in this paper, while Table~\ref{tab:app-s1} lists the thirty-eight-study portfolio itself.

\subsection{Forty-nine physics engines across nine domains}
\label{app:A.20.1}

Table~\ref{tab:app-v1} lists the complete engine registry. Nine presentation-level physics domains partition all 49 engine identifiers exactly, while the registry's internal \texttt{domain} field resolves them into 31 finer subcategories. Together, the 49 engines wrap 23 distinct solver libraries covering first-principles electronic structure, machine-learned interatomic potentials, molecular dynamics, Monte Carlo adsorption, column dynamics, electromagnetics, semiconductor device and circuit simulation, finite elements, pore-network transport, reactor kinetics, and electrochemistry. Three in-house analytic bridges link adjacent solver stages, and eight engines implement specialized physics from scratch, including WKB contact transport, the Aden--Kerker coated-sphere series, Flory--Huggins miscibility, and a Stroh partial-wave solver for layered acoustic dispersion. Each engine exposes a single primary observable with a fixed name and unit. Across all 49 engines this produces 47 unique observables, with the two shared names aligning fidelity-comparison pairs: \texttt{interaction\_\allowbreak{}energy\_\allowbreak{}kcal\_\allowbreak{}per\_\allowbreak{}mol} (shared by \texttt{xtb\_\allowbreak{}molecular} and \texttt{uma\_\allowbreak{}interaction}) and \texttt{vacancy\_\allowbreak{}migration\_\allowbreak{}barrier\_\allowbreak{}eV} (shared by \texttt{uma\_\allowbreak{}solid\_\allowbreak{}migration} and its two-potential successor \texttt{uma\_\allowbreak{}solid\_\allowbreak{}migration\_\allowbreak{}v2}).

Every engine pairs its solver with a formal specification contract. Each of the 49 registry entries defines what the engine computes, which solver library it wraps, what bounded input parameters it accepts, which single primary observable it returns, and which physical effects it omits. Both the scope statement and the explicit exclusion list are embedded in every emitted record, so any downstream reader sees the exact physical boundaries alongside the verdict.

Contract size scales directly with physical complexity. Parameter counts range from 2 (\texttt{uma\_\allowbreak{}interaction} and \texttt{xtb\_\allowbreak{}complex}) to 30 (\texttt{oxide\_\allowbreak{}stack\_\allowbreak{}eis}), with a median of 9, while exclusion counts range from 3 (eleven engines) to 18 (\texttt{uma\_\allowbreak{}solid\_\allowbreak{}migration\_\allowbreak{}v2}), with a median of 4. Engines prone to subtle physical misapplication document more failure boundaries. Each of the 516 input parameters defines two distinct bounds. An objective hard domain encodes physical impossibility, numerical breakdown, or documented model-validity limits, whereas a recommended range reflects scientific judgment. Inputs outside the recommended band still run and trigger a warning, while inputs outside the hard domain are rejected by name before the solver ever launches. Each of the 306 exclusions is a single sentence targeting an effect a reader might otherwise assume is modeled. For example, \texttt{pyscf\_\allowbreak{}dft} explicitly omits zero-point energy as well as relativistic and spin-orbit corrections, and \texttt{voltammetry\_\allowbreak{}diffusion} isolates the faradaic current while directing callers to \texttt{sheet\_\allowbreak{}gate\_\allowbreak{}capacitance} for double-layer charging. Similarly, \texttt{nafion\_\allowbreak{}water\_\allowbreak{}diffusion} lists thirteen exclusions to prevent misuse of a fixed-hydration periodic membrane box on regimes it is unqualified to answer. At the upper end, \texttt{uma\_\allowbreak{}solid\_\allowbreak{}migration\_\allowbreak{}v2} lists eighteen exclusions, beginning with the explicit boundary that its observable is the migration barrier alone, leaving derived ionic conductivity outside its claim.

Multi-fidelity workflows compose engines into typed pipelines. Atomic geometries pass between stages as typed artifacts, wiring the molecular chain \texttt{uma\_\allowbreak{}complex} $\rightarrow$ \texttt{xtb\_\allowbreak{}complex} $\rightarrow$ \texttt{pyscf\_\allowbreak{}complex}. Here the machine-learned potential relaxes the initial complex, GFN2-xTB re-relaxes it in implicit water, and density-functional theory evaluates a counterpoise single point on the exact geometry passed downstream; every stage refuses to run unless the prior stage produced a valid structure. Scalar outputs follow the same discipline, forwarding every half-width alongside its central value to enable uncertainty-aware acceptance at the device stage.

\begingroup
\footnotesize
\setlength{\tabcolsep}{3.0pt}
\renewcommand{\arraystretch}{0.92}
\setlength{\LTleft}{-0.1500\linewidth}
\setlength{\LTright}{-0.1500\linewidth}
\begin{longtable}{rL{0.1347\linewidth}L{0.2082\linewidth}L{0.1532\linewidth}L{0.0820\linewidth}L{0.2400\linewidth}L{0.1120\linewidth}rr}
\caption{Complete OmniPhysVerifier engine registry, listing each engine's presentation physics domain, internal \texttt{domain} field, wrapped solver or library, single primary observable and unit, and parameter and exclusion counts. The nine presentation domains partition all 49 engine identifiers exactly.}\label{tab:app-v1}\\
\toprule
\textbf{\#} & \textbf{Engine id} & \textbf{Physics domain (presentation)} & \textbf{Registry \texttt{domain}} & \textbf{Solver / library wrapped} & \textbf{Primary observable} & \textbf{Unit} & \textbf{Params} & \textbf{Exclusions} \\
\midrule
\endfirsthead
\multicolumn{9}{l}{\emph{Table \thetable\ (continued)}}\\
\toprule
\textbf{\#} & \textbf{Engine id} & \textbf{Physics domain (presentation)} & \textbf{Registry \texttt{domain}} & \textbf{Solver / library wrapped} & \textbf{Primary observable} & \textbf{Unit} & \textbf{Params} & \textbf{Exclusions} \\
\midrule
\endhead
\midrule
\multicolumn{9}{r}{\emph{continued on next page}}\\
\endfoot
\bottomrule
\endlastfoot
1 & \texttt{pyscf\_\allowbreak{}dft} & Molecular and electronic structure & \texttt{quantum\_\allowbreak{}chemi\allowbreak{}stry} & pyscf & \texttt{binding\_\allowbreak{}energy\_\allowbreak{}e\allowbreak{}V} & eV & 6 & 3 \\
2 & \texttt{pyscf\_\allowbreak{}complex} & Molecular and electronic structure & \texttt{quantum\_\allowbreak{}chemi\allowbreak{}stry} & pyscf & \texttt{gas\_\allowbreak{}phase\_\allowbreak{}counterpoise\_\allowbreak{}inter\allowbreak{}action\_\allowbreak{}energy\_\allowbreak{}e\allowbreak{}V} & eV & 3 & 3 \\
3 & \texttt{xtb\_\allowbreak{}molecular} & Molecular and electronic structure & \texttt{molecular\_\allowbreak{}inter\allowbreak{}action} & xtb & \texttt{inter\allowbreak{}action\_\allowbreak{}energy\_\allowbreak{}kcal\_\allowbreak{}per\_\allowbreak{}mol} & kcal/mol & 4 & 4 \\
4 & \texttt{xtb\_\allowbreak{}complex} & Molecular and electronic structure & \texttt{molecular\_\allowbreak{}inter\allowbreak{}action} & xtb & \texttt{aqueous\_\allowbreak{}frozen\_\allowbreak{}fragment\_\allowbreak{}inter\allowbreak{}action\_\allowbreak{}energy\_\allowbreak{}e\allowbreak{}V} & eV & 2 & 3 \\
5 & \texttt{uma\_\allowbreak{}inter\allowbreak{}action} & Molecular and electronic structure & \texttt{molecular\_\allowbreak{}inter\allowbreak{}action} & fairchem & \texttt{inter\allowbreak{}action\_\allowbreak{}energy\_\allowbreak{}kcal\_\allowbreak{}per\_\allowbreak{}mol} & kcal/mol & 2 & 4 \\
6 & \texttt{uma\_\allowbreak{}complex} & Molecular and electronic structure & \texttt{molecular\_\allowbreak{}inter\allowbreak{}action} & fairchem & \texttt{gas\_\allowbreak{}phase\_\allowbreak{}frozen\_\allowbreak{}fragment\_\allowbreak{}inter\allowbreak{}action\_\allowbreak{}energy\_\allowbreak{}e\allowbreak{}V} & eV & 5 & 4 \\
7 & \texttt{openmm\_\allowbreak{}solvation} & Molecular and electronic structure & \texttt{molecular\_\allowbreak{}solvation} & openmm & \texttt{hydration\_\allowbreak{}free\_\allowbreak{}energy\_\allowbreak{}k\allowbreak{}J\_\allowbreak{}per\_\allowbreak{}mol} & kJ/mol & 8 & 7 \\
8 & \texttt{binding\_\allowbreak{}delta} & Molecular and electronic structure & \texttt{binding\_\allowbreak{}thermo\allowbreak{}dynamics} & in-house analytic bridge & \texttt{delta\_\allowbreak{}corrected\_\allowbreak{}implicit\_\allowbreak{}water\_\allowbreak{}inter\allowbreak{}action\_\allowbreak{}energy\_\allowbreak{}e\allowbreak{}V} & eV & 6 & 4 \\
9 & \texttt{competitive\_\allowbreak{}binding} & Molecular and electronic structure & \texttt{binding\_\allowbreak{}thermo\allowbreak{}dynamics} & in-house analytic bridge & \texttt{pfoa\_\allowbreak{}fractional\_\allowbreak{}site\_\allowbreak{}occupancy} & dimensionless & 13 & 4 \\
10 & \texttt{conjugated\_\allowbreak{}monomer\_\allowbreak{}excitation} & Molecular and electronic structure & \texttt{quantum\_\allowbreak{}chemistry} & pyscf & \texttt{brightest\_\allowbreak{}vertical\_\allowbreak{}excitation\_\allowbreak{}nm} & nm & 11 & 5 \\
11 & \texttt{ester\_\allowbreak{}elimination\_\allowbreak{}barrier} & Molecular and electronic structure & \texttt{molecular\_\allowbreak{}reactivity} & fairchem & \texttt{ei\_\allowbreak{}elimination\_\allowbreak{}activation\_\allowbreak{}energy\_\allowbreak{}eV} & eV & 16 & 7 \\
12 & \texttt{uma\_\allowbreak{}surface} & Surfaces and catalysis & \texttt{surface\_\allowbreak{}catalysis} & fairchem & \texttt{adsorption\_\allowbreak{}energy\_\allowbreak{}e\allowbreak{}V} & eV & 9 & 7 \\
13 & \texttt{uma\_\allowbreak{}vibrations} & Surfaces and catalysis & \texttt{surface\_\allowbreak{}catalysis} & fairchem & \texttt{adsorbate\_\allowbreak{}vibrational\_\allowbreak{}entropy\_\allowbreak{}J\_\allowbreak{}per\_\allowbreak{}mol\_\allowbreak{}K} & J/mol/K & 10 & 6 \\
14 & \texttt{uma\_\allowbreak{}sheet\_\allowbreak{}adsorption} & Surfaces and catalysis & \texttt{surface\_\allowbreak{}catalysis} & fairchem & \texttt{sheet\_\allowbreak{}adsorption\_\allowbreak{}energy\_\allowbreak{}e\allowbreak{}V} & eV & 4 & 5 \\
15 & \texttt{pmutt\_\allowbreak{}thermo} & Surfaces and catalysis & \texttt{thermo\allowbreak{}chemistry} & pmutt & \texttt{heat\_\allowbreak{}capacity\_\allowbreak{}over\_\allowbreak{}R} & dimensionless & 8 & 4 \\
16 & \texttt{uma\_\allowbreak{}solid\_\allowbreak{}migration} & Solid-state transport & \texttt{solid\_\allowbreak{}state\_\allowbreak{}transport} & fairchem & \texttt{vacancy\_\allowbreak{}migration\_\allowbreak{}barrier\_\allowbreak{}e\allowbreak{}V} & eV & 7 & 7 \\
17 & \texttt{uma\_\allowbreak{}solid\_\allowbreak{}migration\_\allowbreak{}v2} & Solid-state transport & \texttt{solid\_\allowbreak{}state\_\allowbreak{}transport} & fairchem + sevenn & \texttt{vacancy\_\allowbreak{}migration\_\allowbreak{}barrier\_\allowbreak{}eV} & eV & 14 & 18 \\
18 & \texttt{materials\_\allowbreak{}gate} & Solid-state transport & \texttt{materials\_\allowbreak{}screening} & pymatgen & \texttt{radius\_\allowbreak{}ratio} & dimensionless & 6 & 3 \\
19 & \texttt{alloy\_\allowbreak{}formation\_\allowbreak{}hull} & Condensed-phase thermodynamics & \texttt{alloy\_\allowbreak{}thermodynamics} & fairchem + pymatgen + sevenn & \texttt{competing\_\allowbreak{}phase\_\allowbreak{}margin\_\allowbreak{}meV\_\allowbreak{}per\_\allowbreak{}atom} & meV/atom & 19 & 10 \\
20 & \texttt{polymer\_\allowbreak{}solvent\_\allowbreak{}miscibility} & Condensed-phase thermodynamics & \texttt{polymer\_\allowbreak{}solution\_\allowbreak{}thermodynamics} & from scratch & \texttt{dissolution\_\allowbreak{}boundary\_\allowbreak{}temperature\_\allowbreak{}K} & K & 24 & 16 \\
21 & \texttt{raspa3\_\allowbreak{}gcmc} & Adsorption and separation & \texttt{molecular\_\allowbreak{}simulation} & raspa3 & \texttt{absolute\_\allowbreak{}loading\_\allowbreak{}molecules\_\allowbreak{}per\_\allowbreak{}unit\_\allowbreak{}cell} & molecules/\allowbreak{}unit\_\allowbreak{}cell & 8 & 4 \\
22 & \texttt{pygaps\_\allowbreak{}isotherm} & Adsorption and separation & \texttt{adsorption} & pygaps & \texttt{iast\_\allowbreak{}selectivity\_\allowbreak{}A\_\allowbreak{}over\_\allowbreak{}B} & dimensionless & 7 & 3 \\
23 & \texttt{ruptura\_\allowbreak{}column} & Adsorption and separation & \texttt{gas\_\allowbreak{}column} & ruptura & \texttt{breakthrough\_\allowbreak{}time\_\allowbreak{}s} & s & 11 & 4 \\
24 & \texttt{cadet\_\allowbreak{}column} & Adsorption and separation & \texttt{liquid\_\allowbreak{}column} & cadet & \texttt{mean\_\allowbreak{}residence\_\allowbreak{}time\_\allowbreak{}s} & s & 9 & 4 \\
25 & \texttt{meep\_\allowbreak{}fdtd} & Photonics and optics & \texttt{electro\allowbreak{}magnetics} & meep & \texttt{transmission} & dimensionless & 5 & 5 \\
26 & \texttt{meep\_\allowbreak{}lspr\_\allowbreak{}cylinder} & Photonics and optics & \texttt{electro\allowbreak{}magnetics} & meep & \texttt{lspr\_\allowbreak{}extinction\_\allowbreak{}peak\_\allowbreak{}wavelength\_\allowbreak{}nm} & nm & 10 & 8 \\
27 & \texttt{grcwa\_\allowbreak{}grating} & Photonics and optics & \texttt{periodic\_\allowbreak{}optics} & grcwa & \texttt{zeroth\_\allowbreak{}order\_\allowbreak{}transmittance} & dimensionless & 8 & 4 \\
28 & \texttt{solcore\_\allowbreak{}optics} & Photonics and optics & \texttt{photo\allowbreak{}voltaics} & solcore & \texttt{spectral\_\allowbreak{}Jsc\_\allowbreak{}A\_\allowbreak{}per\_\allowbreak{}m2} & A/m$^{2}$ & 10 & 4 \\
29 & \texttt{solution\_\allowbreak{}colour\_\allowbreak{}metric} & Photonics and optics & \texttt{colorimetry} & from scratch & \texttt{min\_\allowbreak{}achievable\_\allowbreak{}delta\_\allowbreak{}e} & dimensionless & 18 & 7 \\
30 & \texttt{mie\_\allowbreak{}coated\_\allowbreak{}sphere} & Photonics and optics & \texttt{electro\allowbreak{}magnetics} & from scratch & \texttt{extinction\_\allowbreak{}peak\_\allowbreak{}wavelength\_\allowbreak{}nm} & nm & 18 & 13 \\
31 & \texttt{slab\_\allowbreak{}mode\_\allowbreak{}eigengate} & Photonics and optics & \texttt{electro\allowbreak{}magnetics} & from scratch & \texttt{tm\_\allowbreak{}mode\_\allowbreak{}effective\_\allowbreak{}index} & dimensionless & 28 & 15 \\
32 & \texttt{devsim\_\allowbreak{}moscap} & Semiconductors and circuits & \texttt{semiconductor\_\allowbreak{}device} & devsim & \texttt{gate\_\allowbreak{}charge\_\allowbreak{}C\_\allowbreak{}per\_\allowbreak{}cm2} & C/cm$^{2}$ & 6 & 3 \\
33 & \texttt{devsim\_\allowbreak{}fet} & Semiconductors and circuits & \texttt{semiconductor\_\allowbreak{}device} & devsim & \texttt{recommended\_\allowbreak{}relative\_\allowbreak{}drain\_\allowbreak{}current\_\allowbreak{}signal} & dimensionless & 7 & 4 \\
34 & \texttt{ngspice\_\allowbreak{}circuit} & Semiconductors and circuits & \texttt{photo\allowbreak{}voltaic\_\allowbreak{}device} & ngspice & \texttt{open\_\allowbreak{}circuit\_\allowbreak{}voltage\_\allowbreak{}V} & V & 9 & 4 \\
35 & \texttt{sheet\_\allowbreak{}gate\_\allowbreak{}capacitance} & Semiconductors and circuits & \texttt{sensor\_\allowbreak{}transduction} & analytic & \texttt{series\_\allowbreak{}inter\allowbreak{}facial\_\allowbreak{}capacitance\_\allowbreak{}F\_\allowbreak{}per\_\allowbreak{}m2} & F/m$^{2}$ & 5 & 5 \\
36 & \texttt{schottky\_\allowbreak{}contact\_\allowbreak{}transport} & Semiconductors and circuits & \texttt{semiconductor\_\allowbreak{}device} & from scratch & \texttt{specific\_\allowbreak{}contact\_\allowbreak{}resistivity\_\allowbreak{}ohm\_\allowbreak{}cm2} & ohm cm$^{2}$ & 22 & 13 \\
37 & \texttt{skfem\_\allowbreak{}poisson} & Continuum and device physics & \texttt{continuum\_\allowbreak{}pde} & scikit-fem & \texttt{extreme\_\allowbreak{}field\_\allowbreak{}value} & K & 5 & 3 \\
38 & \texttt{skfem\_\allowbreak{}elasticity} & Continuum and device physics & \texttt{continuum\_\allowbreak{}pde} & scikit-fem & \texttt{peak\_\allowbreak{}displacement\_\allowbreak{}m} & m & 8 & 5 \\
39 & \texttt{openpnm\_\allowbreak{}transport} & Continuum and device physics & \texttt{porous\_\allowbreak{}transport} & openpnm & \texttt{effective\_\allowbreak{}diffusivity\_\allowbreak{}m2\_\allowbreak{}per\_\allowbreak{}s} & m$^{2}$/s & 9 & 5 \\
40 & \texttt{cantera\_\allowbreak{}kinetics} & Continuum and device physics & \texttt{catalysis} & cantera & \texttt{equilibrium\_\allowbreak{}conversion\_\allowbreak{}of\_\allowbreak{}A} & dimensionless & 9 & 4 \\
41 & \texttt{stick\_\allowbreak{}slip\_\allowbreak{}1dof} & Continuum and device physics & \texttt{contact\_\allowbreak{}dynamics} & from scratch & \texttt{stick\_\allowbreak{}slip\_\allowbreak{}force\_\allowbreak{}drop\_\allowbreak{}ratio} & dimensionless & 17 & 10 \\
42 & \texttt{saw\_\allowbreak{}layered\_\allowbreak{}dispersion} & Continuum and device physics & \texttt{elastodynamics} & from scratch & \texttt{rayleigh\_\allowbreak{}phase\_\allowbreak{}velocity\_\allowbreak{}m\_\allowbreak{}per\_\allowbreak{}s} & m/s & 28 & 12 \\
43 & \texttt{pybamm\_\allowbreak{}battery} & Electrochemistry & \texttt{battery} & pybamm & \texttt{discharge\_\allowbreak{}capacity\_\allowbreak{}Ah} & A h & 5 & 3 \\
44 & \texttt{pyimpspec\_\allowbreak{}eis} & Electrochemistry & \texttt{electro\allowbreak{}chemistry} & pyimpspec & \texttt{low\_\allowbreak{}frequency\_\allowbreak{}real\_\allowbreak{}impedance\_\allowbreak{}ohm} & ohm & 9 & 3 \\
45 & \texttt{voltammetry\_\allowbreak{}diffusion} & Electrochemistry & \texttt{electro\allowbreak{}chemistry} & scipy & \texttt{peak\_\allowbreak{}faradaic\_\allowbreak{}current\_\allowbreak{}A} & A & 16 & 7 \\
46 & \texttt{solution\_\allowbreak{}chemi\allowbreak{}stry} & Electrochemistry & \texttt{solution\_\allowbreak{}chemi\allowbreak{}stry} & pyEQL & \texttt{debye\_\allowbreak{}length\_\allowbreak{}nm} & nm & 3 & 3 \\
47 & \texttt{chemfet\_\allowbreak{}transduction} & Electrochemistry & \texttt{sensor\_\allowbreak{}transduction} & in-house analytic bridge & \texttt{effective\_\allowbreak{}gate\_\allowbreak{}voltage\_\allowbreak{}shift\_\allowbreak{}V} & V & 10 & 3 \\
48 & \texttt{nafion\_\allowbreak{}water\_\allowbreak{}diffusion} & Electrochemistry & \texttt{membrane\_\allowbreak{}water\_\allowbreak{}transport} & openmm & \texttt{water\_\allowbreak{}msd\_\allowbreak{}at\_\allowbreak{}lag\_\allowbreak{}angstrom2} & A$^{2}$ & 9 & 13 \\
49 & \texttt{oxide\_\allowbreak{}stack\_\allowbreak{}eis} & Electrochemistry & \texttt{electro\allowbreak{}chemistry} & from scratch & \texttt{real\_\allowbreak{}impedance\_\allowbreak{}at\_\allowbreak{}declared\_\allowbreak{}frequency\_\allowbreak{}ohm} & ohm & 30 & 11 \\
 & \textbf{49 engines} & \textbf{9 domains} & \textbf{31 values} & \textbf{23 libraries} & \textbf{47 distinct} & \textbf{22 units} & \textbf{516} & \textbf{306} \\
\end{longtable}
\endgroup

\subsection{Verdict rules and uncertainty intervals}
\label{app:A.20.2}

Workers never assign verdicts directly. Instead, each worker emits structured gates, and a fixed ordered rule maps the complete check sheet onto a verdict. Every gate takes one of three kinds (\texttt{envelope} for the model's valid parameter domain, \texttt{physical} for physical consistency requirements, and \texttt{numerical} for convergence or solver reliability) and one of four statuses: \texttt{passed}, \texttt{failed}, \texttt{warning}, or \texttt{not\_\allowbreak{}applicable}. Both vocabularies are closed and validated at gate construction, preventing any worker from inventing ad-hoc kinds or statuses.

Seven rules execute in strict priority order (Table~\ref{tab:app-v5}). Any \texttt{envelope} failure short-circuits immediately to \texttt{out\_of\_scope} before the solver runs, naming every failed gate. When a worker returns no usable output, an exhausted wall clock yields \texttt{budget\_exceeded} (a compute-budget signal and the sole verdict that a larger time allowance can resolve), whereas any other execution failure yields \texttt{inconclusive}. Next, any \texttt{physical} failure produces \texttt{contradicted}, and any \texttt{numerical} failure produces \texttt{inconclusive}. Rule 6 enforces the fail-closed boundary when zero checks pass. An empty check list returns \texttt{inconclusive} with a reason stating that nothing was verified, while a check list containing only warnings or inapplicable items returns \texttt{inconclusive} with a count-bearing summary, guaranteeing that an unverified run never masquerades as a pass. Only rule 7 issues \texttt{supported}, attaching a reason string that records the count of passing gates, any checks that did not run, and any recommended-range warnings. Finally, a post-check downgrades any \texttt{supported} verdict lacking a finite value to \texttt{inconclusive}, ensuring that downstream decisions rest on measurable outputs.

Uncertainty accounting runs in the same pass over six closed interval kinds. Five kinds specify how the interval was derived: \texttt{discretization\_\allowbreak{}interval} from a refinement ladder, \texttt{replicate\_\allowbreak{}interval} from independent repeats or seeds, \texttt{fit\_\allowbreak{}interval} from fit covariance or bootstrap resampling, \texttt{model\_\allowbreak{}discrepancy\_\allowbreak{}interval} from a propagated model-form allowance, and \texttt{sensitivity\_\allowbreak{}interval} from physical input perturbations. The sixth kind, \texttt{not\_\allowbreak{}established}, marks the interval absent and requires an explicit \texttt{basis} string explaining why. Any non-finite numerical output is coerced to \texttt{null}, and any \texttt{null} value automatically replaces an attached interval with \texttt{not\_\allowbreak{}established} alongside the explanatory basis.

\begin{figure}[htbp]
\centering
\includegraphics[width=\linewidth]{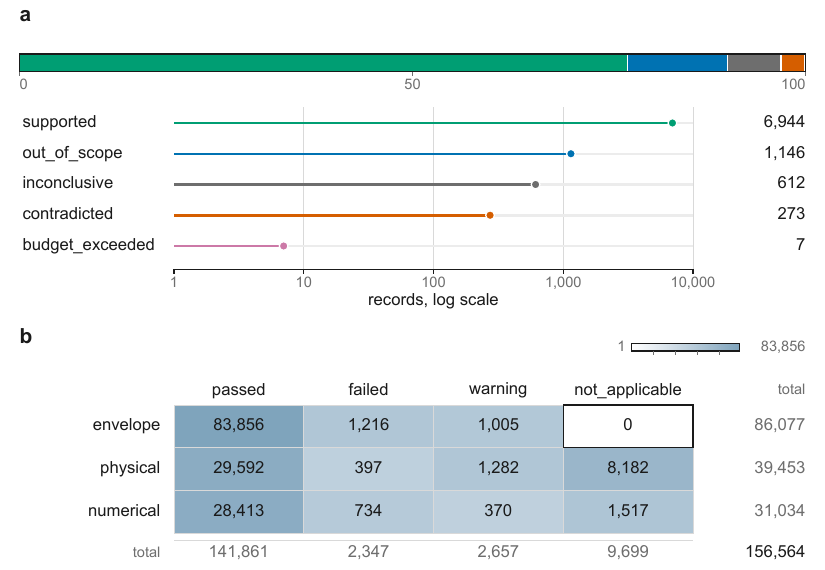}
\caption{\textbf{Empirical usage of the verdict vocabulary and check sheet.} Counts are recomputed across the full evidence store of 10,357 result documents, of which 8,982 are contract-shaped. (a) Every member of the five-value verdict vocabulary is exercised. The top composition strip shows proportional shares (6,944 records, or 77.3\%, are \texttt{supported}), while the logarithmic count axis below keeps small counts legible alongside large ones, plotting \texttt{supported} = 6,944 beside \texttt{out\_\allowbreak{}of\_\allowbreak{}scope} = 1,146 (12.8\%), \texttt{inconclusive} = 612 (6.8\%), \texttt{contradicted} = 273 (3.0\%), and \texttt{budget\_\allowbreak{}exceeded} = 7. Separating the two axes avoids conflating an additive composition with a logarithmic scale. Among the 2,038 non-supported records, 2,031 are scientific refusals citing the deciding gates and 7 are \texttt{budget\_\allowbreak{}exceeded}; all 8,982 records provide a structured verdict reason and check summary, recording physical refusal as a well-formed verified outcome. (b) Cross-tabulation of all 156,564 check evaluations (spanning 674 distinct check names) by check kind and status, printing every raw count over a single-hue logarithmic shading from 1 to 83,856. Envelope gates are never inapplicable because every bounded parameter falls either inside or outside its hard domain, whereas the 8,182 physical and 1,517 numerical checks that did not execute are logged as \texttt{not\_\allowbreak{}applicable} (9,699 total) and excluded from pass counts under the fail-closed rule of \S3.3. Totals by kind are 86,077 envelope, 39,453 physical, and 31,034 numerical; totals by status are 141,861 \texttt{passed}, 2,347 \texttt{failed}, 2,657 \texttt{warning}, and 9,699 \texttt{not\_\allowbreak{}applicable}. Across the same 8,982 records, uncertainty intervals break down into 4,759 \texttt{discretization\_\allowbreak{}interval}, 2,191 \texttt{not\_\allowbreak{}established}, 1,260 \texttt{sensitivity\_\allowbreak{}interval}, 404 \texttt{replicate\_\allowbreak{}interval}, 364 \texttt{fit\_\allowbreak{}interval}, and 4 \texttt{model\_\allowbreak{}discrepancy\_\allowbreak{}interval}.}
\label{fig:A4}
\end{figure}

Escalation tracks specific uncertainty signals independently of the headline verdict. Any \texttt{warning} gate triggers escalation, as does any \texttt{physical} or \texttt{numerical} gate marked \texttt{not\_\allowbreak{}applicable} outside the narrow set of checks where inapplicability is the healthy outcome (such as a benchmark comparison with no measured reference on file, or an energy-conservation identity on a lossy grating). Consequently, a recommended-range breach still yields \texttt{supported} while flagging escalation, keeping extrapolation visible without halting execution. Figure~\ref{fig:A4} audits both vocabularies across the entire recorded evidence store (8,982 contract-shaped records containing 156,564 check evaluations), and Table~\ref{tab:app-v6} tabulates the measured frequency of all six interval kinds.

\begingroup
\footnotesize
\setlength{\tabcolsep}{3.0pt}
\renewcommand{\arraystretch}{0.92}
\begin{longtable}{L{0.1320\linewidth}lL{0.2880\linewidth}L{0.3000\linewidth}L{0.1200\linewidth}}
\caption{The five verifier verdicts, their priority-ordered trigger rules, and the downstream action each authorizes. Rules execute strictly in sequence, with the first match deciding the verdict.}\label{tab:app-v5}\\
\toprule
\textbf{Verdict} & \textbf{Rule} & \textbf{Trigger} & \textbf{\texttt{action}} & \textbf{Escalates by verdict} \\
\midrule
\endfirsthead
\multicolumn{5}{l}{\emph{Table \thetable\ (continued)}}\\
\toprule
\textbf{Verdict} & \textbf{Rule} & \textbf{Trigger} & \textbf{\texttt{action}} & \textbf{Escalates by verdict} \\
\midrule
\endhead
\midrule
\multicolumn{5}{r}{\emph{continued on next page}}\\
\endfoot
\bottomrule
\endlastfoot
\texttt{out\_\allowbreak{}of\_\allowbreak{}scope} & 1 & Any \texttt{envelope} gate failed; the solver is not invoked & \texttt{route\_\allowbreak{}to\_\allowbreak{}a\_\allowbreak{}higher\_\allowbreak{}fidelity\_\allowbreak{}or\_\allowbreak{}different\_\allowbreak{}model} & yes \\
\texttt{budget\_\allowbreak{}exceeded} & 2 & Worker unusable and wall clock exhausted & \texttt{rerun\_\allowbreak{}or\_\allowbreak{}supply\_\allowbreak{}missing\_\allowbreak{}input} & yes \\
\texttt{inconclusive} & 3 & Worker unusable for any other reason & \texttt{rerun\_\allowbreak{}or\_\allowbreak{}supply\_\allowbreak{}missing\_\allowbreak{}input} & yes \\
\texttt{contradicted} & 4 & Any \texttt{physical} gate failed & \texttt{reject\_\allowbreak{}candidate\_\allowbreak{}on\_\allowbreak{}this\_\allowbreak{}route} & no \\
\texttt{inconclusive} & 5 & Any \texttt{numerical} gate failed & \texttt{rerun\_\allowbreak{}or\_\allowbreak{}supply\_\allowbreak{}missing\_\allowbreak{}input} & yes \\
\texttt{inconclusive} & 6 & No gate passed: empty list, or warnings and inapplicable checks only & \texttt{rerun\_\allowbreak{}or\_\allowbreak{}supply\_\allowbreak{}missing\_\allowbreak{}input} & yes \\
\texttt{supported} & 7 & At least one pass and no failure & \texttt{use\_\allowbreak{}within\_\allowbreak{}declared\_\allowbreak{}scope} & no \\
\end{longtable}
\endgroup

\begingroup
\footnotesize
\setlength{\tabcolsep}{3.0pt}
\renewcommand{\arraystretch}{0.92}
\begin{longtable}{L{0.2487\linewidth}L{0.6109\linewidth}r}
\caption{The six uncertainty interval kinds and their measured frequency across all 8,982 stored contract records. Five kinds specify how the interval was obtained, while the sixth marks the interval absent and requires an explanatory basis string.}\label{tab:app-v6}\\
\toprule
\textbf{Kind} & \textbf{How the interval was obtained} & \textbf{Records} \\
\midrule
\endfirsthead
\multicolumn{3}{l}{\emph{Table \thetable\ (continued)}}\\
\toprule
\textbf{Kind} & \textbf{How the interval was obtained} & \textbf{Records} \\
\midrule
\endhead
\midrule
\multicolumn{3}{r}{\emph{continued on next page}}\\
\endfoot
\bottomrule
\endlastfoot
\texttt{discretization\_\allowbreak{}interval} & From a real grid or tolerance refinement ladder & 4,759 \\
\texttt{not\_\allowbreak{}established} & Declared absent; a \texttt{basis} string is forced & 2,191 \\
\texttt{sensitivity\_\allowbreak{}interval} & From perturbing an input rather than a numerical parameter & 1,260 \\
\texttt{replicate\_\allowbreak{}interval} & From independent repeats or seeds & 404 \\
\texttt{fit\_\allowbreak{}interval} & From a fit covariance or bootstrap & 364 \\
\texttt{model\_\allowbreak{}discrepancy\_\allowbreak{}interval} & A propagated model-form allowance, not sampling error & 4 \\
 & \textbf{Total} & \textbf{8,982} \\
\end{longtable}
\endgroup

\subsection{Engine coverage across the registered studies}
\label{app:A.20.3}

The portfolio registers thirty-eight studies comprising 35 \texttt{design\_\allowbreak{}selected}, 2 \texttt{scientific\_\allowbreak{}abstention\_\allowbreak{}with\_\allowbreak{}conditional\_\allowbreak{}design}, and 1 \texttt{scientific\_\allowbreak{}abstention} (\texttt{pfas\_\allowbreak{}gc5a\_\allowbreak{}receptor\_\allowbreak{}screen}, the portfolio's negative control for proton-state and convergence failures). Together, these 38 entries invoke 153 distinct scientific solvers, including 88 across the 25 head-to-head studies (Table~\ref{tab:app-s1}).

Every registered study bundles its own verification evidence, totaling 1,546 complete contract documents across 35 studies. From these documents, we derive 1,230 engine-coverage records spanning all 49 engines (1,074 along a study's primary decision path, 135 independent cross-validations of decisions reached via another route, and 21 negative controls). Every one of the 49 registered engines is exercised, with per-engine counts ranging from 1 to 609 (Table~\ref{tab:app-v13}). Coverage reflects the physical workload of the portfolio. The periodic-optics engine alone accounts for 609 records across the two grating studies, whereas eleven specialized engines appear once each in the specific study requiring their physics.

\begingroup
\footnotesize
\setlength{\tabcolsep}{3.0pt}
\renewcommand{\arraystretch}{0.92}
\setlength{\LTleft}{-0.1200\linewidth}
\setlength{\LTright}{-0.1200\linewidth}
\begin{longtable}{L{0.1280\linewidth}L{0.2167\linewidth}rrrrr}
\caption{Per-engine study coverage across all 49 engines, comprising 1,230 coverage records split by role into 1,074 \texttt{decision\_path}, 135 \texttt{independent\_validation}, and 21 \texttt{negative\_control}, derived from the 1,546 complete contract documents attached to the registered studies.}\label{tab:app-v13}\\
\toprule
\textbf{Engine} & \textbf{Domain} & \textbf{Records} & \textbf{decision\_path} & \textbf{independent\_validation} & \textbf{negative\_control} & \shortstack[r]{\textbf{Distinct}\\\textbf{studies}} \\
\midrule
\endfirsthead
\multicolumn{7}{l}{\emph{Table \thetable\ (continued)}}\\
\toprule
\textbf{Engine} & \textbf{Domain} & \textbf{Records} & \textbf{decision\_path} & \textbf{independent\_validation} & \textbf{negative\_control} & \shortstack[r]{\textbf{Distinct}\\\textbf{studies}} \\
\midrule
\endhead
\midrule
\multicolumn{7}{r}{\emph{continued on next page}}\\
\endfoot
\bottomrule
\endlastfoot
\texttt{pyscf\_\allowbreak{}dft} & Molecular and electronic structure & 1 & 0 & 1 & 0 & 1 \\
\texttt{pyscf\_\allowbreak{}complex} & Molecular and electronic structure & 2 & 1 & 1 & 0 & 2 \\
\texttt{xtb\_\allowbreak{}molecular} & Molecular and electronic structure & 1 & 0 & 1 & 0 & 1 \\
\texttt{xtb\_\allowbreak{}complex} & Molecular and electronic structure & 27 & 27 & 0 & 0 & 1 \\
\texttt{uma\_\allowbreak{}interaction} & Molecular and electronic structure & 1 & 0 & 1 & 0 & 1 \\
\texttt{uma\_\allowbreak{}complex} & Molecular and electronic structure & 27 & 27 & 0 & 0 & 1 \\
\texttt{openmm\_\allowbreak{}solvation} & Molecular and electronic structure & 1 & 1 & 0 & 0 & 1 \\
\texttt{binding\_\allowbreak{}delta} & Molecular and electronic structure & 2 & 1 & 1 & 0 & 2 \\
\texttt{competitive\_\allowbreak{}binding} & Molecular and electronic structure & 1 & 0 & 1 & 0 & 1 \\
\texttt{conjugated\_\allowbreak{}monomer\_\allowbreak{}excitation} & Molecular and electronic structure & 67 & 40 & 27 & 0 & 2 \\
\texttt{ester\_\allowbreak{}elimination\_\allowbreak{}barrier} & Molecular and electronic structure & 4 & 4 & 0 & 0 & 1 \\
\texttt{uma\_\allowbreak{}surface} & Surfaces and catalysis & 16 & 16 & 0 & 0 & 3 \\
\texttt{uma\_\allowbreak{}vibrations} & Surfaces and catalysis & 17 & 17 & 0 & 0 & 3 \\
\texttt{uma\_\allowbreak{}sheet\_\allowbreak{}adsorption} & Surfaces and catalysis & 14 & 11 & 2 & 1 & 2 \\
\texttt{pmutt\_\allowbreak{}thermo} & Surfaces and catalysis & 1 & 0 & 1 & 0 & 1 \\
\texttt{uma\_\allowbreak{}solid\_\allowbreak{}migration} & Solid-state transport & 4 & 4 & 0 & 0 & 1 \\
\texttt{uma\_\allowbreak{}solid\_\allowbreak{}migration\_\allowbreak{}v2} & Solid-state transport & 7 & 6 & 0 & 1 & 1 \\
\texttt{materials\_\allowbreak{}gate} & Solid-state transport & 2 & 2 & 0 & 0 & 1 \\
\texttt{alloy\_\allowbreak{}formation\_\allowbreak{}hull} & Condensed-phase thermodynamics & 15 & 10 & 4 & 1 & 1 \\
\texttt{polymer\_\allowbreak{}solvent\_\allowbreak{}miscibility} & Condensed-phase thermodynamics & 24 & 8 & 16 & 0 & 1 \\
\texttt{raspa3\_\allowbreak{}gcmc} & Adsorption and separation & 9 & 8 & 1 & 0 & 2 \\
\texttt{pygaps\_\allowbreak{}isotherm} & Adsorption and separation & 2 & 1 & 1 & 0 & 2 \\
\texttt{ruptura\_\allowbreak{}column} & Adsorption and separation & 1 & 0 & 1 & 0 & 1 \\
\texttt{cadet\_\allowbreak{}column} & Adsorption and separation & 8 & 8 & 0 & 0 & 1 \\
\texttt{meep\_\allowbreak{}fdtd} & Photonics and optics & 1 & 0 & 1 & 0 & 1 \\
\texttt{meep\_\allowbreak{}lspr\_\allowbreak{}cylinder} & Photonics and optics & 26 & 26 & 0 & 0 & 1 \\
\texttt{grcwa\_\allowbreak{}grating} & Photonics and optics & 609 & 609 & 0 & 0 & 2 \\
\texttt{solcore\_\allowbreak{}optics} & Photonics and optics & 1 & 1 & 0 & 0 & 1 \\
\texttt{solution\_\allowbreak{}colour\_\allowbreak{}metric} & Photonics and optics & 8 & 2 & 6 & 0 & 1 \\
\texttt{mie\_\allowbreak{}coated\_\allowbreak{}sphere} & Photonics and optics & 26 & 16 & 6 & 4 & 1 \\
\texttt{slab\_\allowbreak{}mode\_\allowbreak{}eigengate} & Photonics and optics & 25 & 23 & 2 & 0 & 1 \\
\texttt{devsim\_\allowbreak{}moscap} & Semiconductors and circuits & 24 & 24 & 0 & 0 & 1 \\
\texttt{devsim\_\allowbreak{}fet} & Semiconductors and circuits & 1 & 0 & 1 & 0 & 1 \\
\texttt{ngspice\_\allowbreak{}circuit} & Semiconductors and circuits & 1 & 1 & 0 & 0 & 1 \\
\texttt{sheet\_\allowbreak{}gate\_\allowbreak{}capacitance} & Semiconductors and circuits & 8 & 8 & 0 & 0 & 2 \\
\texttt{schottky\_\allowbreak{}contact\_\allowbreak{}transport} & Semiconductors and circuits & 17 & 13 & 4 & 0 & 1 \\
\texttt{skfem\_\allowbreak{}poisson} & Continuum and device physics & 49 & 38 & 11 & 0 & 5 \\
\texttt{skfem\_\allowbreak{}elasticity} & Continuum and device physics & 16 & 12 & 4 & 0 & 1 \\
\texttt{openpnm\_\allowbreak{}transport} & Continuum and device physics & 63 & 27 & 23 & 13 & 4 \\
\texttt{cantera\_\allowbreak{}kinetics} & Continuum and device physics & 1 & 0 & 1 & 0 & 1 \\
\texttt{stick\_\allowbreak{}slip\_\allowbreak{}1dof} & Continuum and device physics & 13 & 9 & 4 & 0 & 1 \\
\texttt{saw\_\allowbreak{}layered\_\allowbreak{}dispersion} & Continuum and device physics & 13 & 11 & 1 & 1 & 1 \\
\texttt{pybamm\_\allowbreak{}battery} & Electrochemistry & 2 & 2 & 0 & 0 & 1 \\
\texttt{pyimpspec\_\allowbreak{}eis} & Electrochemistry & 2 & 2 & 0 & 0 & 1 \\
\texttt{voltammetry\_\allowbreak{}diffusion} & Electrochemistry & 44 & 44 & 0 & 0 & 1 \\
\texttt{solution\_\allowbreak{}chemistry} & Electrochemistry & 6 & 5 & 1 & 0 & 3 \\
\texttt{chemfet\_\allowbreak{}transduction} & Electrochemistry & 1 & 0 & 1 & 0 & 1 \\
\texttt{nafion\_\allowbreak{}water\_\allowbreak{}diffusion} & Electrochemistry & 2 & 1 & 1 & 0 & 1 \\
\texttt{oxide\_\allowbreak{}stack\_\allowbreak{}eis} & Electrochemistry & 17 & 8 & 9 & 0 & 1 \\
\textbf{49 engines} & \textbf{9 domains} & \textbf{1,230} & \textbf{1,074} & \textbf{135} & \textbf{21} & \textbf{35 of 38} \\
\end{longtable}
\endgroup
\section{Sci-Expert adaptation and held-out evaluation}
\label{app:A.21}

Sci-Expert is a low-rank adaptation of a 9\,B open-weight base model trained on the corpus products of \S3.4. Its training mixture totals 1,232\,M tokens at four to twelve exposures per layer, combining paper-level cover cards across the full corpus, the methods and results prose of 100,000 papers, extracted claims, narrativized paper-level graphs, and fabrication and conflict records. We evaluate the adapted model against five comparators on 54 held-out benchmarks excluded from training.

\subsection{The held-out set and the two-calibration grading protocol}
\label{app:A.21.3}

The held-out split contains 2,479 items drawn from 54 source benchmarks. All six models answer the identical input file at temperature 0 with no output cap, each under a single fixed serving configuration throughout the sweep. Every accuracy, margin, and statistical test below is computed on the 2,364-item intersection where all six models returned a gradeable response.

Every model is graded with the same three-stage ladder. Stage one checks normalized exact match. The parser extracts the final \texttt{\textbackslash{}boxed\{\}} span if present, strips \texttt{\$}, \texttt{\textbackslash{}left}, and \texttt{\textbackslash{}right}, unwraps \texttt{\textbackslash{}text\{\}}, removes whitespace, commas, and any trailing period, lowercases the result, and compares it directly against the normalized gold string. Stage two checks for a tail hit, accepting a gold string that normalizes to at most 20 characters when it appears within the normalized last 300 characters of the response. Stage three invokes \texttt{google/\allowbreak{}gemma-\allowbreak{}4-\allowbreak{}26b-\allowbreak{}a4b-\allowbreak{}it} at temperature 0 as an equivalence judge; given the question truncated to 1,200 characters, the reference answer truncated to 600 characters, and the last 1,200 characters of the candidate response, the judge outputs a single word indicating equivalence regardless of formatting or length. \emph{Exact match} combines stages one and two using deterministic string logic with no model in the loop, whereas \emph{judge-assisted} grading runs all three stages. Unparseable judge verdicts are scored incorrect, an uncommon outcome occurring on 0.00\% of items for the comparison model, 0.13\% for \texttt{openai/\allowbreak{}gpt-\allowbreak{}oss-\allowbreak{}20b} and \texttt{mistralai/\allowbreak{}ministral-\allowbreak{}8b-\allowbreak{}2512}, 0.25\% for \texttt{microsoft/\allowbreak{}phi-\allowbreak{}4}, 0.68\% for Sci-Expert, and 2.62\% for the base model.

The gap between these two calibrations directly measures answer discipline. Sci-Expert earns 1,325 of its 1,728 judge-assisted points (76.7\%) from deterministic string matching alone, compared with 61.9\% for the frontier comparison model and 59.5\% to 63.2\% for the four off-the-shelf comparators. Among the 1,525 items that both Sci-Expert and the comparison model solve under judge-assisted grading, 234 are machine-readable from Sci-Expert alone versus 27 from the comparison model alone. Adaptation aligns both scientific accuracy and output structure, letting downstream modules consume Sci-Expert's answers directly without an intermediate parsing model.

\subsection{Results across all 54 held-out benchmarks}
\label{app:A.21.4}

On the 2,364 shared items, Sci-Expert solves 1,728 correctly under judge-assisted grading (73.1\%) and 1,325 under exact match (56.0\%). The far larger frontier comparison model scores 1,796 (76.0\%) and 1,112 (47.0\%). Among the open-weight baselines, Sci-Expert's unadapted base scores 1,504 (63.6\%) and 950 (40.2\%), \texttt{openai/\allowbreak{}gpt-\allowbreak{}oss-\allowbreak{}20b} reaches 1,567 (66.3\%) and 933 (39.5\%), \texttt{microsoft/\allowbreak{}phi-\allowbreak{}4} reaches 1,446 (61.2\%) and 873 (36.9\%), and \texttt{mistralai/\allowbreak{}ministral-\allowbreak{}8b-\allowbreak{}2512} reaches 1,369 (57.9\%) and 829 (35.1\%). Under judge-assisted grading, the 9 B adapted model attains 96.2\% of the frontier comparator's accuracy; under exact match, it leads that comparator by 9.0 points and every other model in the panel by 15.9 to 21.0 points.

Table~\ref{tab:app-x4} reports both calibrations for all six models across all 54 benchmarks. Evaluated benchmark by benchmark, Sci-Expert matches or exceeds the frontier comparator on 29 of 54 benchmarks under judge-assisted grading and on 46 of 54 under exact match, while matching or exceeding both same-class models (the 9 B base and the 8 B comparator) on 38 of 54. In head-to-head benchmark comparisons under judge-assisted grading, Sci-Expert records 27 wins, 15 ties, and 12 losses against its base, and 24 wins, 21 ties, and 9 losses against \texttt{mistralai/\allowbreak{}ministral-\allowbreak{}8b-\allowbreak{}2512}. The largest improvements occur on benchmarks requiring strict answer formats, including gains over base of +53.8 points on \texttt{moleculariq}, +46.5 on \texttt{chemcotbench}, +26.8 on \texttt{sciassess}, +21.9 on \texttt{atmossci-\allowbreak{}bench}, +19.2 on \texttt{genome-\allowbreak{}bench}, and +17.0 on \texttt{biomaze}.

\begingroup
\scriptsize
\setlength{\tabcolsep}{2.2pt}
\renewcommand{\arraystretch}{0.95}
\setlength{\LTleft}{-0.1500\linewidth}
\setlength{\LTright}{-0.1500\linewidth}
\begin{longtable}{L{0.1580\linewidth}rrrrrrrrrrrrr}
\caption{Per-benchmark accuracy across all 54 held-out benchmarks for all six models under both calibrations. Column suffixes: J judge-assisted grading, E exact match. Models: Sci-Expert, the frontier comparison model, its own unadapted 9\,B base, \texttt{openai/gpt-\allowbreak{}oss-\allowbreak{}20b}, \texttt{microsoft/phi-\allowbreak{}4} and \texttt{mistralai/ministral-\allowbreak{}8b-\allowbreak{}2512}. All figures are computed over the 2,364-item intersection on which all six returned a gradeable response.}\label{tab:app-x4}\\
\toprule
\textbf{Benchmark} & \textbf{n} & \shortstack[r]{\textbf{Sci-Exp}\\\textbf{J}} & \shortstack[r]{\textbf{Sci-Exp}\\\textbf{E}} & \shortstack[r]{\textbf{DeepSeek}\\\textbf{J}} & \shortstack[r]{\textbf{DeepSeek}\\\textbf{E}} & \shortstack[r]{\textbf{Base}\\\textbf{J}} & \shortstack[r]{\textbf{Base}\\\textbf{E}} & \shortstack[r]{\textbf{gpt-oss}\\\textbf{20b J}} & \shortstack[r]{\textbf{gpt-oss}\\\textbf{20b E}} & \shortstack[r]{\textbf{phi-4}\\\textbf{J}} & \shortstack[r]{\textbf{phi-4}\\\textbf{E}} & \shortstack[r]{\textbf{Minis-8B}\\\textbf{J}} & \shortstack[r]{\textbf{Minis-8B}\\\textbf{E}} \\
\midrule
\endfirsthead
\multicolumn{14}{l}{\emph{Table \thetable\ (continued)}}\\
\toprule
\textbf{Benchmark} & \textbf{n} & \shortstack[r]{\textbf{Sci-Exp}\\\textbf{J}} & \shortstack[r]{\textbf{Sci-Exp}\\\textbf{E}} & \shortstack[r]{\textbf{DeepSeek}\\\textbf{J}} & \shortstack[r]{\textbf{DeepSeek}\\\textbf{E}} & \shortstack[r]{\textbf{Base}\\\textbf{J}} & \shortstack[r]{\textbf{Base}\\\textbf{E}} & \shortstack[r]{\textbf{gpt-oss}\\\textbf{20b J}} & \shortstack[r]{\textbf{gpt-oss}\\\textbf{20b E}} & \shortstack[r]{\textbf{phi-4}\\\textbf{J}} & \shortstack[r]{\textbf{phi-4}\\\textbf{E}} & \shortstack[r]{\textbf{Minis-8B}\\\textbf{J}} & \shortstack[r]{\textbf{Minis-8B}\\\textbf{E}} \\
\midrule
\endhead
\midrule
\multicolumn{14}{r}{\emph{continued on next page}}\\
\endfoot
\bottomrule
\endlastfoot
sciknoweval & 539 & 89.6 & 81.1 & 90.0 & 79.8 & 86.3 & 78.3 & 88.7 & 78.3 & 80.1 & 64.4 & 65.9 & 56.2 \\
supergpqa & 425 & 73.4 & 66.6 & 76.9 & 47.5 & 65.9 & 37.2 & 53.4 & 24.0 & 53.4 & 27.3 & 51.5 & 27.3 \\
mmclima & 148 & 59.5 & 48.6 & 77.7 & 55.4 & 54.7 & 40.5 & 58.8 & 46.6 & 65.5 & 50.0 & 60.1 & 45.3 \\
hydrollm & 114 & 64.0 & 17.5 & 71.1 & 16.7 & 66.7 & 18.4 & 55.3 & 7.9 & 53.5 & 8.8 & 55.3 & 7.0 \\
suprabench & 114 & 57.9 & 55.3 & 57.0 & 55.3 & 54.4 & 53.5 & 56.1 & 55.3 & 55.3 & 55.3 & 57.0 & 55.3 \\
biomaze & 100 & 82.0 & 55.0 & 85.0 & 30.0 & 65.0 & 33.0 & 80.0 & 29.0 & 81.0 & 53.0 & 74.0 & 36.0 \\
sciassess & 97 & 71.1 & 68.0 & 70.1 & 60.8 & 44.3 & 18.6 & 72.2 & 45.4 & 62.9 & 23.7 & 49.5 & 38.1 \\
matqna & 90 & 70.0 & 37.8 & 76.7 & 36.7 & 65.6 & 36.7 & 71.1 & 37.8 & 62.2 & 37.8 & 67.8 & 37.8 \\
moleculariq & 78 & 66.7 & 57.7 & 61.5 & 38.5 & 12.8 & 2.6 & 38.5 & 20.5 & 21.8 & 9.0 & 20.5 & 7.7 \\
chemcotbench & 71 & 76.1 & 67.6 & 47.9 & 15.5 & 29.6 & 12.7 & 50.7 & 12.7 & 33.8 & 12.7 & 35.2 & 12.7 \\
eve & 60 & 85.0 & 45.0 & 73.3 & 41.7 & 75.0 & 41.7 & 65.0 & 43.3 & 66.7 & 43.3 & 75.0 & 41.7 \\
genome-bench & 52 & 80.8 & 3.8 & 55.8 & 0.0 & 61.5 & 0.0 & 59.6 & 0.0 & 61.5 & 0.0 & 51.9 & 0.0 \\
hle-verified & 35 & 31.4 & 28.6 & 51.4 & 42.9 & 40.0 & 37.1 & 31.4 & 28.6 & 25.7 & 25.7 & 25.7 & 25.7 \\
atmossci-bench & 32 & 96.9 & 90.6 & 93.8 & 50.0 & 75.0 & 46.9 & 87.5 & 34.4 & 62.5 & 21.9 & 75.0 & 59.4 \\
chembench & 31 & 58.1 & 25.8 & 71.0 & 19.4 & 51.6 & 22.6 & 54.8 & 16.1 & 51.6 & 25.8 & 67.7 & 25.8 \\
msqa & 31 & 77.4 & 0.0 & 93.5 & 0.0 & 61.3 & 0.0 & 67.7 & 0.0 & 74.2 & 0.0 & 58.1 & 0.0 \\
ugphysics & 26 & 46.2 & 3.8 & 69.2 & 0.0 & 46.2 & 0.0 & 80.8 & 0.0 & 34.6 & 0.0 & 38.5 & 0.0 \\
engtrace & 25 & 96.0 & 28.0 & 100.0 & 0.0 & 84.0 & 0.0 & 100.0 & 0.0 & 88.0 & 0.0 & 96.0 & 0.0 \\
scieval & 25 & 64.0 & 64.0 & 60.0 & 52.0 & 80.0 & 40.0 & 84.0 & 84.0 & 84.0 & 84.0 & 84.0 & 84.0 \\
scireas-pro & 23 & 78.3 & 78.3 & 100.0 & 82.6 & 82.6 & 82.6 & 82.6 & 73.9 & 73.9 & 73.9 & 91.3 & 82.6 \\
lab-bench & 21 & 19.0 & 9.5 & 4.8 & 4.8 & 9.5 & 9.5 & 4.8 & 0.0 & 0.0 & 0.0 & 9.5 & 4.8 \\
oneatmos-bench & 18 & 61.1 & 11.1 & 61.1 & 11.1 & 50.0 & 11.1 & 44.4 & 11.1 & 33.3 & 11.1 & 55.6 & 0.0 \\
astabench & 17 & 64.7 & 23.5 & 64.7 & 0.0 & 58.8 & 0.0 & 64.7 & 0.0 & 64.7 & 0.0 & 64.7 & 0.0 \\
hydro-se-bench & 15 & 80.0 & 73.3 & 93.3 & 46.7 & 73.3 & 6.7 & 73.3 & 40.0 & 60.0 & 40.0 & 86.7 & 26.7 \\
matscibench & 15 & 60.0 & 13.3 & 93.3 & 13.3 & 66.7 & 20.0 & 80.0 & 0.0 & 66.7 & 6.7 & 46.7 & 0.0 \\
physics-yale & 15 & 13.3 & 0.0 & 73.3 & 0.0 & 46.7 & 0.0 & 53.3 & 0.0 & 26.7 & 0.0 & 53.3 & 0.0 \\
scivqr & 15 & 33.3 & 26.7 & 60.0 & 13.3 & 46.7 & 20.0 & 40.0 & 6.7 & 40.0 & 6.7 & 53.3 & 26.7 \\
proteinlmbench & 14 & 78.6 & 71.4 & 85.7 & 78.6 & 35.7 & 35.7 & 71.4 & 50.0 & 71.4 & 71.4 & 78.6 & 78.6 \\
mascqa & 12 & 100.0 & 66.7 & 100.0 & 58.3 & 100.0 & 58.3 & 91.7 & 58.3 & 91.7 & 58.3 & 100.0 & 58.3 \\
scida & 12 & 83.3 & 41.7 & 66.7 & 0.0 & 16.7 & 0.0 & 58.3 & 0.0 & 41.7 & 0.0 & 50.0 & 0.0 \\
climaqa & 11 & 72.7 & 54.5 & 81.8 & 63.6 & 72.7 & 54.5 & 81.8 & 54.5 & 90.9 & 54.5 & 81.8 & 54.5 \\
chemiq & 10 & 50.0 & 40.0 & 70.0 & 50.0 & 20.0 & 20.0 & 50.0 & 40.0 & 10.0 & 10.0 & 10.0 & 10.0 \\
physreason & 9 & 22.2 & 0.0 & 66.7 & 0.0 & 44.4 & 0.0 & 44.4 & 0.0 & 55.6 & 0.0 & 55.6 & 0.0 \\
gpqa & 8 & 37.5 & 0.0 & 75.0 & 0.0 & 37.5 & 0.0 & 50.0 & 0.0 & 12.5 & 0.0 & 12.5 & 0.0 \\
cmphysbench & 7 & 85.7 & 71.4 & 85.7 & 0.0 & 42.9 & 0.0 & 85.7 & 14.3 & 85.7 & 14.3 & 85.7 & 14.3 \\
superchem-mm & 6 & 100.0 & 100.0 & 83.3 & 83.3 & 83.3 & 83.3 & 100.0 & 83.3 & 100.0 & 100.0 & 100.0 & 100.0 \\
moltextqa & 5 & 80.0 & 60.0 & 60.0 & 40.0 & 40.0 & 20.0 & 60.0 & 20.0 & 40.0 & 40.0 & 40.0 & 40.0 \\
superchem & 5 & 100.0 & 100.0 & 100.0 & 100.0 & 100.0 & 100.0 & 60.0 & 60.0 & 100.0 & 100.0 & 100.0 & 100.0 \\
bioprobench & 4 & 100.0 & 100.0 & 50.0 & 0.0 & 25.0 & 0.0 & 0.0 & 0.0 & 25.0 & 0.0 & 75.0 & 0.0 \\
cfe-bench & 4 & 50.0 & 0.0 & 75.0 & 0.0 & 25.0 & 0.0 & 50.0 & 0.0 & 25.0 & 0.0 & 25.0 & 0.0 \\
qcbench & 4 & 75.0 & 0.0 & 75.0 & 0.0 & 75.0 & 25.0 & 75.0 & 25.0 & 75.0 & 25.0 & 75.0 & 25.0 \\
raw-hle & 3 & 0.0 & 0.0 & 0.0 & 0.0 & 0.0 & 0.0 & 0.0 & 0.0 & 0.0 & 0.0 & 0.0 & 0.0 \\
atlas & 2 & 0.0 & 0.0 & 0.0 & 0.0 & 50.0 & 0.0 & 0.0 & 0.0 & 0.0 & 0.0 & 0.0 & 0.0 \\
frontierscience & 2 & 0.0 & 0.0 & 0.0 & 0.0 & 50.0 & 0.0 & 0.0 & 0.0 & 0.0 & 0.0 & 0.0 & 0.0 \\
hle-verified-visual & 2 & 0.0 & 0.0 & 100.0 & 50.0 & 0.0 & 0.0 & 0.0 & 0.0 & 0.0 & 0.0 & 0.0 & 0.0 \\
isosci & 2 & 100.0 & 100.0 & 100.0 & 0.0 & 100.0 & 0.0 & 100.0 & 0.0 & 100.0 & 0.0 & 100.0 & 0.0 \\
prl-bench & 2 & 0.0 & 0.0 & 50.0 & 0.0 & 50.0 & 0.0 & 50.0 & 0.0 & 50.0 & 0.0 & 0.0 & 0.0 \\
scibench & 2 & 100.0 & 50.0 & 100.0 & 50.0 & 100.0 & 0.0 & 100.0 & 100.0 & 100.0 & 0.0 & 100.0 & 0.0 \\
cellvoyager & 1 & 0.0 & 0.0 & 0.0 & 0.0 & 0.0 & 0.0 & 0.0 & 0.0 & 0.0 & 0.0 & 0.0 & 0.0 \\
cfe-bench-mm & 1 & 0.0 & 0.0 & 0.0 & 0.0 & 0.0 & 0.0 & 0.0 & 0.0 & 0.0 & 0.0 & 0.0 & 0.0 \\
frontierscience-\allowbreak{}research & 1 & 0.0 & 0.0 & 0.0 & 0.0 & 0.0 & 0.0 & 0.0 & 0.0 & 0.0 & 0.0 & 0.0 & 0.0 \\
hipho & 1 & 0.0 & 0.0 & 100.0 & 100.0 & 100.0 & 100.0 & 0.0 & 0.0 & 0.0 & 0.0 & 0.0 & 0.0 \\
phybench & 1 & 0.0 & 0.0 & 0.0 & 0.0 & 0.0 & 0.0 & 0.0 & 0.0 & 0.0 & 0.0 & 0.0 & 0.0 \\
xbench-deepsearch & 1 & 0.0 & 0.0 & 0.0 & 0.0 & 0.0 & 0.0 & 0.0 & 0.0 & 0.0 & 0.0 & 0.0 & 0.0 \\
\textbf{All 54} & \textbf{2,364} & \textbf{73.1} & \textbf{56.0} & \textbf{76.0} & \textbf{47.0} & \textbf{63.6} & \textbf{40.2} & \textbf{66.3} & \textbf{39.5} & \textbf{61.2} & \textbf{36.9} & \textbf{57.9} & \textbf{35.1} \\
\end{longtable}
\endgroup

\subsection{Paired item-level comparisons}
\label{app:A.21.5}

Because all six models answer the same 2,364 items, we evaluate every pairwise margin on discordant items using an exact two-sided binomial test. Under exact match, Sci-Expert solves 350 items that the frontier comparison model misses against 137 in the reverse direction ($p = 1.5\times10^{-22}$). Against the four open-weight comparators, exact-match discordant ratios span 458:83 to 559:63, each with $p < 10^{-63}$. Under judge-assisted grading, all four open-weight margins retain their sign at $p < 10^{-12}$, while the Sci-Expert--DeepSeek discordant pair is 203:271. Table~\ref{tab:app-x5} reports the full contingency tables, including concordant items, for all five comparators across both calibrations.

\begingroup
\footnotesize
\setlength{\tabcolsep}{3.0pt}
\renewcommand{\arraystretch}{0.92}
\setlength{\LTleft}{-0.0300\linewidth}
\setlength{\LTright}{-0.0300\linewidth}
\begin{longtable}{L{0.2333\linewidth}L{0.1157\linewidth}rrrrrr}
\caption{Paired item-level contingency tables against every comparator under both calibrations, with exact two-sided binomial $p$-values on the discordant pairs.}\label{tab:app-x5}\\
\toprule
\textbf{Comparator} & \textbf{Calibration} & \shortstack[r]{\textbf{Both}\\\textbf{correct}} & \shortstack[r]{\textbf{Sci-Expert}\\\textbf{only}} & \shortstack[r]{\textbf{Comparator}\\\textbf{only}} & \textbf{Neither} & \shortstack[r]{\textbf{Margin}\\\textbf{(pt)}} & \textbf{\emph{p}} \\
\midrule
\endfirsthead
\multicolumn{8}{l}{\emph{Table \thetable\ (continued)}}\\
\toprule
\textbf{Comparator} & \textbf{Calibration} & \shortstack[r]{\textbf{Both}\\\textbf{correct}} & \shortstack[r]{\textbf{Sci-Expert}\\\textbf{only}} & \shortstack[r]{\textbf{Comparator}\\\textbf{only}} & \textbf{Neither} & \shortstack[r]{\textbf{Margin}\\\textbf{(pt)}} & \textbf{\emph{p}} \\
\midrule
\endhead
\midrule
\multicolumn{8}{r}{\emph{continued on next page}}\\
\endfoot
\bottomrule
\endlastfoot
\texttt{deepseek-\allowbreak{}ai/\allowbreak{}Deep\allowbreak{}Seek-\allowbreak{}V4-\allowbreak{}Flash-\allowbreak{}0731} (comparison) & Judge-assisted & 1,525 & 203 & 271 & 365 & $-$2.9 & 2.1e-03 \\
\texttt{deepseek-\allowbreak{}ai/\allowbreak{}Deep\allowbreak{}Seek-\allowbreak{}V4-\allowbreak{}Flash-\allowbreak{}0731} (comparison) & Exact match & 975 & 350 & 137 & 902 & \textbf{+9.0} & \textbf{1.5e-22} \\
\texttt{Qwen/\allowbreak{}Qwen3.5-\allowbreak{}9\allowbreak{}B} (base) & Judge-assisted & 1,348 & 380 & 156 & 480 & +9.5 & 1.4e-22 \\
\texttt{Qwen/\allowbreak{}Qwen3.5-\allowbreak{}9\allowbreak{}B} (base) & Exact match & 867 & 458 & 83 & 956 & +15.9 & 8.1e-64 \\
\texttt{openai/\allowbreak{}gpt-\allowbreak{}oss-\allowbreak{}20b} & Judge-assisted & 1,398 & 330 & 169 & 467 & +6.8 & 5.0e-13 \\
\texttt{openai/\allowbreak{}gpt-\allowbreak{}oss-\allowbreak{}20b} & Exact match & 869 & 456 & 64 & 975 & +16.6 & 6.2e-74 \\
\texttt{microsoft/\allowbreak{}phi-\allowbreak{}4} & Judge-assisted & 1,305 & 423 & 141 & 495 & +11.9 & 1.1e-33 \\
\texttt{microsoft/\allowbreak{}phi-\allowbreak{}4} & Exact match & 807 & 518 & 66 & 973 & +19.1 & 5.6e-88 \\
\texttt{mistralai/\allowbreak{}ministral-\allowbreak{}8b-\allowbreak{}2512} & Judge-assisted & 1,229 & 499 & 140 & 496 & +15.2 & 3.7e-48 \\
\texttt{mistralai/\allowbreak{}ministral-\allowbreak{}8b-\allowbreak{}2512} & Exact match & 766 & 559 & 63 & 976 & +21.0 & 2.6e-100 \\
\end{longtable}
\endgroup

\subsection{Generation stability and sweep economics}
\label{app:A.21.6}

Sci-Expert fits inside a long-horizon planning loop because adaptation collapses the runaway tail of the output-length distribution alongside lifting accuracy. Across the 2,364 shared items, the unadapted base model generates a median of 22,543 reasoning characters, a 90th percentile of 188,713, and a maximum of 2,544,644, with 559 responses (23.6\% of the set) exceeding 100,000 characters and a single item taking 7,214~s. Sci-Expert generates a median of 1,793 reasoning characters, a 90th percentile of 3,799, a 99th percentile of 9,593, and a maximum of 45,679. Zero Sci-Expert generations exceed 100,000 characters, and none hit a length limit, compared with 721 length-limited terminations for the base model. At sweep scale under 16-way concurrency, the 2,479-item evaluation drops from 63,152.3~s of recorded wall clock (17.5~h) on the base model to 22 minutes (0.4~h) on Sci-Expert, a 44-fold speedup.

\begin{figure}[htbp]
\centering
\includegraphics[width=\linewidth]{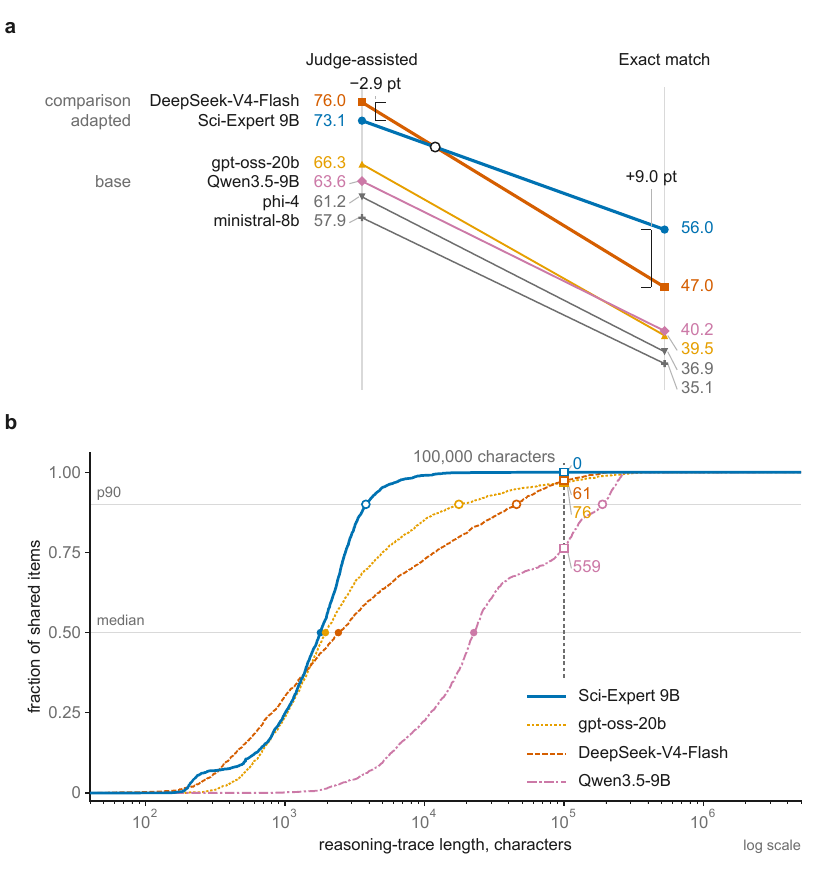}
\caption{Sci-Expert calibration reversal and collapsed reasoning-length tail. (a) Judge-assisted and exact-match accuracy for all six models on the 2,364 shared items across 54 held-out benchmarks, plotted on a shared vertical accuracy scale. Under judge-assisted grading, the 9 B adapted model scores 73.1\%, within 2.9 points of deepseek-ai/DeepSeek-V4-Flash-0731. Under exact match, which downstream machine consumption requires, it reaches 56.0\% and leads the same comparator by 9.0 points. Because both rails grade identical generations, the crossing stems purely from the calibration rule. Paired McNemar exact two-sided binomial tests on discordant pairs yield p = 2.1$\times$10$^{-3}$ (203 Sci-Expert-only versus 271 comparison-model-only) under judge-assisted grading and p = 1.5$\times$10$^{-22}$ (350 versus 137) under exact match. A second rank reversal occurs lower in the panel as Qwen/Qwen3.5-9B (63.6 $\rightarrow$ 40.2) overtakes openai/gpt-oss-20b (66.3 $\rightarrow$ 39.5). (b) Empirical distributions of reasoning-trace length over the same 2,364 items for the four models that expose a separate reasoning channel, shown on a logarithmic axis spanning five orders of magnitude with a reference rule at 100,000 characters. While medians cluster closely (1,793 characters for Sci-Expert, 1,950 for gpt-oss-20b, and 2,414 for the comparison model), the ninetieth percentile spans a 49.7-fold range from 3,799 characters for Sci-Expert to 188,713 for the unadapted base, whose longest trace reaches 2,544,644 characters versus 45,679 for Sci-Expert. A total of 559 base generations exceed 100,000 characters, compared with 61 for the comparison model, 76 for gpt-oss-20b, and zero for Sci-Expert, showing that adaptation eliminates the runaway tail. Because microsoft/phi-4 and mistralai/ministral-8b-2512 embed derivations inside the answer body without a separate reasoning channel, they appear in panel (a) only.}
\label{fig:A7}
\end{figure}

Inference cost tracks output token volume directly. Priced consistently at published serverless rates (with the adapted checkpoint priced at its base model's rate), the full sweep emits 1.64~M output tokens for Sci-Expert, compared with 45.71~M for the base model and 11.87~M for the frontier comparison model (673, 18,919, and 4,790 output tokens per question, respectively). Those volumes translate to \$0.12 per thousand questions and \$0.17 per thousand correct answers for Sci-Expert, versus \$4.55 for the base model and \$1.17 for the comparison model. At 27 times lower cost per correct answer than its unadapted base and one seventh the cost of the frontier comparator, Sci-Expert runs in the fast lane of the closed loop on every iteration. Table~\ref{tab:app-x7} summarizes length percentiles, runaway counts, median latency, wall clock, and cost per thousand correct answers across the panel, and Figure~\ref{fig:A7} pairs the calibration reversal with the reasoning-length distributions.

\begingroup
\footnotesize
\setlength{\tabcolsep}{1.3pt}
\renewcommand{\arraystretch}{0.92}
\setlength{\LTleft}{-0.1500\linewidth}
\setlength{\LTright}{-0.1500\linewidth}
\begin{longtable}{L{0.2143\linewidth}L{0.0755\linewidth}L{0.0755\linewidth}L{0.0755\linewidth}L{0.0755\linewidth}L{0.0755\linewidth}L{0.0755\linewidth}L{0.0755\linewidth}L{0.0755\linewidth}L{0.0755\linewidth}L{0.0755\linewidth}L{0.0755\linewidth}L{0.0755\linewidth}L{0.0755\linewidth}}
\caption{Generation stability and sweep economics across the panel: reasoning-length percentiles, runaway generations, length-limit terminations, per-item latency medians, full-sweep wall clock, and dollars per thousand correct answers.}\label{tab:app-x7}\\
\toprule
\textbf{Model} & \textbf{Params} & \textbf{Reasoning chars\allowbreak{} p50} & \textbf{p90} & \textbf{p99} & \textbf{max} & \textbf{>100k chars} & \textbf{Length-\allowbreak{}capped} & \textbf{Latency p50 (s)} & \textbf{Sweep wall clock} & \textbf{Output tokens} & \textbf{Tokens/\allowbreak{}question} & \textbf{\$/\allowbreak{}1k questions} & \textbf{\$/\allowbreak{}1k correct} \\
\midrule
\endfirsthead
\multicolumn{14}{l}{\emph{Table \thetable\ (continued)}}\\
\toprule
\textbf{Model} & \textbf{Params} & \textbf{Reasoning chars\allowbreak{} p50} & \textbf{p90} & \textbf{p99} & \textbf{max} & \textbf{>100k chars} & \textbf{Length-\allowbreak{}capped} & \textbf{Latency p50 (s)} & \textbf{Sweep wall clock} & \textbf{Output tokens} & \textbf{Tokens/\allowbreak{}question} & \textbf{\$/\allowbreak{}1k questions} & \textbf{\$/\allowbreak{}1k correct} \\
\midrule
\endhead
\midrule
\multicolumn{14}{r}{\emph{continued on next page}}\\
\endfoot
\bottomrule
\endlastfoot
\textbf{Sci-Expert \texttt{Qwen3.5-\allowbreak{}9\allowbreak{}B-\allowbreak{}Sci}} & 9B & \textbf{1,793} & 3,799 & 9,593 & 45,679 & \textbf{0} & \textbf{0} & 17 & \textbf{0.4 h} & 1.64 M & 673 & \$0.12 & \textbf{\$0.17} \\
\texttt{deepseek-\allowbreak{}ai/\allowbreak{}Deep\allowbreak{}Seek-\allowbreak{}V4-\allowbreak{}Flash-\allowbreak{}0731} & --- & 2,414 & 45,676 & 147,194 & 236,794 & 61 & 21 & 8.8 & 1.9 h & 11.87 M & 4,790 & \$0.88 & \$1.17 \\
\texttt{openai/\allowbreak{}gpt-\allowbreak{}oss-\allowbreak{}20b} & 20B & 1,950 & 17,646 & 207,014 & 392,179 & 76 & 83 & 13.1 & 3.6 h & 9.57 M & 3,879 & \$0.51 & \$0.78 \\
\texttt{Qwen/\allowbreak{}Qwen3.5-\allowbreak{}9\allowbreak{}B} (base) & 9B & 22,543 & 188,713 & 259,247 & 2,544,644 & \textbf{559} & 721 & 103.3 & \textbf{17.5 h} & 45.71 M & 18,919 & \$2.86 & \$4.55 \\
\texttt{microsoft/\allowbreak{}phi-\allowbreak{}4} & 14B & --- & --- & --- & --- & 0 & 7 & 9.1 & 0.6 h & 1.40 M & 565 & \$0.10 & \$0.16 \\
\texttt{mistralai/\allowbreak{}ministral-\allowbreak{}8b-\allowbreak{}2512} & 8B & --- & --- & --- & --- & 0 & 45 & 11.6 & 2.2 h & 6.07 M & 2,455 & \$0.40 & \$0.71 \\
\end{longtable}
\endgroup

\section{SciKGFM pretraining panel, confidence gate, and gated routing}
\label{app:A.22}

\subsection{The pretraining panel, the fold rotation, and the zero-shot protocol}
\label{app:A.22.1}

SciKGFM is pretrained on 150 scientific knowledge graphs totaling 121,674,080 triples, embedding target materials and device graphs inside a broad vocabulary of physical, chemical, and biological relations. Graph sizes span four orders of magnitude, from 1,794 to 10,360,892 triples. Every graph has a recorded license and a topology label fixing its distance from the device target (73 \texttt{near}, 36 \texttt{bridge}, 40 \texttt{far}, and one \texttt{target}). Across the 150 graphs, 129 distinct domain tags range from \texttt{analytes} and \texttt{organic-\allowbreak{}reactions} through \texttt{pem-\allowbreak{}electro\allowbreak{}lyzer-\allowbreak{}device}, \texttt{orr-\allowbreak{}electro\allowbreak{}catalyst}, and \texttt{superconducting-\allowbreak{}qubit} to \texttt{pulsars} and \texttt{stratigraphy}. Table~\ref{tab:app-k1} lists the complete panel.

Pretraining uses a six-fold rotation that makes every evaluation cell \emph{zero-shot}. Each fold trains on 118--121 graphs while holding out 25, partitioning the panel exactly so every graph is scored by the single model that never saw it during training. We retain the unmodified ULTRA architecture \cite{ref17}, isolating the pretraining corpus as the sole experimental variable. The resulting checkpoint is compact at 168,705 parameters with a per-graph pretraining edge cap of 100,000, loading 8.03--8.47 million target edges across 5.67--6.21 million entities and 1,926--3,511 relation types per fold (Table~\ref{tab:app-k2}). Scoring any newly compiled graph therefore requires a single forward pass with zero retraining.

Evaluation runs at \emph{full-context}, scoring each target graph without an inference-time edge cap under a protocol locked before the sweep and applied identically to SciKGFM and every comparator. Across 150 graphs $\times$ 3 pretrained models, SciKGFM achieves median MRR 0.3224 and Hits@10 0.4614, compared with 0.3069 and 0.4595 for a 50-graph ULTRA comparator and 0.3135 and 0.4629 for a 3-graph comparator under the identical protocol. We measure cross-boundary overlap between each fold's training mixture and each graph's evaluation split directly, identifying 6,431 overlapping triples out of 5,811,715 (0.1107\%) per graph and stripping them identically from SciKGFM and every comparator prior to scoring.

\begingroup
\footnotesize
\setlength{\tabcolsep}{3.0pt}
\renewcommand{\arraystretch}{0.92}
\setlength{\LTleft}{-0.1500\linewidth}
\setlength{\LTright}{-0.1500\linewidth}
\begin{longtable}{rL{0.1308\linewidth}rL{0.1308\linewidth}L{0.2527\linewidth}lrrr}
\caption{The SciKGFM pretraining panel: all 150 scientific knowledge graphs. \emph{Triples} is the graph size as harvested; \emph{Layer} is its topology distance from the device target; \emph{Domain} is its subject tag; \emph{Fold} is the single fold of the six for which the graph is held out, making every row zero-shot for that fold; \emph{Queries} and \emph{Median candidates} are the evaluation query count and median candidate-set size against which those queries are ranked; \emph{Mean RR} is SciKGFM's mean reciprocal rank on that graph. Triples sum to 121,674,080 and queries to 36,560.}\label{tab:app-k1}\\
\toprule
\textbf{\#} & \textbf{Graph} & \textbf{Triples} & \textbf{Layer} & \textbf{Domain} & \textbf{Fold} & \textbf{Queries} & \shortstack[r]{\textbf{Median}\\\textbf{candidates}} & \textbf{Mean RR} \\
\midrule
\endfirsthead
\multicolumn{9}{l}{\emph{Table \thetable\ (continued)}}\\
\toprule
\textbf{\#} & \textbf{Graph} & \textbf{Triples} & \textbf{Layer} & \textbf{Domain} & \textbf{Fold} & \textbf{Queries} & \shortstack[r]{\textbf{Median}\\\textbf{candidates}} & \textbf{Mean RR} \\
\midrule
\endhead
\midrule
\multicolumn{9}{r}{\emph{continued on next page}}\\
\endfoot
\bottomrule
\endlastfoot
1 & \texttt{pubchem} & 10,360,892 & bridge & analytes & A & 160 & 177,428 & 0.046 \\
2 & \texttt{primekg} & 8,100,128 & far & biomedical-2 & A & 292 & 38,043 & 0.017 \\
3 & \texttt{mekg} & 6,874,587 & near & workflow & C & 22 & 99,304 & 0.095 \\
4 & \texttt{matkg} & 5,396,084 & near & functional & F & 264 & 27,066 & 0.052 \\
5 & \texttt{hetionet} & 2,250,197 & far & biomedical & F & 288 & 29,052 & 0.021 \\
6 & \texttt{pglib\_\allowbreak{}opf} & 2,000,000 & near & electric-grid & F & 128 & 159,584 & 0.183 \\
7 & \texttt{ncbitaxon} & 1,999,997 & far & taxonomy & E & 96 & 144,066 & 0.172 \\
8 & \texttt{otol} & 1,999,861 & far & taxonomy & F & 104 & 131,435 & 0.165 \\
9 & \texttt{bindingdb} & 1,998,942 & bridge & protein-ligand-binding & E & 126 & 117,208 & 0.185 \\
10 & \texttt{gwas} & 1,990,242 & far & population-genomics & C & 144 & 120,275 & 0.028 \\
11 & \texttt{uspto\_\allowbreak{}rxn} & 1,938,987 & bridge & organic-reactions & F & 152 & 133,963 & 0.103 \\
12 & \texttt{mesh} & 1,903,794 & far & medical-ontology & C & 92 & 188,648 & 0.131 \\
13 & \texttt{lotus} & 1,900,000 & bridge & natural-products & A & 178 & 95,863 & 0.179 \\
14 & \texttt{ceder\_\allowbreak{}synth} & 1,886,155 & near & inorganic-synthesis & C & 132 & 118,302 & 0.192 \\
15 & \texttt{thermoml} & 1,884,953 & bridge & thermophysical-properties & F & 150 & 89,130 & 0.218 \\
16 & \texttt{string} & 1,875,702 & far & protein-protein-interaction & E & 256 & 86,125 & 0.025 \\
17 & \texttt{nmrexp} & 1,863,961 & bridge & nmr-spectra & B & 188 & 98,784 & 0.272 \\
18 & \texttt{epa\_\allowbreak{}tri} & 1,840,781 & far & environmental-emissions & E & 168 & 105,160 & 0.103 \\
19 & \texttt{coconut} & 1,829,191 & bridge & natural-products & F & 164 & 92,983 & 0.210 \\
20 & \texttt{orbnet\_\allowbreak{}denali} & 1,816,828 & bridge & quantum-chemistry & B & 172 & 100,247 & 0.284 \\
21 & \texttt{epa\_\allowbreak{}toxcast} & 1,815,482 & far & in-vitro-toxicology & A & 144 & 102,044 & 0.263 \\
22 & \texttt{ord} & 1,793,961 & bridge & organic-reactions & E & 128 & 126,802 & 0.112 \\
23 & \texttt{macrostrat} & 1,793,108 & far & stratigraphy & B & 156 & 103,552 & 0.161 \\
24 & \texttt{mdf\_\allowbreak{}g4mp2\_\allowbreak{}solv} & 1,786,062 & bridge & quantum-chemistry & A & 152 & 108,610 & 0.245 \\
25 & \texttt{fars} & 1,725,963 & far & transport-safety-epidemiology & B & 130 & 152,661 & 0.285 \\
26 & \texttt{georoc} & 1,694,337 & bridge & igneous-geochemistry & B & 162 & 111,701 & 0.206 \\
27 & \texttt{tmqm} & 1,682,004 & bridge & organometallic & A & 202 & 68,321 & 0.299 \\
28 & \texttt{chembl} & 1,661,768 & bridge & chem-bioactivity & C & 218 & 103,158 & 0.142 \\
29 & \texttt{pubchemqc} & 1,612,683 & bridge & quantum-chemistry & C & 148 & 92,845 & 0.251 \\
30 & \texttt{usgs\_\allowbreak{}mrds} & 1,519,661 & bridge & mineral-deposit & D & 206 & 78,417 & 0.285 \\
31 & \texttt{pdb} & 1,511,874 & far & structural-biology & C & 154 & 95,934 & 0.226 \\
32 & \texttt{usgs\_\allowbreak{}ngdb} & 1,509,853 & bridge & geochemistry & A & 158 & 102,704 & 0.195 \\
33 & \texttt{mc\_\allowbreak{}formed} & 1,506,736 & bridge & organic-molecules & D & 198 & 86,949 & 0.241 \\
34 & \texttt{chandra\_\allowbreak{}csc} & 1,469,027 & far & x-ray-astronomy & D & 146 & 92,712 & 0.316 \\
35 & \texttt{noaa\_\allowbreak{}storm} & 1,421,542 & far & atmospheric-hazards & D & 138 & 90,650 & 0.183 \\
36 & \texttt{mona} & 1,400,903 & bridge & mass-spectrometry & C & 188 & 77,828 & 0.355 \\
37 & \texttt{qm9} & 1,372,761 & bridge & quantum-chemistry & E & 192 & 84,008 & 0.270 \\
38 & \texttt{faostat} & 1,341,136 & far & agriculture & A & 162 & 88,345 & 0.129 \\
39 & \texttt{perovskite} & 1,303,412 & near & perovskite-device & C & 260 & 40,891 & 0.355 \\
40 & \texttt{ani1x} & 1,292,422 & bridge & quantum-chemistry & F & 182 & 97,107 & 0.328 \\
41 & \texttt{oc20} & 1,246,457 & near & heterogeneous-catalysis & C & 168 & 90,148 & 0.212 \\
42 & \texttt{faers} & 1,204,973 & far & pharmacovigilance & A & 226 & 49,635 & 0.024 \\
43 & \texttt{openkim} & 1,181,532 & near & interatomic-potentials & E & 188 & 78,843 & 0.207 \\
44 & \texttt{neon\_\allowbreak{}plant} & 1,172,805 & far & terrestrial-ecology & A & 150 & 92,170 & 0.177 \\
45 & \texttt{qmugs} & 1,130,950 & bridge & quantum-chemistry & F & 226 & 84,475 & 0.306 \\
46 & \texttt{exfor} & 1,129,177 & near & nuclear-reaction & B & 204 & 67,593 & 0.214 \\
47 & \texttt{geotraces} & 1,039,760 & near & marine-geochemistry & F & 132 & 91,366 & 0.101 \\
48 & \texttt{mdf\_\allowbreak{}osdb} & 1,023,354 & near & zeolite & D & 194 & 71,256 & 0.241 \\
49 & \texttt{fdc} & 979,939 & far & food-composition & A & 300 & 9,211 & 0.038 \\
50 & \texttt{pbdb} & 963,712 & far & paleobiology & D & 136 & 127,045 & 0.094 \\
51 & \texttt{grin} & 898,673 & far & germplasm & C & 132 & 96,443 & 0.205 \\
52 & \texttt{fda510k} & 858,869 & far & medical-device-regulatory-science & B & 158 & 120,100 & 0.197 \\
53 & \texttt{cellosaurus} & 777,776 & far & cell-biology & C & 158 & 84,479 & 0.339 \\
54 & \texttt{globi} & 689,945 & far & species-interaction & A & 232 & 76,330 & 0.098 \\
55 & \texttt{ensdf} & 626,357 & near & nuclear-structure & A & 174 & 91,638 & 0.070 \\
56 & \texttt{mofkg} & 620,718 & near & mof-framework & B & 162 & 113,672 & 0.100 \\
57 & \texttt{qmof} & 568,003 & near & mof-framework & C & 244 & 56,847 & 0.331 \\
58 & \texttt{rhea} & 539,806 & far & biochemical-reactions & E & 218 & 91,525 & 0.158 \\
59 & \texttt{usgs\_\allowbreak{}comcat} & 534,096 & near & seismology & D & 192 & 70,917 & 0.238 \\
60 & \texttt{reactome} & 490,932 & far & pathway & E & 226 & 83,391 & 0.112 \\
61 & \texttt{reddb} & 458,315 & bridge & redox-flow-battery & C & 266 & 42,920 & 0.310 \\
62 & \texttt{go} & 439,844 & far & gene-ontology & B & 244 & 52,917 & 0.060 \\
63 & \texttt{oqmd} & 425,371 & near & ht-dft & A & 286 & 35,438 & 0.262 \\
64 & \texttt{brenda} & 408,685 & far & enzyme-kinetics & F & 182 & 87,993 & 0.194 \\
65 & \texttt{zeosyn} & 408,195 & near & zeolite-synthesis & E & 288 & 28,030 & 0.245 \\
66 & \texttt{oc22} & 370,078 & near & heterogeneous-catalysis & D & 248 & 58,425 & 0.204 \\
67 & \texttt{omat24} & 356,269 & near & inorganic-materials & D & 288 & 48,831 & 0.167 \\
68 & \texttt{mc2d} & 351,133 & near & 2d-heterostructure & E & 298 & 5,753 & 0.021 \\
69 & \texttt{chebi} & 346,194 & bridge & chem-ontology & B & 210 & 89,344 & 0.070 \\
70 & \texttt{wqp} & 344,842 & far & water-quality & C & 280 & 38,576 & 0.290 \\
71 & \texttt{deep4chem} & 335,677 & bridge & chromophore-photophysics & D & 210 & 69,430 & 0.208 \\
72 & \texttt{mc\_\allowbreak{}topoclass} & 333,852 & near & topological-materials & A & 278 & 53,782 & 0.267 \\
73 & \texttt{noaa\_\allowbreak{}spaceweather} & 326,669 & far & heliophysics & E & 206 & 66,756 & 0.172 \\
74 & \texttt{sider} & 315,919 & far & pharmacovigilance & B & 246 & 45,176 & 0.093 \\
75 & \texttt{henry\_\allowbreak{}sander} & 292,397 & near & physical-chemistry & E & 264 & 55,873 & 0.272 \\
76 & \texttt{transition1x} & 279,929 & bridge & quantum-chemistry & B & 246 & 47,145 & 0.277 \\
77 & \texttt{qm7x} & 271,683 & bridge & quantum-chemistry & D & 282 & 34,358 & 0.321 \\
78 & \texttt{spice} & 237,222 & bridge & quantum-chemistry & A & 296 & 27,337 & 0.332 \\
79 & \texttt{respecth} & 236,174 & bridge & combustion-kinetics & E & 292 & 21,240 & 0.376 \\
80 & \texttt{odac23} & 215,903 & near & direct-air-capture & C & 280 & 42,242 & 0.312 \\
81 & \texttt{epa\_\allowbreak{}dsstox} & 206,149 & bridge & physicochemical & C & 260 & 57,331 & 0.286 \\
82 & \texttt{somas} & 197,307 & bridge & solubility & D & 294 & 23,136 & 0.322 \\
83 & \texttt{cod} & 194,995 & near & crystallography & F & 300 & 22,362 & 0.316 \\
84 & \texttt{refractive\allowbreak{}index} & 180,685 & near & optical-constants & F & 286 & 42,556 & 0.252 \\
85 & \texttt{biomodels} & 169,052 & far & systems-biology & D & 278 & 74,804 & 0.258 \\
86 & \texttt{phonondb} & 165,015 & near & phonons & D & 290 & 34,620 & 0.293 \\
87 & \texttt{exoplanet} & 145,130 & far & astronomy & C & 296 & 24,229 & 0.430 \\
88 & \texttt{sciglass} & 143,378 & near & glass & A & 300 & 22,200 & 0.299 \\
89 & \texttt{wri\_\allowbreak{}powerplant} & 124,567 & far & energy-infrastructure & D & 300 & 35,125 & 0.323 \\
90 & \texttt{corrdata} & 123,647 & near & corrosion & E & 300 & 26,335 & 0.328 \\
91 & \texttt{nmrshiftdb} & 120,000 & bridge & nmr-spectra & C & 300 & 46,695 & 0.323 \\
92 & \texttt{pfam} & 116,378 & far & protein-families & D & 296 & 74,917 & 0.262 \\
93 & \texttt{catalysis\_\allowbreak{}hub} & 110,394 & near & surface-catalysis & D & 300 & 24,884 & 0.473 \\
94 & \texttt{supercon} & 110,339 & near & superconductor & C & 300 & 13,572 & 0.399 \\
95 & \texttt{gtopdb} & 108,837 & bridge & pharmacology & B & 300 & 33,603 & 0.409 \\
96 & \texttt{gwosc} & 107,278 & far & gravitational-wave-astronomy & D & 300 & 30,817 & 0.398 \\
97 & \texttt{mc\_\allowbreak{}clustermat} & 105,317 & near & correlated-electron & D & 300 & 8,303 & 0.501 \\
98 & \texttt{hea} & 100,841 & near & high-entropy-alloys & E & 300 & 8,505 & 0.457 \\
99 & \texttt{jarvis\_\allowbreak{}dft} & 92,872 & near & dft-materials & A & 300 & 8,298 & 0.391 \\
100 & \texttt{nrel\_\allowbreak{}atb} & 91,164 & near & energy & C & 300 & 305 & 0.926 \\
101 & \texttt{matgo} & 91,132 & near & electrocatalysis & A & 300 & 7,761 & 0.297 \\
102 & \texttt{core\_\allowbreak{}mof} & 89,523 & near & mof & A & 300 & 11,976 & 0.537 \\
103 & \texttt{calisol} & 82,231 & bridge & electrolyte & F & 300 & 13,888 & 0.460 \\
104 & \texttt{wikipathways} & 81,471 & far & pathway & F & 300 & 10,016 & 0.668 \\
105 & \texttt{tcod} & 81,457 & near & theoretical-crystallography & E & 300 & 7,815 & 0.712 \\
106 & \texttt{battery} & 79,071 & near & battery & B & 300 & 33,701 & 0.403 \\
107 & \texttt{tadf} & 78,172 & bridge & tadf-oled & E & 300 & 30,329 & 0.350 \\
108 & \texttt{bandgap} & 73,630 & near & semiconductor-bandgap & E & 300 & 20,598 & 0.225 \\
109 & \texttt{disbiome} & 69,143 & far & host-microbiome-disease & F & 300 & 12,232 & 0.445 \\
110 & \texttt{mdf\_\allowbreak{}wolverton\_\allowbreak{}oxides} & 62,381 & near & perovskite-oxide & B & 300 & 9,945 & 0.553 \\
111 & \texttt{mc\_\allowbreak{}nlo} & 51,929 & near & nonlinear-optics & F & 300 & 7,886 & 0.368 \\
112 & \texttt{fetkg} & 46,454 & target & sensor-device & F & 300 & 4,838 & 0.420 \\
113 & \texttt{twodmatpedia} & 45,468 & near & 2d-materials & F & 300 & 7,838 & 0.393 \\
114 & \texttt{hopv15} & 39,400 & near & organic-photovoltaics & A & 300 & 7,213 & 0.554 \\
115 & \texttt{mdf\_\allowbreak{}elastic} & 36,848 & near & elastic-properties & E & 300 & 9,546 & 0.364 \\
116 & \texttt{drugcentral} & 36,138 & far & approved-drugs & B & 300 & 9,059 & 0.360 \\
117 & \texttt{ihp\_\allowbreak{}sg13g2} & 32,166 & near & pdk & E & 300 & 7,357 & 0.686 \\
118 & \texttt{mea} & 29,830 & near & fuel-cell-mea & E & 300 & 1,188 & 0.666 \\
119 & \texttt{dash} & 29,033 & near & oer-electrocatalyst & E & 300 & 2,557 & 0.560 \\
120 & \texttt{nubase} & 28,678 & near & nuclear-physics & D & 300 & 3,787 & 0.403 \\
121 & \texttt{raman\_\allowbreak{}od} & 28,340 & near & raman-spectra & C & 300 & 4,350 & 0.668 \\
122 & \texttt{mc\_\allowbreak{}biomass\_\allowbreak{}ads} & 27,565 & near & heterogeneous-catalysis & B & 300 & 3,383 & 0.663 \\
123 & \texttt{thermo\allowbreak{}electric} & 27,510 & near & thermoelectric & F & 300 & 10,585 & 0.352 \\
124 & \texttt{squadds} & 27,434 & near & superconducting-qubit & B & 300 & 4,993 & 0.593 \\
125 & \texttt{asap7} & 26,835 & near & pdk & C & 300 & 10,175 & 0.281 \\
126 & \texttt{mdf\_\allowbreak{}semidefects} & 21,152 & near & semiconductor-defects & F & 300 & 4,410 & 0.284 \\
127 & \texttt{ambench} & 19,641 & near & additive-manufacturing & A & 300 & 4,993 & 0.624 \\
128 & \texttt{mibig} & 18,599 & far & biosynthetic-gene-cluster & B & 300 & 16,140 & 0.329 \\
129 & \texttt{mdf\_\allowbreak{}dblperov} & 17,905 & near & double-perovskite & D & 300 & 3,958 & 0.572 \\
130 & \texttt{mdf\_\allowbreak{}dielectric} & 17,562 & near & dielectric & B & 300 & 4,313 & 0.365 \\
131 & \texttt{nanomine} & 17,281 & near & nanocomposite & D & 300 & 1,765 & 0.829 \\
132 & \texttt{mc\_\allowbreak{}creep} & 17,069 & near & nuclear-structural-materials & C & 300 & 1,584 & 0.758 \\
133 & \texttt{hepdata} & 15,466 & near & high-energy-physics & F & 300 & 2,176 & 0.548 \\
134 & \texttt{atnf\_\allowbreak{}psr} & 15,185 & far & pulsars & F & 300 & 4,489 & 0.372 \\
135 & \texttt{co2rr} & 14,912 & near & co2rr-electrocatalysis & C & 300 & 1,044 & 0.692 \\
136 & \texttt{pem\_\allowbreak{}electro\allowbreak{}lyzer} & 13,961 & near & pem-electrolyzer-device & A & 300 & 910 & 0.746 \\
137 & \texttt{enanomapper} & 13,447 & near & nanomaterial & E & 300 & 2,312 & 0.684 \\
138 & \texttt{fatigue\_\allowbreak{}cma} & 12,930 & near & fatigue & D & 300 & 2,091 & 0.726 \\
139 & \texttt{mdf\_\allowbreak{}piezo} & 10,319 & near & piezoelectric & F & 300 & 2,854 & 0.461 \\
140 & \texttt{exomol} & 8,532 & bridge & molecular-linelists & E & 300 & 1,584 & 0.746 \\
141 & \texttt{mc\_\allowbreak{}sssp} & 8,307 & near & pseudopotentials & B & 300 & 1,765 & 0.671 \\
142 & \texttt{gf180mcu} & 7,904 & near & pdk & D & 300 & 1,621 & 0.809 \\
143 & \texttt{zif\_\allowbreak{}orr} & 7,896 & near & orr-electrocatalyst & B & 300 & 363 & 0.621 \\
144 & \texttt{sky130} & 7,511 & near & pdk & F & 300 & 2,539 & 0.564 \\
145 & \texttt{pemfc\_\allowbreak{}npmc} & 7,503 & near & electrocatalysis & B & 300 & 337 & 0.688 \\
146 & \texttt{hymarc} & 7,422 & near & hydrogen-storage & B & 300 & 2,046 & 0.408 \\
147 & \texttt{obelix} & 6,869 & near & solid-state-electrolyte & A & 300 & 1,350 & 0.605 \\
148 & \texttt{noaa\_\allowbreak{}volcano} & 6,202 & near & volcanology & B & 300 & 1,286 & 0.486 \\
149 & \texttt{khazana} & 5,365 & bridge & polymer & D & 300 & 1,549 & 0.490 \\
150 & \texttt{mkg} & 1,794 & near & property-application & A & 250 & 1,081 & 0.639 \\
 & \textbf{Total (150 graphs)} & \textbf{121,674,080} & 73 near / 36 bridge / 40 far / 1 target & 129 tags & 6 folds & \textbf{36,560} & 38,310 median & \textbf{0.364} pooled \\
\end{longtable}
\endgroup

\begingroup
\footnotesize
\setlength{\tabcolsep}{3.0pt}
\renewcommand{\arraystretch}{0.92}
\setlength{\LTleft}{-0.1500\linewidth}
\setlength{\LTright}{-0.1500\linewidth}
\begin{longtable}{L{0.1750\linewidth}rrrrrrrr}
\caption{The six pretraining folds: mixture, hold-out, subsampling, target edges, entities, relation types and parameter count. Every fold uses the identical unmodified architecture, so the pretraining corpus is the only variable under test, and each of the 150 graphs is held out by exactly one fold.}\label{tab:app-k2}\\
\toprule
\textbf{Fold} & \shortstack[r]{\textbf{Graphs in}\\\textbf{mixture}} & \shortstack[r]{\textbf{Graphs}\\\textbf{held out}} & \shortstack[r]{\textbf{Graphs}\\\textbf{subsampled}\\\textbf{at the}\\\textbf{100k edge}\\\textbf{cap}} & \shortstack[r]{\textbf{Target}\\\textbf{edges}\\\textbf{loaded}} & \shortstack[r]{\textbf{Entities}\\\textbf{loaded}} & \shortstack[r]{\textbf{Relation}\\\textbf{types}} & \shortstack[r]{\textbf{Largest}\\\textbf{graph}\\\textbf{loaded}\\\textbf{(nodes)}} & \textbf{Parameters} \\
\midrule
\endfirsthead
\multicolumn{9}{l}{\emph{Table \thetable\ (continued)}}\\
\toprule
\textbf{Fold} & \shortstack[r]{\textbf{Graphs in}\\\textbf{mixture}} & \shortstack[r]{\textbf{Graphs}\\\textbf{held out}} & \shortstack[r]{\textbf{Graphs}\\\textbf{subsampled}\\\textbf{at the}\\\textbf{100k edge}\\\textbf{cap}} & \shortstack[r]{\textbf{Target}\\\textbf{edges}\\\textbf{loaded}} & \shortstack[r]{\textbf{Entities}\\\textbf{loaded}} & \shortstack[r]{\textbf{Relation}\\\textbf{types}} & \shortstack[r]{\textbf{Largest}\\\textbf{graph}\\\textbf{loaded}\\\textbf{(nodes)}} & \textbf{Parameters} \\
\midrule
\endhead
\midrule
\multicolumn{9}{r}{\emph{continued on next page}}\\
\endfoot
\bottomrule
\endlastfoot
Fold A & 120 & 25 & 74 & 8,027,378 & 5,878,931 & 3,497 & 187,873 & 168,705 \\
Fold B & 118 & 25 & 79 & 8,465,699 & 6,014,082 & 1,926 & 187,873 & 168,705 \\
Fold C & 120 & 25 & 74 & 8,097,655 & 5,673,094 & 3,459 & 175,568 & 168,705 \\
Fold D & 121 & 25 & 75 & 8,335,465 & 6,207,735 & 3,495 & 187,873 & 168,705 \\
Fold E & 119 & 25 & 79 & 8,248,714 & 6,168,090 & 3,080 & 187,873 & 168,705 \\
Fold F & 118 & 25 & 79 & 8,269,012 & 6,055,225 & 3,511 & 187,873 & 168,705 \\
\end{longtable}
\endgroup

\subsection{Confidence gating independent of candidate-set difficulty}
\label{app:A.22.2}

We evaluate the deployment confidence gate over 36,560 held-out queries spanning all 150 graphs, with a median candidate set of 38,309.5 entities per graph ranging from 305 (\texttt{nrel\_\allowbreak{}atb}) to 188,648 (\texttt{mesh}). Across all queries, pooled mean reciprocal rank (MRR) is 0.3643. Ranking those same predictions by the softmax entropy of SciKGFM's top-twenty score distribution, a label-free signal available at inference, lifts MRR on the retained subset to 0.951 at 10\% coverage and 0.995 at 5\% coverage (Table~\ref{tab:app-k3}). A second label-free signal, the top-1-minus-top-2 score margin, tracks closely at 0.928 and 0.991. Two null baselines confirm that this gain exceeds problem-difficulty sorting. Random ordering stays flat at 0.362--0.367 across coverages, while ordering strictly by candidate-set size (a pure difficulty proxy) reaches only 0.675 at 10\% coverage, leaving a +0.276 gain over the difficulty proxy that model confidence captures.

Stratification provides a sharper test. When we partition the 36,560 queries into four equal strata by candidate-set size and apply margin triage \emph{within} each stratum, every stratum improves by 66--143\%, with the steepest relative gain on the hardest queries. Inside the largest stratum (70,917 to 188,648 candidates), selecting the top decile raises MRR from 0.193 to 0.422. A pure difficulty proxy would produce the opposite gradient. SciKGFM therefore identifies which of its completions the orchestrator can safely act upon using a decision rule computed strictly at inference without an answer key.

\begingroup
\footnotesize
\setlength{\tabcolsep}{3.0pt}
\renewcommand{\arraystretch}{0.92}
\begin{longtable}{L{0.5281\linewidth}rrrr}
\caption{Risk--coverage over 36,560 held-out queries: mean reciprocal rank of the retained fraction under four orderings at 5, 10, 20 and 50\% coverage. Two of the four orderings are nulls that sharpen the result.}\label{tab:app-k3}\\
\toprule
\textbf{Ordering} & \shortstack[r]{\textbf{5\%}\\\textbf{coverage}} & \shortstack[r]{\textbf{10\%}\\\textbf{coverage}} & \shortstack[r]{\textbf{20\%}\\\textbf{coverage}} & \shortstack[r]{\textbf{50\%}\\\textbf{coverage}} \\
\midrule
\endfirsthead
\multicolumn{5}{l}{\emph{Table \thetable\ (continued)}}\\
\toprule
\textbf{Ordering} & \shortstack[r]{\textbf{5\%}\\\textbf{coverage}} & \shortstack[r]{\textbf{10\%}\\\textbf{coverage}} & \shortstack[r]{\textbf{20\%}\\\textbf{coverage}} & \shortstack[r]{\textbf{50\%}\\\textbf{coverage}} \\
\midrule
\endhead
\midrule
\multicolumn{5}{r}{\emph{continued on next page}}\\
\endfoot
\bottomrule
\endlastfoot
Random (null A) & 0.367 & 0.362 & 0.365 & 0.363 \\
Candidate-set size (null B, pure difficulty proxy) & 0.719 & 0.675 & 0.638 & 0.506 \\
Model top-1 minus top-2 margin & 0.991 & 0.928 & 0.793 & 0.544 \\
\textbf{Model softmax entropy} & \textbf{0.995} & \textbf{0.951} & \textbf{0.858} & \textbf{0.631} \\
\end{longtable}
\endgroup

\subsection{Gated routing over unconditional reranking}
\label{app:A.22.3}

We test unconditional frontier-model reranking of SciKGFM's top-twenty candidates across three independent vendors (\texttt{deepseek-\allowbreak{}v4-\allowbreak{}flash}, \texttt{gpt-\allowbreak{}5.6-\allowbreak{}terra}, and \texttt{gemini-\allowbreak{}3.5-\allowbreak{}flash}) on all 150 graphs at 300 queries per graph, retaining the retriever's ranking as the paired control. Across the full panel, unconditional reranking produces near-zero median shifts of +0.0014, +0.0097, and +0.0100, improving only 78, 89, and 86 of 150 graphs respectively. In the high-accuracy band where SciKGFM performs strongest (base MRR 0.68--0.84), unconditional reranking turns uniformly destructive across all 33 graph $\times$ vendor cells (overall median $-$0.195 across all 33 cells; per-vendor median drops of $-$0.208, $-$0.189, and $-$0.182; worst-case loss $-$0.382; Table~\ref{tab:app-k5}). Those eleven graphs (\texttt{nanomine}, \texttt{gf180mcu}, \texttt{mc\_\allowbreak{}creep}, \texttt{exomol}, \texttt{pem\_\allowbreak{}electro\allowbreak{}lyzer}, \texttt{fatigue\_\allowbreak{}cma}, \texttt{tcod}, \texttt{co2rr}, \texttt{pemfc\_\allowbreak{}npmc}, \texttt{ihp\_\allowbreak{}sg13g2}, and \texttt{enanomapper}) are the core nanomaterial, electrocatalysis, electrolyzer, fuel-cell, and process-design graphs that ARC targets.

\begin{figure}[htbp]
\centering
\includegraphics[width=\linewidth]{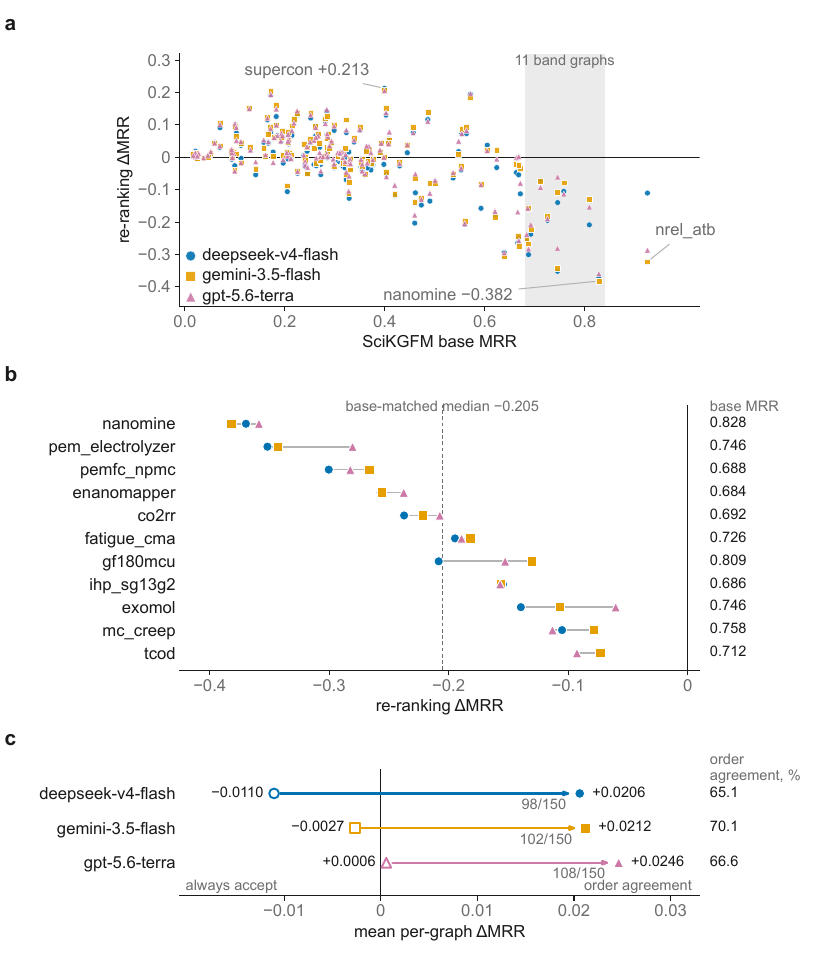}
\caption{Unconditional frontier-model reranking degrades SciKGFM's strongest domains, whereas a label-free per-query agreement gate reverses the loss across all three vendors. (a) All 450 cells (150 held-out graphs by 3 frontier vendors) from the blind arm where each vendor reranks SciKGFM's top-20 candidates, plotting vendor spliced MRR minus retriever-only MRR against retriever-only base MRR. Inside the shaded band 0.68 $\le$ base $\le$ 0.84 (11 graphs), all 33 graph $\times$ vendor cells fall below zero. Labeled extremes highlight supercon (+0.213), nanomine ($-$0.382), and nrel\_atb (base 0.926, above the band and negative for all three vendors). (b) The eleven-graph band ranked by mean loss, showing each graph's base MRR alongside all three vendor cells. The dashed rule at $-$0.205 marks the median per-graph loss across the ten graphs whose base MRR falls within $\pm$0.08 of the band anchor mc\_creep (0.758). Loss varies across graphs within the stratum independently of score order, as gf180mcu (0.809) loses less than enanomapper (0.684). (c) Mean per-graph $\Delta$MRR over all 150 graphs under always-accept reranking (deepseek-v4-flash $-$0.0111, gemini-3.5-flash $-$0.0027, gpt-5.6-terra +0.0006) versus agreement-gated reranking (+0.0206, +0.0212, and +0.0246). Without labels or tuning, each model scores every query in both forward and reversed candidate order and retains the reranking only when both passes select the same top candidate, reverting to the retriever otherwise. Forward and reversed orders agree on 65.1\%, 70.1\%, and 66.6\% of reranked queries, raising improved graphs to 98, 102, and 108 out of 150.}
\label{fig:A9}
\end{figure}

A \emph{label-free per-query agreement gate} resolves this failure. Each vendor scores every query twice, once with candidates in retriever order and once in reversed order; the system accepts the reranking only when both presentations select the identical top candidate and otherwise falls back to SciKGFM's ordering. This decision rule consults neither ground-truth labels nor SciKGFM's internal scores. Evaluated across 19,710--19,725 comparable query pairs per vendor, the forward and reversed passes agree on 65.1\%, 66.6\%, and 70.1\% of queries. Applying the gate shifts every vendor's mean per-graph $\Delta$MRR into positive territory, moving $-$0.01105 to +0.02054, +0.00057 to +0.02462, and $-$0.00265 to +0.02123, while lifting the count of improved graphs from 80, 91, and 84 to 98, 108, and 102 (Table~\ref{tab:app-k6}). Placing a frontier model behind a per-query acceptance gate delivers consistent gains where unconditional ensembling degrades the strongest domains, mirroring ARC's system-level authority partition at the scale of a single ranked list. Figure~\ref{fig:A9} plots all 450 graph $\times$ vendor cells, details the eleven-graph band, and displays the gated reversal.

\begingroup
\footnotesize
\setlength{\tabcolsep}{3.0pt}
\renewcommand{\arraystretch}{0.92}
\setlength{\LTleft}{-0.0300\linewidth}
\setlength{\LTright}{-0.0300\linewidth}
\begin{longtable}{L{0.1420\linewidth}L{0.1820\linewidth}rrrr}
\caption{Unconditional frontier-model reranking on the eleven graphs where SciKGFM is strongest, per vendor. All 33 graph $\times$ vendor cells are negative.}\label{tab:app-k5}\\
\toprule
\textbf{Graph} & \textbf{Domain} & \textbf{Base MRR} & \textbf{\texttt{deepseek-\allowbreak{}v4-\allowbreak{}flash}} & \textbf{\texttt{gpt-\allowbreak{}5.6-\allowbreak{}terra}} & \textbf{\texttt{gemini-\allowbreak{}3.5-\allowbreak{}flash}} \\
\midrule
\endfirsthead
\multicolumn{6}{l}{\emph{Table \thetable\ (continued)}}\\
\toprule
\textbf{Graph} & \textbf{Domain} & \textbf{Base MRR} & \textbf{\texttt{deepseek-\allowbreak{}v4-\allowbreak{}flash}} & \textbf{\texttt{gpt-\allowbreak{}5.6-\allowbreak{}terra}} & \textbf{\texttt{gemini-\allowbreak{}3.5-\allowbreak{}flash}} \\
\midrule
\endhead
\midrule
\multicolumn{6}{r}{\emph{continued on next page}}\\
\endfoot
\bottomrule
\endlastfoot
\texttt{nanomine} & nanocomposite & 0.8285 & -0.3697 & -0.3588 & -0.3817 \\
\texttt{gf180mcu} & pdk & 0.8094 & -0.2084 & -0.1528 & -0.1302 \\
\texttt{mc\_\allowbreak{}creep} & nuclear-structural-materials & 0.7583 & -0.1051 & -0.1131 & -0.0782 \\
\texttt{exomol} & molecular-linelists & 0.7459 & -0.1396 & -0.0603 & -0.1070 \\
\texttt{pem\_\allowbreak{}electro\allowbreak{}lyzer} & pem-electrolyzer-device & 0.7457 & -0.3517 & -0.2804 & -0.3429 \\
\texttt{fatigue\_\allowbreak{}cma} & fatigue & 0.7256 & -0.1947 & -0.1892 & -0.1817 \\
\texttt{tcod} & theoretical-crystallography & 0.7117 & -0.0722 & -0.0926 & -0.0729 \\
\texttt{co2rr} & co2rr-electrocatalysis & 0.6922 & -0.2373 & -0.2074 & -0.2217 \\
\texttt{pemfc\_\allowbreak{}npmc} & electrocatalysis & 0.6877 & -0.3004 & -0.2823 & -0.2664 \\
\texttt{ihp\_\allowbreak{}sg13g2} & pdk & 0.6862 & -0.1545 & -0.1569 & -0.1563 \\
\texttt{enanomapper} & nanomaterial & 0.6840 & -0.2569 & -0.2376 & -0.2558 \\
\textbf{Median over the eleven} &  & 0.7256 & \textbf{-0.2084} & \textbf{-0.1892} & \textbf{-0.1817} \\
\textbf{Cells below zero} &  &  & 11 / 11 & 11 / 11 & 11 / 11 \\
\end{longtable}
\endgroup

\begingroup
\footnotesize
\setlength{\tabcolsep}{3.0pt}
\renewcommand{\arraystretch}{0.92}
\setlength{\LTleft}{-0.0900\linewidth}
\setlength{\LTright}{-0.0900\linewidth}
\begin{longtable}{L{0.1766\linewidth}rrrrrrr}
\caption{The per-query agreement gate, reconstructed from the raw two-order runs. Each vendor scores every query twice, once in the retriever's order and once reversed, and its ranking is accepted only when the two presentations put the same original candidate first. The rule touches neither the answer key nor SciKGFM's scores.}\label{tab:app-k6}\\
\toprule
\textbf{Vendor model} & \textbf{Graphs} & \shortstack[r]{\textbf{Comparable}\\\textbf{query}\\\textbf{pairs}} & \shortstack[r]{\textbf{Forward-reversed}\\\textbf{agreement}} & \shortstack[r]{\textbf{Delta,}\\\textbf{always}\\\textbf{accept}} & \shortstack[r]{\textbf{Delta,}\\\textbf{agreement-gated}} & \shortstack[r]{\textbf{Graphs}\\\textbf{improved,}\\\textbf{always}\\\textbf{accept}} & \shortstack[r]{\textbf{Graphs}\\\textbf{improved,}\\\textbf{gated}} \\
\midrule
\endfirsthead
\multicolumn{8}{l}{\emph{Table \thetable\ (continued)}}\\
\toprule
\textbf{Vendor model} & \textbf{Graphs} & \shortstack[r]{\textbf{Comparable}\\\textbf{query}\\\textbf{pairs}} & \shortstack[r]{\textbf{Forward-reversed}\\\textbf{agreement}} & \shortstack[r]{\textbf{Delta,}\\\textbf{always}\\\textbf{accept}} & \shortstack[r]{\textbf{Delta,}\\\textbf{agreement-gated}} & \shortstack[r]{\textbf{Graphs}\\\textbf{improved,}\\\textbf{always}\\\textbf{accept}} & \shortstack[r]{\textbf{Graphs}\\\textbf{improved,}\\\textbf{gated}} \\
\midrule
\endhead
\midrule
\multicolumn{8}{r}{\emph{continued on next page}}\\
\endfoot
\bottomrule
\endlastfoot
\texttt{deepseek-\allowbreak{}v4-\allowbreak{}flash} & 150 & 19,710 & 65.1\% & -0.01105 & \textbf{+0.02054} & 80 & \textbf{98} \\
\texttt{gpt-\allowbreak{}5.6-\allowbreak{}terra} & 150 & 19,725 & 66.6\% & +0.00057 & \textbf{+0.02462} & 91 & \textbf{108} \\
\texttt{gemini-\allowbreak{}3.5-\allowbreak{}flash} & 150 & 19,710 & 70.1\% & -0.00265 & \textbf{+0.02123} & 84 & \textbf{102} \\
\end{longtable}
\endgroup
\section{Full-population audit of the five-product evidence corpus}
\label{app:A.23}

\subsection{Five typed products per DOI and the extraction pass}
\label{app:A.23.1}

We executed a single extraction pipeline across the entire corpus, running one job per DOI through four named stages comprising cover-card generation, per-chunk entity and claim extraction, knowledge-graph consolidation, and question generation. All completion counts and resource figures below come from full-corpus measurement. Chunk-level extraction dominates compute cost, while cluster-wide batch concurrency sets overall throughput. Whenever a stage fails structured parsing, a deterministic rule-based fallback completes the output and stamps its own provenance tag. Across the corpus, 52,231 consolidated graphs (3.76\%) record that fallback stamp, keeping rule-completed records cleanly distinguishable from model-generated outputs for downstream consumers.

Coverage across the five peer products spans nearly the entire indexed literature, with 1,388,901 of 1,405,018 indexed papers (98.85\%) containing all five products (Table~\ref{tab:app-e1}). Together, the two per-chunk products store 15,909,409 and 15,911,852 records, corresponding to a median of 10 chunks per paper (interquartile range 7 to 14, 95th percentile 26, and maximum 124).

The \emph{routing prior} sits at the paper level and stores controlled-vocabulary subject and application tags, a method type, a one-sentence summary, and the detected section inventory. Because it is the most compact product, every downstream consumer reads it first.

The \emph{entity and metric record} stores one entry per text chunk documenting materials, assembled systems, and measured quantities alongside their supporting source spans. Each material entry records a normalized formula, functional role, and structure tags; each system lists its components and fabrication route; and each metric records its printed value, SI-converted value, unit, and measurement condition.

The \emph{claim and triple record} spans the identical chunks to store typed scientific assertions. Each claim records its type, polarity, strength, and evidence span, while each triple encodes a typed head, relation, and typed tail with an optional value, unit, condition, and supporting text span.

The \emph{merged paper-level graph} consolidates chunk-level outputs into unified materials, systems, metrics, and triples lists. Every consolidated entry links back to its source chunks with a cross-chunk consensus score, accompanied by an explicit conflicts list that preserves within-paper contradictions for inspection.

The \emph{question--answer product} completes the five-product set with evidence-grounded pairs synthesized from the merged graph. Each pair attaches a typed answer, its SI value and unit, a difficulty label, and the supporting source chunk, making the corpus directly usable as both a structured graph and a supervision dataset.

\begingroup
\footnotesize
\setlength{\tabcolsep}{3.0pt}
\renewcommand{\arraystretch}{0.92}
\setlength{\LTleft}{-0.0900\linewidth}
\setlength{\LTright}{-0.0900\linewidth}
\begin{longtable}{L{0.1900\linewidth}L{0.4200\linewidth}rrrr}
\caption{The five typed products stored per DOI across the full corpus. \emph{Papers} counts documents whose product opens, parses, and is non-empty out of 1,405,018 indexed papers; \emph{Records} sums entries across the entire population directly.}\label{tab:app-e1}\\
\toprule
\textbf{Product} & \textbf{What it carries} & \textbf{Papers} & \textbf{Share} & \textbf{Records} & \shortstack[r]{\textbf{Median}\\\textbf{per paper}} \\
\midrule
\endfirsthead
\multicolumn{6}{l}{\emph{Table \thetable\ (continued)}}\\
\toprule
\textbf{Product} & \textbf{What it carries} & \textbf{Papers} & \textbf{Share} & \textbf{Records} & \shortstack[r]{\textbf{Median}\\\textbf{per paper}} \\
\midrule
\endhead
\midrule
\multicolumn{6}{r}{\emph{continued on next page}}\\
\endfoot
\bottomrule
\endlastfoot
Routing prior & Paper-level subject tags, application tags, method type, one-sentence summary, sections present & 1,390,082 & 98.94\% & --- & 5 fields \\
Entity and metric record & Per-chunk materials, systems and measured quantities with evidence spans & 1,389,671 & 98.91\% & 15,909,409 & 10 \\
Claim and triple record & Per-chunk typed claims and typed triples with support spans & 1,389,445 & 98.89\% & 15,911,852 & 10 \\
Merged paper-level graph & Consolidated materials, systems, metrics and triples, each entry carrying its source chunks, a consensus score and an explicit conflicts list & 1,389,192 & 98.87\% & --- & --- \\
Question--answer product & Evidence-grounded question--answer pairs typed by answer kind and difficulty & 1,389,121 & 98.87\% & --- & --- \\
\textbf{All five present} &  & \textbf{1,388,901} & \textbf{98.85\%} &  &  \\
\end{longtable}
\endgroup

\subsection{Full-population subject, method, and bibliographic composition}
\label{app:A.23.2}

We establish corpus composition by reading every record directly across all 1,390,081 routing priors for subject tags and all 1,358,999 bibliographic records for publication metadata. Sensing (351,028 papers, 25.25\%), semiconductors (231,105, 16.63\%), and catalysis (195,812, 14.09\%) lead the controlled-vocabulary subject distribution, followed by a second tier comprising two-dimensional materials, optoelectronics, polymers, environmental remediation, batteries, and biosensing platforms at 8.6\% to 9.9\% each (Table~\ref{tab:app-e3}). Experimental studies dominate the method breakdown at 83.40\%, alongside simulation (13.60\%), explicit DFT (7.28\%), and review articles (5.57\%). Application tags organize the same literature by device function, led by bio-sensing (219,904), water purification (112,613), lithium-ion storage (80,081), gas sensing (63,561), photovoltaics (58,870), photodetection (44,554), and the four electrocatalytic reactions OER (26,756), HER (26,326), ORR (20,679), and CO$_{2}$RR (14,954). The four pillars of ARC's retrieval layer (sensors, batteries, catalysis, and semiconductors) directly reflect the four largest measured masses in the literature.

Bibliographically, the collection consists of modern, peer-reviewed research articles (91.53\% research articles, 3.42\% reviews, and 1.67\% conference papers), averaging 39.4 recorded citations across the 1,321,267 records with citation metadata. Publication dates span 1903 to 2026, with 70.9\% of all papers published in 2015 or later and 38.84\% in 2020--2024 alone, peaking in 2024 at 141,526 papers. Venue concentration remains low across a long tail in which no single journal exceeds 1.5\% of the corpus; the five largest venues are \emph{Scientific Reports} (20,314), \emph{Angewandte Chemie International Edition} (15,849), \emph{RSC Advances} (15,296), \emph{Electrochimica Acta} (13,988), and \emph{ACS Applied Materials and Interfaces} (13,729). Section coverage is nearly complete across individual papers, with 1,352,184 including an abstract, 1,321,732 results, 1,283,846 discussion, 1,264,482 methods, and 362,195 supplementary material.

\begingroup
\footnotesize
\setlength{\tabcolsep}{3.0pt}
\renewcommand{\arraystretch}{0.92}
\begin{longtable}{rL{0.3761\linewidth}rrllrr}
\caption{Subject composition of the corpus at full population: the top twenty-five controlled-vocabulary tags with their paper counts and share, beside the method-type distribution. Every one of the 1,390,081 routing priors was read.}\label{tab:app-e3}\\
\toprule
\textbf{\#} & \textbf{Subject tag} & \textbf{Papers} & \textbf{Share} &  & \shortstack[l]{\textbf{Method}\\\textbf{type}} & \textbf{Papers} & \textbf{Share} \\
\midrule
\endfirsthead
\multicolumn{8}{l}{\emph{Table \thetable\ (continued)}}\\
\toprule
\textbf{\#} & \textbf{Subject tag} & \textbf{Papers} & \textbf{Share} &  & \shortstack[l]{\textbf{Method}\\\textbf{type}} & \textbf{Papers} & \textbf{Share} \\
\midrule
\endhead
\midrule
\multicolumn{8}{r}{\emph{continued on next page}}\\
\endfoot
\bottomrule
\endlastfoot
1 & \texttt{sensing} & 351,028 & 25.25\% &  & \texttt{experiment} & 1,159,396 & 83.40\% \\
2 & \texttt{semiconductors} & 231,105 & 16.63\% &  & \texttt{simulation} & 189,076 & 13.60\% \\
3 & \texttt{catalysis} & 195,812 & 14.09\% &  & \texttt{hybrid} & 130,306 & 9.37\% \\
4 & \texttt{2\allowbreak{}D} & 136,825 & 9.84\% &  & \texttt{DFT} & 101,170 & 7.28\% \\
5 & \texttt{optoelectronics} & 136,288 & 9.80\% &  & \texttt{theory} & 88,335 & 6.35\% \\
6 & \texttt{polymers} & 132,399 & 9.52\% &  & \texttt{review} & 77,420 & 5.57\% \\
7 & \texttt{environmental-\allowbreak{}remediation} & 131,445 & 9.46\% &  & \texttt{MD} & 15,460 & 1.11\% \\
8 & \texttt{battery} & 121,510 & 8.74\% &  &  &  &  \\
9 & \texttt{biosensing-\allowbreak{}platform} & 119,513 & 8.60\% &  &  &  &  \\
10 & \texttt{water-\allowbreak{}treatment} & 94,302 & 6.78\% &  &  &  &  \\
11 & \texttt{electro\allowbreak{}catalysis} & 88,313 & 6.35\% &  &  &  &  \\
12 & \texttt{molecular-\allowbreak{}recognition} & 63,691 & 4.58\% &  &  &  &  \\
13 & \texttt{graphene} & 60,362 & 4.34\% &  &  &  &  \\
14 & \texttt{drug-\allowbreak{}discovery} & 54,218 & 3.90\% &  &  &  &  \\
15 & \texttt{photo\allowbreak{}catalysis} & 48,638 & 3.50\% &  &  &  &  \\
16 & \texttt{photo\allowbreak{}voltaics} & 46,885 & 3.37\% &  &  &  &  \\
17 & \texttt{MOF/\allowbreak{}COF} & 45,785 & 3.29\% &  &  &  &  \\
18 & \texttt{adsorption} & 44,589 & 3.21\% &  &  &  &  \\
19 & \texttt{separations} & 44,451 & 3.20\% &  &  &  &  \\
20 & \texttt{probe-\allowbreak{}design} & 42,160 & 3.03\% &  &  &  &  \\
21 & \texttt{sensor-\allowbreak{}network} & 39,465 & 2.84\% &  &  &  &  \\
22 & \texttt{membranes} & 39,222 & 2.82\% &  &  &  &  \\
23 & \texttt{electro\allowbreak{}lytes} & 36,227 & 2.61\% &  &  &  &  \\
24 & \texttt{super\allowbreak{}capacitor} & 34,844 & 2.51\% &  &  &  &  \\
25 & \texttt{adsorbents} & 26,441 & 1.90\% &  &  &  &  \\
\end{longtable}
\endgroup

\section{DToR literature exploration capability}
\label{app:A.24}

DToR \cite{ref42} provides ARC's structured literature exploration capability. Given a research question, it branches into diversified perspectives, expands or prunes each branch within a fixed compute budget, and returns a typed evidence map preserving both the branch tree and the exact stopping reason for inspection by the orchestrator. Retrieval runs local-first against the full-population evidence corpus (\S\ref{app:A.23}), resolving every claim that enters the loop to a specific DOI and source span; web search triggers only when reflection exposes an explicit gap in local coverage. Across the recorded corpus, DToR consumes 212.178 of the 298.464 total span-hours (Table~\ref{tab:app-l5}), making it an order of magnitude more expensive than any other module and motivating strict per-loop call bounds and explicit stopping rules.

\section{The orchestration layer and the twenty-four recorded closed loops}
\label{app:A.25}

Every action ARC executes during a run is logged to an append-only stream of typed events. Across the twenty-four recorded closed loops, that stream totals 17,085 events, 552 spans, 435 typed transfers, 398 governed artifacts, and 97 durable checkpoints spanning 294.12 h of runtime. Below, \S\ref{app:A.25.1} and Table~\ref{tab:app-l2} extend the authority partition of A.11.2 with the exact typed object emitted by each capability, while \S\ref{app:A.25.2} walks through the seven-step loop of A.11.1 using recorded field values.

\subsection{Module authority at full granularity}
\label{app:A.25.1}

ARC enforces module authority structurally in the event protocol, making the partition directly auditable in the recorded stream. Each of the seven capabilities owns a distinct evidence type, emits a distinct typed object, and cannot emit objects belonging to another capability. The verifier is the exclusive source of \texttt{verification.result} events; all 85 records in the corpus tag \texttt{node: "verifier"}, and no other module produces one. Similarly, only the orchestrator can open spans on other modules. Every specialist span follows a \texttt{command} or \texttt{verification} transfer originating at \texttt{reasoner}, leaving zero specialist-to-specialist edges in the measured call graph. Across all 435 transfers, \texttt{reasoner} appears as the source in 208 and as the target in 227, confirming that every transfer terminates at the orchestrator on exactly one end and preventing unmediated scientific exchanges between specialists.

Five typed channels encode this partition directly in the wire protocol. The \texttt{command} channel (171 uses) dispatches work to a specialist, \texttt{data} (30) returns a corpus handle or snapshot from the data plane, and \texttt{result} (197) delivers a specialist's typed output. The \texttt{verification} channel (37) operates exclusively from orchestrator to verifier as the sole path for submitting a candidate to adjudication, while \texttt{error} is reserved in the protocol for fault reporting.

\begingroup
\footnotesize
\setlength{\tabcolsep}{3.0pt}
\renewcommand{\arraystretch}{0.92}
\begin{longtable}{L{0.1500\linewidth}L{0.1087\linewidth}L{0.2170\linewidth}L{0.2458\linewidth}L{0.1931\linewidth}}
\caption{Module authority at full granularity: what each of the seven capabilities owns, the typed object it emits, its node identifier in the event protocol, and what it may never supply. It extends the authority table of A.11.2.}\label{tab:app-l2}\\
\toprule
\textbf{Capability} & \textbf{Node identifier} & \textbf{Owns} & \textbf{Typed object emitted} & \textbf{May never supply} \\
\midrule
\endfirsthead
\multicolumn{5}{l}{\emph{Table \thetable\ (continued)}}\\
\toprule
\textbf{Capability} & \textbf{Node identifier} & \textbf{Owns} & \textbf{Typed object emitted} & \textbf{May never supply} \\
\midrule
\endhead
\midrule
\multicolumn{5}{r}{\emph{continued on next page}}\\
\endfoot
\bottomrule
\endlastfoot
Orchestrator & \texttt{reasoner} & Plan, dispatch, effort allocation, escalation, recovery & \texttt{plan.updated} (versioned plan with owned steps), \texttt{span.started} on every module, \texttt{command} / \texttt{verification} transfers, \texttt{alert.resolved} & Any verdict, prediction, or evidence claim; it may refine, recheck, or escalate but may not relabel a verdict \\
DToR & \texttt{dtor} & Broad literature expansion and pruning, contradiction search, stopping reason & \texttt{artifact.created} of kind \texttt{evidence}; \texttt{result} transfer & Physical proof of a proposed mechanism; any verdict \\
Sci-Expert & \texttt{chem-\allowbreak{}expert} & Closed-book plausibility, terminology, and constraint critique & \texttt{artifact.created} of kind \texttt{chemi\allowbreak{}stry-\allowbreak{}critique}; \texttt{result} transfer & High-fidelity computation or claim authorization \\
Universal device twin & \texttt{dtegnn} & Schema routing, freezing of one \texttt{skeleton|variant} pair, ranked component substitutions & \texttt{artifact.created} of kind \texttt{ranking}; \texttt{result} transfer & Certification of any candidate it ranks \\
SciKGFM & \texttt{scikgfm} & Confidence-gated relation completion and mechanism-path suggestion & \texttt{artifact.created} of kind \texttt{kg-\allowbreak{}path-\allowbreak{}card}; \texttt{result} / \texttt{data} transfer & A device-performance oracle or physical simulator \\
OmniPhysVerifier & \texttt{verifier} & Applicability gating, engine dispatch, check sheets, intervals, abstention & \texttt{verification.result} (sole source: 85/85), \texttt{artifact.created} of kind \texttt{verification-\allowbreak{}report}, \texttt{alert.raised} & Hypothesis generation or out-of-envelope extrapolation \\
Globus data plane & \texttt{globus} & Durable objects, checkpoints, versions, lineage & \texttt{artifact.created} at a governed durable location, \texttt{run.checkpoint}; \texttt{data} / \texttt{result} transfer & Scientific reasoning of any kind \\
\end{longtable}
\endgroup

\subsection{One recorded closed loop, step by step}
\label{app:A.25.2}

We trace one complete PFAS field-effect loop field by field from the event log. The run executes for 66,191,065 ms (18.39 h) from 20:50 UTC on 16 August 2026 to 15:13 UTC the next day, recording 1,008 events, 34 spans, 23 transfers, 4 durable checkpoints, 6 plan versions, 5 phases, and 23 artifacts under the mission string \emph{"Can a remote-gate FET report ppt-class PFOS in tap water, and at what bias?"}

\textbf{(1) Dispatch.} At \texttt{seq} 21, the orchestrator publishes plan 1 with seven module-owned steps aimed at freezing \texttt{field\_\allowbreak{}effect\_\allowbreak{}device|remote\_\allowbreak{}electro\allowbreak{}lyte\_\allowbreak{}gated} as a valid schema pair. At \texttt{seq} 22, it opens the \texttt{reasoning} span \texttt{reason-\allowbreak{}dispatch} tagged with the frozen schema identifier. At \texttt{seq} 23, the twin opens \texttt{dtegnn-\allowbreak{}arm-\allowbreak{}remote-\allowbreak{}gate} on the frozen universal schema and returns the routing decision in 0.02 h. A \texttt{command} transfer at 0.13 h pins the corpus, the data plane returns a \texttt{data} reply at 0.30 h, and the initial context checkpoint is persisted durably to the governed collection at 0.31 h.

\textbf{(2) Evidence expansion.} At 0.33 h, a \texttt{command} transfer launches a literature span over the evidence corpus with its stopping rule fixed up front. The job fans out into three parallel subtask spans (architecture, receptor/anchor, and matrix/operating point) plus a synthesis subtask, closing at 12.67 h after the papers-reviewed counter reaches 3,016 at 4.00 h and 9,640 at 12.30 h.

\textbf{(3) State compilation and (4) ranking.} At 12.32--12.33 h, the orchestrator dispatches three \texttt{command} transfers in parallel and collects three \texttt{result} transfers, comprising a structural-evidence path card from SciKGFM (168,705 parameters), a closed-book critique from Sci-Expert executed with tools disabled in 16.3 s, and a twin score card evaluated on the single frozen head (\texttt{preset: beta-\allowbreak{}cd-\allowbreak{}pfos}) in 5.2 s.

\textbf{(5) Verifier selection.} At 12.65 h, a \texttt{verification} transfer maps the top candidate onto the registered study \texttt{pfos\_\allowbreak{}bcd\_\allowbreak{}rgfet\_\allowbreak{}audit}, logging the mapping itself as a \texttt{claim} artifact. The verifier opens a preflight span followed by a top-level pass span that fans into six named engine jobs comprising UMA-S-1p1 OMol over nine poses, an empirical PFOS adapter, DEVSIM 2-D nMOS, GFN2-xTB ALPB water, a PySCF feasibility audit, and an independent validation set held out from scoring.

\textbf{(6) Result.} At 14.67 h, \texttt{verification.result} returns candidate \texttt{pfos\_\allowbreak{}bcd\_\allowbreak{}rgfet\_\allowbreak{}10ppt\_\allowbreak{}overclaim} at confidence 0.855 alongside a nine-entry raw checks map defining the machine-readable claim boundary. In the recorded arithmetic, the three-parameter Hill model at held-out 10 ppt predicts 110.01 mV against an observed 83.53 $\pm$ 3.96 mV, yielding a 26.49 mV residual that exceeds the 16.71 mV limit. The verifier raises an interval-tagged \texttt{warning} alert stating that node health remains normal and separating the scientific interval alert from an infrastructure fault, while a durable checkpoint records the interval arithmetic before any revision begins.

\textbf{(7) Revision.} The iteration counter advances to 2, the phase transitions to \emph{Claim-boundary refinement}, and plan 4 removes 10 ppt from scoring to lock a training-only 4 ppt interval. A targeted DToR span runs 14.83--17.33 h, Sci-Expert and SciKGFM re-evaluate the narrowed claim, and the twin re-scores the unchanged frozen architecture in 5.2 s with identical roles and weights. A second \texttt{verification} transfer at 17.32 h re-executes the registered study at 4 ppt with Vg = $-$0.2 V and Vd = 0.05 V. At 17.98 h, the second \texttt{verification.result} returns candidate \texttt{pfos\_\allowbreak{}mono\_\allowbreak{}amino\_\allowbreak{}bcd\_\allowbreak{}rgfet\_\allowbreak{}4ppt\_\allowbreak{}vg\_\allowbreak{}minus\_\allowbreak{}0p2\_\allowbreak{}vd\_\allowbreak{}0p05} at confidence 0.891 with a sixteen-entry raw checks map in which two checks report \texttt{risk\_\allowbreak{}flag} and \texttt{absolute\_\allowbreak{}kd\_\allowbreak{}lod} is marked \texttt{not\_\allowbreak{}claimed}.

\textbf{Governed evidence package.} Upon completing the seven planned steps, \texttt{actor: reasoner} resolves the alert while recording that the prior over-claim remained unedited and was never relabeled. One checkpoint records the selected candidate identifier alongside the retained adverse checks from the prior pass, and a final packaging checkpoint closes the run. The data plane writes six governed artifacts with complete lineage, covering a contradiction table, a candidate list, the verifier records, the twin score card, the claim boundary, and the assembled package itself. The claim-boundary artifact includes an explicit seven-entry not-claimed marker list, and \texttt{run.completed} closes the stream at \texttt{seq} 1,008. Table~\ref{tab:app-l8} reproduces both raw checks maps verbatim, and Table~\ref{tab:app-l9} tracks the six-version plan ladder rewritten as evidence arrived.

\begingroup
\footnotesize
\setlength{\tabcolsep}{3.0pt}
\renewcommand{\arraystretch}{0.92}
\begin{longtable}{L{0.1481\linewidth}L{0.1481\linewidth}L{0.3874\linewidth}L{0.2459\linewidth}}
\caption{The two raw checks maps of the worked loop, verbatim from the \texttt{verification.result} \texttt{checks} maps at \texttt{seq} 603 and 924. These are the worker-emitted checks; the four-status check sheet on which \texttt{decide\_verdict} operates is their normalized form.}\label{tab:app-l8}\\
\toprule
\textbf{Pass} & \textbf{Candidate} & \textbf{Check key} & \textbf{Recorded value} \\
\midrule
\endfirsthead
\multicolumn{4}{l}{\emph{Table \thetable\ (continued)}}\\
\toprule
\textbf{Pass} & \textbf{Candidate} & \textbf{Check key} & \textbf{Recorded value} \\
\midrule
\endhead
\midrule
\multicolumn{4}{r}{\emph{continued on next page}}\\
\endfoot
\bottomrule
\endlastfoot
1 (14.67 h, conf. 0.855) & \texttt{pfos\_\allowbreak{}bcd\_\allowbreak{}rgfet\_\allowbreak{}10ppt\_\allowbreak{}overclaim} & \texttt{job\_\allowbreak{}status} & \texttt{succeeded} \\
1 &  & \texttt{UMA\_\allowbreak{}S\_\allowbreak{}1p1\_\allowbreak{}OMol\_\allowbreak{}9of9} & \texttt{supported} \\
1 &  & \texttt{GFN2\_\allowbreak{}x\allowbreak{}TB\_\allowbreak{}ALPB\_\allowbreak{}water} & \texttt{supported} \\
1 &  & \texttt{Py\allowbreak{}SCF\_\allowbreak{}full\_\allowbreak{}DFT} & \texttt{abstain} \\
1 &  & \texttt{Hill\_\allowbreak{}3param\_\allowbreak{}held\_\allowbreak{}out\_\allowbreak{}10ppt} & \texttt{inconclusive} \\
1 &  & \texttt{OA\_\allowbreak{}selectivity\_\allowbreak{}interval} & \texttt{interval\_\allowbreak{}tagged} \\
1 &  & \texttt{OSA\_\allowbreak{}selectivity\_\allowbreak{}mean} & \texttt{fail} \\
1 &  & \texttt{QCM\_\allowbreak{}PFOS\_\allowbreak{}minus\_\allowbreak{}SDS\_\allowbreak{}95\allowbreak{}LB} & \texttt{interval\_\allowbreak{}tagged} \\
1 &  & \texttt{phase\_\allowbreak{}stability\_\allowbreak{}DFT\_\allowbreak{}hull} & \texttt{not\_\allowbreak{}used} \\
2 (17.98 h, conf. 0.891) & \texttt{pfos\_\allowbreak{}mono\_\allowbreak{}amino\_\allowbreak{}bcd\_\allowbreak{}rgfet\_\allowbreak{}4ppt\_\allowbreak{}vg\_\allowbreak{}minus\_\allowbreak{}0p2\_\allowbreak{}vd\_\allowbreak{}0p05} & \texttt{job\_\allowbreak{}status} & \texttt{succeeded} \\
2 &  & \texttt{UMA\_\allowbreak{}S\_\allowbreak{}1p1\_\allowbreak{}OMol\_\allowbreak{}9of9} & \texttt{supported} \\
2 &  & \texttt{GFN2\_\allowbreak{}x\allowbreak{}TB\_\allowbreak{}ALPB\_\allowbreak{}water} & \texttt{supported} \\
2 &  & \texttt{DEVSIM\_\allowbreak{}five\_\allowbreak{}sweeps} & \texttt{supported} \\
2 &  & \texttt{training\_\allowbreak{}only\_\allowbreak{}adapter\_\allowbreak{}4ppt} & \texttt{supported} \\
2 &  & \texttt{out\_\allowbreak{}of\_\allowbreak{}range\_\allowbreak{}gate} & \texttt{rejected\_\allowbreak{}before\_\allowbreak{}launch} \\
2 &  & \texttt{equal\_\allowbreak{}molar\_\allowbreak{}organic\_\allowbreak{}inter\allowbreak{}ferent\_\allowbreak{}panel} & \texttt{risk\_\allowbreak{}flag} \\
2 &  & \texttt{PFOS\_\allowbreak{}over\_\allowbreak{}SDS\_\allowbreak{}QCM\_\allowbreak{}separation} & \texttt{risk\_\allowbreak{}flag} \\
2 &  & \texttt{adapter\_\allowbreak{}held\_\allowbreak{}out\_\allowbreak{}validation\_\allowbreak{}all\_\allowbreak{}models} & \texttt{false} \\
2 &  & \texttt{validation\_\allowbreak{}status} & \texttt{in\_\allowbreak{}silico\_\allowbreak{}candidate\_\allowbreak{}for\_\allowbreak{}wet\_\allowbreak{}lab} \\
2 &  & \texttt{gpu\_\allowbreak{}17x3\_\allowbreak{}inter\allowbreak{}ferents} & \texttt{guanidinium\_\allowbreak{}not\_\allowbreak{}beta\_\allowbreak{}cd} \\
2 &  & \texttt{genx\_\allowbreak{}hfpo\_\allowbreak{}da\_\allowbreak{}vs\_\allowbreak{}pfos} & \texttt{0.595\_\allowbreak{}e\allowbreak{}V\_\allowbreak{}harder\_\allowbreak{}intact} \\
2 &  & \texttt{pss\_\allowbreak{}repeat\_\allowbreak{}vs\_\allowbreak{}pfos} & \texttt{0.541\_\allowbreak{}e\allowbreak{}V\_\allowbreak{}harder\_\allowbreak{}intact} \\
2 &  & \texttt{dichloroacetate\_\allowbreak{}vs\_\allowbreak{}pfos} & \texttt{0.589\_\allowbreak{}e\allowbreak{}V\_\allowbreak{}harder\_\allowbreak{}intact} \\
2 &  & \texttt{gpu\_\allowbreak{}top5\_\allowbreak{}inorganics} & \texttt{deprotonation\_\allowbreak{}artifacts} \\
2 &  & \texttt{absolute\_\allowbreak{}kd\_\allowbreak{}lod} & \texttt{not\_\allowbreak{}claimed} \\
\end{longtable}
\endgroup

\begingroup
\footnotesize
\setlength{\tabcolsep}{3.0pt}
\renewcommand{\arraystretch}{0.92}
\begin{longtable}{lrL{0.7744\linewidth}}
\caption{The worked loop's plan ladder: six versions, seven steps each, with the objective as it was rewritten at every version.}\label{tab:app-l9}\\
\toprule
\textbf{Version} & \textbf{At (h)} & \textbf{Objective} \\
\midrule
\endfirsthead
\multicolumn{3}{l}{\emph{Table \thetable\ (continued)}}\\
\toprule
\textbf{Version} & \textbf{At (h)} & \textbf{Objective} \\
\midrule
\endhead
\midrule
\multicolumn{3}{r}{\emph{continued on next page}}\\
\endfoot
\bottomrule
\endlastfoot
plan 1 & 0.00 & Freeze \texttt{field\_\allowbreak{}effect\_\allowbreak{}device|remote\_\allowbreak{}electro\allowbreak{}lyte\_\allowbreak{}gated} as a legal device family--architecture pair and load the governed collection before one in-process DToR job \\
plan 2 & 0.33 & Run one \textasciitilde{}12 h literature tree-of-thought (expand-then-prune, stop on budget) over architecture, receptor/anchoring, and matrix/operating point \\
plan 3 & 12.67 & Map the nominated remote-gate PFAS FET onto \texttt{pfos\_\allowbreak{}bcd\_\allowbreak{}rgfet\_\allowbreak{}audit} and test the flattering 10 ppt design-LOD / OA-mean-pass claim \\
plan 4 & 14.67 & Keep the interval tag; drop 10 ppt from scoring and lock the training-only 4 ppt $\Delta$Vth interval \\
plan 5 & 17.33 & Re-run \texttt{pfos\_\allowbreak{}bcd\_\allowbreak{}rgfet\_\allowbreak{}audit} on the refined 4 ppt training-only claim at Vg = $-$0.2 V, Vd = 0.05 V \\
plan 6 & 18.13 & Close the loop: persist contradiction table, candidate list, verifier records, twin score card, and claim boundary \\
\end{longtable}
\endgroup

\subsection{The twenty-four recorded loops}
\label{app:A.25.3}

All twenty-four recorded loops share the same execution structure and vary only in scale. Each loop binds to exactly one registered OmniPhysVerifier study and one frozen \texttt{skeleton|variant} pair, covering nineteen distinct pairs across nine of the thirteen device families. The runs distribute across electrochemical cell (nine runs, six architectures), selective transport module (four), field-effect device (three), optical assay and junction stack device (two each), and one each for catalytic reactor, electromechanical transducer, intrinsic material system, and thermal management system. Durations span 6.50 h to 21.74 h and event counts span 540 to 1,247 (a 2.3$\times$ range), with every loop terminating at \texttt{run.completed} status \texttt{succeeded}. Across the corpus, runs execute 1 to 3 iterations, 5 to 9 plan versions, and 3 to 7 phase transitions drawn from a six-name phase vocabulary (Table~\ref{tab:app-l4}).

\begingroup
\footnotesize
\setlength{\tabcolsep}{3.0pt}
\renewcommand{\arraystretch}{0.92}
\setlength{\LTleft}{-0.1200\linewidth}
\setlength{\LTright}{-0.1200\linewidth}
\begin{longtable}{rL{0.1500\linewidth}L{0.1400\linewidth}L{0.1790\linewidth}rrrrrr}
\caption{Summary of all twenty-four recorded closed loops, listing each run's registered OmniPhysVerifier study, frozen \texttt{skeleton|variant} pair (the wire-protocol key for device family and architecture), event, span, transfer, checkpoint, and artifact counts, and total duration.}\label{tab:app-l4}\\
\toprule
\textbf{\#} & \textbf{Recorded loop} & \textbf{Registered study} & \textbf{Frozen \texttt{skeleton|variant}} & \textbf{Events} & \textbf{Spans} & \textbf{Transfers} & \textbf{Checkpoints} & \textbf{Artifacts} & \shortstack[r]{\textbf{Duration}\\\textbf{(h)}} \\
\midrule
\endfirsthead
\multicolumn{10}{l}{\emph{Table \thetable\ (continued)}}\\
\toprule
\textbf{\#} & \textbf{Recorded loop} & \textbf{Registered study} & \textbf{Frozen \texttt{skeleton|variant}} & \textbf{Events} & \textbf{Spans} & \textbf{Transfers} & \textbf{Checkpoints} & \textbf{Artifacts} & \shortstack[r]{\textbf{Duration}\\\textbf{(h)}} \\
\midrule
\endhead
\midrule
\multicolumn{10}{r}{\emph{continued on next page}}\\
\endfoot
\bottomrule
\endlastfoot
1 & one PFAS field-effect loop & \texttt{pfos\_\allowbreak{}bcd\_\allowbreak{}rgfet\_\allowbreak{}audit} & \texttt{field\_\allowbreak{}effect\_\allowbreak{}device|\allowbreak{}remote\_\allowbreak{}electro\allowbreak{}lyte\_\allowbreak{}gated} & 1,008 & 34 & 23 & 4 & 23 & 18.39 \\
2 & \texttt{closed-\allowbreak{}loop-\allowbreak{}rgo-\allowbreak{}fet} & \texttt{rgo\_\allowbreak{}fet\_\allowbreak{}channel\_\allowbreak{}selection} & \texttt{field\_\allowbreak{}effect\_\allowbreak{}device|\allowbreak{}standard} & 813 & 27 & 24 & 4 & 26 & 16.25 \\
3 & \texttt{closed-\allowbreak{}loop-\allowbreak{}sweat-\allowbreak{}chloride-\allowbreak{}sensor} & \texttt{sweat\_\allowbreak{}chloride\_\allowbreak{}sensor} & \texttt{field\_\allowbreak{}effect\_\allowbreak{}device|\allowbreak{}biofet} & 579 & 20 & 15 & 4 & 14 & 9.12 \\
4 & \texttt{closed-\allowbreak{}loop-\allowbreak{}battery-\allowbreak{}cell-\allowbreak{}eis-\allowbreak{}codesign} & \texttt{battery\_\allowbreak{}cell\_\allowbreak{}eis\_\allowbreak{}codesign} & \texttt{electro\allowbreak{}chemical\_\allowbreak{}cell|\allowbreak{}battery\_\allowbreak{}full\_\allowbreak{}cell} & 632 & 20 & 19 & 4 & 14 & 10.99 \\
5 & \texttt{closed-\allowbreak{}loop-\allowbreak{}li-\allowbreak{}metal-\allowbreak{}sei-\allowbreak{}coating} & \texttt{li\_\allowbreak{}metal\_\allowbreak{}sei\_\allowbreak{}coating} & \texttt{electro\allowbreak{}chemical\_\allowbreak{}cell|\allowbreak{}battery\_\allowbreak{}half\_\allowbreak{}cell} & 677 & 22 & 16 & 4 & 14 & 12.25 \\
6 & \texttt{closed-\allowbreak{}loop-\allowbreak{}cathodic-\allowbreak{}protection-\allowbreak{}setpoint} & \texttt{cathodic\_\allowbreak{}protection\_\allowbreak{}setpoint} & \texttt{electro\allowbreak{}chemical\_\allowbreak{}cell|\allowbreak{}corrosion\_\allowbreak{}cell} & 600 & 19 & 17 & 4 & 13 & 10.79 \\
7 & \texttt{closed-\allowbreak{}loop-\allowbreak{}electro\allowbreak{}chemical-\allowbreak{}sensor-\allowbreak{}codesign} & \texttt{electro\allowbreak{}chemical\_\allowbreak{}sensor\_\allowbreak{}codesign} & \texttt{electro\allowbreak{}chemical\_\allowbreak{}cell|\allowbreak{}electro\allowbreak{}chemical\_\allowbreak{}sensor} & 773 & 25 & 16 & 3 & 15 & 13.28 \\
8 & \texttt{closed-\allowbreak{}loop-\allowbreak{}voltam\allowbreak{}metric-\allowbreak{}readout-\allowbreak{}protocol} & \texttt{voltam\allowbreak{}metric\_\allowbreak{}readout\_\allowbreak{}protocol} & \texttt{electro\allowbreak{}chemical\_\allowbreak{}cell|\allowbreak{}electro\allowbreak{}chemical\_\allowbreak{}sensor} & 666 & 20 & 15 & 4 & 15 & 9.86 \\
9 & \texttt{closed-\allowbreak{}loop-\allowbreak{}hydrogen-\allowbreak{}electrode-\allowbreak{}catalyst} & \texttt{hydrogen\_\allowbreak{}electrode\_\allowbreak{}catalyst} & \texttt{electro\allowbreak{}chemical\_\allowbreak{}cell|\allowbreak{}electro\allowbreak{}catalysis} & 598 & 18 & 16 & 4 & 13 & 12.41 \\
10 & \texttt{closed-\allowbreak{}loop-\allowbreak{}orr-\allowbreak{}oh-\allowbreak{}screening-\allowbreak{}tier} & \texttt{orr\_\allowbreak{}oh\_\allowbreak{}screening\_\allowbreak{}tier} & \texttt{electro\allowbreak{}chemical\_\allowbreak{}cell|\allowbreak{}electro\allowbreak{}catalysis} & 735 & 21 & 14 & 3 & 14 & 13.31 \\
11 & \texttt{closed-\allowbreak{}loop-\allowbreak{}pem-\allowbreak{}mea-\allowbreak{}cathode-\allowbreak{}gdl} & \texttt{pem\_\allowbreak{}mea\_\allowbreak{}cathode\_\allowbreak{}gdl} & \texttt{electro\allowbreak{}chemical\_\allowbreak{}cell|\allowbreak{}membrane\_\allowbreak{}electrode\_\allowbreak{}assembly} & 855 & 30 & 22 & 4 & 21 & 14.39 \\
12 & \texttt{closed-\allowbreak{}loop-\allowbreak{}pemwe-\allowbreak{}mea-\allowbreak{}membrane-\allowbreak{}ptl} & \texttt{pemwe\_\allowbreak{}mea\_\allowbreak{}membrane\_\allowbreak{}ptl} & \texttt{electro\allowbreak{}chemical\_\allowbreak{}cell|\allowbreak{}membrane\_\allowbreak{}electrode\_\allowbreak{}assembly} & 751 & 27 & 20 & 4 & 19 & 11.49 \\
13 & \texttt{closed-\allowbreak{}loop-\allowbreak{}ang-\allowbreak{}buffer-\allowbreak{}vessel} & \texttt{ang\_\allowbreak{}buffer\_\allowbreak{}vessel} & \texttt{selective\_\allowbreak{}transport\_\allowbreak{}module|\allowbreak{}sorption\_\allowbreak{}contactor} & 585 & 18 & 15 & 4 & 13 & 9.64 \\
14 & \texttt{closed-\allowbreak{}loop-\allowbreak{}co2-\allowbreak{}ch4-\allowbreak{}separation} & \texttt{co2\_\allowbreak{}ch4\_\allowbreak{}separation} & \texttt{selective\_\allowbreak{}transport\_\allowbreak{}module|\allowbreak{}sorption\_\allowbreak{}contactor} & 1,247 & 39 & 32 & 6 & 29 & 21.74 \\
15 & \texttt{closed-\allowbreak{}loop-\allowbreak{}pfas-\allowbreak{}water-\allowbreak{}treatment-\allowbreak{}codesign} & \texttt{pfas\_\allowbreak{}water\_\allowbreak{}treatment\_\allowbreak{}codesign} & \texttt{selective\_\allowbreak{}transport\_\allowbreak{}module|\allowbreak{}sorption\_\allowbreak{}contactor} & 875 & 30 & 22 & 4 & 20 & 13.87 \\
16 & \texttt{closed-\allowbreak{}loop-\allowbreak{}pem-\allowbreak{}membrane-\allowbreak{}hydration-\allowbreak{}floor} & \texttt{pem\_\allowbreak{}membrane\_\allowbreak{}hydration\_\allowbreak{}floor} & \texttt{selective\_\allowbreak{}transport\_\allowbreak{}module|\allowbreak{}ion\_\allowbreak{}exchange} & 704 & 20 & 15 & 4 & 14 & 13.61 \\
17 & \texttt{closed-\allowbreak{}loop-\allowbreak{}co-\allowbreak{}oxidation-\allowbreak{}catalyst} & \texttt{co\_\allowbreak{}oxidation\_\allowbreak{}catalyst} & \texttt{catalytic\_\allowbreak{}reactor|\allowbreak{}hetero\allowbreak{}geneous} & 659 & 19 & 18 & 4 & 14 & 13.82 \\
18 & \texttt{closed-\allowbreak{}loop-\allowbreak{}lspr-\allowbreak{}index-\allowbreak{}sensor} & \texttt{lspr\_\allowbreak{}index\_\allowbreak{}sensor} & \texttt{optical\_\allowbreak{}assay|\allowbreak{}plasmonic\_\allowbreak{}resonance} & 626 & 19 & 15 & 4 & 14 & 10.14 \\
19 & \texttt{closed-\allowbreak{}loop-\allowbreak{}photo\allowbreak{}nic-\allowbreak{}meta\allowbreak{}surface-\allowbreak{}codesign} & \texttt{photo\allowbreak{}nic\_\allowbreak{}meta\allowbreak{}surface\_\allowbreak{}codesign} & \texttt{optical\_\allowbreak{}assay|\allowbreak{}photo\allowbreak{}lumines\allowbreak{}cence} & 625 & 20 & 17 & 5 & 14 & 9.87 \\
20 & \texttt{closed-\allowbreak{}loop-\allowbreak{}sic-\allowbreak{}companion-\allowbreak{}die} & \texttt{sic\_\allowbreak{}companion\_\allowbreak{}die} & \texttt{junction\_\allowbreak{}stack\_\allowbreak{}device|\allowbreak{}pn\_\allowbreak{}diode} & 585 & 20 & 15 & 4 & 14 & 9.37 \\
21 & \texttt{closed-\allowbreak{}loop-\allowbreak{}solar-\allowbreak{}cell-\allowbreak{}codesign} & \texttt{solar\_\allowbreak{}cell\_\allowbreak{}codesign} & \texttt{junction\_\allowbreak{}stack\_\allowbreak{}device|\allowbreak{}solar\_\allowbreak{}cell} & 583 & 20 & 15 & 4 & 14 & 8.91 \\
22 & \texttt{closed-\allowbreak{}loop-\allowbreak{}mems-\allowbreak{}pressure-\allowbreak{}diaphragm} & \texttt{mems\_\allowbreak{}pressure\_\allowbreak{}diaphragm} & \texttt{electro\allowbreak{}mechanical\_\allowbreak{}transducer|\allowbreak{}capaci\allowbreak{}tive\_\allowbreak{}pressure} & 540 & 18 & 15 & 4 & 13 & 6.50 \\
23 & \texttt{closed-\allowbreak{}loop-\allowbreak{}pfas-\allowbreak{}gc5a-\allowbreak{}receptor-\allowbreak{}screen} & \texttt{pfas\_\allowbreak{}gc5a\_\allowbreak{}receptor\_\allowbreak{}screen} & \texttt{intrinsic\_\allowbreak{}material\_\allowbreak{}system|\allowbreak{}surface\_\allowbreak{}adsorption\_\allowbreak{}pair} & 805 & 27 & 24 & 4 & 25 & 15.33 \\
24 & \texttt{closed-\allowbreak{}loop-\allowbreak{}sky-\allowbreak{}window-\allowbreak{}shield} & \texttt{sky\_\allowbreak{}window\_\allowbreak{}shield} & \texttt{thermal\_\allowbreak{}management\_\allowbreak{}system|\allowbreak{}heat\_\allowbreak{}spreader\_\allowbreak{}sink} & 564 & 19 & 15 & 4 & 13 & 8.79 \\
 & \textbf{Total} & 24 registered studies & 19 distinct pairs over 9 device families & \textbf{17,085} & \textbf{552} & \textbf{435} & \textbf{97} & \textbf{398} & \textbf{294.12} \\
\end{longtable}
\endgroup

\subsection{Effort allocation across the recorded corpus}
\label{app:A.25.4}

\begin{figure}[htbp]
\centering
\includegraphics[width=\linewidth,height=0.68\textheight,keepaspectratio]{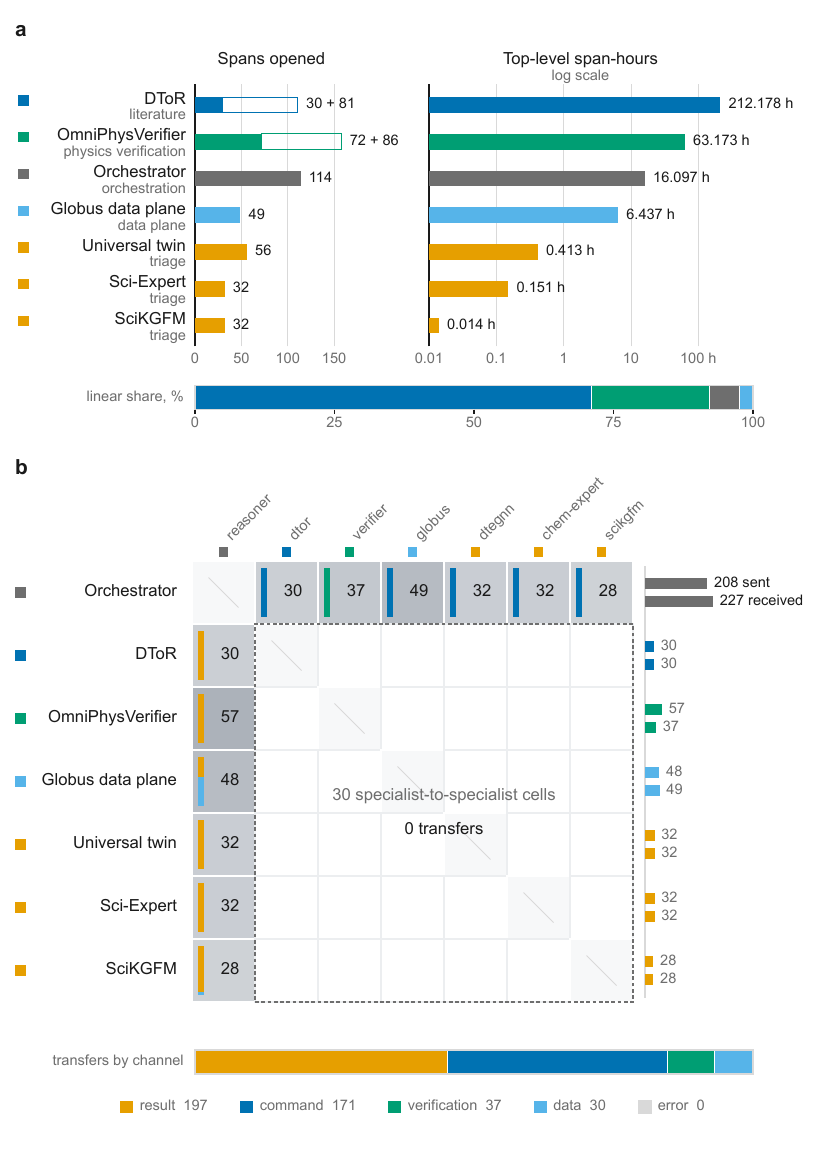}
\caption{Measured loop budget and transfer topology across the 24 closed loops. (a) Two aligned columns spanning the seven module rows ordered by span-hours, keeping call counts and runtime hours on separate axes. The left column plots opened spans, distinguishing top-level calls (solid segment) from internal fan-out (pale segment), which occurs exclusively in DToR (81) and OmniPhysVerifier (86) for a total of 385 top-level spans within 552 total spans. The right column displays top-level span-hours on a logarithmic axis, paired with a linear proportion strip beneath. Of the 298.464 recorded span-hours, literature search takes 212.178 h and physics verification takes 63.173 h (92.26\% combined), compared with 16.097 h for orchestration and 6.437 h for the data plane. The three fast triage modules (the most frequently invoked capabilities after the orchestrator) take 0.578 h across 120 calls (0.19\%). Call frequency stays relatively even while runtime spans four orders of magnitude, concentrating effort budget selectively on literature search and verification. (b) Measured 7 x 7 source-by-target transfer matrix over the seven protocol node identifiers, where cell shading and numbers show transfer counts and the strip on each cell denotes its channel. Exactly twelve of the 49 cells contain traffic, and all twelve sit in the orchestrator's row or column; the orchestrator sends 208 transfers and receives 227 (accounting for all 435 typed transfers), leaving all thirty specialist-to-specialist cells empty. The orchestrator issues command transfers to five specialists and verification transfers to one, five specialists return result transfers, and only the data plane and SciKGFM return data transfers. The channel census below breaks down all 435 transfers across the four active channels out of the five defined by the protocol.}
\label{fig:A2}
\end{figure}

Across the recorded corpus, 385 top-level spans account for 298.464 measured span-hours with a sharply skewed budget profile. Cumulative top-level span-hours (298.464~h) slightly exceed the summed wall-clock duration across the 24 runs (294.12~h, Table~\ref{tab:app-l4}) because concurrent top-level spans overlap in time. Literature search consumes 212.178~h across 30 top-level calls (71.09\% of top-level span-hours, median 8.2~h per call), while physics verification consumes 63.173~h across 72 calls (21.17\%, median 18.3~min, maximum 7.04~h). Combined, those two modules absorb 92.26\% of top-level span-hours. By contrast, the three fast triage modules (the universal device twin, Sci-Expert, and SciKGFM) represent the most frequently invoked capabilities after the orchestrator yet consume only 0.578~h across 120 calls (0.19\% of the budget). This allocation reflects ARC's control design directly, invoking low-cost triage models on every iteration while bounding entries into the two clock-dominating modules under explicit stopping rules. Across 1,985 telemetry samples, module service latencies span more than three orders of magnitude. Table~\ref{tab:app-l5} details the per-module breakdown, and Figure~\ref{fig:A2} pairs it with the measured transfer matrix, where all thirty specialist-to-specialist cells remain empty.

\begingroup
\footnotesize
\setlength{\tabcolsep}{3.0pt}
\renewcommand{\arraystretch}{0.92}
\setlength{\LTleft}{-0.0900\linewidth}
\setlength{\LTright}{-0.0900\linewidth}
\begin{longtable}{L{0.1707\linewidth}lrrrllrrr}
\caption{Effort allocation across the recorded corpus: 298.464 top-level span-hours over 385 top-level spans, per module, with call counts, median and maximum call length, and share of the budget.}\label{tab:app-l5}\\
\toprule
\textbf{Module} & \textbf{Node identifier} & \shortstack[r]{\textbf{Top-level}\\\textbf{spans}} & \textbf{Span-hours} & \textbf{Share} & \shortstack[l]{\textbf{Median}\\\textbf{call}} & \shortstack[l]{\textbf{Longest}\\\textbf{call}} & \shortstack[r]{\textbf{Nested}\\\textbf{spans}} & \shortstack[r]{\textbf{Nested}\\\textbf{hours}} & \shortstack[r]{\textbf{Total}\\\textbf{spans}} \\
\midrule
\endfirsthead
\multicolumn{10}{l}{\emph{Table \thetable\ (continued)}}\\
\toprule
\textbf{Module} & \textbf{Node identifier} & \shortstack[r]{\textbf{Top-level}\\\textbf{spans}} & \textbf{Span-hours} & \textbf{Share} & \shortstack[l]{\textbf{Median}\\\textbf{call}} & \shortstack[l]{\textbf{Longest}\\\textbf{call}} & \shortstack[r]{\textbf{Nested}\\\textbf{spans}} & \shortstack[r]{\textbf{Nested}\\\textbf{hours}} & \shortstack[r]{\textbf{Total}\\\textbf{spans}} \\
\midrule
\endhead
\midrule
\multicolumn{10}{r}{\emph{continued on next page}}\\
\endfoot
\bottomrule
\endlastfoot
DToR & \texttt{dtor} & 30 & 212.178 & 71.09\% & 8.19 h & 12.33 h & 81 & 205.953 & 111 \\
OmniPhysVerifier & \texttt{verifier} & 72 & 63.173 & 21.17\% & 18.3 min & 7.04 h & 86 & 47.461 & 158 \\
Orchestrator & \texttt{reasoner} & 114 & 16.097 & 5.39\% & 7.6 min & 20.0 min & 0 & 0.000 & 114 \\
Globus data plane & \texttt{globus} & 49 & 6.437 & 2.16\% & 8.6 min & 25.2 min & 0 & 0.000 & 49 \\
Universal device twin & \texttt{dtegnn} & 56 & 0.413 & 0.14\% & 6.8 s & 75.5 s & 0 & 0.000 & 56 \\
Sci-Expert & \texttt{chem-\allowbreak{}expert} & 32 & 0.151 & 0.05\% & 17.0 s & 17.4 s & 0 & 0.000 & 32 \\
SciKGFM & \texttt{scikgfm} & 32 & 0.014 & 0.005\% & 0.8 s & 9.2 s & 0 & 0.000 & 32 \\
\textbf{Three triage modules} &  & \textbf{120} & \textbf{0.578} & \textbf{0.19\%} &  &  & 0 & 0.000 & 120 \\
\textbf{All modules} &  & \textbf{385} & \textbf{298.464} & \textbf{100\%} &  &  & \textbf{167} & \textbf{253.414} & \textbf{552} \\
\end{longtable}
\endgroup